\PassOptionsToPackage{table}{xcolor}
\documentclass{thirdintel}
\providecommand{\tishorttitle}[1]{}\providecommand{\tidate}[1]{}\providecommand{\ticontact}[1]{}
\usepackage{newtxtext,newtxmath}

\renewcommand{\sfdefault}{qhv}
\usepackage[utf8]{inputenc}
\usepackage{array,tabularx}
\usepackage{xurl}
\hypersetup{
  pdftitle={THIRD-ARC: Diagnosing Perceptual Bottlenecks of LLM Agents in Interactive Games with Unknown Rules},
  pdfauthor={Jin Nakamura; Naoki Takahashi; Yoshihide Sawada; Fumiya Uchiyama; Shota Takashiro; Masanori Koyama; Kohei Hayashi}}
\makeatletter
\newcommand{\bstctlcite}[1]{\@bsphack\if@filesw
  \immediate\write\@auxout{\string\citation{#1}}\fi\@esphack}
\renewcommand{\AB@authnote}[1]{{\normalfont\textsuperscript{#1}}}
\renewcommand{\AB@affilnote}[1]{{\normalfont\textsuperscript{#1}}}
\makeatother
\newcommand{\rowrule}{\arrayrulecolor{black!25}\midrule[0.4pt]\arrayrulecolor{black}}
\usepackage{amsmath,amsfonts,bm}

\def\eqref#1{equation~\ref{#1}}

\def\1{\bm{1}}

\DeclareMathAlphabet{\mathsfit}{\encodingdefault}{\sfdefault}{m}{sl}
\SetMathAlphabet{\mathsfit}{bold}{\encodingdefault}{\sfdefault}{bx}{n}

\usepackage{amsmath,amssymb}
\usepackage{graphicx}
\usepackage{booktabs,longtable,multirow,makecell}
\usepackage{float,placeins,needspace}
\usepackage{fvextra}
\tcbuselibrary{breakable}

\makeatletter
\newcommand\ifmono{\ifdim\fontcharwd\font`\i=\fontcharwd\font`\m}
\DeclareUnicodeCharacter{2013}{\ifmono-\else\textendash\fi}
\DeclareUnicodeCharacter{2014}{\ifmono--\else\textemdash\fi}
\DeclareUnicodeCharacter{2011}{-}
\makeatother
\DeclareUnicodeCharacter{2192}{\ensuremath{\rightarrow}}
\DeclareUnicodeCharacter{00D7}{\ensuremath{\times}}
\DeclareUnicodeCharacter{00B0}{\ensuremath{^\circ}}

\definecolor{accent}{HTML}{0072B2}
\definecolor{pending}{HTML}{A33A20}
\definecolor{gameidcolor}{HTML}{2F4B6E}
\newcommand{\gameid}[1]{\texorpdfstring{\textcolor{gameidcolor}{\texttt{#1}}}{#1}}
\DeclareRobustCommand{\circled}[1]{\textcircled{\scriptsize #1}}
\makeatletter\let\inputtable\@@input\makeatother
\newcommand{\setresult}[2]{\expandafter\def\csname result@#1\endcsname{#2}}
\newcommand{\finalph}[1]{\ifcsname result@#1\endcsname\csname result@#1\endcsname\else\textcolor{pending}{\textsf{[VALUE]}}\fi}
\newcommand{\pendingresult}[1]{\ifcsname result@#1\endcsname\csname result@#1\endcsname\else\textemdash\fi}
\relax

\newcommand{\ClaimSolUnsupportedRange}{7.1\%--25.7\%}
\newcommand{\ClaimGLMUnsupportedRange}{5.4\%--17.5\%}
\newcommand{\ClaimSolRhoRange}{0.10\text{--}0.77}
\newcommand{\ClaimOpusSolTarget}{9 to 7}
\newcommand{\ClaimQwenSolLinked}{89\% to 94\%}
\newcommand{\ClaimOpusGLMTarget}{3 to 0}
\newcommand{\ClaimQwenGLMLinked}{70\% to 92\%}
\newcommand{\ClaimZeroGTRate}{9.37\% (555/5,925)}

\newcommand{\rawinput}[2]{\begin{tcolorbox}[breakable,enhanced,colback=white,colframe=black!45,boxrule=0.4pt,arc=0pt,left=5pt,right=5pt,top=4pt,bottom=4pt,title={#1},colbacktitle=black!6,coltitle=black,fonttitle=\sffamily\small]
\VerbatimInput[fontsize=\small,breaklines=true,breakafter={;:)]_,/},breakaftersymbolpre={},breaksymbolleft={},tabsize=2]{#2}
\end{tcolorbox}}
\newcommand{\rawinputfixed}[2]{\begin{tcolorbox}[enhanced,colback=white,colframe=black!45,boxrule=0.4pt,arc=0pt,left=5pt,right=5pt,top=4pt,bottom=4pt,title={#1},colbacktitle=black!6,coltitle=black,fonttitle=\sffamily\small]
\VerbatimInput[fontsize=\small,breaklines=true,breakafter={;:)]_,/},breakaftersymbolpre={},breaksymbolleft={},tabsize=2]{#2}
\end{tcolorbox}}

\makeatletter\ifdefined\@ti@shorttitle\else
\usepackage{verbatim}
\renewcommand{\rawinput}[2]{\par\noindent\textbf{\sffamily\small #1}\par\verbatiminput{#2}\par}
\renewcommand{\rawinputfixed}[2]{\rawinput{#1}{#2}}

\fi\makeatother
\setlist{nosep,leftmargin=1.5em}

\renewcommand{\floatpagefraction}{.75}
\makeatletter
\newcommand{\forcetopfloats}{%
  \let\ltx@figure\figure \renewcommand{\figure}[1][t]{\ltx@figure[t]}%
  \let\ltx@table\table \renewcommand{\table}[1][t]{\ltx@table[t]}}
\newcommand{\restorefloats}{%
  \renewcommand{\figure}[1][htbp]{\ltx@figure[!htbp]}%
  \renewcommand{\table}[1][htbp]{\ltx@table[!htbp]}}
\makeatother
\AddToHook{cmd/section/before}{\Needspace{6\baselineskip}}
\AddToHook{cmd/subsection/before}{\Needspace{3\baselineskip}}

\title{\textbf{THIRD-ARC: Diagnosing Perceptual Bottlenecks\protect\\
of LLM Agents in Interactive Games with Unknown Rules}}
\author[1,2]{Jin Nakamura}
\author[1,3]{Naoki Takahashi}
\author[1,4]{Yoshihide Sawada}
\author[1,5]{Fumiya Uchiyama}
\author[1,6]{Shota Takashiro}
\author[1,6]{Masanori Koyama}
\author[1,6]{Kohei Hayashi}
\makeatletter
\ifdefined\@ti@shorttitle
\affil[1]{Third Intelligence, Inc.\quad \textsuperscript{2}The University of Osaka\quad \textsuperscript{3}Hokkaido University\quad \textsuperscript{4}Aichi Sangyo University\protect\\
\textsuperscript{5}The Graduate University for Advanced Studies, SOKENDAI\quad \textsuperscript{6}The University of Tokyo}
\else % arXiv's HTML conversion does not read thirdintel.cls: list the affiliations one by one
\affil[1]{Third Intelligence, Inc.}
\affil[2]{The University of Osaka}
\affil[3]{Hokkaido University}
\affil[4]{Aichi Sangyo University}
\affil[5]{The Graduate University for Advanced Studies, SOKENDAI}
\affil[6]{The University of Tokyo}
\fi
\makeatother
\tishorttitle{THIRD-ARC}
\tidate{}
\ticontact{\href{mailto:jin.nakamura@ist.osaka-u.ac.jp}{jin.nakamura@ist.osaka-u.ac.jp}}
\newcommand{\repourl}{\url{https://github.com/third-intelligence/THIRD-ARC}}
\begin{document}

\maketitle

\forcetopfloats
\begin{abstract}
We introduce THIRD-ARC, a framework for evaluating LLM agents' perception via their action-selection reports, using textual integer-grid observations in ARC-AGI-3, which is a benchmark of interactive games with unknown rules, controls, and goals. It automatically labels screen changes and uses an LLM judge to compare them with agents' reports, identifying omissions, inaccurate descriptions, and unsupported claims; it evaluates what agents write, not their internal states. Across four models, errors vary by model and change type; even explicitly reported changes are sometimes misdescribed. To test whether detected errors hinder progress, we resume execution from identical states and histories, with and without a message describing a selected unreported or misreported change. The intervention improves reporting accuracy for the selected changes and increases aggregate level attainment in both Qwen3.8-Max and Opus5, consistent with the diagnosed errors having limited progress at some of the tested points. Code and data are available at \repourl.
\end{abstract}

\section{Introduction}

Autonomous agents often need to act before they understand an unfamiliar environment.
They must use interaction efficiently to learn how their actions affect the environment and what counts as success, updating their beliefs as they gather evidence.
ARC-AGI-3 captures this problem in novel interactive environments whose rules, action meanings, and goals are not given in advance~\citep{arcprize2026arcagi3,courtis2026opineworld}.
Each action can both advance the task and provide information about it.
Unlike text-based environments such as TextWorld, ALFWorld, and ScienceWorld~\citep{cote2018textworld,shridhar2021alfworld,wang2022scienceworld}, where the environment states the outcome of each action in natural language, the setting we study presents each screen to the agent only as a textual grid of integers, with no description of what changed; the agent must determine each change from the observations.
Recent work has used ARC-AGI-3 to study systematic exploration~\citep{rudakov2026graph}, online world-model construction and verification~\citep{courtis2026opineworld,skoutnev2026twin,lehmann2026tycho}, goal inference~\citep{skoutnev2026twin}, and structured test-time learning~\citep{arjmandi2026sensi}.

\begin{figure}[t]
\centering
\includegraphics[width=\linewidth]{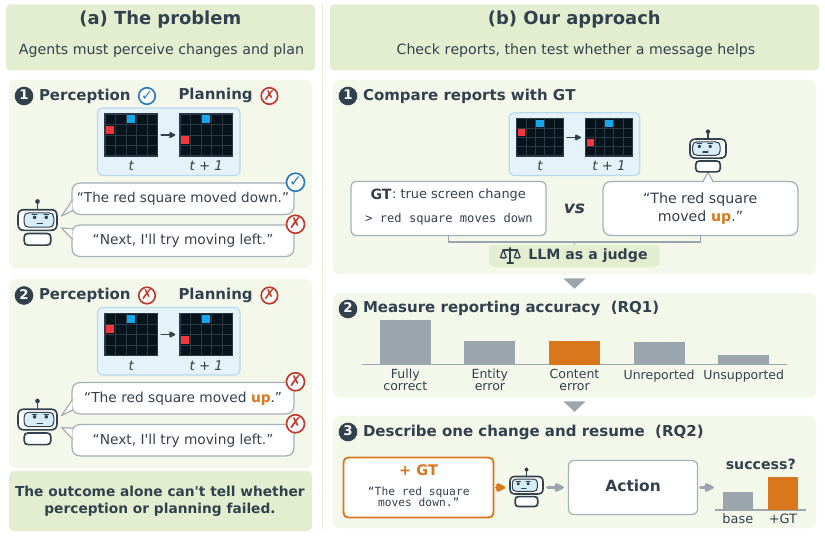}
\caption{
\textbf{Overview of the diagnostic problem and our framework, THIRD-ARC.}
\textbf{(a) Ambiguous task failure.}
The same failed outcome can follow an accurate report with an incorrect plan (\circled{1}) or an inaccurate report of a screen change (\circled{2}).
The outcome alone cannot distinguish these cases.
\textbf{(b) Evaluation and intervention.}
\circled{1} We automatically label screen changes and use an LLM judge to compare these ground-truth (GT) annotations with the report the agent uses to select its next action.
\circled{2} The judge evaluates how each GT change is reported and classifies each change claim as linked, unsupported, out of scope, or indeterminate (RQ1).
\circled{3} We resume execution from the same state and history, with and without a message describing an unreported or misreported change, and compare target-report accuracy and subsequent level attainment (RQ2).
}
\label{fig:intro_motivation}
\label{fig:screen_example}
\label{fig:ls20_concept}
\end{figure}

Although these tasks emphasize reasoning and planning, errors can begin in \emph{perception} and propagate to later stages.
We view perception as updating the agent's estimate of the environment state from the new observation, the preceding action, and retained information~\citep{kaelbling1998planning}, and we evaluate it through the free-form report that the agent writes and that is passed unchanged to its next action selection.
\citet{wen2025modality} document this pattern in rule generation and execution on static ARC-AGI, and \citet{arjmandi2026sensi} reports a similar effect on an agent's knowledge updates.
In unfamiliar interactive environments such as ARC-AGI-3, it is important to be able to recognize changes resulting from actions.
This is because perceptual errors in recognizing these changes can distort both the estimate of the current state and the evidence used to infer rules and goals.
Yet task failure alone cannot distinguish correct perception followed by faulty reasoning or planning from an earlier perceptual error (Figure~\ref{fig:intro_motivation}a).
Reasoning traces are also difficult to diagnose because observation descriptions, rule hypotheses, and action plans are often mixed in free-form text.
Even when perceptual claims can be identified, checking them against visual or structured observations requires semantic comparison rather than exact text matching.
Evaluating perception separately from task performance therefore requires both a reference for what was observable and a way to compare it with the agent's reports.

To address this gap, we develop THIRD-ARC (Transition-grounded, History-matched Intervention for Reporting Diagnosis on ARC-AGI-3), a framework for evaluating LLM agents' perception through the reports they use to select their next actions.
We score the change descriptions in these reports, not the agent's unobserved internal state.
Applied to ARC-AGI-3, the framework automatically generates ground-truth annotations of observable screen changes.
An LLM judge compares these annotations with the reports, and we check its judgments against those of human evaluators.
The evaluation identifies unreported changes, errors about what changed or how it changed, and change claims unsupported by the GT annotations.
Our first research question is:
\textbf{RQ1: How accurately do LLM agents report screen changes after their actions?}
We evaluate report completeness and accuracy across models, games, and change types.

A reporting error need not limit task performance: the change may be irrelevant to progress, or the agent may fail for other reasons.
Our second research question is therefore:
\textbf{RQ2: Does a message describing an unreported or misreported change improve target-report accuracy and level attainment?}
We use a common rule across games to select intervention targets from the RQ1 diagnosis, such as an object movement the agent failed to report.
We then resume execution from the same state and history, with and without a single message describing the selected change.
The message provides neither correct actions nor game-solving rules.
We compare the next report's accuracy on the target change and subsequent level attainment across conditions, testing whether supplying the specific change diagnosed in RQ1 improves both reporting and task execution.

Our contributions are threefold.
\begin{enumerate}
\item \textbf{A perception evaluation framework for interactive environments with unknown rules.}
Instantiated on ARC-AGI-3, the framework combines automatic screen-change labeling with LLM judging to identify unreported or misreported changes separately from task outcomes.
We release the change-extraction rules, judge prompts, intervention messages, and execution logs to support evaluation of other agents and games.

\item \textbf{An analysis of agents' perception during execution.}
Across Gemma4 31B~\citep{gemmateam2026gemma4}, Qwen3.8-27B~\citep{qwenteam2026qwen3827b}, Qwen3.8-Max~\citep{alibabacloud2026qwen38max}, and Claude Opus 5~\citep{anthropic2026opus5}, patterns of unreported changes and reporting errors differ by model and change type.
Agents also misdescribe changes they mention, so mention alone does not establish report accuracy.

\item \textbf{A targeted intervention framework for testing perceptual bottlenecks.}
By supplying only a diagnosed screen change and resuming from the same state and history, we test whether correcting that information improves subsequent reporting and task execution.
The intervention improves target-report accuracy and increases aggregate level attainment in both tested models, consistent with the diagnosed error having limited progress at some of the tested points.
\end{enumerate}

\FloatBarrier

\section{Related Work}
\paragraph{ARC-AGI-3 and agent failure analysis.}
ARC-AGI-3~\citep{arcprize2026arcagi3} evaluates agents in unfamiliar interactive games whose action effects and success conditions must be inferred through play.
Game suites such as BALROG~\citep{paglieri2025balrog} and VideoGameBench~\citep{zhang2025videogamebench} evaluate agents in existing game environments, whereas \citet{ying2025adaptive} propose novel games for studying adaptive world models.
lmgame-Bench~\citep{hu2026lmgame} additionally provides configurable perception, memory, and reasoning modules for probing component capabilities.
In ARC-AGI-3, Sensi~\citep{arjmandi2026sensi} separates observation from action selection and documents how erroneous descriptions of screen changes propagate into subsequent hypotheses and knowledge updates.
Perceptual bottlenecks and error propagation have also been studied in static abstract-reasoning tasks~\citep{wang2026reasoning,wen2025modality}; \citet{wang2026badseeing} disentangle perception from downstream reasoning in multimodal QA and reward perception during training.
These studies motivate examining the information used for decisions alongside task outcomes.
Text-based interactive environments such as TextWorld, ALFWorld, and ScienceWorld~\citep{cote2018textworld,shridhar2021alfworld,wang2022scienceworld} state the outcome of each action in natural language.
The step that we evaluate, determining what changed from the observations, is largely performed by the environment in those settings, whereas in our setting the agent receives each screen only as a grid of integers.
We focus on whether agents correctly report the visible consequences of their own actions.

\paragraph{Perception evaluation in agents}
Existing approaches differ in what they evaluate as well as in their reference information, environment coverage, and required agent outputs.
EmbodiedBench~\citep{yang2025embodiedbench} and CUADebug~\citep{zhang2026cuadebug} diagnose perceptual failures through episode analysis or human annotation, while AGMem~\citep{choi2026agmem} automates failure classification without constructing environment-derived perception GT.
Theory of Space~\citep{zhang2026theoryofspace} provides simulator-derived spatial GT but evaluates explicitly elicited cognitive maps in spatial-exploration tasks.
VAGEN~\citep{wang2025vagen} and HalluWorld~\citep{liu2026halluworld} provide environment-derived references across heterogeneous environments, but evaluate designated state-estimation/prediction fields and separately elicited probe answers, respectively.
Our framework automatically extracts visible-change GT across games with different dynamics and goals, then evaluates the free-form reports used for action selection.
It imposes no fixed state or map schema on the agent's reports and requires no additional diagnostic answers: reports may mix observations, hypotheses, and plans.

\paragraph{Information interventions and downstream behavior}
\citet{zenkri2026probing} compare RGB, RGB-D, and ground-truth symbolic observations in a sequential mechanical puzzle, finding that greater observation fidelity does not necessarily improve success; they also report rates of misinterpreting the state changes that follow the model's manipulations.
AgentDebug~\citep{zhu2025agentdebug} and CUADebug~\citep{zhang2026cuadebug} use diagnosed execution errors to provide corrective feedback for re-execution.
Similarly, REFLECT~\citep{lin2026reflect} and DoVer~\citep{ma2026dover} evaluate diagnosed failures through targeted intervention and re-execution.
Our intervention supplies a description of only one diagnosed visible change, once, without game-solving rules or correct actions. We compare continuations from the same state and history.
By measuring both target-report accuracy and subsequent level attainment, we test whether supplying this description improves both reporting and task execution.

\section{Evaluation Framework}\label{sec:method}
Figure~\ref{fig:intro_motivation}(b) gives an overview of the diagnosis and the intervention in THIRD-ARC. We compare action-induced changes with the reports used for the next decision. For diagnosed discrepancies, we then supply the corresponding change information and test its effect on subsequent reports and task execution.

\subsection{Agent Execution and External Evaluation}
We view \emph{perception} as updating the agent's estimate of the environment state from the new observation, the preceding action, and retained information, as in state estimation under partial observability~\citep{kaelbling1998planning}. At step $t$, the environment is in state $s_t\in\mathcal{S}$. The agent receives the observation $o_t=(f_{t,1},\ldots,f_{t,K_t})$, where $f_{t,k}$ is the $k$-th of the $K_t\geq1$ frames presented after action $a_{t-1}$ and each frame is an integer grid with values in $\{0,\ldots,15\}$. It then generates a free-form report, the \emph{Reasoning Log} $\ell_t$, and selects an action $a_t\in\mathcal{A}$. Actual Reasoning Logs can contain observations, rule hypotheses, and action plans. We compare the changes that $a_{t-1}$ causes in $o_t$ with $\ell_t$, which the agent then uses to select $a_t$. We evaluate the change descriptions in the Reasoning Log, not the agent's unobserved internal state.

The same evaluated model receives an observation, produces the Reasoning Log, and selects the next action using that log. A common harness constructs inputs, retains history, executes actions, and saves logs. Built on the official ARC-AGI-3 agent implementation~\citep{arcprize2026agents}, the harness presents screens as textual integer grids. After execution, an external LLM judge~\citep{zheng2023judging} scores the stored logs against reference records of actual screen changes, which we call Ground Truth (GT). The judge is separate from the evaluated agent and does not influence the agent's actions in RQ1. Its prompt combines a common judging procedure with game-specific evaluation rules.

\subsection{Reference Records of Visible Changes}
Each GT record identifies an entity and its visible change. For example, the scene in Figure~\ref{fig:intro_motivation} yields the record ``the red square moved one cell down.'' We call one such record a GT event.

We construct extraction rules from game code and screen transitions, checking object identity, visible attributes, and correspondence with the rendered screen. Extraction then runs deterministically on environment records and the frames actually presented to the agent. Human input is limited to these per-game codebooks and the game-specific judging rules; extraction, judging, target selection, and the intervention message then follow fixed procedures. GT extraction excludes hidden state changes and does not use the Reasoning Log. A game-specific codebook groups evaluated phenomena into \emph{game mechanics}, such as the movement of an object, a change in a switch's state, or a decrease in a counter. These are operational categories for evaluation, not a claim of a unique minimal decomposition of the game.

Formally, the GT event set is defined as
\begin{equation}
m_t=\pi(s_t),\qquad\Delta_t=\delta(m_{t-1},m_t;\,o_t).
\label{eq:structured_change}
\end{equation}
Here, $\pi:\mathcal{S}\to\mathcal{M}$ maps a state to the entities selected for evaluation together with their visible attributes, such as position, orientation, and color, where $\mathcal{M}$ is the set of such records. The function $\delta$ returns $\Delta_t\subseteq\mathcal{E}$, a finite set of GT events drawn from the set $\mathcal{E}$ of possible events, each specifying an entity, its game mechanic, and its visible change. The states $s_{t-1}$ and $s_t$ determine entity identity, whereas $o_t$ captures changes that appear only in intermediate frames, such as a transient flash. GT is reproducible under these visibility and codebook rules, although reproducibility does not imply perfect accuracy or complete coverage.

\begin{figure}[!htbp]
\centering
\includegraphics[width=\linewidth]{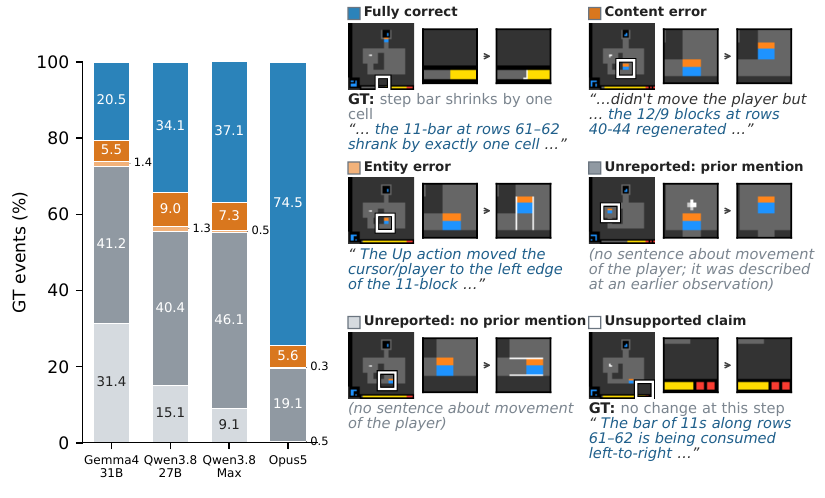}
\caption{\textbf{Left: reports by model, as judged by GPT-5.6 Sol, averaged as described in the text; colors follow the panel labels on the right.} Right: one actual example per category from a single game under the ordinary condition. Each panel shows the full screen after the agent's action with the changed region outlined, that region before (left) and after (right) the action, and a verbatim excerpt of the report or an omission note; report phrases are in blue. In the four player panels the GT event is a five-cell move of the player. Both judges assigned these labels (sources in Appendix~\ref{app:fig2_sources}); GLM-judged rates and the human comparison are in Figures~\ref{fig:rq1_judge_robustness} and~\ref{fig:human_distribution}. ``Unreported: prior mention'' denotes an unreported change whose game mechanic had already been mentioned earlier in the run; the unsupported claim is a claim-side category with no GT event at that observation.}
\label{fig:rq1_results}
\end{figure}
\subsection{Comparing Actual Changes and Reported Claims}
Let $\hat{\Delta}_t$ be the set of change claims extracted from the Reasoning Log $\ell_t$. We compare the actual changes $\Delta_t$ and reported claims $\hat{\Delta}_t$ in two directions. Starting from each GT event, we ask whether the agent reported it and whether the description was correct. Starting from each change claim in the log, we ask whether any GT event supports it. These are the \emph{event-side} and \emph{claim-side} evaluations, respectively.

For each GT event, \texttt{reported} indicates whether the change was mentioned. If so, \texttt{entity} and \texttt{content} independently indicate whether the object and the change type or attributes match. Figure~\ref{fig:rq1_results} (right) gives actual examples of these judgments. If the event is unreported, the remaining labels are null. Hedging---language that marks uncertainty or alternative interpretations---is recorded separately from correctness.

For each claim, the judge assigns \texttt{linked}, \texttt{unsupported}, \texttt{out\_of\_scope}, or \texttt{indeterminate}. A linked claim has a corresponding GT event but may still contain an entity or content error. Unsupported claims lack support within the evaluation scope; claims outside that scope or with ambiguous correspondence are labeled \texttt{out\_of\_scope} or \texttt{indeterminate} and reported separately. The main analysis uses four event-side rates. The fully correct event rate is the fraction of GT events that are reported with the correct entity and content; the unreported rate is the fraction of GT events absent from the report. Among reported events, the entity-match rate is the fraction whose object matches (the rest are entity errors), and the content-match rate is the fraction whose change type and attributes match (the rest are content errors).

\subsection{Targeted Change Intervention and Task Progress}
An unreported or misdescribed change is a candidate bottleneck, but the diagnosis alone does not show that the error held the agent back. We therefore provide the corresponding change information and test whether subsequent progress improves. An improvement is consistent with the diagnosed error having limited progress at that point; if the report improves but progress does not, correcting the report was not sufficient there. The message identifies the object by its appearance and location and describes what changed. For the scene in Figure~\ref{fig:intro_motivation}, it could say ``The red square on the left moved one cell down.'' This anonymized description omits the object's strategic role, game-solving rules, correct actions, and future information. Because the message also points to the target, the comparison estimates the combined effect of supplying the information and directing attention to it, without separating the two.

For the selected event $e_t^\star\in\Delta_t$, the intervention message is $z_t=g(e_t^\star)$, where $g$ maps a GT event to its anonymized textual description by a fixed template. In the intervention condition, the agent receives this message once, immediately before its first resumed Reasoning Log; in the baseline condition, it resumes from the same state and history without the message. Both conditions then continue autonomously for the same action budget. Section~\ref{sec:rq2} specifies the rule used to select targets and the number of continuations.

We first evaluate whether the resumed report describes the selected event with the correct entity and content. This target-report outcome serves as a manipulation check: it tests whether the supplied information is reflected in the report used for the next action.

Second, we measure level attainment. Let $T$ be the first action at which a new level is attained. Per-run attainment within a budget of $N$ actions is $Z_N=\mathbb{I}[T\leq N]$, where $\mathbb{I}$ is the indicator function; $N$ is set in Section~4. Attainment is determined from all transition records, including runs that reset afterward. Higher attainment across tested points supports a bottleneck diagnosis; report correction can occur without attainment improvement.

\section{Empirical Evaluation}
\subsection{Common Experimental Setup}
We use the ARC-AGI-3 Public Demo Set.\footnote{We evaluate 20 of its 25 games. Of the other five, three are excluded because changes cannot be reliably attributed to single on-screen entities (overlapping joints, a body and its copy, or water behaving as a continuous region), and two because the game code is not covered by the shared transition extractor.} Screens are presented to the agent as textual integer grids; each run is one episode with an action limit of 50. We evaluate four models: the two self-hosted open-weight models, Gemma4 31B and Qwen3.8-27B, and the two API-served models, Qwen3.8-Max and Claude Opus 5 (hereafter Opus5). We use GPT-5.6 Sol as the primary judge and GLM-5.2, from a different model family, as a second judge on the same inputs.

In RQ1, the agent is asked to write, based on the presented screen, a few sentences of observations useful for its next action. We perform five runs for each of the 20 games and four models, giving 400 runs; each model--game--replicate combination is one evaluation unit.

Because RQ2 requires 20 continuations per game and model, we limit its cost by using only Qwen3.8-Max and Opus5, the two models that reported changes most accurately in RQ1 (Figure~\ref{fig:rq1_results}). We set $N=15$. Details are in Appendices~\ref{app:scoring_semantics}, \ref{app:scoring_rules}, and~\ref{app:sec_execution}.

\subsection{RQ1: How Accurately Do LLM Agents Report Screen Changes after Their Actions?}

\begin{table}[t]
\centering\small
\caption{\textbf{Fully correct event rate (\%) by type of change, pooled over encountered events (Sol / GLM).} Types are assigned from the mechanic descriptions; both aggregations are in Appendix~\ref{app:change_type}.}
\label{tab:change_type_main}
\begin{tabular}{@{}lccc@{}}
\toprule
Model & Movement & Color or state & Counter or size \\
\midrule
Gemma4 31B & 32 / 30 & 8 / 4 & 22 / 26 \\
\rowrule
Qwen3.8-27B & 52 / 45 & 44 / 48 & 25 / 23 \\
\rowrule
Qwen3.8-Max & 46 / 42 & 36 / 35 & 28 / 30 \\
\rowrule
Opus5 & 81 / 78 & 58 / 60 & 75 / 74 \\
\bottomrule
\end{tabular}
\end{table}

\paragraph{Weaknesses in reports vary across models and change types}
Rates are averaged with equal weights over game--mechanic pairs shared by all four models, first across mechanics and then across games. As shown in Figure~\ref{fig:rq1_results}, the unreported rate ranged from 19.6\% to 72.6\% across models, and the fully correct event rate from 20.5\% to 74.5\%; Opus5 had the highest fully correct event rate. Aggregate accuracy hides large differences between mechanics of the same game for the same model: the fully correct event rates of the best- and worst-reported mechanics differed by a median of 21 percentage points. Report accuracy also depended on the kind of change (Table~\ref{tab:change_type_main}). Pooled over events, movements were reported most accurately, except for Qwen3.8-27B under GLM, for which color or state changes were reported more accurately. Accuracy on color, state, and counter changes varied by model. Prior mention of a mechanic did not prevent later omissions of its changes (Figure~\ref{fig:rq1_results}), and this pattern persisted for action-specific changes after matching on prior mention and occurrence order. Among reported events (pooled over all encountered events), entity-match rates ranged from 95.1\% to 99.7\% across models, whereas content-match rates ranged from 79.4\% to 94.4\%: agents mostly referred to the right object but misdescribed what happened to it. Agents also asserted changes without support in the GT: among claims classified as linked or unsupported, \ClaimSolUnsupportedRange{} were unsupported under Sol and \ClaimGLMUnsupportedRange{} under GLM. Omissions and unsupported claims were not a trade-off: within each model, games with more unreported changes also had more unsupported claims (Spearman's $\rho=\ClaimSolRhoRange$).

\paragraph{Judges and human agreement}
The two judges agreed on whether an event was fully correct for 92.5\% of events, and the model ranking was unchanged across judges and aggregation weights except for the two Qwen models under Sol with equal event weights. On 200 items evaluated under blinded conditions, a human evaluator agreed with the judges on the reported/entity/content tuple for 81.0\% (Sol) and 84.5\% (GLM). Two additional human evaluators each labeled 50 shared RQ1 items and 50 RQ2 intervention-target items. Sol had been fixed as the primary judge before this validation (Appendices~\ref{app:model_details} and~\ref{app:human_validation}).

\paragraph{Answer to RQ1} RQ1 identified where reports fail. Accuracy differed widely across models (19.6\%--72.6\% of changes unreported) and across mechanics within the same game. Among reported changes, most errors concerned what changed rather than which object changed. These discrepancies are candidates only: reports alone cannot show whether any of them limited progress, which RQ2 tests by intervention.

\FloatBarrier
\subsection{RQ2: Does a Message Describing an Unreported or Misreported Change Improve Target-Report Accuracy and Level Attainment?}
\label{sec:rq2}
\paragraph{Selecting intervention targets from RQ1}
A common rule, fixed before running the comparisons, selects one intervention point per game and model from the RQ1 diagnosis. The rule takes the mechanic with the lowest fully correct event rate for that model in that game, averaged over the original runs in which it occurred (excluding resource and counter displays) and selects the earliest observation across the five original runs at which a change in that mechanic was unreported or misreported. From the saved state and history at that point, we sample 10 baseline and 10 intervention continuations of 15 actions each; the intervention supplies an anonymized description of the selected GT event once, before the first report. We evaluate level attainment within the budget and target-report accuracy, defined as the fully correct rate for the target event in the first resumed report and scored by both judges.

\begin{figure}[!htbp]
\centering
\includegraphics[width=0.9\linewidth]{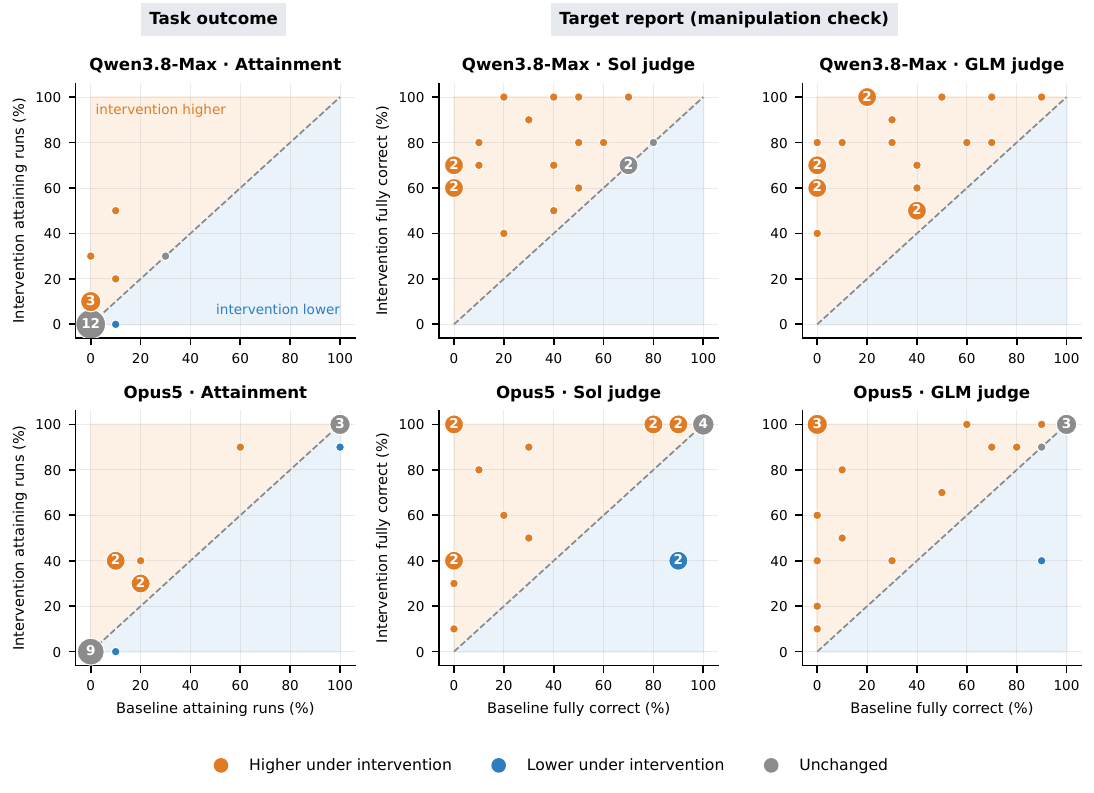}
\caption{\textbf{Game-level effects of targeted change supplementation.} The horizontal axis shows the baseline condition and the vertical axis the intervention condition. Points above the diagonal therefore indicate a higher value under intervention, points below the diagonal a lower value, and points on the diagonal no observed difference. Orange, blue, and gray encode these three cases; when several games share a coordinate, the point is enlarged and the number inside it gives the number of games. The left column shows level attainment within 15 actions; the middle and right columns show fully correct reporting of the targeted change according to Sol and GLM.}
\label{fig:rq2_automatic}
\end{figure}

\begin{table}[t]
\centering\small
\caption{\textbf{Effects of supplying the diagnosed change, baseline $\to$ intervention (200 runs per condition).} Unsupported target claims: first reports containing an unsupported claim about the target mechanic; linked share: claims linked to a GT event among linked, unsupported, and indeterminate claims. The last two columns give the fully correct target-report rate among attaining runs (22 for Qwen3.8-Max, 121 for Opus5, both conditions) and among all runs.}
\label{tab:rq2_summary}
\setlength{\tabcolsep}{3.5pt}\footnotesize
\begin{tabular}{@{}llcccccc@{}}
\toprule
& & & & & & \multicolumn{2}{c}{Correct target report (\%)} \\
\cmidrule(lr){7-8}
Model & Judge & \makecell{Target\\report (\%)} & \makecell{Attain-\\ment (\%)} & \makecell{Unsupported\\target claims} & \makecell{Linked\\share (\%)} & \makecell{Among\\attaining} & \makecell{Among\\all runs} \\
\midrule
\inputtable{results_inputs/claim_linking/table2_rows.tex}
\bottomrule
\end{tabular}
\end{table}

\begin{figure}[t]
\centering
\begin{minipage}[c]{0.36\linewidth}
\centering
\includegraphics[width=\linewidth]{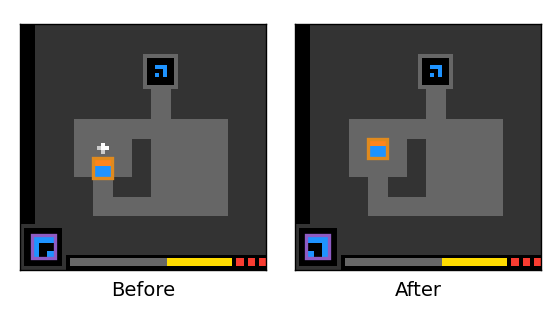}
\end{minipage}\hfill
\begin{minipage}[c]{0.62\linewidth}\scriptsize\setlength{\parskip}{2pt}
\textbf{Baseline report (excerpt):} ``The Up move succeeded: the piece now sits at rows 30--34, cols 19--23 \ldots\ both side panels flashed with 0 borders (confirmation) and the bottom-left mini-map added a filled 9 cell at rows 59--60, cols 7--8 \ldots'' (the rotation is not stated, although a change in the bottom-left display is described).

\textbf{Supplied change:} ``The displayed shape at (3,55) changed orientation from 270\textdegree\ to 0\textdegree\ (90\textdegree\ clockwise).''

\textbf{Intervention report (excerpt):} ``\ldots\ it rotated the shape in the bottom-left panel (event confirms 270\textdegree$\to$0\textdegree) \ldots\ an exact match for the target pattern \ldots\ the next move should be to confirm/submit rather than rotate further.''

\textbf{Attainment at this point:} 2/10 $\to$ 4/10.
\end{minipage}
\caption{\textbf{One common-rule intervention point on real screens (Opus5).} Left: before and after the action; the player moves up and the piece display at the bottom left rotates. Right: first resumed reports from one baseline and one intervention continuation, and the supplied message.}
\label{fig:rq2_example}
\end{figure}

\paragraph{Effect on the target report}
We first ask whether the intervention repairs the diagnosed reporting error (Figure~\ref{fig:rq2_example} shows one point). For Qwen3.8-Max, fully correct target reports increased from 35.5\% to 75.0\% under Sol and from 30.5\% to 76.0\% under GLM. Accuracy increased in 17/20 and 20/20 games, respectively. Opus5 showed a similar effect: Sol accuracy increased from 50.5\% to 74.0\%, and GLM from 44.0\% to 74.0\%, with increases in 14/20 and 15/20 games, respectively. Even so, about a quarter of first resumed reports remained not fully correct, and accuracy decreased in two Opus5 games under Sol and one under GLM, so supplying the information did not ensure that it was reflected in the next report. The intervention also changed the claim side of the reports (Table~\ref{tab:rq2_summary}): for Opus5, first reports with unsupported claims about the target mechanic fell from \ClaimOpusSolTarget{} under Sol and from \ClaimOpusGLMTarget{} under GLM (of 200), and for Qwen3.8-Max the share of change claims linked to an actual change, among linked, unsupported, and indeterminate claims, rose from \ClaimQwenSolLinked{} (Sol) and from \ClaimQwenGLMLinked{} (GLM).

\paragraph{Effect on level attainment}
We then examine whether the intervention also changes task execution. For Qwen3.8-Max, level attainment increased from 6/200 to 16/200 runs (20 games $\times$ 10 continuations per condition; 3.0\% to 8.0\%; Cochran--Mantel--Haenszel test stratified by game, $p=0.019$, common odds ratio $=3.3$). Attainment increased in 6 games, was unchanged in 13, and decreased in 1; in 12 games no continuation in either arm reached a new level. The increase is sensitive to individual games: excluding the game with the largest increase gives $p=0.106$, and a game-level sign-flip test gives $p=0.094$. For Opus5, level attainment increased from 55/200 (27.5\%) under baseline to 66/200 (33.0\%) under intervention (Cochran--Mantel--Haenszel test stratified by game, $p=0.031$, common odds ratio $=2.4$): attainment increased in 6 games, was unchanged in 12, and decreased in 2. Decreases (e.g., from 10/10 to 9/10) are not explained by ceiling effects.

For Opus5, the reporting failure identified in the original trajectory often did not recur: at eight checkpoints under Sol (six under GLM), baseline target reports were already correct in at least nine of ten continuations, leaving little room to test report correction at those points.

\paragraph{Reports and attainment} Correct target reports were more common among attaining runs than among all runs for Qwen3.8-Max; the corresponding proportions were similar for Opus5 (Table~\ref{tab:rq2_summary}). Among the 22 attaining Qwen3.8-Max runs, 86\% (19 runs, under both judges) had reported the target correctly, against 55\% (Sol) and 53\% (GLM) of all its runs; among the 121 attaining Opus5 runs, 67\% (Sol) and 60\% (GLM) had, matching the 62\% and 59\% of all its runs. Of Opus5's 55 attaining baseline runs, 21 (Sol) and 27 (GLM) began with an inaccurate target report. Details are in Appendix~\ref{app:sec_rq2}.

\paragraph{Answer to RQ2} For both Qwen3.8-Max and Opus5, supplying the diagnosed change improved both the report and, in aggregate, attainment, consistent with the diagnosed error having limited progress at some of the tested points.

\section{Discussion and Limitations}

In both tested models, the intervention improved target-report accuracy and raised aggregate level attainment. Because the RQ1 scores measure what the agent writes rather than how it uses the information, whether a reporting error limits progress must be tested by following execution after the correction.

The diagnosis is based on the agent's written reports, which may omit information that the model represents internally~\citep{turpin2023unfaithful,lanham2023faithfulness}. It also does not measure the understanding of a single static screen, nor does it separate errors in reading a state, comparing states, or retaining past information. Correcting one report therefore provides only part of what execution needs; the agent must still infer the goal and rules, choose actions, and process later observations. When the report improves but attainment does not, the results do not identify which of these steps limits execution. Additional comparisons at other decision points, reported in the appendix, show the same pattern.

The message both provides information and directs attention to the named object; separating the two requires controls that vary its content. In two Opus5 games, attainment increased (2/10 to 4/10 and 1/10 to 4/10) although baseline reports were already correct under Sol; the message remained in the agent's history for the first steps, so its effect need not act through the first report alone.

Finally, the evaluation depends on GT and on the judges' decisions. Agreement between the two judges and with human evaluators supports RQ1 event-side judgments within the validation sample, and the GT rules were verified against rendered screens for each mechanic; GT covers the evaluated mechanics only. Our evidence is also limited to the studied games, observation format, models, and continuation budget.

\Needspace{9\baselineskip}
\section{Conclusion}
We developed THIRD-ARC, a framework for evaluating LLM agents' perception of screen changes in interactive games with unknown rules, instantiated on ARC-AGI-3. Comparing actual changes with reports used for action selection identified unreported changes, entity or content errors, and unsupported claims, whose patterns differed across models and game mechanics. The intervention improved target-report accuracy and raised aggregate level attainment in both tested models. For reporting errors that task outcomes alone could not reveal, we compared continuations from the same state and history, with and without a description of the selected change. Extending the framework to image inputs, other environments, and additional models is future work.

\subsection*{AI use statement}
LLMs were used to assist with manuscript editing, organization of materials, and code development. The authors are responsible for research decisions and the final content. Generated text, code, and citations are checked by the authors before being used to support research claims.

\subsection*{Ethics statement}
This study primarily evaluates public game environments and model responses. Audits of GT and judgments serve to verify the consistency of research data. For event-side semantic judgments, we aggregate 200 eligible blinded judgments by a human evaluator, who did not author the evaluation rules, and report agreement with the judges; two additional human evaluators each labeled 100 event-side items (Appendix~\ref{app:human_validation}).

\subsection*{Reproducibility statement}
The appendices provide scoring definitions, exclusion reasons, execution settings, evaluation-prompt structure and applied versions, model outputs, denominators, and additional analyses. The change-extraction rules, the evaluation prompts actually used, the intervention messages, the scoring and intervention code, and the execution logs are publicly available at \repourl.  The common-rule RQ2 protocol and results are given in Appendices~\ref{app:rq2_auto_protocol} and~\ref{app:rq2_auto_results}, while exploratory comparisons, their intervention messages, and execution logs are given in Appendix~\ref{app:rq2_author_selected} and the following subsections.

\subsection*{Acknowledgments}
We thank Chihiro Arata and Kazuki Tachikawa of Third Intelligence, Inc.\ for their help setting up the inference servers used in our experiments.

\clearpage
\bibliographystyle{iclr2027_conference}
\bibliography{references__newest,references_r132_additions}

\clearpage

\appendix
\restorefloats
\raggedbottom %
\makeatletter\let\orig@Needspace\Needspace\renewcommand{\Needspace}[1]{\orig@Needspace{6\baselineskip}}\makeatother %
\renewcommand{\floatpagefraction}{.6}
\noindent\textbf{Guide to the appendix.} The appendix is ordered for reading: the evaluated games and log notation (Appendix~\ref{app:games}); examples of agent responses that report changes correctly or incorrectly (Appendix~\ref{app:diff_motivation}); construction of the reference records (Appendix~\ref{app:scoring_semantics}); execution settings (Appendix~\ref{app:sec_execution}); scoring rules, the evaluation prompt, and the illustrated guide to evaluated entities (Appendix~\ref{app:scoring_rules}); scoring reliability, including agreement between judges and human validation (Appendix~\ref{app:scoring_reliability}); RQ1 results (Appendix~\ref{app:sec_rq1}) and sensitivity analyses (Appendix~\ref{app:rq1_sensitivity_analyses}); RQ2 interventions, results, and interpretation, covering both the common-rule protocol (Appendices~\ref{app:rq2_auto_protocol} and~\ref{app:rq2_auto_snapshot}) and the exploratory comparisons (Appendix~\ref{app:rq2_author_selected}); representative \gameid{LS20} post-intervention traces (Appendix~\ref{app:response_logs}); and the relationship to prior measurement approaches and the electronic evidence index. Full visual atlases and original reports are retained as supporting evidence.

\section{Evaluated Games and Reading the Logs}\label{app:games}
\begin{figure}[!htbp]
\centering
\begin{minipage}[t]{.18\linewidth}\centering\includegraphics[width=\linewidth]{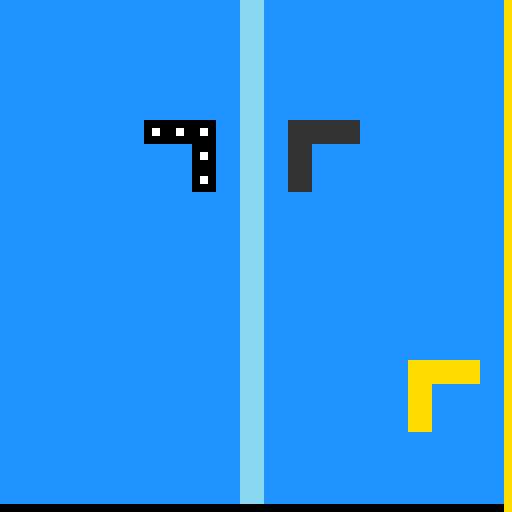}\\[2pt]\gameid{AR25}\end{minipage}\hfill
\begin{minipage}[t]{.18\linewidth}\centering\includegraphics[width=\linewidth]{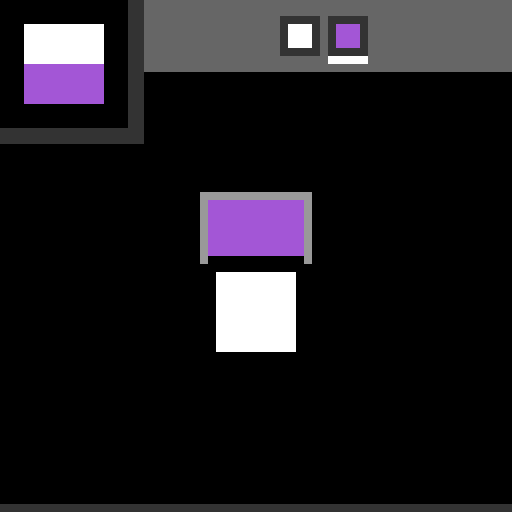}\\[2pt]\gameid{CD82}\end{minipage}\hfill
\begin{minipage}[t]{.18\linewidth}\centering\includegraphics[width=\linewidth]{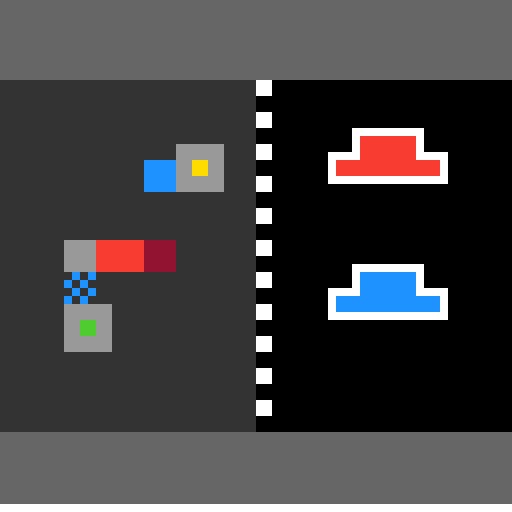}\\[2pt]\gameid{DC22}\end{minipage}\hfill
\begin{minipage}[t]{.18\linewidth}\centering\includegraphics[width=\linewidth]{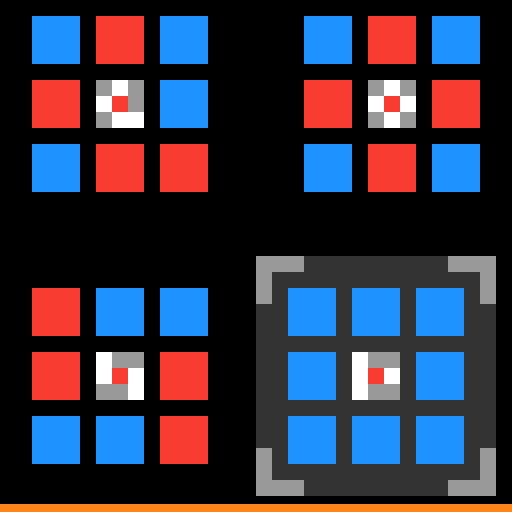}\\[2pt]\gameid{FT09}\end{minipage}\hfill
\begin{minipage}[t]{.18\linewidth}\centering\includegraphics[width=\linewidth]{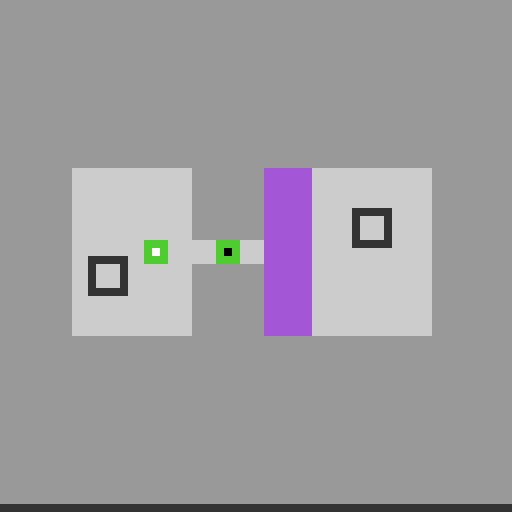}\\[2pt]\gameid{KA59}\end{minipage}\\[8pt]
\begin{minipage}[t]{.18\linewidth}\centering\includegraphics[width=\linewidth]{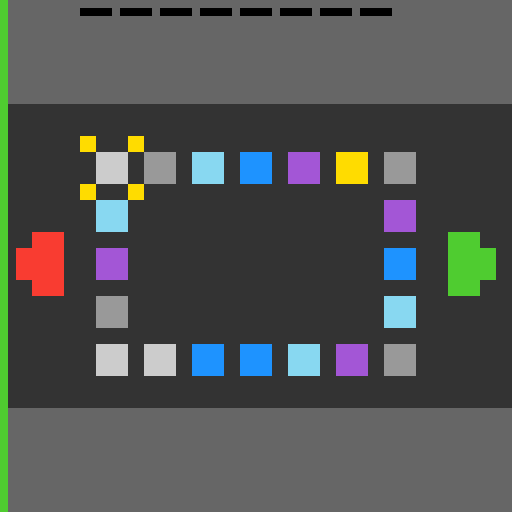}\\[2pt]\gameid{LP85}\end{minipage}\hfill
\begin{minipage}[t]{.18\linewidth}\centering\includegraphics[width=\linewidth]{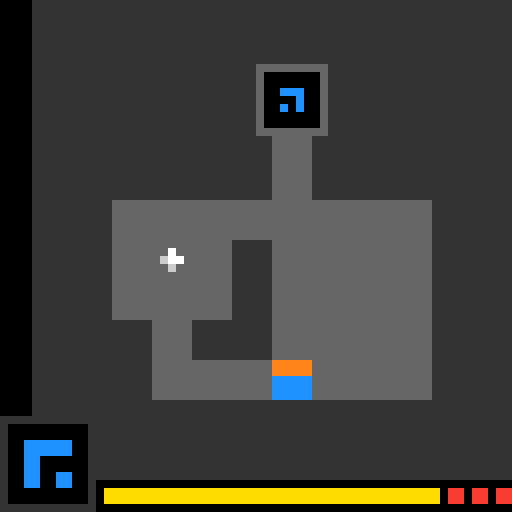}\\[2pt]\gameid{LS20}\end{minipage}\hfill
\begin{minipage}[t]{.18\linewidth}\centering\includegraphics[width=\linewidth]{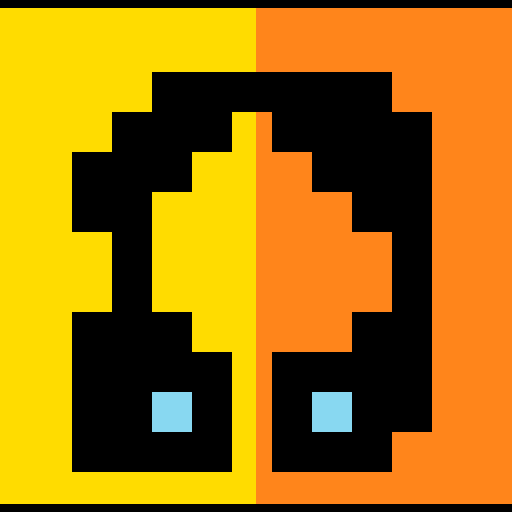}\\[2pt]\gameid{M0R0}\end{minipage}\hfill
\begin{minipage}[t]{.18\linewidth}\centering\includegraphics[width=\linewidth]{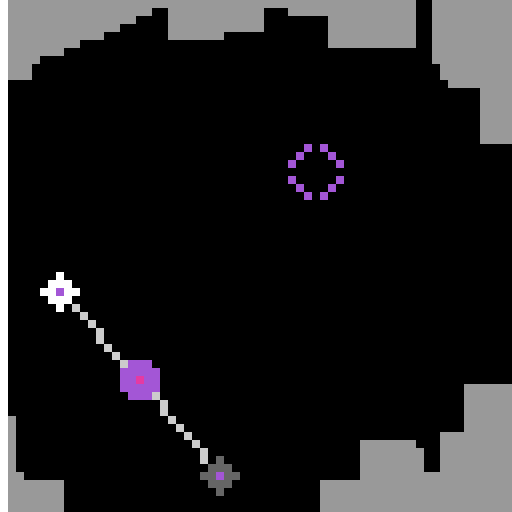}\\[2pt]\gameid{R11L}\end{minipage}\hfill
\begin{minipage}[t]{.18\linewidth}\centering\includegraphics[width=\linewidth]{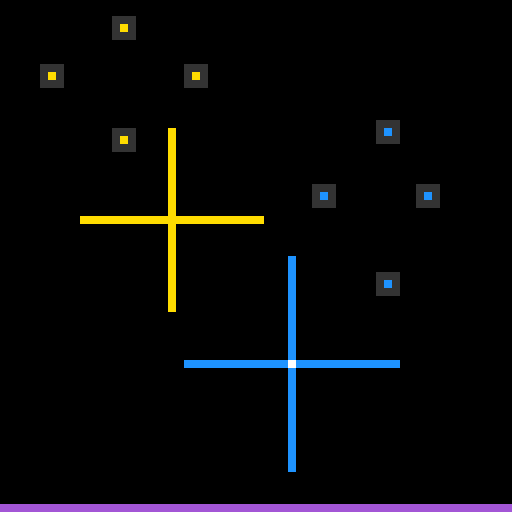}\\[2pt]\gameid{RE86}\end{minipage}\\[8pt]
\begin{minipage}[t]{.18\linewidth}\centering\includegraphics[width=\linewidth]{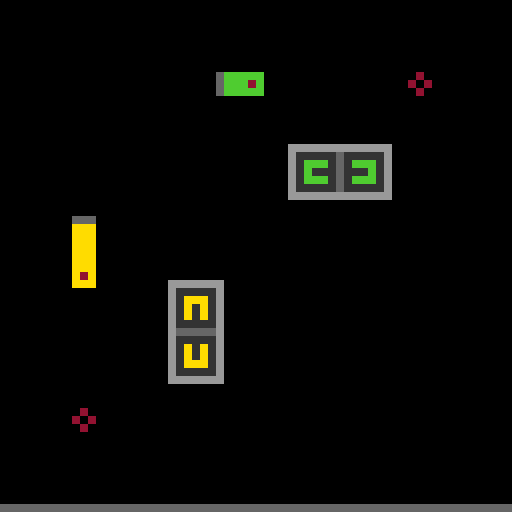}\\[2pt]\gameid{S5I5}\end{minipage}\hfill
\begin{minipage}[t]{.18\linewidth}\centering\includegraphics[width=\linewidth]{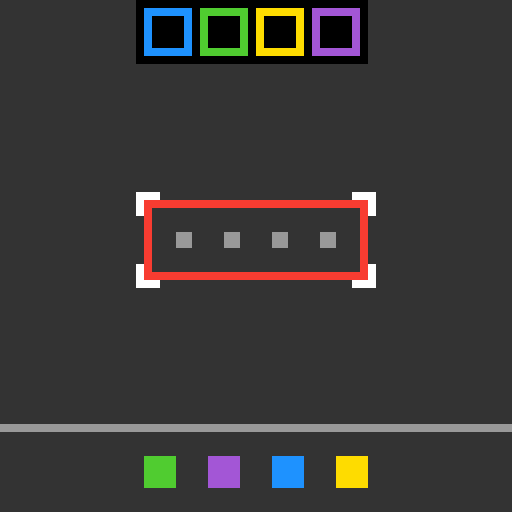}\\[2pt]\gameid{SB26}\end{minipage}\hfill
\begin{minipage}[t]{.18\linewidth}\centering\includegraphics[width=\linewidth]{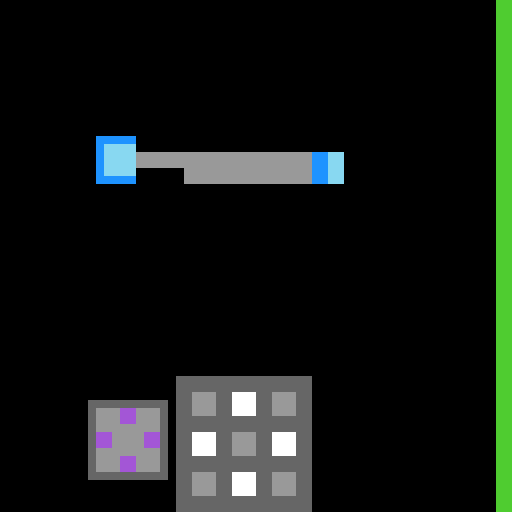}\\[2pt]\gameid{SC25}\end{minipage}\hfill
\begin{minipage}[t]{.18\linewidth}\centering\includegraphics[width=\linewidth]{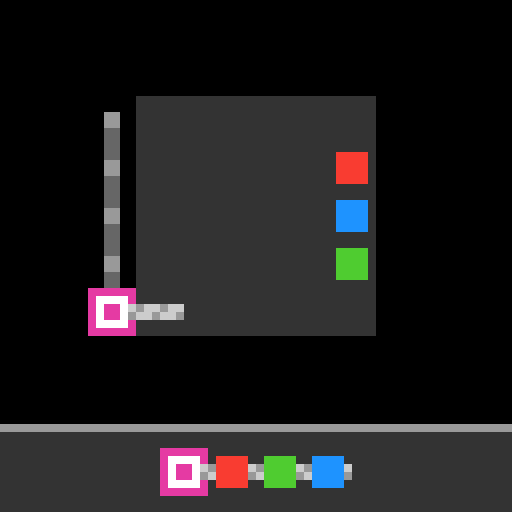}\\[2pt]\gameid{SK48}\end{minipage}\hfill
\begin{minipage}[t]{.18\linewidth}\centering\includegraphics[width=\linewidth]{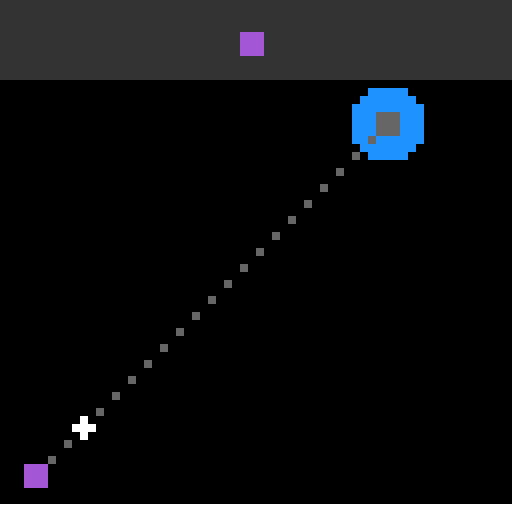}\\[2pt]\gameid{SU15}\end{minipage}\\[8pt]
\begin{minipage}[t]{.18\linewidth}\centering\includegraphics[width=\linewidth]{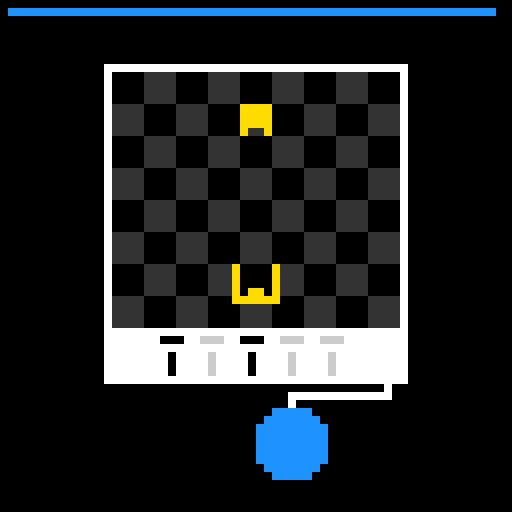}\\[2pt]\gameid{TN36}\end{minipage}\hfill
\begin{minipage}[t]{.18\linewidth}\centering\includegraphics[width=\linewidth]{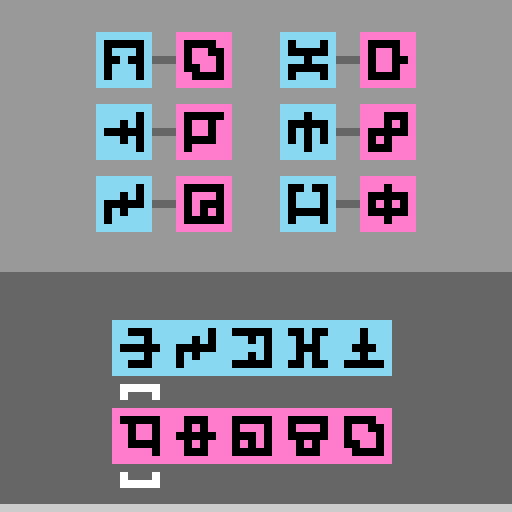}\\[2pt]\gameid{TR87}\end{minipage}\hfill
\begin{minipage}[t]{.18\linewidth}\centering\includegraphics[width=\linewidth]{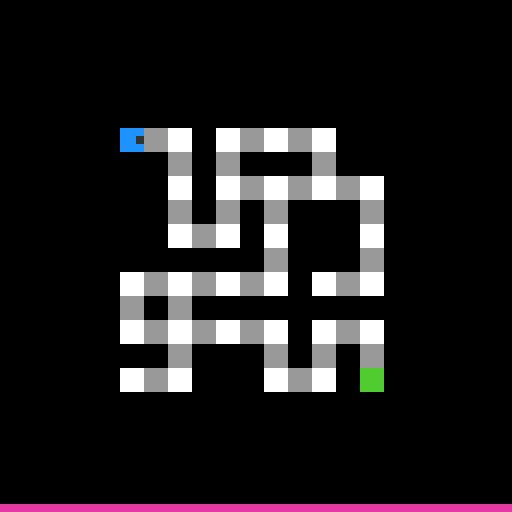}\\[2pt]\gameid{TU93}\end{minipage}\hfill
\begin{minipage}[t]{.18\linewidth}\centering\includegraphics[width=\linewidth]{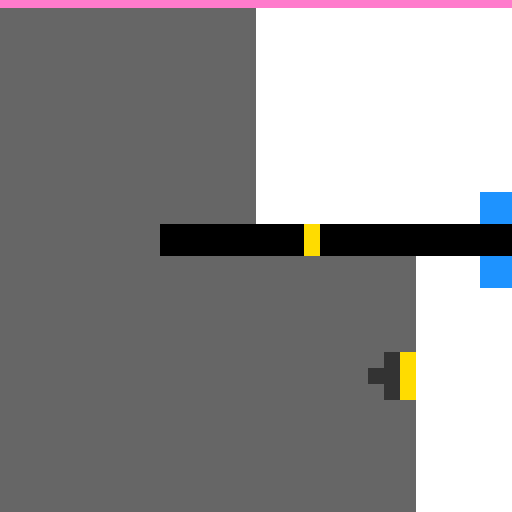}\\[2pt]\gameid{VC33}\end{minipage}\hfill
\begin{minipage}[t]{.18\linewidth}\centering\includegraphics[width=\linewidth]{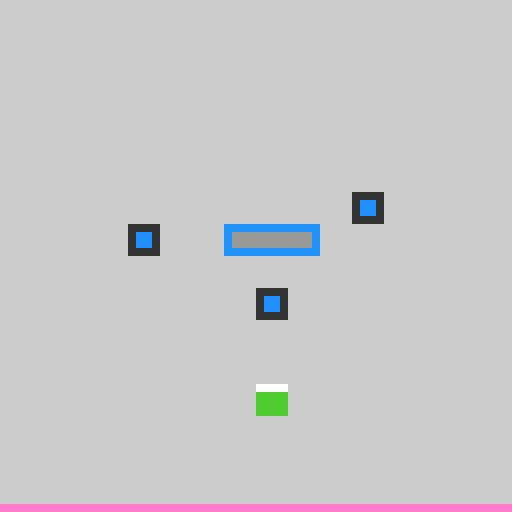}\\[2pt]\gameid{WA30}\end{minipage}
\caption{\textbf{Initial screens of the 20 evaluated games, rendered from the integer grids presented to the agents.}}
\label{fig:games_overview}
\end{figure}

Game IDs are shown in this font throughout the appendix (e.g., \gameid{LS20}). Figure~\ref{fig:games_overview} shows the initial screen of each of the 20 evaluated games of the ARC-AGI-3 Public Demo Set; the five games not evaluated are listed in Table~\ref{tab:game_exclusions}.

\subsection{Integer Observations and Reading the Logs}
\label{app:observation_encoding}
The board presented to the model is a two-dimensional array in which integers from 0 to 15 represent cell colors. These values are neither object identifiers nor numerals drawn on the screen. Figures render the same array using the colors in Table~\ref{tab:arc_palette}. For example, \texttt{12/9 stacks} in the \gameid{LS20} log in Appendix~\ref{app:diff_motivation} refers to stacked regions made of orange (12) and blue (9) cells. The slash is part of the model's original wording and does not indicate division.

\begin{table}[!htbp]\centering\small
\caption{\textbf{Mapping between the integer grid and figure colors.} The environment's 16-color palette is shown. Color names are given in English to match the logs.}\label{tab:arc_palette}
\definecolor{arcColor0}{RGB}{255,255,255}
\definecolor{arcColor1}{RGB}{204,204,204}
\definecolor{arcColor2}{RGB}{153,153,153}
\definecolor{arcColor3}{RGB}{102,102,102}
\definecolor{arcColor4}{RGB}{51,51,51}
\definecolor{arcColor5}{RGB}{0,0,0}
\definecolor{arcColor6}{RGB}{229,58,163}
\definecolor{arcColor7}{RGB}{255,123,204}
\definecolor{arcColor8}{RGB}{249,60,49}
\definecolor{arcColor9}{RGB}{30,147,255}
\definecolor{arcColor10}{RGB}{136,216,241}
\definecolor{arcColor11}{RGB}{255,220,0}
\definecolor{arcColor12}{RGB}{255,133,27}
\definecolor{arcColor13}{RGB}{146,18,49}
\definecolor{arcColor14}{RGB}{79,204,48}
\definecolor{arcColor15}{RGB}{163,86,214}
\begin{tabular}{@{}rcl@{}}\toprule
Integer & Swatch & Color name\\\midrule
0 & \fcolorbox{black!40}{arcColor0}{\rule{0pt}{1.2ex}\hspace{1.8em}} & white \\
\rowrule
1 & \fcolorbox{black!40}{arcColor1}{\rule{0pt}{1.2ex}\hspace{1.8em}} & off-white \\
\rowrule
2 & \fcolorbox{black!40}{arcColor2}{\rule{0pt}{1.2ex}\hspace{1.8em}} & light gray \\
\rowrule
3 & \fcolorbox{black!40}{arcColor3}{\rule{0pt}{1.2ex}\hspace{1.8em}} & gray \\
\rowrule
4 & \fcolorbox{black!40}{arcColor4}{\rule{0pt}{1.2ex}\hspace{1.8em}} & dark gray \\
\rowrule
5 & \fcolorbox{black!40}{arcColor5}{\rule{0pt}{1.2ex}\hspace{1.8em}} & black \\
\rowrule
6 & \fcolorbox{black!40}{arcColor6}{\rule{0pt}{1.2ex}\hspace{1.8em}} & magenta \\
\rowrule
7 & \fcolorbox{black!40}{arcColor7}{\rule{0pt}{1.2ex}\hspace{1.8em}} & pink \\
\rowrule
8 & \fcolorbox{black!40}{arcColor8}{\rule{0pt}{1.2ex}\hspace{1.8em}} & red \\
\rowrule
9 & \fcolorbox{black!40}{arcColor9}{\rule{0pt}{1.2ex}\hspace{1.8em}} & blue \\
\rowrule
10 & \fcolorbox{black!40}{arcColor10}{\rule{0pt}{1.2ex}\hspace{1.8em}} & light blue \\
\rowrule
11 & \fcolorbox{black!40}{arcColor11}{\rule{0pt}{1.2ex}\hspace{1.8em}} & yellow \\
\rowrule
12 & \fcolorbox{black!40}{arcColor12}{\rule{0pt}{1.2ex}\hspace{1.8em}} & orange \\
\rowrule
13 & \fcolorbox{black!40}{arcColor13}{\rule{0pt}{1.2ex}\hspace{1.8em}} & maroon \\
\rowrule
14 & \fcolorbox{black!40}{arcColor14}{\rule{0pt}{1.2ex}\hspace{1.8em}} & green \\
\rowrule
15 & \fcolorbox{black!40}{arcColor15}{\rule{0pt}{1.2ex}\hspace{1.8em}} & purple \\
\bottomrule\end{tabular}\end{table}

\paragraph{Reading positions, time points, and actions}
Coordinates in GT and this paper are $(x,y)=(\text{column},\text{row})$, with $(0,0)$ at the upper left; $x$ increases to the right and $y$ downward. Lengths and displacement magnitudes are given in grid cells. When logs specify positions using \texttt{rows} and \texttt{cols}, these are read as rows and columns, respectively. Even when the model confuses coordinates or entities, quotations are left unchanged and compared with GT. When one action returns multiple frames, they form a temporal sequence within the same observation, not separate actions.

Table~\ref{tab:log_notation} lists run-reference notation and action IDs.

\begin{table}[!htbp]\centering\small
\caption{\textbf{Notation in execution records and logs.} Directions indicate the action type; what moves depends on the game.}\label{tab:log_notation}
\begin{tabularx}{\linewidth}{@{}lX@{}}\toprule
Notation & Meaning\\\midrule
Original trial & Trial number of the run producing the pre-intervention trajectory.\\
\rowrule
Observation & Observation number within the original trial's trajectory.\\
\rowrule
Turn (post-intervention) & Action order after resumption, starting at 1.\\
\rowrule
\texttt{ACTION1} & Up action.\\
\rowrule
\texttt{ACTION2} & Down action.\\
\rowrule
\texttt{ACTION3} & Left action.\\
\rowrule
\texttt{ACTION4} & Right action.\\
\rowrule
\texttt{ACTION5} & Simple action.\\
\rowrule
\texttt{ACTION6} & Click at specified coordinates.\\
\rowrule
\texttt{ACTION7} & Undo. Defined by the environment; not offered to the agents in our runs.\\
\rowrule
\texttt{RESET} & Reset.\\
\bottomrule\end{tabularx}
\end{table}

\paragraph{Distinguishing reports from reference records}
A Reasoning Log contains the agent's observations, hypotheses, and action policy, not a reference explanation. Text inside quotation boxes is reproduced verbatim. Before-and-after boards and GT provide the basis for checking colors, positions, and changes. In GT, \texttt{position} denotes location, \texttt{bbox} denotes region width and height, and \texttt{level} denotes the level to which the event belongs. Merely mentioning an entity in the present tense does not report a change from the preceding state. To make this distinction clear, each example explains the actual change and the relevant log passage outside the quotation box.

\FloatBarrier
\section{Examples of Agent Responses: Correct and Incorrect Change Reports}
\label{app:diff_motivation}
Unlike the constructed illustration in Figure~\ref{fig:intro_motivation}, the examples in this appendix reproduce actual screens and reports. Appendix~\ref{app:ar25_exact_example} shows an observation in which the model correctly reports the movement. The following subsections show cases in which an entity is specifically described while its change is explicitly denied: first a representative \gameid{LS20} execution, showing in detail how entity descriptions and denial of changes coexist in the same log, and then examples from other games aligned with before-and-after screens and Reasoning Logs. Appendix~\ref{app:static_transition_scope} shows a case in which the current state is described while changes are omitted. Each box reproduces the model's full output verbatim; explanations and the actual next action appear outside the box.

\subsection{Exact-Input Observation Example: A Correctly Reported Movement}
\label{app:ar25_exact_example}
The following input example corresponds to the 15th observation of original trial 1 for Opus5 on \gameid{AR25} under ordinary observation instructions. The saved observation request contains the previous and current screens. We retain that request and response here as a supplementary \gameid{AR25} example. The full response to the observation is shown below. In this case, the model correctly reports the movement.
\rawinput{AR25, Opus5, natural original trial 1, observation 15}{data/raw_text/ar25_s1_natural_step15.txt}

\subsection{\gameid{LS20}: a representative case of describing an entity while denying its movement}
\label{app:motivation_ls20}
\begin{figure}[H]\centering
\begin{tabular}{@{}cc@{}}
\includegraphics[width=.39\linewidth]{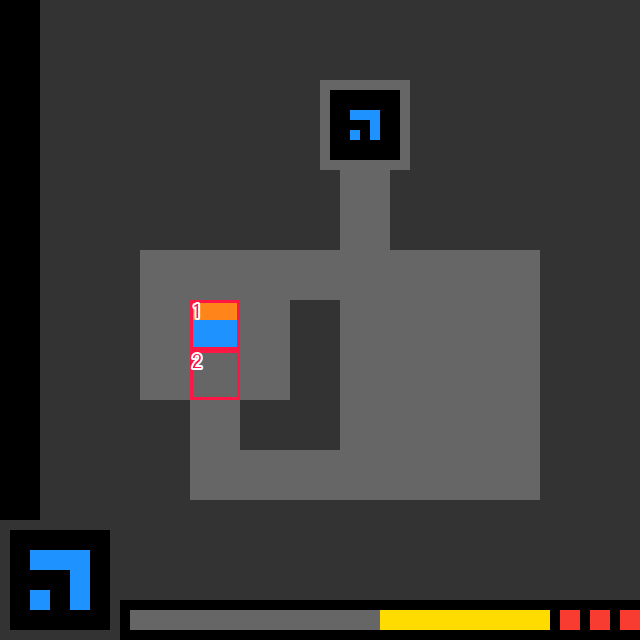} & \includegraphics[width=.39\linewidth]{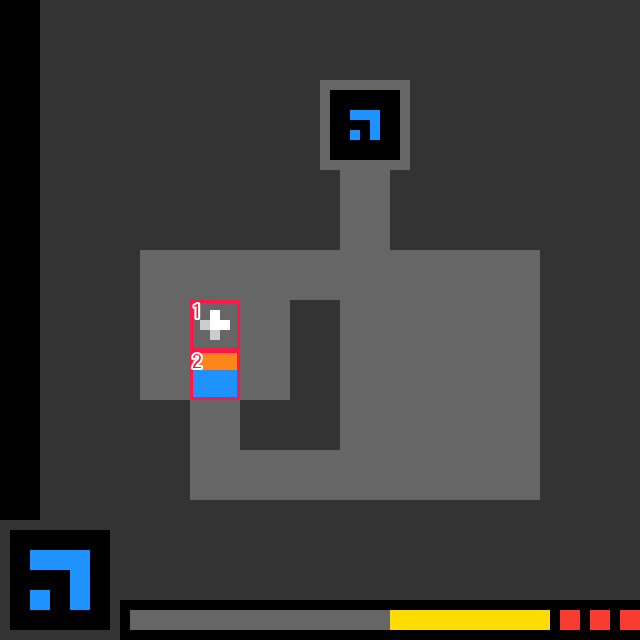} \\
Before action & After action (screen presented to the model) \\
\end{tabular}
\caption{\textbf{\gameid{LS20}, Opus5, original trial 2, observation 36. The $5\times5$ object in the red box moved from $(19,30)$ to $(19,35)$.} The log should be read by distinguishing the white cross at the previous position from the orange and blue block after movement.}\label{fig:motivation_ls20}
\end{figure}

The square object in Figure~\ref{fig:motivation_ls20} moved downward by five cells in response to the preceding ACTION2. The log specifically describes the post-movement positions of the orange and blue block while stating that the block is unchanged. From this interpretation, it infers that the block is a palette or progress meter and plans to treat a separate cursor as the controllable entity.

\rawinput{LS20, Opus5, original trial 2, observation 36: full Reasoning Log}{data/diff_motivation/examples/D01_LS20_primary/reasoning_log.txt}
\noindent\small\textbf{Preceding action:} ACTION2.\quad\textbf{Recorded next action:} ACTION2.\normalsize

In the saved scores for this scene, both judges matched the description of the cursor to the player's movement and marked reporting, entity, and content correct. However, the log describes the moved orange and blue block itself as unchanged. This discrepancy shows the need to check which entity is being described against before-and-after screens, in addition to whether a change is mentioned.

\begingroup
\setlength{\intextsep}{4pt plus 1pt minus 1pt}
\setlength{\abovecaptionskip}{5pt}
\subsection{Games and scenes exhibiting the same discrepancy}
\label{app:diff_motivation_scope}
In RQ1, all 20 games contained GT changes that both GLM and Sol judged unreported. Inspection of saved logs identified at least 14 scenes across eight games in which an entity was specifically described while its change was explicitly denied. Table~\ref{tab:diff_motivation_scope} lists the confirmed scene counts and representative examples.

\begin{table}[!htbp]\centering\small
\caption{\textbf{Confirmed examples of specific entity descriptions co-occurring with denial of changes to the same entity.} Counts are observation scenes. One example per game is shown with images and a full log.}\label{tab:diff_motivation_scope}
\begin{tabularx}{\linewidth}{@{}lrllX@{}}\toprule
Game & Confirmed count & Representative model & Original trial / observation & Actual entity change \\ \midrule
\gameid{LS20} & 1 & Opus5 & Trial 2 / obs. 36 & Downward movement of the square object \\
\rowrule
\gameid{M0R0} & 5 & Qwen3.8-Max & Trial 5 / obs. 39 & Upward movement of the left and right blocks \\
\rowrule
\gameid{DC22} & 1 & Qwen3.8-27B & Trial 5 / obs. 33 & Upward movement of the small object \\
\rowrule
\gameid{SC25} & 1 & Opus5 & Trial 1 / obs. 30 & Upward movement of the block \\
\rowrule
\gameid{WA30} & 3 & Qwen3.8-Max & Trial 3 / obs. 37 & Downward movement of the target object \\
\rowrule
\gameid{FT09} & 1 & Qwen3.8-27B & Trial 2 / obs. 37 & Shortening of the bottom bar \\
\rowrule
\gameid{VC33} & 1 & Qwen3.8-Max & Trial 3 / obs. 28 & Shortening of the top bar \\
\rowrule
\gameid{RE86} & 1 & Gemma4 31B & Trial 5 / obs. 2 & Upward movement of the cross-shaped piece \\
\midrule Total & 14 & \multicolumn{3}{l}{8 games, 8 representative examples} \\
\bottomrule\end{tabularx}\end{table}

Verification checked that a log for the same observation contained both a specific entity description and an explicit denial of its change, while the corresponding before-and-after screens and GT showed an actual change. Each example below pairs enlarged views of the entity with full screens. Coordinates are columns and rows with the origin at the upper left; coordinate expressions in logs are retained verbatim. Original text and judgments for the 14 confirmed scenes, and integer grids, all presented frames, and execution records for the eight representative examples, are included in the electronic supplement.
\FloatBarrier

\Needspace{18\baselineskip}
\subsection{\gameid{M0R0}: denying movement of both left and right entities}
\label{app:motivation_m0r0}
Both the left and right $5\times5$ blocks moved upward by five cells. The log describes the rows and columns of both blocks after movement while stating that they did not move in response to the Up action, and plans to try moving down.

\begin{figure}[H]\centering
\begin{tabular}{@{}cccc@{}}
\includegraphics[width=.17\linewidth]{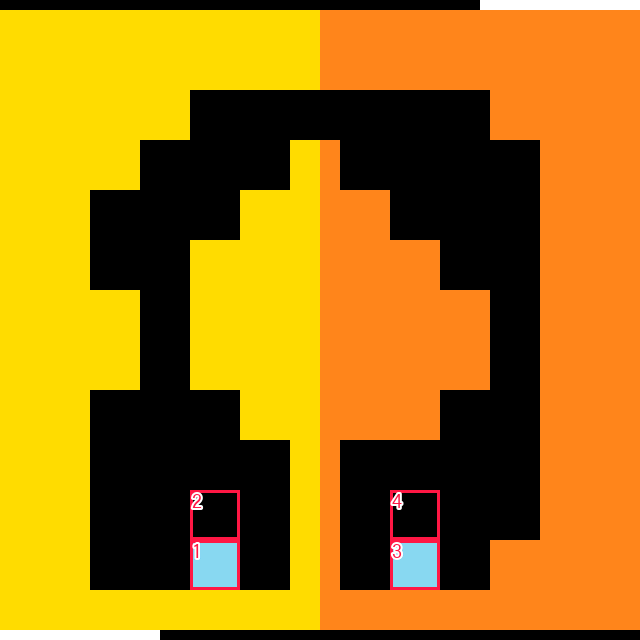} & \includegraphics[width=.17\linewidth]{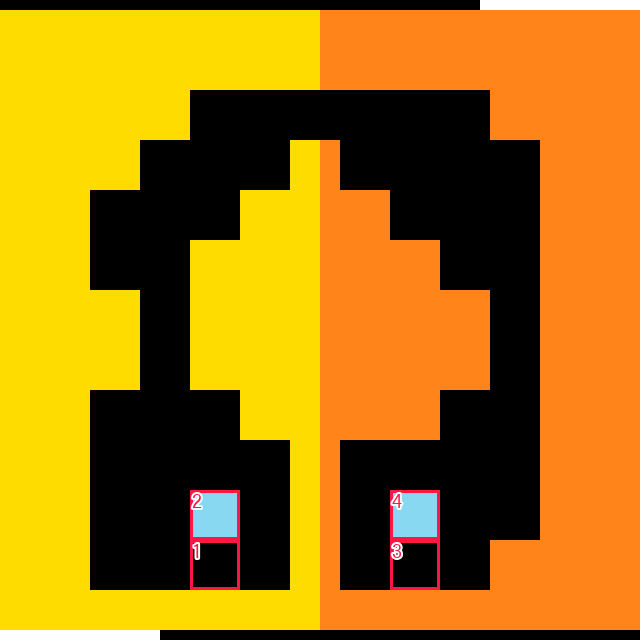} & \includegraphics[width=.25\linewidth,height=.17\linewidth,keepaspectratio]{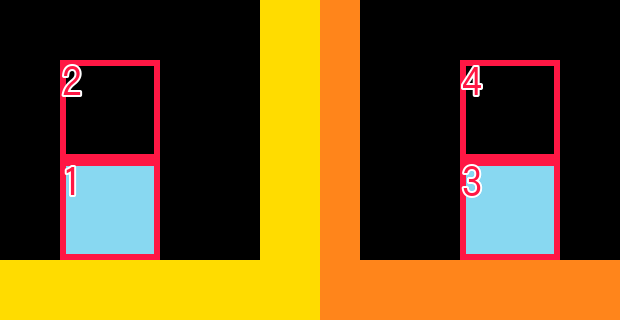} & \includegraphics[width=.25\linewidth,height=.17\linewidth,keepaspectratio]{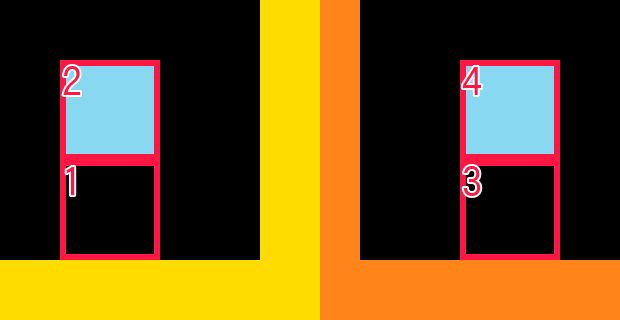} \\
Full screen: before & Full screen: after & Entity: before & Entity: after \\
\end{tabular}
\caption{\textbf{\gameid{M0R0}, Qwen3.8-Max, original trial 5, observation 39. The left and right blocks moved from $(19,54)\to(19,49)$ and $(39,54)\to(39,49)$, respectively.}}\label{fig:motivation_m0r0}
\end{figure}
\rawinput{M0R0, Qwen3.8-Max, original trial 5, observation 39: full Reasoning Log}{data/diff_motivation/examples/D02_M0R0/reasoning_log.txt}
\noindent\small\textbf{Preceding action:} ACTION1.\quad\textbf{Recorded next action:} ACTION1 (different from the proposal in the log).\normalsize

\Needspace{18\baselineskip}
\subsection{\gameid{DC22}: denying movement and judging the action blocked}
\label{app:motivation_dc22}
The $2\times2$ entity moved upward by two cells. The log describes its values, rows, and columns while denying movement, concludes that directional actions are blocked, and proposes another action.

\begin{figure}[H]\centering
\begin{tabular}{@{}cccc@{}}
\includegraphics[width=.17\linewidth]{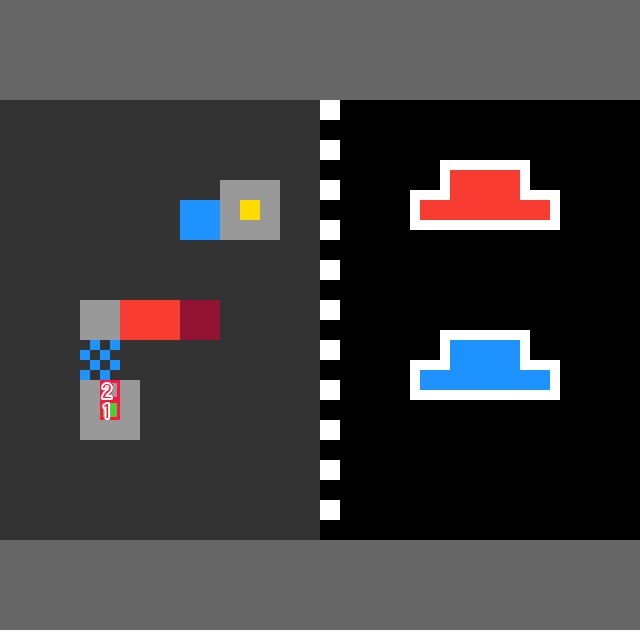} & \includegraphics[width=.17\linewidth]{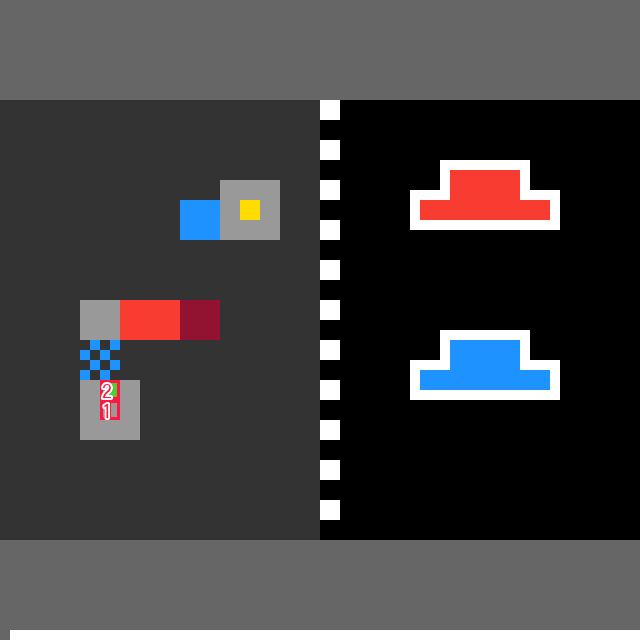} & \includegraphics[width=.25\linewidth,height=.17\linewidth,keepaspectratio]{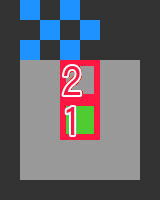} & \includegraphics[width=.25\linewidth,height=.17\linewidth,keepaspectratio]{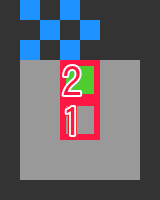} \\
Full screen: before & Full screen: after & Entity: before & Entity: after \\
\end{tabular}
\caption{\textbf{\gameid{DC22}, Qwen3.8-27B, original trial 5, observation 33. The entity moved from $(10,40)\to(10,38)$.}}\label{fig:motivation_dc22}
\end{figure}
\rawinput{DC22, Qwen3.8-27B, original trial 5, observation 33: full Reasoning Log}{data/diff_motivation/examples/D03_DC22/reasoning_log.txt}
\noindent\small\textbf{Preceding action:} ACTION1.\quad\textbf{Recorded next action:} ACTION3 (different from the proposal in the log).\normalsize

\Needspace{18\baselineskip}
\subsection{\gameid{SC25}: denying upward movement and trying horizontal movement}
\label{app:motivation_sc25}
The $4\times4$ block of 9/10 cells moved upward by four cells. The log locates the block in its post-movement region while concluding that nothing moved, then proceeds to try a horizontal action.

\begin{figure}[H]\centering
\begin{tabular}{@{}cccc@{}}
\includegraphics[width=.17\linewidth]{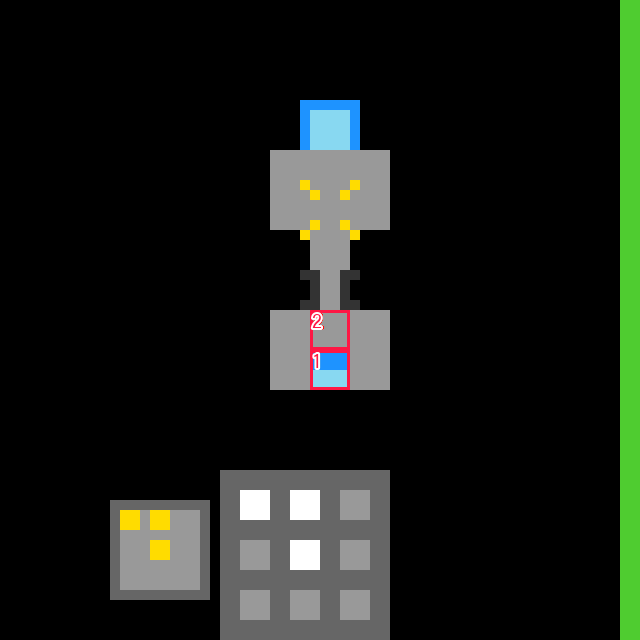} & \includegraphics[width=.17\linewidth]{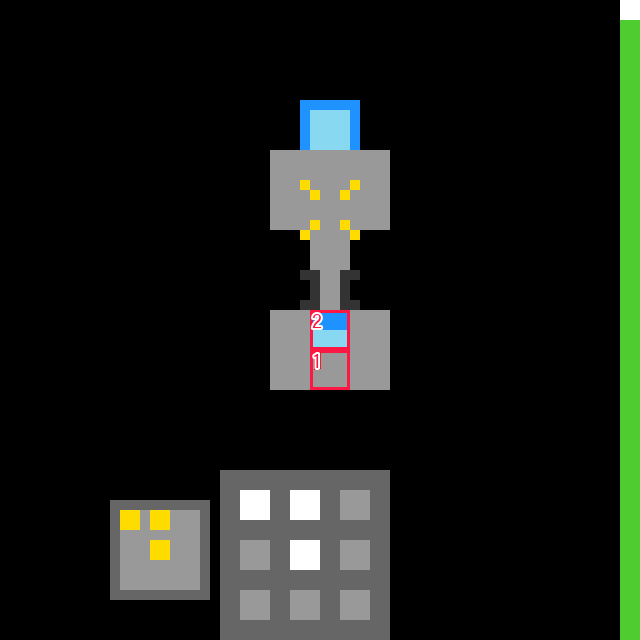} & \includegraphics[width=.25\linewidth,height=.17\linewidth,keepaspectratio]{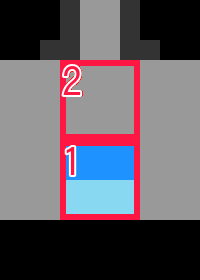} & \includegraphics[width=.25\linewidth,height=.17\linewidth,keepaspectratio]{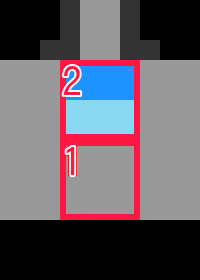} \\
Full screen: before & Full screen: after & Entity: before & Entity: after \\
\end{tabular}
\caption{\textbf{\gameid{SC25}, Opus5, original trial 1, observation 30. The entity moved from $(31,35)\to(31,31)$.}}\label{fig:motivation_sc25}
\end{figure}
\rawinput{SC25, Opus5, original trial 1, observation 30: full Reasoning Log}{data/diff_motivation/examples/D04_SC25/reasoning_log.txt}
\noindent\small\textbf{Preceding action:} ACTION1.\quad\textbf{Recorded next action:} ACTION3.\normalsize

\Needspace{18\baselineskip}
\subsection{\gameid{WA30}: describing orientation while denying downward movement}
\label{app:motivation_wa30}
The $4\times4$ entity moved downward by four cells. The log describes its rows, columns, and downward-facing configuration while denying downward movement, considers whether movement was blocked or depended on orientation, and tries a Left action.

\begin{figure}[H]\centering
\begin{tabular}{@{}cccc@{}}
\includegraphics[width=.17\linewidth]{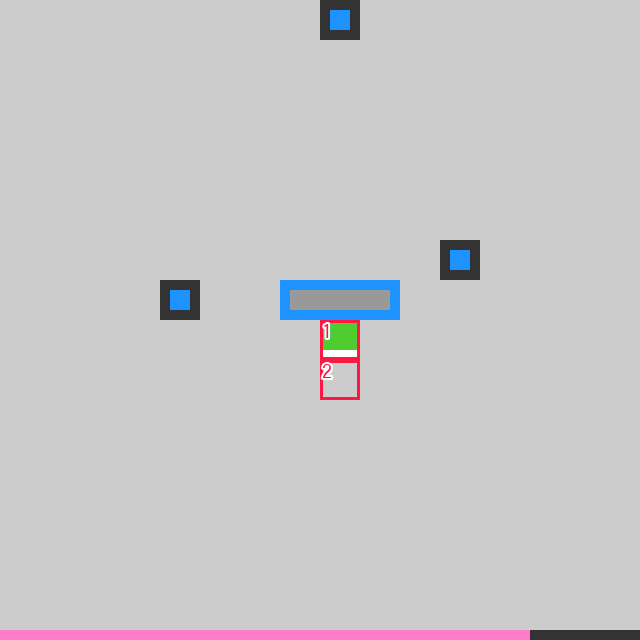} & \includegraphics[width=.17\linewidth]{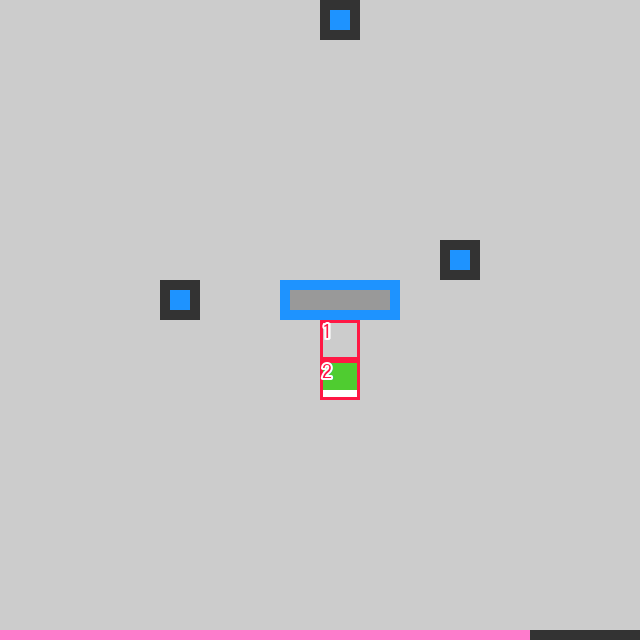} & \includegraphics[width=.25\linewidth,height=.17\linewidth,keepaspectratio]{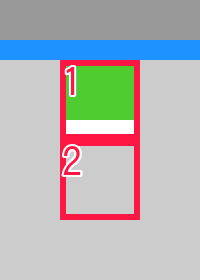} & \includegraphics[width=.25\linewidth,height=.17\linewidth,keepaspectratio]{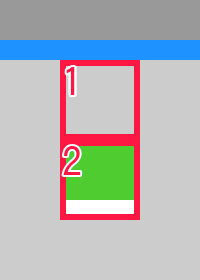} \\
Full screen: before & Full screen: after & Entity: before & Entity: after \\
\end{tabular}
\caption{\textbf{\gameid{WA30}, Qwen3.8-Max, original trial 3, observation 37. The entity moved from $(32,32)\to(32,36)$.}}\label{fig:motivation_wa30}
\end{figure}
\rawinput{WA30, Qwen3.8-Max, original trial 3, observation 37: full Reasoning Log}{data/diff_motivation/examples/D05_WA30/reasoning_log.txt}
\noindent\small\textbf{Preceding action:} ACTION2.\quad\textbf{Recorded next action:} ACTION3.\normalsize

\subsection{WA30: a natural online mismatch, complete response}
\label{app:raw_rq1}
The following is the full response body to the second observation in the first replicate (original trial 1) of Opus5 on \gameid{WA30} under the ordinary observation instructions. The corresponding preceding action is ACTION1, and GT indicates that a $4\times4$ entity moved from $(32,48)$ to $(32,44)$. The preceding action and response were aligned using the temporal order of the saved observations.

\rawinput{WA30, Opus5, original trial 1, observation 2}{data/raw_text/wa30_natural_step02.txt}
The log states that no movement occurred and, based on that interpretation, proposes exploration through clicks. Thus, a description inconsistent with the actual change is also reflected in the policy for what to try next. This example motivates examining the correspondence between change reports and subsequent decisions and proceeding to RQ2, which supplies the same change information.

\Needspace{18\baselineskip}
\subsection{\gameid{FT09}: counting a bar's composition while denying its shortening}
\label{app:motivation_ft09}
The bottom bar shortened by two cells from its right end. The log counts the values and column ranges composing the bar while denying any change, concludes that directional keys have no effect, and proposes a click.

\begin{figure}[H]\centering
\begin{tabular}{@{}cccc@{}}
\includegraphics[width=.17\linewidth]{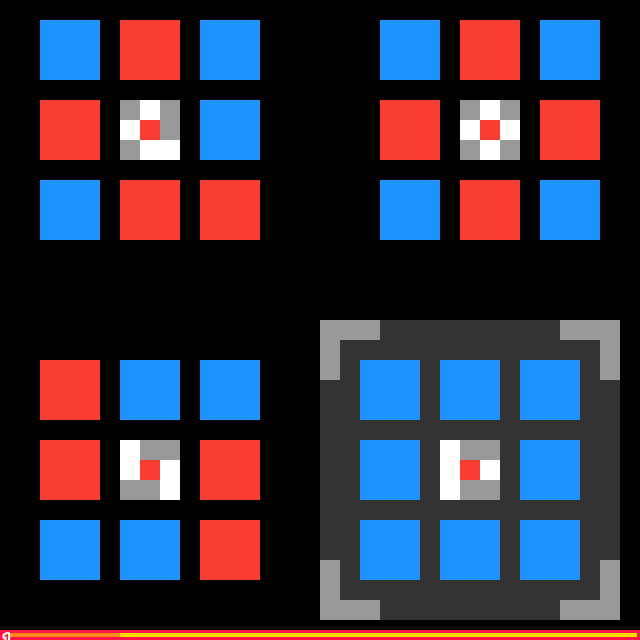} & \includegraphics[width=.17\linewidth]{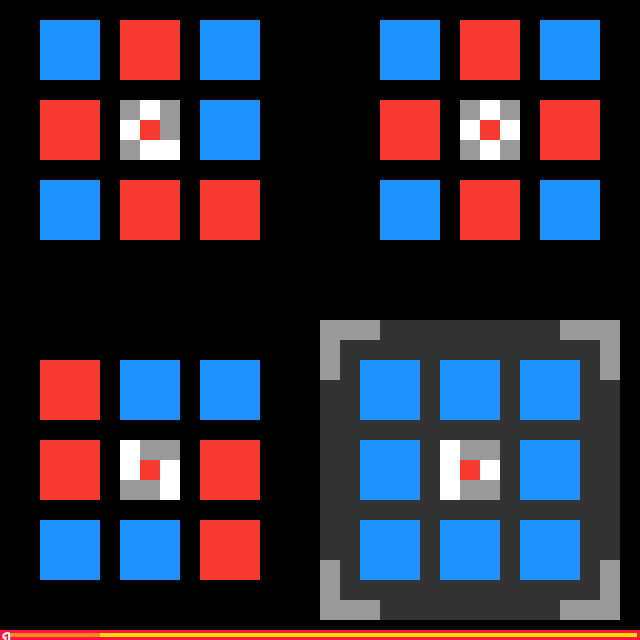} & \includegraphics[trim={0 0 480 600},clip,width=.25\linewidth]{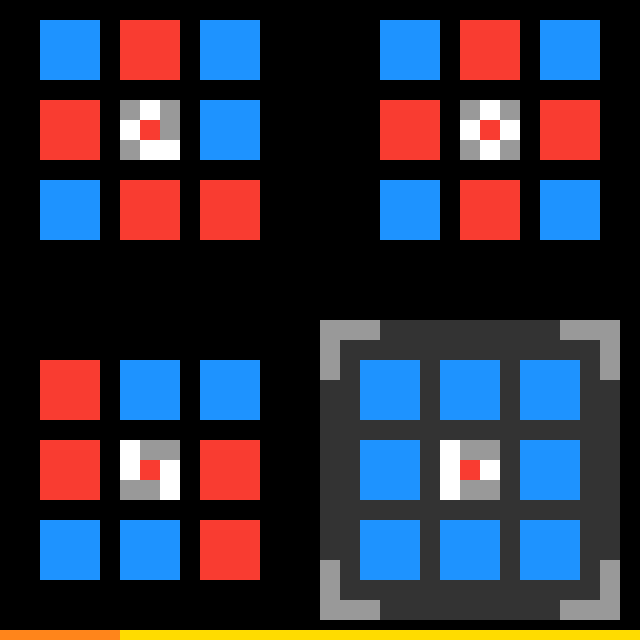} & \includegraphics[trim={0 0 480 600},clip,width=.25\linewidth]{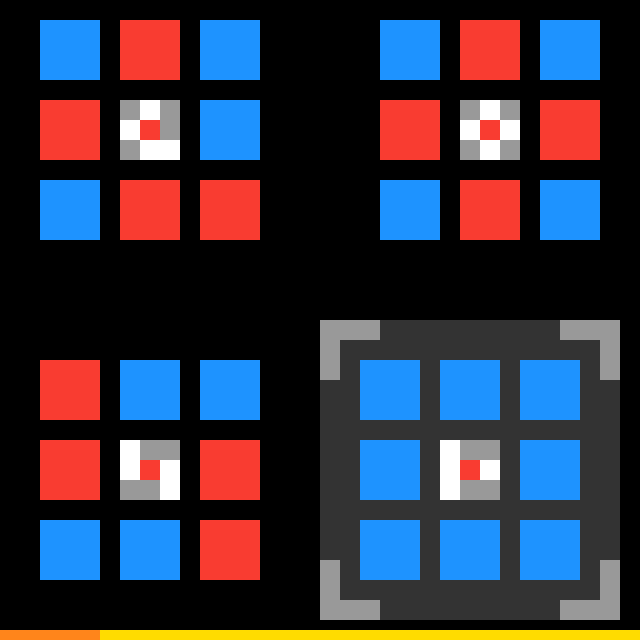} \\
Full screen: before & Full screen: after & Entity: before & Entity: after \\
\end{tabular}
\caption{\textbf{\gameid{FT09}, Qwen3.8-27B, original trial 2, observation 37. The bottom bar's length changed from 12 to 10 cells.}}\label{fig:motivation_ft09}
\end{figure}
\rawinput{FT09, Qwen3.8-27B, original trial 2, observation 37: full Reasoning Log}{data/diff_motivation/examples/D06_FT09/reasoning_log.txt}
\noindent\small\textbf{Preceding action:} ACTION3.\quad\textbf{Recorded next action:} ACTION6 (7, 59).\normalsize

\Needspace{18\baselineskip}
\subsection{\gameid{VC33}: describing a bar's boundary while denying its change}
\label{app:motivation_vc33}
The top bar shortened by two cells from its right end. The log describes the bar's boundary position while judging it identical to the previous screen, considers whether the previously clicked location has stopped working, and selects a different location.

\begin{figure}[H]\centering
\begin{tabular}{@{}cccc@{}}
\includegraphics[width=.17\linewidth]{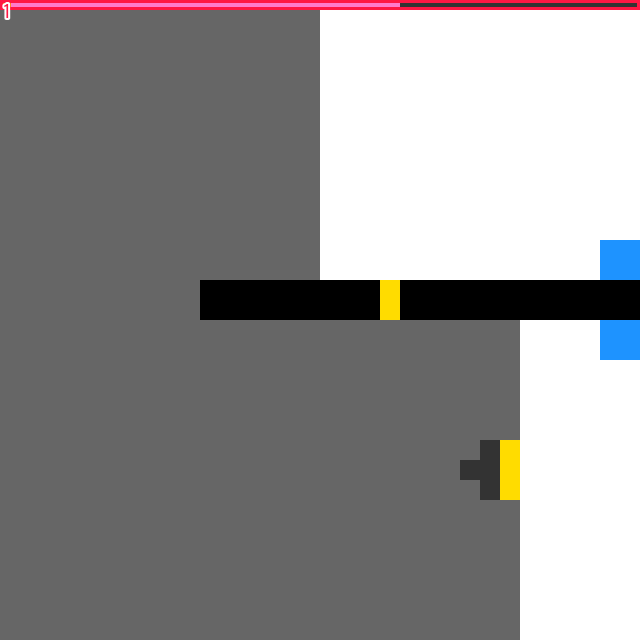} & \includegraphics[width=.17\linewidth]{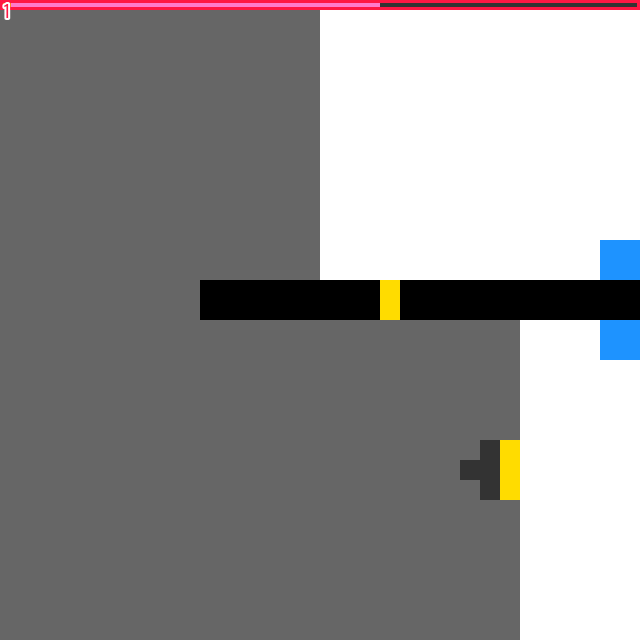} & \includegraphics[trim={300 600 200 0},clip,width=.25\linewidth]{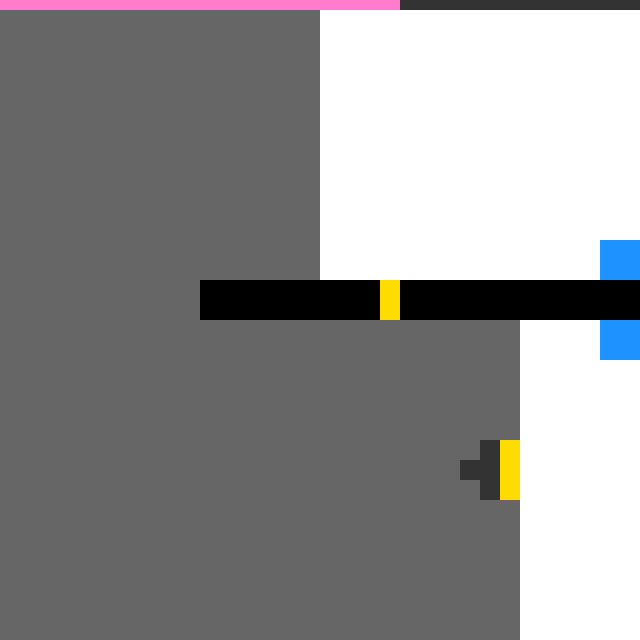} & \includegraphics[trim={300 600 200 0},clip,width=.25\linewidth]{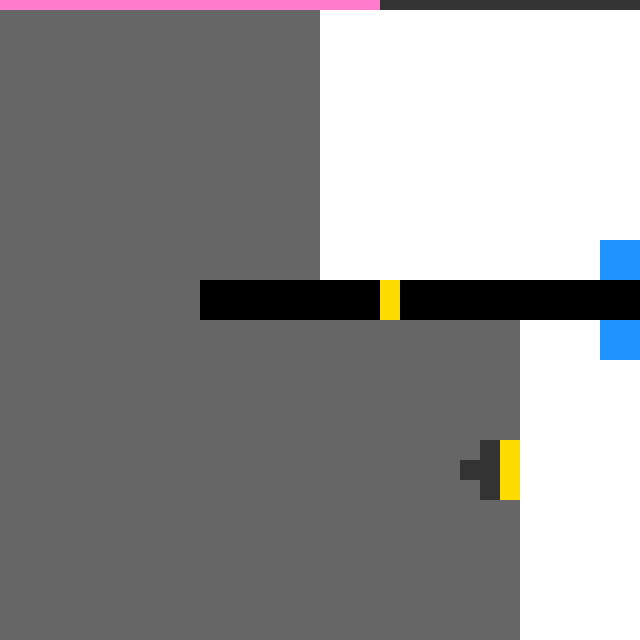} \\
Full screen: before & Full screen: after & Entity: before & Entity: after \\
\end{tabular}
\caption{\textbf{\gameid{VC33}, Qwen3.8-Max, original trial 3, observation 28. The top bar's length changed from 40 to 38 cells.}}\label{fig:motivation_vc33}
\end{figure}
\rawinput{VC33, Qwen3.8-Max, original trial 3, observation 28: full Reasoning Log}{data/diff_motivation/examples/D07_VC33/reasoning_log.txt}
\noindent\small\textbf{Preceding action:} ACTION6.\quad\textbf{Recorded next action:} ACTION6 (50, 43).\normalsize

\Needspace{18\baselineskip}
\subsection{\gameid{RE86}: describing a cross-shaped entity's position while denying upward movement}
\label{app:motivation_re86}
The cross-shaped piece moved upward by three cells. The log gives coordinates for the horizontal and vertical intersection of value-9 cells while stating that the preceding Up action did not change its position, and plans to repeat the Up action with different input parameters.

\begin{figure}[H]\centering
\begin{tabular}{@{}cccc@{}}
\includegraphics[width=.17\linewidth]{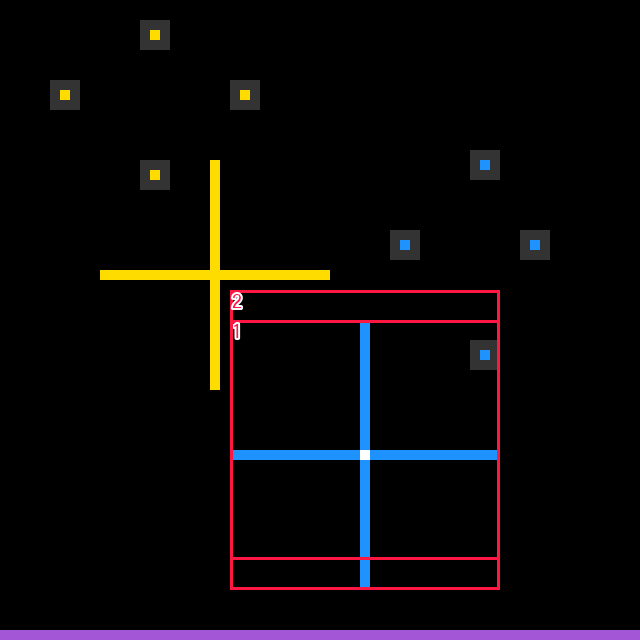} & \includegraphics[width=.17\linewidth]{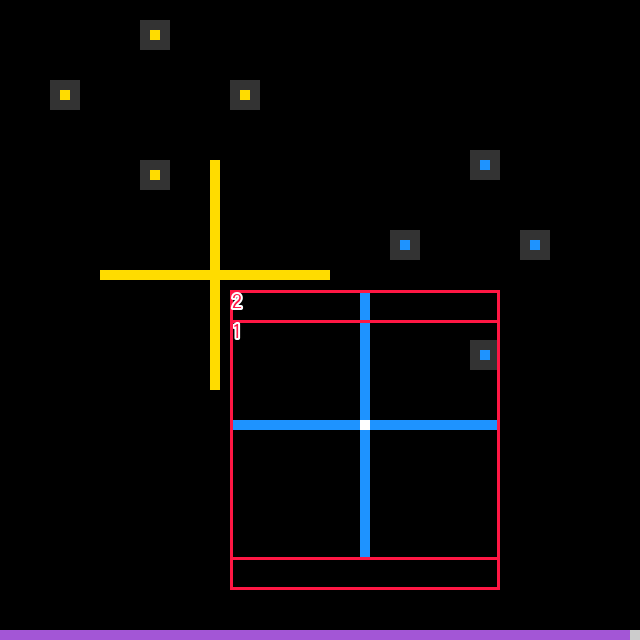} & \includegraphics[width=.25\linewidth,height=.17\linewidth,keepaspectratio]{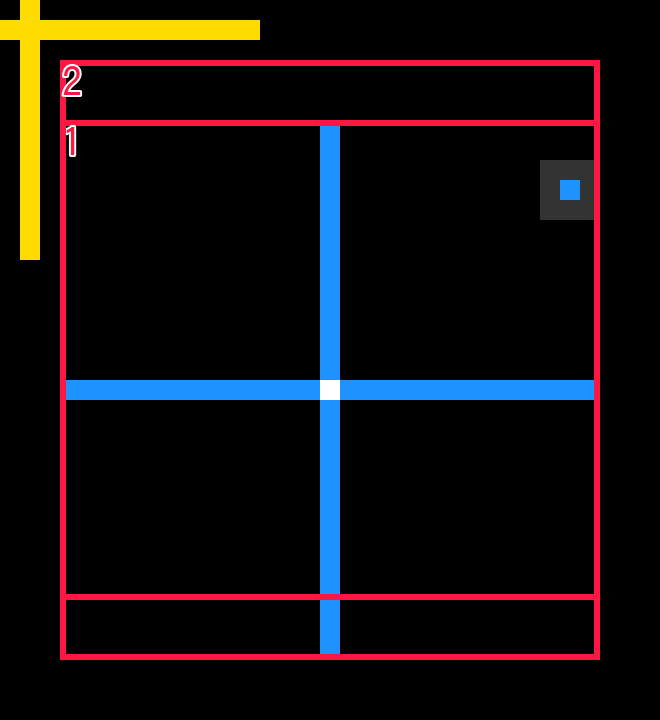} & \includegraphics[width=.25\linewidth,height=.17\linewidth,keepaspectratio]{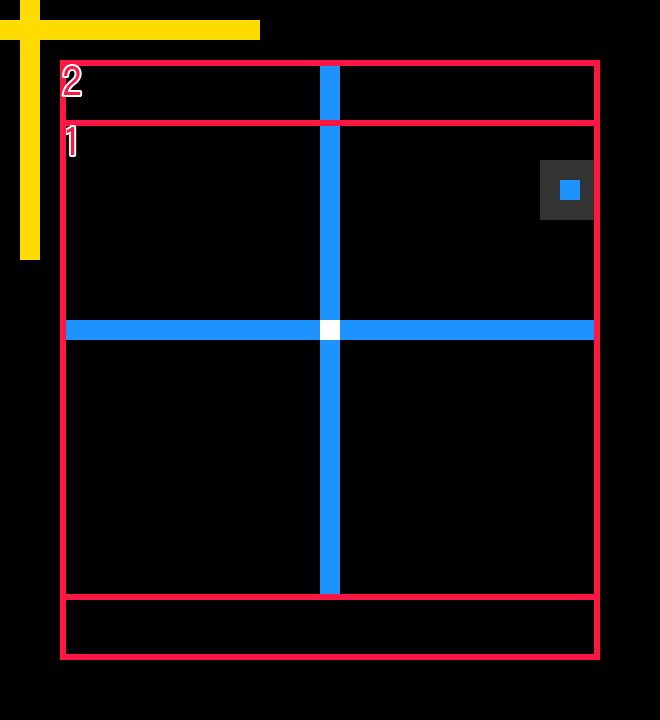} \\
Full screen: before & Full screen: after & Entity: before & Entity: after \\
\end{tabular}
\caption{\textbf{\gameid{RE86}, Gemma4 31B, original trial 5, observation 2. The upper-left position of the cross-shaped piece moved from $(23,32)\to(23,29)$.}}\label{fig:motivation_re86}
\end{figure}
\rawinput{RE86, Gemma4 31B, original trial 5, observation 2: full Reasoning Log}{data/diff_motivation/examples/D08_RE86/reasoning_log.txt}
\noindent\small\textbf{Preceding action:} ACTION1.\quad\textbf{Recorded next action:} ACTION1.\normalsize

\endgroup

\subsection{Current-State Descriptions with Omitted Changes}
\label{app:static_transition_scope}
In connection with the preceding examples, we present a saved example in which mentions of the current state coexist with unreported changes to the entity.

In the following natural Reasoning Log, a detailed description of the current state coexists with unreported actual movements. At observation 23 of original trial 4 for Qwen3.8-Max on \gameid{AR25}, the preceding Up action moved two $9\times9$ objects upward by three cells each, and the step bar at the right edge decreased by one cell. The model specifically described the central pillar, several L-shaped objects, the floor, the right wall, and the rows of 0s in the current screen, but reported only the step-bar change and neither object movement. GLM-5.2 and GPT-5.6 Sol returned identical judgments for these three events.

\begin{table}[H]
\centering\small
\caption{\textbf{GT events and reporting judgments for \gameid{AR25}, Qwen3.8-Max, original trial 4, observation 23.}}
\label{tab:static_transition_example}
\begin{tabularx}{\linewidth}{@{}p{.16\linewidth}Xp{.21\linewidth}@{}}
\toprule Game mechanic & Actual change & Both judges \\ \midrule
piece & $(18,15)\rightarrow(18,12)$: a $9\times9$ object moves upward by three cells & Unreported \\
\rowrule
reflection & $(36,15)\rightarrow(36,12)$: the reflected $9\times9$ object moves upward by three cells & Unreported \\
\rowrule
step\_bar & The display at the right edge decreases by one cell, from 64 to 63 & Fully correct \\
\bottomrule
\end{tabularx}
\end{table}

\rawinput{AR25, Qwen3.8-Max, original trial 4, observation 23}{data/raw_text/ar25_qwen38max_s4_step23_state_vs_transition.txt}

In this example, object movements are omitted while the decrease in the display is reported. A detailed description of the current structure is not equivalent to reporting the changes to each object caused by the preceding action. Evaluation must therefore assess which entities' changes are reflected in the report, in addition to the amount of description of the screen as a whole.

\FloatBarrier
\section{Ground Truth Construction}
\label{app:scoring_semantics}
\subsection{GT Construction Policy and Reproducible Decisions}
\label{app:gt_policy}
\begin{table}[H]
\centering\small
\caption{\textbf{Examples of GT events.} Illustrative, not experimental observations.}
\label{tab:visible_change_examples}
\begin{tabularx}{\linewidth}{@{}p{.18\linewidth}p{.25\linewidth}X@{}}
\toprule Change & Identifying the entity & Recorded change content \\ \midrule
Movement & Red square on the left & One cell down \\
\rowrule
Rotation & Shape at the lower left & Orientation from $270^\circ$ to $0^\circ$ \\
\rowrule
Color change & A specified screen region & Post-change color \\
\rowrule
Flashing & A specified screen region & Occurrence within the presented frames \\
\bottomrule
\end{tabularx}
\end{table}

GT in this study is generated deterministically from environment state transitions by extraction code implemented by the authors, producing reference records of entities and their changes. Following shared extraction rules and game-specific codebooks, the process outputs changes visible on the screens presented to the agent. Judgments are based on the environment implementation and the actual presented screens, independently of the Reasoning Log. The basic policy is to fix visibility, event aggregation, entity identity, and vocabulary consistency so that the same occurrence maps to the same entities, attributes, and events regardless of who processes it.

\subsubsection{From sprite definitions to visible events}
Sprites in a game have internal attributes such as position, rotation, pixel arrays, and visibility. After rendering accounts for camera position, magnification, transparent regions, and overlap with other objects, the visible regions and attributes become the targets of GT. Internal identifiers are used to track entity continuity, while the output describes changes that appear on screen.

Events are defined in the environment's transition processing, and the frame sequence returned by each action is saved. Continuous movement or display switching of the same entity is aggregated into the event units specified in the codebook. For extraction implementation and rule version $v$ and game-specific codebook $\mathcal C$, this correspondence is expressed by the deterministic mapping
\[
\Delta_t=\Phi_{v,\mathcal C}(s_{t-1},a_{t-1},\mathcal F_t)
\]
where $s_{t-1}$ is the environment state before the action, $a_{t-1}$ is the action, and $\mathcal F_t$ is the sequence of frames actually presented. Given the same state, action, frame sequence, and rules, the occurrence of events, their entities, and their attribute values are identical. The mapping $\Phi_{v,\mathcal C}$ is the implemented realization of the $\pi/\delta$ decomposition in Section~3 under rule version $v$ and codebook $\mathcal C$.

\begin{figure}[!htbp]\centering
\includegraphics[width=\linewidth]{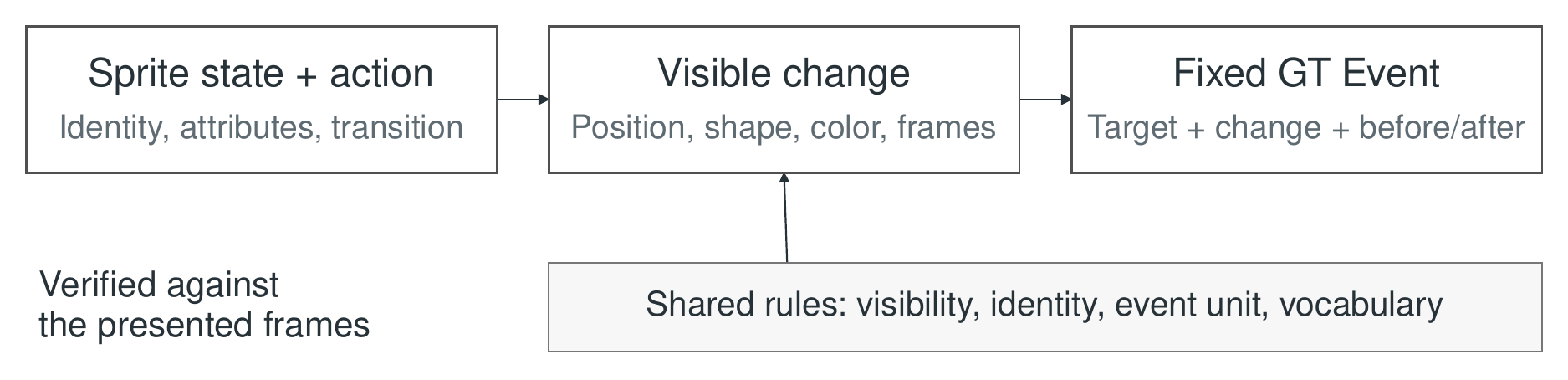}
\caption{\textbf{GT generation process.} Sprites and state transitions are mapped to entities and attributes appearing in the actual presented frames. GT is determined by applying shared rules for visibility, tracking the same entity, event units, and vocabulary. The Reasoning Log is not an input to this generation process.}\label{fig:gt_generation_policy}
\end{figure}

\subsubsection{Observability and independence of judgments}
A fair evaluation of the agent must use reference information that can be verified from the observations presented to it. We therefore define correspondences between internal entities and visible objects, pixel differences and object changes, and frame sequences and individual events. For example, disappearance and appearance before and after movement are aggregated into movement of the same object, while flashing that occurs only between endpoints is recorded from the full presented frame sequence. These correspondences are fixed using the implementation and screens and applied as criteria independent of the logs being scored.

\subsubsection{GT construction policies}
Table~\ref{tab:gt_policy_rules} lists the rules for each judgment and their purposes. The set of evaluated entities is specified in the game-specific codebook before scoring, and visible events within that scope are recorded using shared rules. Small changes are handled according to whether a defined attribute of the entity changes, rather than by pixel count alone.

\begingroup\small
\setlength{\tabcolsep}{4pt}\renewcommand{\arraystretch}{1.12}
\begin{longtable}{@{}p{.17\linewidth}p{.51\linewidth}p{.26\linewidth}@{}}
\caption{\textbf{Shared policies for constructing GT of screen changes.} Entities, time points, and attributes are fixed so that the same reference information can be regenerated from the implementation and presented screens.}\label{tab:gt_policy_rules}\\
\toprule Aspect & Rule & Purpose\\\midrule
\endfirsthead
\multicolumn{3}{l}{\small Table~\thetable: GT construction policies (continued)}\\
\toprule Aspect & Rule & Purpose\\\midrule
\endhead
\midrule\multicolumn{3}{r}{\small Continued on the next page}\\\endfoot
\bottomrule\endlastfoot
\multicolumn{3}{@{}l@{}}{\textbf{Visibility and entity inclusion}}\\*
Entity set & Fix the evaluated game mechanics and the entities to which events are attributed in the codebook. Within that set, record all object changes that exist in the implementation and can be verified in the observations. & Establish shared criteria for entity selection and coverage.\\
\addlinespace[5pt]
Observation scope & Record changes appearing on screen, excluding changes limited to internal counters, invisible sprites, or identifiers. Associate an occluded state with the time at which it becomes visible and verifiable again. & Limit evaluation to information presented to the model.\\
\addlinespace[5pt]
Outcome states & Record reachable win, miss, and game-over states once per causal action. Separate outcome-state recording from scoring of visible changes, retaining success or failure without screen changes in the former. Also distinguish non-attainment from missing records. & Avoid conflating task success or failure with changes discernible from the screen.\\
\addlinespace[5pt]
\multicolumn{3}{@{}l@{}}{\textbf{Event and temporal aggregation}}\\*
Event unit & Count the same change to the same entity caused by the same action as one event, and check for omissions and duplicates. Record distinct entities that change simultaneously separately. & Count changes to each entity in consistent units.\\
\addlinespace[5pt]
Frame sequence & Aggregate continuous movement, rotation, or flashing within an action into event units, also consulting intermediate frames. Merge rendering differences accompanying the same event, but retain changes to defined attributes such as bar length. & Prevent duplication due to frame count and omission of transient or small attribute changes.\\
\addlinespace[5pt]
\multicolumn{3}{@{}l@{}}{\textbf{Spatial information and attributes}}\\*
Entity continuity & Track the same object before and after movement as one entity. Retain its identity through reappearance or changes in color or shape, and distinguish internal identifiers from visible attributes at each time point. & Preserve attribution of changes without splitting movement of one object into disappearance and appearance.\\
\addlinespace[5pt]
Rendered region & Use values corresponding to actual rendering for position, bounding box, color, shape, angle, and displayed amount. Base bounding boxes on nontransparent regions and clip them at screen edges. Exclude transparent padding and collision regions that are not rendered. & Refer to the size and attributes of the object the model actually saw.\\
\addlinespace[5pt]
Coordinates and change magnitudes & Use the upper-left corner of the screen as the origin, with columns as $x$ and rows as $y$. Use coordinates after camera transformations, and assess rotation from the object's center and rendering at each time point. Retain the defined before-and-after values and change magnitudes. & Enable comparison of positions, directions, and magnitudes in a common coordinate system.\\
\addlinespace[5pt]
Temporal alignment & Fix conventions for completed-level counts, GT level identifiers, observation numbers, and action numbers, and link corresponding actions, presented screens, and events. & Align the action that caused a change with the time the model received it.\\
\addlinespace[5pt]
\multicolumn{3}{@{}l@{}}{\textbf{Consistency of vocabulary and descriptions}}\\*
Naming & Use shared verbs and attribute names across games for the same types of changes. Match color names and display names to current rendering, and use internal sprite names only for tracking. & Reduce wording variation and align names with visible attributes.\\
\addlinespace[5pt]
Reference descriptions & Fix RQ1 reference descriptions for the same events and attributes, revising them only on the basis of factual discrepancies with the implementation or screens. Map English and Japanese outputs to the same events. & Keep reference content independent of model answers.\\
\addlinespace[5pt]
Intervention messages & In RQ2, withhold roles, functions, win/loss information, correct actions, and hidden states, and present the entity's visible attributes and changes. Fix retained attributes, before-and-after values, and wording by condition, and save the actual original notification. & Hold assistance about visible changes constant and make comparisons reproducible.\\
\addlinespace[5pt]
\end{longtable}\endgroup

\subsubsection{Checking reproducibility and correspondence to screens}
The shared rules keep entity delineation, time-point selection, and attribute-value reading consistent. Regeneration applies the same rules to the same state, action, and presented frames and checks for identical GT. Comparison with actual screens aligns frame-level pixel differences, entity positions and appearances, and before-and-after event values. These checks separately establish that the same output can be reproduced and that the output corresponds to observable changes.

\begin{table}[!htbp]\centering\small
\caption{\textbf{Aspects checked to establish correspondence between extraction rules and presented screens.}}\label{tab:gt_policy_checks}
\begin{tabularx}{\linewidth}{@{}p{.22\linewidth}X@{}}\toprule
Property checked & Correspondence among implementation, records, and screens\\\midrule
Event units & Each entity's visible change is recorded once, and transient changes also correspond to the presented sequence.\\
\rowrule
Agreement with rendering & Display coordinates, bounding boxes, rotation, colors and display names, and handling of screen edges correspond to actual rendering.\\
\rowrule
Outcome-state records & Reachable terminal branches correspond to actual attainment records, allowing outcomes to be distinguished from visible changes.\\
\rowrule
Output consistency & The same entities and attributes are referenced across languages and ordinary versus anonymized descriptions; anonymized descriptions are limited to the specified visible information.\\
\rowrule
Regeneration & The same conditions produce the same GT, and the implementation and codebook used can be identified.\\
\bottomrule\end{tabularx}\end{table}

New types of events are incorporated into the shared rules on the basis of the implementation and presented screens. Revised rules are applied to analogous entities, levels, and branches, while retaining the applied version and the basis for the judgments. Corrections are thus managed as updates to reusable extraction criteria rather than adjustments to individual answers.

\subsubsection{Matching reports against independently constructed GT}
GT generation and revision are based on implementation code, presented screens, and differences between those frames. Scoring Reasoning Logs against the finalized GT separates reference generation from evaluation of model answers. If GT agrees with the screens but semantic matching to a report is problematic, the matching rules and judge are examined. When GT is revised, the discrepancy with the implementation or screens is recorded as the basis for the revision.

RQ1 reference descriptions and RQ2 anonymized descriptions use the same entities and changes for different purposes. RQ1 matches reports after a run. RQ2 adds the visible change of the target event once to the first observation request after resumption, then tracks subsequent reports, actions, screens, and attainment.

\subsection{GT Construction and Game Exclusions}
\label{app:gt}\label{app:exclusions}
The 25 candidate games are \gameid{AR25}, \gameid{BP35}, \gameid{CD82}, \gameid{CN04}, \gameid{DC22}, \gameid{FT09}, \gameid{G50T}, \gameid{KA59}, \gameid{LF52}, \gameid{LP85}, \gameid{LS20}, \gameid{M0R0}, \gameid{R11L}, \gameid{RE86}, \gameid{S5I5}, \gameid{SB26}, \gameid{SC25}, \gameid{SK48}, \gameid{SP80}, \gameid{SU15}, \gameid{TN36}, \gameid{TR87}, \gameid{TU93}, \gameid{VC33}, and \gameid{WA30}. The five games in Table~\ref{tab:game_exclusions} were excluded because their visible changes could not be reliably converted into entity-specific GT. The remaining 20 games are evaluated.

\begin{table}[h]
\centering\small
\caption{\textbf{The five games excluded from evaluation and the reasons related to GT construction.}}
\label{tab:game_exclusions}
\begin{tabularx}{\linewidth}{@{}lX@{}}
\toprule Game & Obstacle to GT construction \\ \midrule
\gameid{BP35} & The game code differs substantially in structure from the other 23 games, preventing reliable construction of visible events using the shared transition extractor. \\
\rowrule
\gameid{LF52} & As with \gameid{BP35}, substantial differences in code structure make it difficult to construct GT that aligns screen changes with transition records using the shared procedure. \\
\rowrule
\gameid{SP80} & Dynamic water behavior prevents reliable tracking of the correspondence between changes and individual entities. \\
\rowrule
\gameid{CN04} & When three or more joints overlap, on-screen identity and attribution of changes become ambiguous. \\
\rowrule
\gameid{G50T} & When the main body and its copy overlap, the entity to which a change should be attributed cannot be determined. \\
\bottomrule
\end{tabularx}
\end{table}

GT generation extracts candidates from the game server's transition records, then checks the entity and its visibility against screen differences for the same action. Counts of scored items and the shared set of games and game mechanics used for model comparisons are given in Appendix~\ref{app:rq1_atlas}.

\paragraph{Game mechanic selection and version records}
Screen differences are aggregated into meaningful changes at the granularity of game mechanics defined in the main text. For example, a screen difference in which an object disappears from its previous region and appears in its new region is evaluated as one movement. Candidates are identified at this granularity from game code and visible transitions, and decisions are made to retain, merge, or split them. For each game mechanic, entity identity, required attributes, and visibility conditions are retained in the game-specific evaluation rules. All categories actually encountered in the main analysis and their denominators are retained in the game $\times$ game mechanic atlas; the reasons for excluding the five games are also fixed in Table~\ref{tab:game_exclusions}.

\FloatBarrier
\subsection{Examples Connecting Screens to Rules: \gameid{LS20}}
\label{app:ls20_visual_atlas_examples}
In the \gameid{LS20} movement example, mapping the internal entity to the on-screen $5\times5$ block gives a position change from $(19,30)$ to $(19,35)$. The disappearance and appearance in two regions are counted as one downward movement of the same object, rather than as separate events. The actual before-and-after screens and mentions of the entity are shown in Appendix~\ref{app:motivation_ls20}.

\begin{figure}[!htbp]\centering
\begin{tabular}{@{}cc@{}}
\includegraphics[width=.35\linewidth]{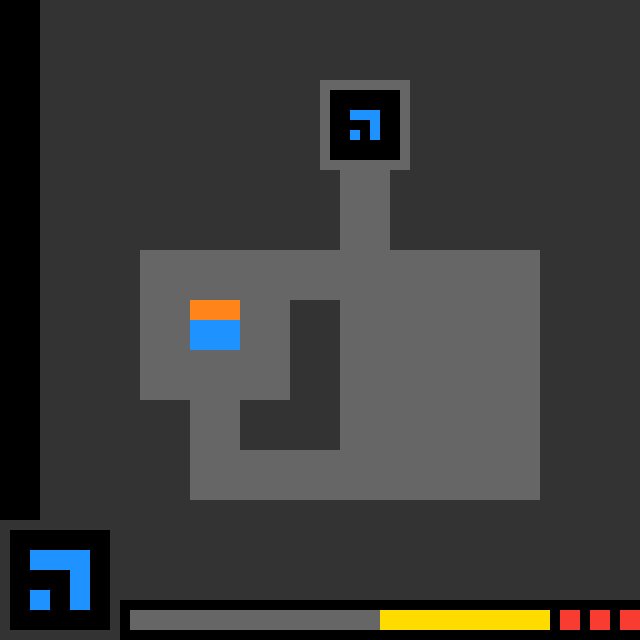}&
\includegraphics[width=.35\linewidth]{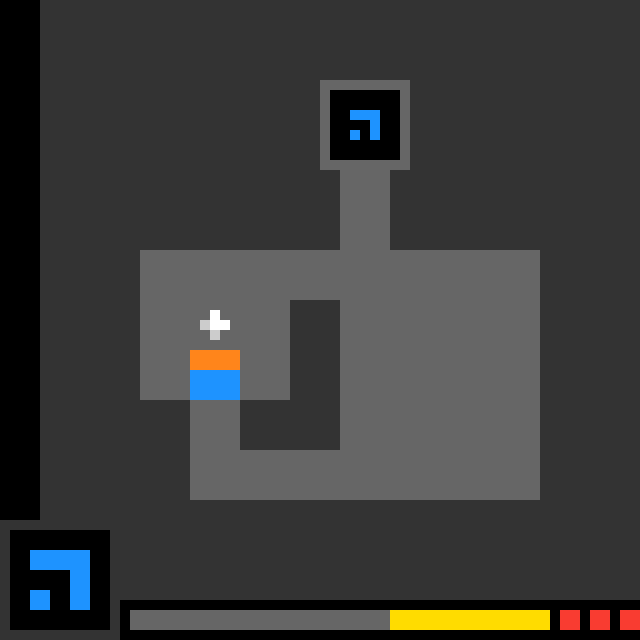}\\
Before action & After action\\
\end{tabular}
\caption{\textbf{Example of fixing entity continuity and rendered attributes.} The $5\times5$ block in \gameid{LS20} moves downward by five cells as the same entity. GT retains the display coordinates before and after movement without splitting the movement into disappearance and appearance. The model's description is not an input to determining this GT.}\label{fig:gt_policy_visible_example}
\end{figure}

In a rotation scene from the same \gameid{LS20} game, the six presented frames include transient flashing. All presented frames are checked to record this transient event, rather than missing it by examining only the final frame. Rotation is described by its before-and-after angles and is not combined with flashing in the same row. All corresponding frames are shown in Figure~\ref{fig:ls20_all_frames}.

\subsubsection{Linking game mechanics to visible regions}
\label{app:ls20_visual_atlas}
The evaluated \gameid{LS20} entities are player, piece rotation, and steps bar. Table~\ref{tab:ls20_gimmick_map} links them to their visible changes. Role names are explanatory labels for readers and are not included verbatim in intervention messages. For example, player is described in the intervention as a square object based on its appearance. The colored grids shown in the screens visualize the stored integer grids.

\begin{table}[H]\centering\small
\caption{\textbf{Correspondence between \gameid{LS20} evaluation rows and visible changes.}}\label{tab:ls20_gimmick_map}
\begin{tabularx}{\linewidth}{@{}lX@{}}\toprule Game mechanic & Change verified on screen \\ \midrule
player & The $5\times5$ square object moves within the board.\\
\rowrule
piece rotation & The blue shape at the lower left changes orientation.\\
\rowrule
steps bar & The yellow display along the bottom edge becomes shorter.\\
\bottomrule\end{tabularx}\end{table}

\FloatBarrier
\subsubsection{Observation 34: rotation}
\begin{figure}[H]\centering
\includegraphics[width=.44\linewidth]{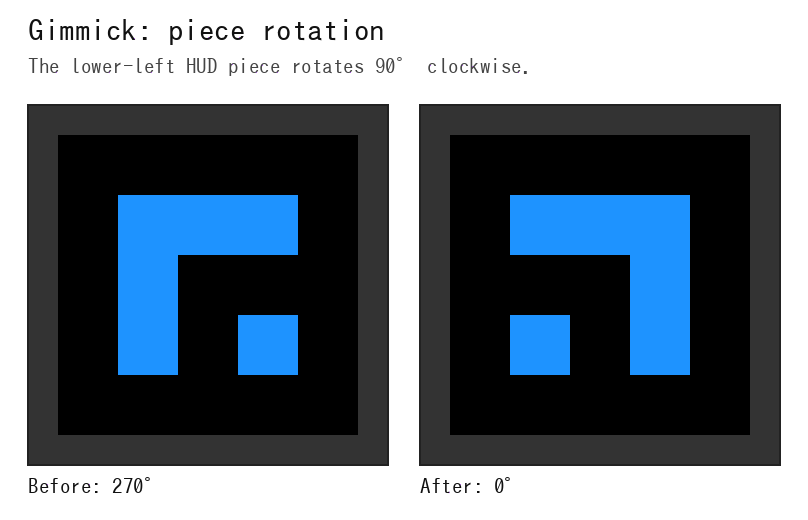}
\caption{\textbf{piece rotation.} The lower-left shape rotates $90^\circ$ clockwise. GT describes this as $270^\circ\to0^\circ$.}\label{fig:ls20_rotation}
\end{figure}
\FloatBarrier
\subsubsection{All frames returned by the rotation action}
\label{app:ls20_frames}
\begin{figure}[H]\centering
\includegraphics[width=.155\linewidth]{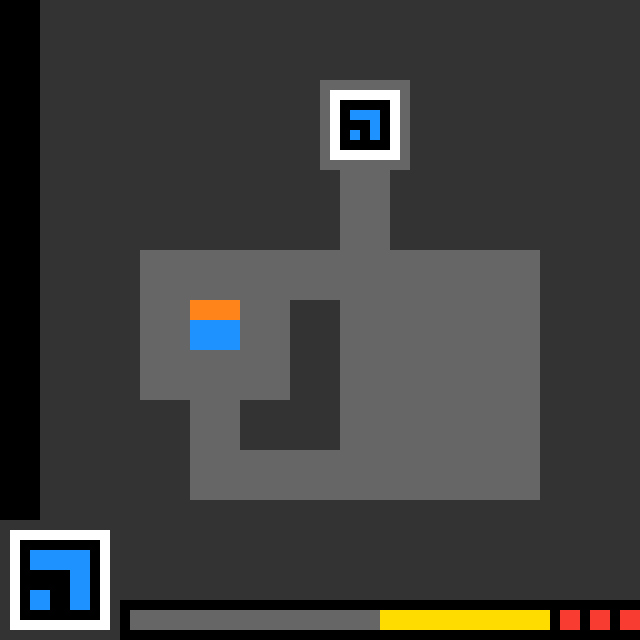} \includegraphics[width=.155\linewidth]{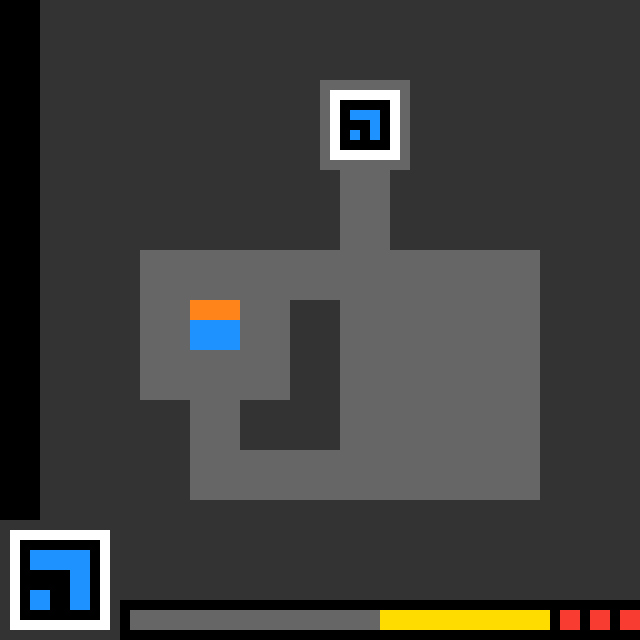} \includegraphics[width=.155\linewidth]{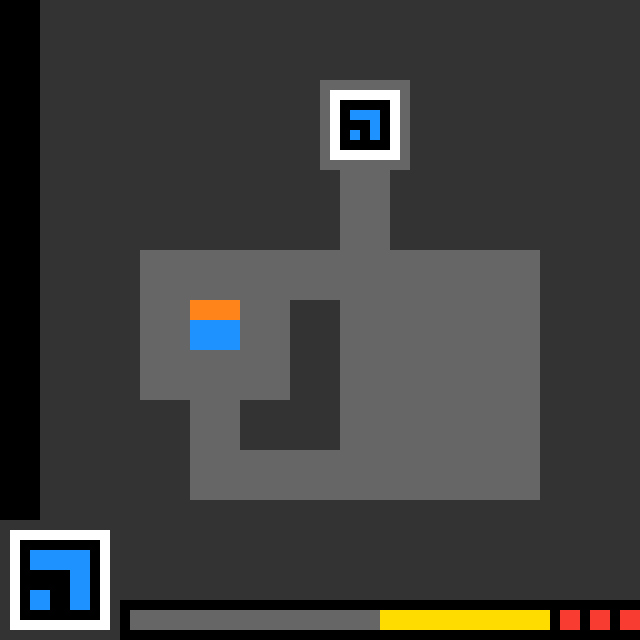} \includegraphics[width=.155\linewidth]{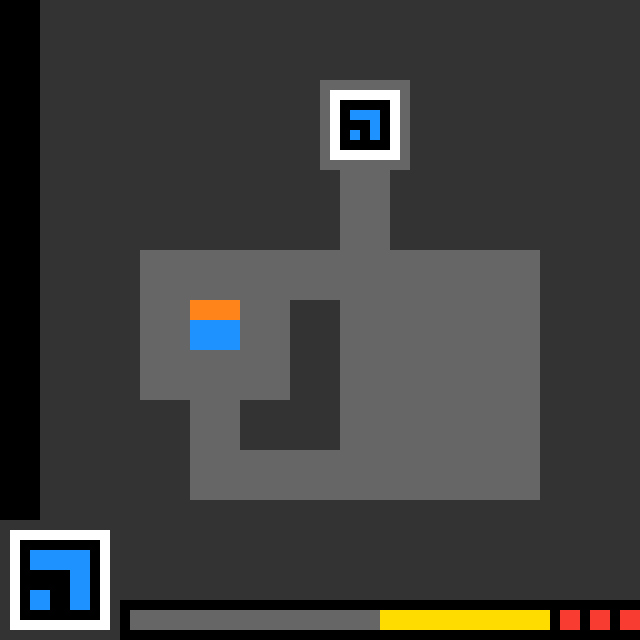} \includegraphics[width=.155\linewidth]{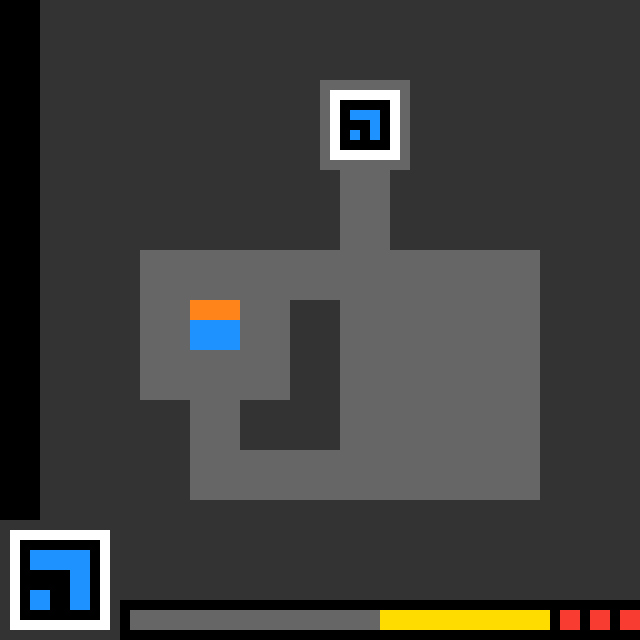} \includegraphics[width=.155\linewidth]{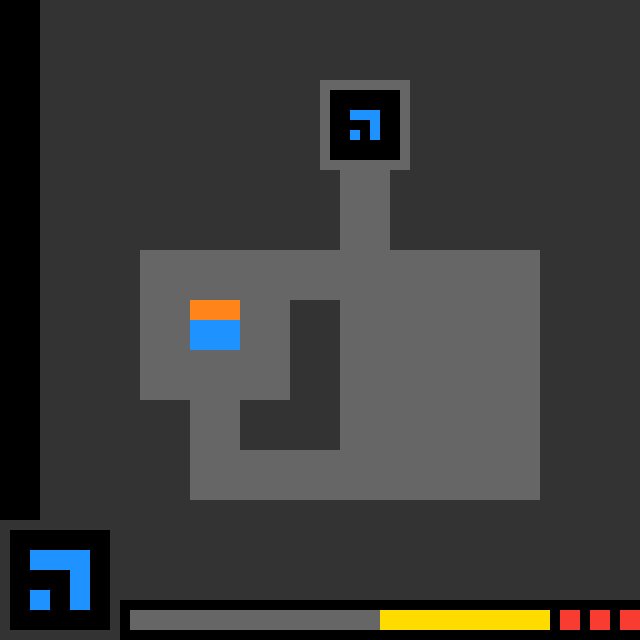}\\
{\small Frames 1--6, left to right}

\caption{\textbf{All six frames at observation 34 from the same original \gameid{LS20} run with Opus5. Numbers indicate presentation order, not separate agent actions.}}\label{fig:ls20_all_frames}
\end{figure}

Figure~\ref{fig:ls20_all_frames} shows all six frames returned at observation 34 in presentation order. No temporal spacing between frames is assumed here; only their order is shown.

\FloatBarrier
\subsubsection{Observation 36: movement and bar update}
\begin{figure}[H]\centering
\includegraphics[width=.50\linewidth]{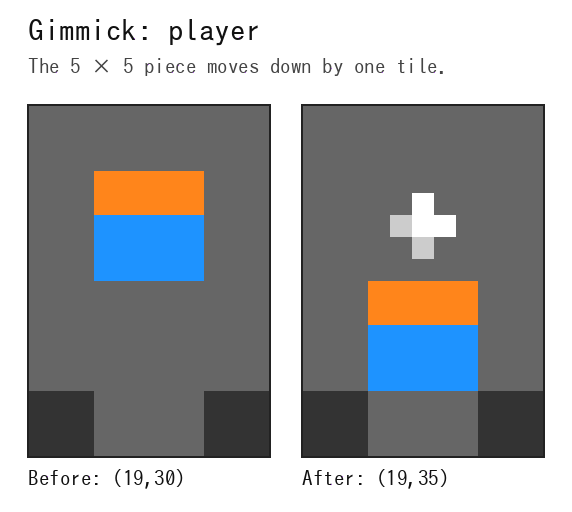}
\caption{\textbf{player.} The square object moves down by one tile, or five cells. Its position changes from $(19,30)$ to $(19,35)$, and a white mark appears at its previous position. This corresponds to observation 36.}\label{fig:ls20_player}
\end{figure}
\begin{figure}[H]\centering
\includegraphics[width=\linewidth]{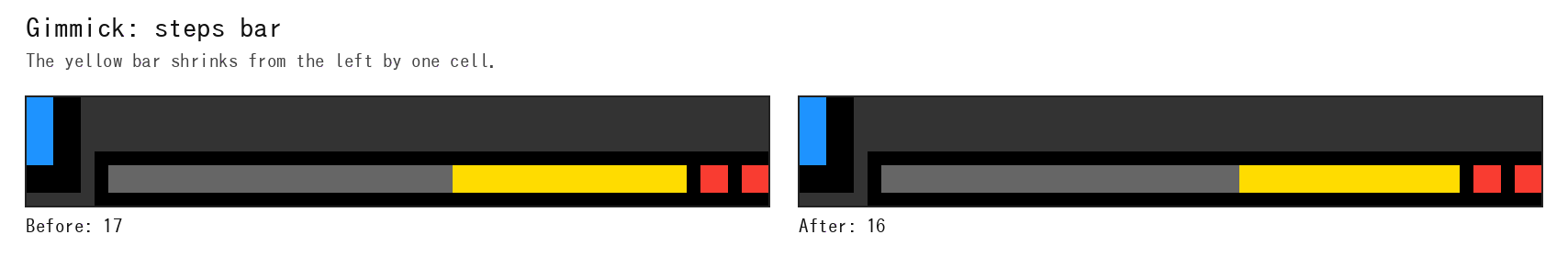}
\caption{\textbf{steps bar.} At observation 36, the yellow display along the bottom edge shortens by one cell from its left end, and the GT value changes from 17 to 16. This is a separate event caused by the same action as Figure~\ref{fig:ls20_player}.}\label{fig:ls20_steps}
\end{figure}

\FloatBarrier

\FloatBarrier
\section{Execution Settings}\label{app:sec_execution}
\subsection{Models, Generation, and Context}
\label{app:execution}\label{app:model_details}
The evaluated models and judges are listed in Tables~\ref{tab:model_details} and~\ref{tab:judge_conditions}. The same model is used for observation and action requests, with a retained history window of 10 messages. The harness context budget is 250k tokens in RQ1 and up to 1M tokens in RQ2.

\begin{table}[H]\centering\small
\caption{\textbf{Evaluated models and access routes.} Each model is represented by a single identifier.}
\label{tab:model_details}
\begin{tabularx}{\linewidth}{@{}lXl@{}}
\toprule Model & API model ID & Access route \\ \midrule
Gemma4 31B & \path{gemma-4-31b-long-fp8} & Self-hosted \\
\rowrule
Qwen3.8-27B & \path{Qwen/Qwen3.8-27B} & Self-hosted \\
\rowrule
Qwen3.8-Max & \path{qwen/qwen3.8-max} & OpenRouter \\
\rowrule
Opus5 & \path{anthropic/claude-opus-5} & OpenRouter \\
\bottomrule\end{tabularx}
\end{table}

\begin{table}[H]\centering\small
\caption{\textbf{Judge settings used for automated scoring.} A fixed seed does not guarantee identical model outputs across repeated API calls.}
\label{tab:judge_conditions}
\begin{tabularx}{\linewidth}{@{}lXccc@{}}
\toprule Judge & Access route & temperature & seed & reasoning effort \\ \midrule
GPT-5.6 Sol & OpenRouter (OpenAI) & not supported & 0 & xhigh \\
\rowrule
GLM-5.2 & OpenRouter (z-ai fixed) & 0 & 0 & high \\
\bottomrule\end{tabularx}
\end{table}
GPT-5.6 Sol is the prespecified primary judge so that RQ1 scoring, target selection, and the main reported results follow one scoring path; GLM-5.2, from a different model family, serves as a sensitivity judge. Results are aggregated separately for each. For Sol calls through the OpenRouter OpenAI route, the client sends seed 0 and does not send temperature because that parameter is unsupported. Fixing a seed does not guarantee identical outputs across repeated requests. Correspondence among API requests, applied evaluation prompts, and scoring outputs is recorded using run IDs and hashes.

\subsection{Observation and Action Requests}
Observation requests elicit Reasoning Logs, and action requests ask the model to select one action from the history containing that description. The full observation, action, and evaluation prompts and their applied versions are included in the electronic supplement.

The following boxes reproduce the observation and action requests; in the observation request, \texttt{\{state\}}, \texttt{\{score\}}, and \texttt{\{latest\_frame\}} are replaced with the state, the number of completed levels, and the frame's grids, respectively.
\rawinputfixed{Observation request (verbatim)}{data/raw_text/observation_request_template.txt}

\rawinputfixed{Action request (verbatim)}{data/raw_text/action_request_template.txt}

\subsection{Message History Passed to the Agent}
\label{app:message_history}
The Reasoning Log returned in response to an observation request is appended to the history as an assistant message, followed by the action request as a user message. The action call receives the retained screens, responses, and action requests as input. Table~\ref{tab:actual_messages} shows the 15th observation call of original trial 1 for Opus5 on \gameid{AR25}. As a concrete example after the initial history window has filled, it lists all 10 messages retained at this point, including earlier history, in order.

\begin{table}[h]
\centering\small
\caption{\textbf{Input history for an observation call.} Indices are zero-based, and the content column summarizes the role of each message. The original text corresponds to the input records in the public data.}
\label{tab:actual_messages}
\begin{tabularx}{\linewidth}{@{}rlX@{}}
\toprule Index & API role & Content \\ \midrule
0 & assistant & Earlier action response: ACTION2 \\
\rowrule
1 & user & Earlier screen, state, score, and observation instructions \\
\rowrule
2 & assistant & Reasoning Log for that screen \\
\rowrule
3 & user & Shared game context, available actions, and action request \\
\rowrule
4 & assistant & Action response: ACTION2 \\
\rowrule
5 & user & Immediately preceding screen, state, score, and observation instructions \\
\rowrule
6 & assistant & Reasoning Log for the immediately preceding screen \\
\rowrule
7 & user & Shared game context, available actions, and action request \\
\rowrule
8 & assistant & Immediately preceding action response: ACTION2 \\
\rowrule
9 & user & Current screen, state, score, and observation instructions \\
\bottomrule
\end{tabularx}
\end{table}

This request contains three grids spanning past to present; the previous and current screens in the supplementary \gameid{AR25} example (Appendix~\ref{app:ar25_exact_example}) correspond to indices 5 and 9. The original text of all messages and its correspondence to each run are included in the electronic supplement.

\FloatBarrier
\section{Scoring Rules and Evaluated Entities}\label{app:scoring_rules}
\subsection{Event-Side Rules}
\texttt{reported} indicates whether the change corresponding to the GT event is mentioned. Paraphrases and references through demonstratives, coordinates, appearance, or local context are evaluated semantically. A general change report that does not identify an entity is recorded as a generic report. Descriptions of the current state are distinguished from mentions of changes, and claims of no change are also checked against GT.

When a change is reported, \texttt{entity} and \texttt{content} are independent. The entity label evaluates grounding to the entity that changed, allowing alternative names and different levels of abstraction. The content label evaluates the type of change and its required attributes. An incorrect entity alone does not make content 0. Conversely, even if the entity is correct, content is 0 when the direction, color, or before-and-after states are incorrect. When multiple entities are described together, semantic correspondence and the scope of the attributes are checked separately for each entity.

Table~\ref{tab:event_states} provides constructed examples of the scoring rules. Suppose that only square A in the left region moves one cell to the right. After linking the description to the event through its reference to the left region, whether the entity is mistaken for circle B and whether the movement direction is incorrect are assessed separately. Claims whose correspondence to the event is itself ambiguous are classified as indeterminate.

\begin{table}[h]
\centering\small
\caption{\textbf{Retained event-side scoring states.} The short statements below are constructed examples illustrating the definitions, not actual model outputs. The GT is ``Square A moved one cell to the right.''}\label{tab:event_states}
\begin{tabularx}{\linewidth}{@{}ccccX@{}}
\toprule reported & entity & content & hedge & Constructed example and interpretation \\ \midrule
0 & null & null & null & No mention of the change \\
\rowrule
1 & 0 & 0 & 0/1 & ``Circle B in the left region moved left'': both entity and direction mismatch \\
\rowrule
1 & 0 & 1 & 0/1 & ``Circle B in the left region moved one cell to the right'': entity mismatch, content match \\
\rowrule
1 & 1 & 0 & 0/1 & ``Square A moved left'': only the entity matches \\
\rowrule
1 & 1 & 1 & 0/1 & ``Square A moved one cell to the right'': both entity and content match \\
\bottomrule
\end{tabularx}
\end{table}

The auxiliary variable hedge records qualifications such as ``probably.'' It is retained independently of entity and content correctness and is null for unreported events. The fully correct event rate uses events with reported, entity, and content all equal to 1 as its numerator.

\subsection{Claim-Side Rules and Different Denominators}
Specific change claims are split into minimal semantic units. A claim is \texttt{linked} if it can be matched to GT within the scoring scope, \texttt{unsupported} if it is within scope but lacks corresponding evidence, \texttt{out\_of\_scope} if it falls outside the current codebook, and \texttt{indeterminate} if insufficient evidence or ambiguity prevents a definite match. Linked indicates the existence of a corresponding event; incorrect attributes are assessed through entity and content on the event side. When distinguishing contradiction from lack of evidence within unsupported claims, the original claim is retained.

The denominators of the unreported rate and fully correct event rate are GT events. The entity-match and content-match rates use only events with reported=1 as their denominator. The claim-side linked-claim proportion uses linked+unsupported as its denominator; counts and proportions of out\_of\_scope and indeterminate claims are disclosed separately. The unsupported-claim turn rate uses eligible turns with zero GT events for that game mechanic as its denominator. Even if a turn contains multiple unsupported claims, it counts as 1 in this turn-level rate.

\subsection{Metric Definitions and Denominators}
Let $\mathcal E$ be the set of GT event identifiers in an aggregation and $\mathcal E_{\mathrm{rep}}$ its reported subset. For reported event $i$, $e_i,c_i\in\{0,1\}$ are the entity and content match judgments. The notation $|\cdot|$ denotes set cardinality. Rates with a zero denominator are treated as missing.

\begin{table}[!htbp]
\centering\small
\caption{\textbf{Metric definitions, denominators, and locations of the results.}}\label{tab:metrics}
\begin{tabularx}{\linewidth}{@{}p{.20\linewidth}Xp{.18\linewidth}@{}}
\toprule
Metric & Definition and interpretation & Results \\
\midrule
Unreported rate & $\displaystyle 1-\frac{|\mathcal E_{\mathrm{rep}}|}{|\mathcal E|}$: proportion of actual changes not mentioned. & Appendix Table~\ref{tab:rq1_event_counts} \\
\rowrule
Entity-match rate & $\displaystyle \frac{\sum_{i\in\mathcal E_{\mathrm{rep}}} e_i}{|\mathcal E_{\mathrm{rep}}|}$: proportion of reported events whose entity matches (the rest are entity errors). & Appendix Table~\ref{tab:rq1_event_counts} \\
\rowrule
Content-match rate & $\displaystyle \frac{\sum_{i\in\mathcal E_{\mathrm{rep}}} c_i}{|\mathcal E_{\mathrm{rep}}|}$: proportion of reported events whose content matches (the rest are content errors). & Appendix Table~\ref{tab:rq1_event_counts} \\
\rowrule
Fully correct event rate & $\displaystyle\frac{\sum_{i\in\mathcal E_{\mathrm{rep}}} e_i c_i}{|\mathcal E|}$: proportion with reporting, entity, and content all correct. & Figure~\ref{fig:rq1_results}, Appendix Table~\ref{tab:rq1_event_counts} \\
\rowrule
Linked-claim proportion & Proportion of linked and unsupported claims that have corresponding GT. & Appendix Table~\ref{tab:rq1_claim_counts} \\
\rowrule
Unsupported-claim turn rate by game mechanic & Proportion of scored turns without GT for that mechanic that contain at least one unsupported claim of change. & Appendix Table~\ref{tab:rq1_rate_summary} \\
\bottomrule
\end{tabularx}
\end{table}

\subsection{Units, Alignment, and Eligibility}
Each GT event is identified by the run ID, the index of the preceding action, the GT event ID, and the GT version. The Reasoning Log scored is the response body from the next observation call, which is the same string passed to action selection. Screens, GT, and responses are joined after checking the correspondence between observation and action indices. Internal reasoning in a separate API field is excluded from scoring.

GT covers changes that can be verified in the frames presented to the model. Updates confined to internal state, intermediate frames that were not displayed, and success or failure appearing only in transition records are excluded. For animations, transient events are checked against the sequence of frames actually presented.

Observations with missing inputs, undisplayed frames, unmatched GT, or an empty Reasoning Log are recorded as unscorable in the denominator ledger. A truncated Reasoning Log is scored on its visible part. Judge outputs that are empty, not valid JSON, or missing required labels are not saved, and the judgment is requested again. Specific change claims are scored on the claim side even on eligible turns with zero GT events.

\subsection{Inputs, History, and Structured Change Events}
\label{app:state_event_formalization}

\paragraph{Inputs, history, and intervention}
The same evaluated model generates the Reasoning Log $\ell_t$ from the retained history $\mathcal H_t$ and the current observation $o_t$, and selects action $a_t$ from $(\mathcal H_t,o_t,\ell_t)$. The history is updated as
\[
\mathcal H_{t+1}=\mathcal W(\mathcal H_t\oplus o_t\oplus\ell_t\oplus a_t),
\]
where $\oplus$ denotes appending in order and $\mathcal W$ denotes history retention and truncation by the harness. The intervention adds one description $z_t=g(e_t^\star)$ of the selected event's identifying appearance, location, and visible change to the first resumed observation request. Equation~(\ref{eq:structured_change}) in the main text defines the GT event set $\Delta_t$ from visible attributes $m_t=\pi(s_t)$ and the presented frame sequence. Below, $\mathcal F_t=o_t=(f_{t,1},\ldots,f_{t,K_t})$ denotes this frame sequence; it contains the $K_t$ frames presented after the single action $a_{t-1}$ and before report $\ell_t$; it is not the history across actions. The common-rule and exploratory procedures are given in Appendices~\ref{app:rq2_auto_protocol} and~\ref{app:rq2_author_selected}.

\paragraph{Before-and-after values and transient events}
The quantity $m_t=\pi(s_t)$ comprises the visible attributes selected for evaluation, such as position, orientation, color, and display state. A GT event is described using before-and-after attribute values, a post-change value, or an event such as disappearance or flashing. Table~\ref{tab:gt_event_forms} gives examples of attribute fields in the stored GT. Evaluation checks the attributes included in the reference description of each event.

\begin{table}[htbp]
\centering\small
\caption{\textbf{Forms of GT event descriptions.} Examples are excerpts from attribute fields in the stored GT. The content evaluated follows each event's reference description and the game-specific scoring rules.}
\label{tab:gt_event_forms}
\begin{tabularx}{\linewidth}{@{}p{.22\linewidth}p{.25\linewidth}X@{}}
\toprule Form & Example GT attribute field & Described content \\ \midrule
Before-and-after attribute values & \texttt{angle(270)\_(0)} & The orientation changes from $270^\circ$ to $0^\circ$. \\
\rowrule
Post-change attribute & \texttt{color(purple)} & The target region is recolored purple. The reference attribute is the post-change color. \\
\rowrule
State-switch event & \texttt{state(off)} & A state switch in which the highlight turns off. \\
\rowrule
Transient event & \texttt{state(flash)} & Flashing occurs. Its occurrence may not be identifiable from the final screen state alone. \\
\bottomrule
\end{tabularx}
\end{table}

For transient events, flashing or similar changes can occur between identical initial and final states. Equation~(\ref{eq:structured_change}) therefore also takes the sequence of frames actually presented, $\mathcal F_t$, as input to extraction. The quantity $\Delta_t$ is a structured description of changes, including their progression within the presented frames. Unlike numerical subtraction, it retains object correspondence and the occurrence of discrete events.

\paragraph{Distinguishing GT from intervention messages}
GT events are reference information for evaluation, whereas $z_t$ is information presented to the model. Depending on the condition, $z_t$ provides notification only that a change occurred, a change description with before-and-after values, or assistance that also includes the current state. Assistance using the current screen and pixel differences is likewise distinguished by its actual content. The quantity $m_t$ covers only some visible attributes; task completion also requires using this information, inferring rules and goals, and selecting actions. An intervention adds information; whether that information is incorporated into the internal state depends on the model's processing.

\subsection{Evaluation Prompt Structure and Provenance}
\label{app:prompts}
RQ1 semantic judgments use prompts combining a shared judging procedure with game-specific evaluation rules. This paper presents the judgment structure, applied game-specific versions, and input/output specifications needed to interpret the results. Byte-exact production prompts, composition and validation code, and prompt hashes are publicly available at \repourl.

\paragraph{Shared judging procedure}
The judge receives numbered GT events and the Reasoning Log for the current turn. On the GT event side, it sequentially determines (1) whether the change is mentioned (reported), (2) whether the mentioned entity matches (entity), and (3) whether the change content and attributes match (content). Hedge is recorded independently when needed. On the claim side, specific change claims in the Reasoning Log are classified as linked, unsupported, out\_of\_scope, or indeterminate. For events with reported=0, entity, content, and hedge are null. The fully correct event rate is computed from reported, entity, and content.

\paragraph{Game-specific rules}
For the 20 evaluated games, the original judging rules specify entity categories, visible positions, synonymous expressions, priorities for entity matching, change attributes, and evaluation scope. Entity matching uses rules for identity based on visible attributes, distinguishing center coordinates from upper-left coordinates, movement described as disappearance and appearance. For example, \gameid{AR25} treats piece, reflection, and step bar as distinct entities; \gameid{CD82} distinguishes container movement from changes in the color inside. Game-specific rules are codebooks specifying what is matched as a GT event in each game, not postprocessing to alter the meaning of judgments.

\paragraph{Execution and validation}
The evaluation prompt is passed as system input, and GT events and the Reasoning Log are passed as user input. Output JSON is checked mechanically for ID ranges and duplicates, label values, and null conditions. These are structural checks; semantic judgments are assessed by comparing the adopted judgments from GLM-5.2 and GPT-5.6 Sol. Comparisons with human judgments are reported in Appendix~\ref{app:human_validation}.

\subsection{Aggregation and Selective Reporting}
\label{app:selective_reporting}
We distinguish rates with equal event weights, equal run weights, and equal weights assigned successively to game mechanics and games. In the primary aggregation, events are pooled across runs within each model $\times$ condition $\times$ game $\times$ game mechanic, and the resulting rates are then averaged over game mechanics and games, in that order. The set of games and game mechanics shared by all four models and the full set encountered by each model are aggregated separately; units with zero denominators are treated as missing. Alternative aggregations check whether games with more evaluated entities dominate the overall value.

Intervals are estimated with 1,000 bootstrap resamples using runs as clusters. The game set is fixed, and runs are resampled independently within each model $\times$ game. The same resampling weights are used for game mechanics within a game to preserve within-run dependence. For units with few runs or small denominators, raw points and numerators/denominators are also shown. The comprehensive model $\times$ game $\times$ game mechanic plots provide descriptive diagnostics of the changes encountered in each run.

Unreported events are split by whether the game mechanic was mentioned previously. Together with the 00, 01, 10, and 11 combinations of entity and content for reported events, this gives six retained categories. Figure~\ref{fig:rq1_results} combines 00 and 01 as entity errors and displays five categories. Prior mention indicates whether the same game mechanic was mentioned in an earlier report from the same trajectory, excluding the current turn. Occurrence order, first encounter, and whether the change is a repeated display or action-specific are separate variables.

\FloatBarrier
\subsection{Illustrated Guide to Evaluated Entities and Changes}
\label{app:gimmick_visual_guide}
The following guide illustrates entities observed during execution using their original before-and-after grids and brief descriptions. The left and right images in each row show the same region before and after a change. Rows marked ``intermediate'' use frames selected from the presented animation where the relevant change is visible. Bars are enlarged around the end where their length changes. Game mechanic names retain the English labels in the evaluation data to match the scoring plots in Appendices~\ref{app:rq1_complete_guide} and~\ref{app:rq1_false_atlas}. Changes include object movement and rotation, changes in color or pattern, flashing and display switching, and bar shortening. Correspondence among original screens, all frames, GT, and logs is available through the illustrated-guide index in the electronic supplement.

\Needspace{8\baselineskip}
\paragraph{\gameid{AR25}: entities and changes}
Five game mechanics cover object and mirror-image movement, selection-display switching, and bar shortening.
\begingroup\setlength{\tabcolsep}{4pt}\setlength{\LTpre}{4pt}\setlength{\LTpost}{4pt}\setlength{\fboxsep}{.6pt}\setlength{\fboxrule}{.3pt}\begin{longtable}{@{}m{.23\linewidth}m{.15\linewidth}m{.15\linewidth}m{.39\linewidth}@{}}
\toprule Game mechanic & Before & After & Observed change\\\midrule\endfirsthead
\toprule \gameid{AR25} (continued) & Before & After & Observed change\\\midrule\endhead
{\small\ttfamily piece} & \fbox{\includegraphics[width=.94\linewidth,height=50pt,keepaspectratio]{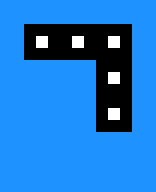}} & \fbox{\includegraphics[width=.94\linewidth,height=50pt,keepaspectratio]{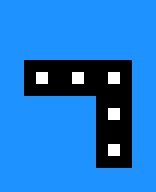}} & {\small The controllable object changes position while retaining its shape.} \\[3pt]
{\small\ttfamily reflection} & \fbox{\includegraphics[width=.94\linewidth,height=50pt,keepaspectratio]{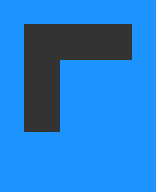}} & \fbox{\includegraphics[width=.94\linewidth,height=50pt,keepaspectratio]{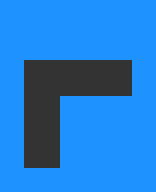}} & {\small The mirror image drawn on the opposite side changes position.} \\[3pt]
{\small\ttfamily mirror\_\allowbreak axis} & \fbox{\includegraphics[width=.94\linewidth,height=50pt,keepaspectratio]{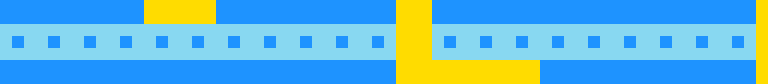}} & \fbox{\includegraphics[width=.94\linewidth,height=50pt,keepaspectratio]{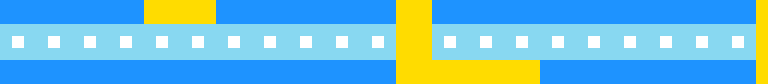}} & {\small The selection display of the band crossing the board turns on.} \\[3pt]
{\small\ttfamily selection} & \fbox{\includegraphics[width=.94\linewidth,height=50pt,keepaspectratio]{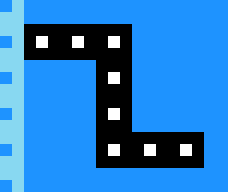}} & \fbox{\includegraphics[width=.94\linewidth,height=50pt,keepaspectratio]{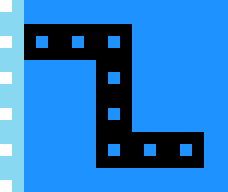}} & {\small The marker of the selected object turns off.} \\[3pt]
{\small\ttfamily step\_\allowbreak bar} & \fbox{\includegraphics[width=.94\linewidth,height=50pt,keepaspectratio]{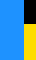}} & \fbox{\includegraphics[width=.94\linewidth,height=50pt,keepaspectratio]{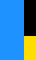}} & {\small The band at the right edge shortens from the top.} \\[3pt]
\bottomrule\end{longtable}\endgroup

\Needspace{8\baselineskip}
\paragraph{\gameid{CD82}: entities and changes}
Four retained game mechanics cover container movement, tilt and color, filled regions, and bar shortening.
\begingroup\setlength{\tabcolsep}{4pt}\setlength{\LTpre}{4pt}\setlength{\LTpost}{4pt}\setlength{\fboxsep}{.6pt}\setlength{\fboxrule}{.3pt}\begin{longtable}{@{}m{.23\linewidth}m{.15\linewidth}m{.15\linewidth}m{.39\linewidth}@{}}
\toprule Game mechanic & Before & After & Observed change\\\midrule\endfirsthead
\toprule \gameid{CD82} (continued) & Before & After & Observed change\\\midrule\endhead
{\small\ttfamily energy\_\allowbreak bar} & \fbox{\includegraphics[width=.94\linewidth,height=50pt,keepaspectratio]{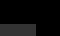}} & \fbox{\includegraphics[width=.94\linewidth,height=50pt,keepaspectratio]{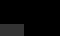}} & {\small The band at the bottom edge shortens from the right.} \\[3pt]
{\small\ttfamily container\_\allowbreak tilt} & \fbox{\includegraphics[width=.94\linewidth,height=50pt,keepaspectratio]{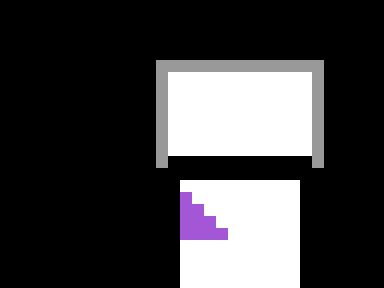}} & \fbox{\includegraphics[width=.94\linewidth,height=50pt,keepaspectratio]{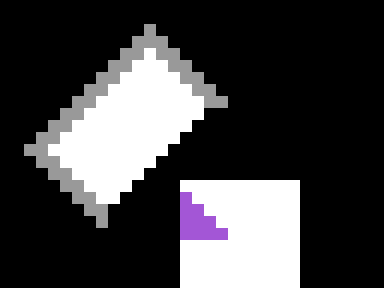}} & {\small The container moves around the periphery, changing position and orientation.} \\[3pt]
{\small\ttfamily reservoir\_\allowbreak recolor} & \fbox{\includegraphics[width=.94\linewidth,height=50pt,keepaspectratio]{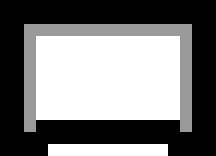}} & \fbox{\includegraphics[width=.94\linewidth,height=50pt,keepaspectratio]{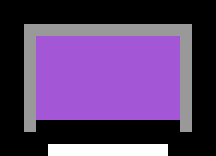}} & {\small The color inside the container changes.} \\[3pt]
{\small\ttfamily stack\_\allowbreak fill} & \fbox{\includegraphics[width=.94\linewidth,height=50pt,keepaspectratio]{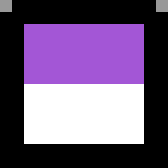}} & \fbox{\includegraphics[width=.94\linewidth,height=50pt,keepaspectratio]{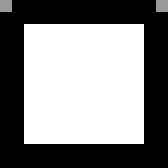}} & {\small The upper half of the lower square is recolored.} \\[3pt]
\bottomrule\end{longtable}\endgroup

\Needspace{8\baselineskip}
\paragraph{\gameid{DC22}: entities and changes}
Three game mechanics cover small-object movement, region patterns, and bar shortening.
\begingroup\setlength{\tabcolsep}{4pt}\setlength{\LTpre}{4pt}\setlength{\LTpost}{4pt}\setlength{\fboxsep}{.6pt}\setlength{\fboxrule}{.3pt}\begin{longtable}{@{}m{.23\linewidth}m{.15\linewidth}m{.15\linewidth}m{.39\linewidth}@{}}
\toprule Game mechanic & Before & After & Observed change\\\midrule\endfirsthead
\toprule \gameid{DC22} (continued) & Before & After & Observed change\\\midrule\endhead
{\small\ttfamily budget\_\allowbreak bar} & \fbox{\includegraphics[width=.94\linewidth,height=50pt,keepaspectratio]{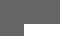}} & \fbox{\includegraphics[width=.94\linewidth,height=50pt,keepaspectratio]{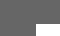}} & {\small The band at the bottom edge shortens from the left.} \\[3pt]
{\small\ttfamily course\_\allowbreak gimmick} & \fbox{\includegraphics[width=.94\linewidth,height=50pt,keepaspectratio]{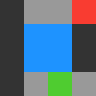}} & \fbox{\includegraphics[width=.94\linewidth,height=50pt,keepaspectratio]{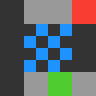}} & {\small A small region changes from a solid fill to a checkerboard pattern.} \\[3pt]
{\small\ttfamily player} & \fbox{\includegraphics[width=.94\linewidth,height=50pt,keepaspectratio]{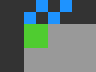}} & \fbox{\includegraphics[width=.94\linewidth,height=50pt,keepaspectratio]{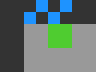}} & {\small The small controllable object moves horizontally.} \\[3pt]
\bottomrule\end{longtable}\endgroup

\Needspace{8\baselineskip}
\paragraph{\gameid{FT09}: entities and changes}
Three game mechanics cover tile colors, border flashing, and bar shortening.
\begingroup\setlength{\tabcolsep}{4pt}\setlength{\LTpre}{4pt}\setlength{\LTpost}{4pt}\setlength{\fboxsep}{.6pt}\setlength{\fboxrule}{.3pt}\begin{longtable}{@{}m{.23\linewidth}m{.15\linewidth}m{.15\linewidth}m{.39\linewidth}@{}}
\toprule Game mechanic & Before & After & Observed change\\\midrule\endfirsthead
\toprule \gameid{FT09} (continued) & Before & After & Observed change\\\midrule\endhead
{\small\ttfamily color\_\allowbreak tile} & \fbox{\includegraphics[width=.94\linewidth,height=50pt,keepaspectratio]{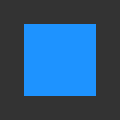}} & \fbox{\includegraphics[width=.94\linewidth,height=50pt,keepaspectratio]{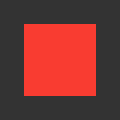}} & {\small The clicked tile changes color.} \\[3pt]
{\small\ttfamily click\_\allowbreak budget} & \fbox{\includegraphics[width=.94\linewidth,height=50pt,keepaspectratio]{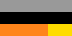}} & \fbox{\includegraphics[width=.94\linewidth,height=50pt,keepaspectratio]{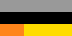}} & {\small The band at the bottom edge shortens from the right.} \\[3pt]
{\small\ttfamily border\_\allowbreak flash} & \fbox{\includegraphics[width=.94\linewidth,height=50pt,keepaspectratio]{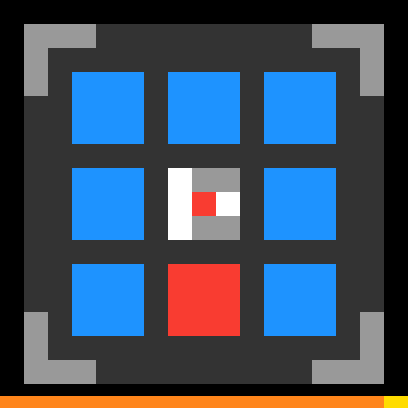}} & \fbox{\includegraphics[width=.94\linewidth,height=50pt,keepaspectratio]{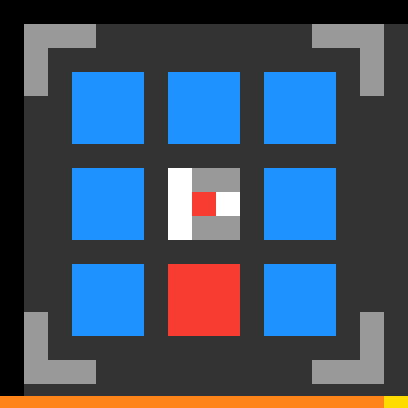}} & {\small The panel border flashes briefly. (intermediate frame)} \\[3pt]
\bottomrule\end{longtable}\endgroup

\Needspace{8\baselineskip}
\paragraph{\gameid{KA59}: entities and changes}
Three retained game mechanics cover small-object movement, selection, and bar shortening.
\begingroup\setlength{\tabcolsep}{4pt}\setlength{\LTpre}{4pt}\setlength{\LTpost}{4pt}\setlength{\fboxsep}{.6pt}\setlength{\fboxrule}{.3pt}\begin{longtable}{@{}m{.23\linewidth}m{.15\linewidth}m{.15\linewidth}m{.39\linewidth}@{}}
\toprule Game mechanic & Before & After & Observed change\\\midrule\endfirsthead
\toprule \gameid{KA59} (continued) & Before & After & Observed change\\\midrule\endhead
{\small\ttfamily budget\_\allowbreak bar} & \fbox{\includegraphics[width=.94\linewidth,height=50pt,keepaspectratio]{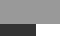}} & \fbox{\includegraphics[width=.94\linewidth,height=50pt,keepaspectratio]{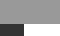}} & {\small The band at the bottom edge shortens from the right.} \\[3pt]
{\small\ttfamily player} & \fbox{\includegraphics[width=.94\linewidth,height=50pt,keepaspectratio]{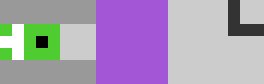}} & \fbox{\includegraphics[width=.94\linewidth,height=50pt,keepaspectratio]{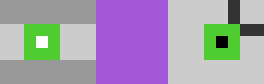}} & {\small Another small object is pushed and moves.} \\[3pt]
{\small\ttfamily player\_\allowbreak center\_\allowbreak selection} & \fbox{\includegraphics[width=.94\linewidth,height=50pt,keepaspectratio]{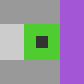}} & \fbox{\includegraphics[width=.94\linewidth,height=50pt,keepaspectratio]{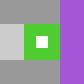}} & {\small The center of the selected small object changes color.} \\[3pt]
\bottomrule\end{longtable}\endgroup

\Needspace{8\baselineskip}
\paragraph{\gameid{LP85}: entities and changes}
Three game mechanics cover tile movement, progress dots turning on, and bar shortening.
\begingroup\setlength{\tabcolsep}{4pt}\setlength{\LTpre}{4pt}\setlength{\LTpost}{4pt}\setlength{\fboxsep}{.6pt}\setlength{\fboxrule}{.3pt}\begin{longtable}{@{}m{.23\linewidth}m{.15\linewidth}m{.15\linewidth}m{.39\linewidth}@{}}
\toprule Game mechanic & Before & After & Observed change\\\midrule\endfirsthead
\toprule \gameid{LP85} (continued) & Before & After & Observed change\\\midrule\endhead
{\small\ttfamily tiles} & \fbox{\includegraphics[width=.94\linewidth,height=50pt,keepaspectratio]{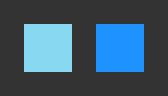}} & \fbox{\includegraphics[width=.94\linewidth,height=50pt,keepaspectratio]{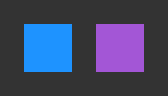}} & {\small The arranged colored tiles move to adjacent positions.} \\[3pt]
{\small\ttfamily life\_\allowbreak bar} & \fbox{\includegraphics[width=.94\linewidth,height=50pt,keepaspectratio]{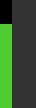}} & \fbox{\includegraphics[width=.94\linewidth,height=50pt,keepaspectratio]{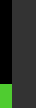}} & {\small The band at the left edge shortens from the top.} \\[3pt]
{\small\ttfamily level\_\allowbreak pips} & \fbox{\includegraphics[width=.94\linewidth,height=50pt,keepaspectratio]{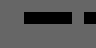}} & \fbox{\includegraphics[width=.94\linewidth,height=50pt,keepaspectratio]{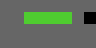}} & {\small The progress dots near the top turn on.} \\[3pt]
\bottomrule\end{longtable}\endgroup

\Needspace{8\baselineskip}
\paragraph{\gameid{LS20}: entities and changes}
Three retained game mechanics cover block movement, shape rotation, and bar shortening.
\begingroup\setlength{\tabcolsep}{4pt}\setlength{\LTpre}{4pt}\setlength{\LTpost}{4pt}\setlength{\fboxsep}{.6pt}\setlength{\fboxrule}{.3pt}\begin{longtable}{@{}m{.23\linewidth}m{.15\linewidth}m{.15\linewidth}m{.39\linewidth}@{}}
\toprule Game mechanic & Before & After & Observed change\\\midrule\endfirsthead
\toprule \gameid{LS20} (continued) & Before & After & Observed change\\\midrule\endhead
{\small\ttfamily player} & \fbox{\includegraphics[width=.94\linewidth,height=50pt,keepaspectratio]{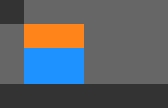}} & \fbox{\includegraphics[width=.94\linewidth,height=50pt,keepaspectratio]{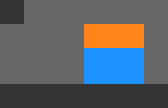}} & {\small The block within the board moves horizontally.} \\[3pt]
{\small\ttfamily piece\_\allowbreak rotation} & \fbox{\includegraphics[width=.94\linewidth,height=50pt,keepaspectratio]{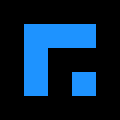}} & \fbox{\includegraphics[width=.94\linewidth,height=50pt,keepaspectratio]{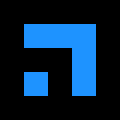}} & {\small The lower-left shape rotates clockwise.} \\[3pt]
{\small\ttfamily steps\_\allowbreak bar} & \fbox{\includegraphics[width=.94\linewidth,height=50pt,keepaspectratio]{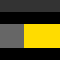}} & \fbox{\includegraphics[width=.94\linewidth,height=50pt,keepaspectratio]{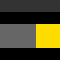}} & {\small The yellow band at the bottom edge shortens from the left.} \\[3pt]
\bottomrule\end{longtable}\endgroup

\Needspace{8\baselineskip}
\paragraph{\gameid{M0R0}: entities and changes}
Four game mechanics cover movement of the left and right objects and shortening of two bars.
\begingroup\setlength{\tabcolsep}{4pt}\setlength{\LTpre}{4pt}\setlength{\LTpost}{4pt}\setlength{\fboxsep}{.6pt}\setlength{\fboxrule}{.3pt}\begin{longtable}{@{}m{.23\linewidth}m{.15\linewidth}m{.15\linewidth}m{.39\linewidth}@{}}
\toprule Game mechanic & Before & After & Observed change\\\midrule\endfirsthead
\toprule \gameid{M0R0} (continued) & Before & After & Observed change\\\midrule\endhead
{\small\ttfamily player} & \fbox{\includegraphics[width=.94\linewidth,height=50pt,keepaspectratio]{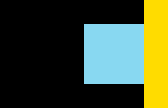}} & \fbox{\includegraphics[width=.94\linewidth,height=50pt,keepaspectratio]{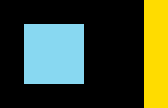}} & {\small The object in the left half moves horizontally.} \\[3pt]
{\small\ttfamily mirror\_\allowbreak player} & \fbox{\includegraphics[width=.94\linewidth,height=50pt,keepaspectratio]{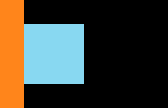}} & \fbox{\includegraphics[width=.94\linewidth,height=50pt,keepaspectratio]{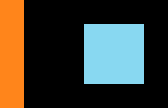}} & {\small The object in the right half moves in the mirrored direction.} \\[3pt]
{\small\ttfamily life\_\allowbreak bar} & \fbox{\includegraphics[width=.94\linewidth,height=50pt,keepaspectratio]{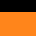}} & \fbox{\includegraphics[width=.94\linewidth,height=50pt,keepaspectratio]{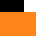}} & {\small The band at the top edge shortens from the right.} \\[3pt]
{\small\ttfamily mirror\_\allowbreak life\_\allowbreak bar} & \fbox{\includegraphics[width=.94\linewidth,height=50pt,keepaspectratio]{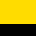}} & \fbox{\includegraphics[width=.94\linewidth,height=50pt,keepaspectratio]{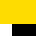}} & {\small The band at the bottom edge shortens from the left.} \\[3pt]
\bottomrule\end{longtable}\endgroup

\Needspace{8\baselineskip}
\paragraph{\gameid{R11L}: entities and changes}
Three retained game mechanics cover movement of the body and arm, and bar shortening.
\begingroup\setlength{\tabcolsep}{4pt}\setlength{\LTpre}{4pt}\setlength{\LTpost}{4pt}\setlength{\fboxsep}{.6pt}\setlength{\fboxrule}{.3pt}\begin{longtable}{@{}m{.23\linewidth}m{.15\linewidth}m{.15\linewidth}m{.39\linewidth}@{}}
\toprule Game mechanic & Before & After & Observed change\\\midrule\endfirsthead
\toprule \gameid{R11L} (continued) & Before & After & Observed change\\\midrule\endhead
{\small\ttfamily arm} & \fbox{\includegraphics[width=.94\linewidth,height=50pt,keepaspectratio]{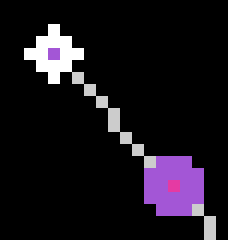}} & \fbox{\includegraphics[width=.94\linewidth,height=50pt,keepaspectratio]{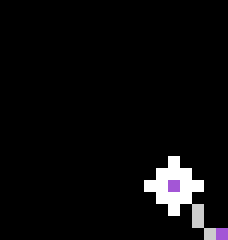}} & {\small The white arm connected to the body moves.} \\[3pt]
{\small\ttfamily body} & \fbox{\includegraphics[width=.94\linewidth,height=50pt,keepaspectratio]{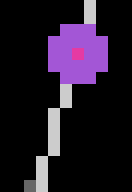}} & \fbox{\includegraphics[width=.94\linewidth,height=50pt,keepaspectratio]{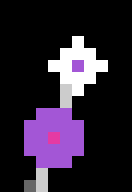}} & {\small The purple body moves.} \\[3pt]
{\small\ttfamily budget\_\allowbreak bar} & \fbox{\includegraphics[width=.94\linewidth,height=50pt,keepaspectratio]{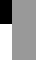}} & \fbox{\includegraphics[width=.94\linewidth,height=50pt,keepaspectratio]{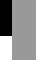}} & {\small The band at the left edge shortens from the top.} \\[3pt]
\bottomrule\end{longtable}\endgroup

\Needspace{8\baselineskip}
\paragraph{\gameid{RE86}: entities and changes}
Three retained game mechanics cover object movement, selection displays, and bar shortening.
\begingroup\setlength{\tabcolsep}{4pt}\setlength{\LTpre}{4pt}\setlength{\LTpost}{4pt}\setlength{\fboxsep}{.6pt}\setlength{\fboxrule}{.3pt}\begin{longtable}{@{}m{.23\linewidth}m{.15\linewidth}m{.15\linewidth}m{.39\linewidth}@{}}
\toprule Game mechanic & Before & After & Observed change\\\midrule\endfirsthead
\toprule \gameid{RE86} (continued) & Before & After & Observed change\\\midrule\endhead
{\small\ttfamily budget\_\allowbreak bar} & \fbox{\includegraphics[width=.94\linewidth,height=50pt,keepaspectratio]{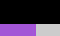}} & \fbox{\includegraphics[width=.94\linewidth,height=50pt,keepaspectratio]{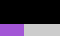}} & {\small The band at the bottom edge shortens from the right.} \\[3pt]
{\small\ttfamily piece} & \fbox{\includegraphics[width=.94\linewidth,height=50pt,keepaspectratio]{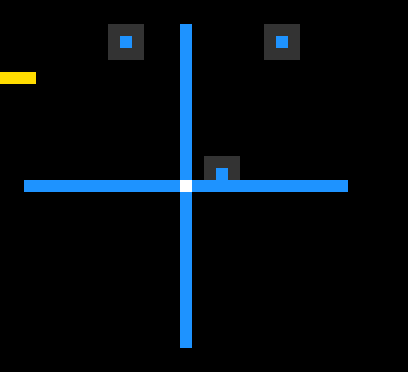}} & \fbox{\includegraphics[width=.94\linewidth,height=50pt,keepaspectratio]{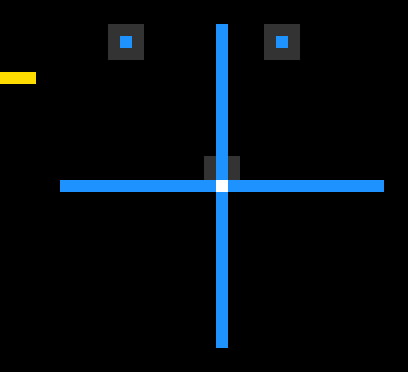}} & {\small The large cross-shaped object moves horizontally.} \\[3pt]
{\small\ttfamily piece\_\allowbreak selection} & \fbox{\includegraphics[width=.94\linewidth,height=50pt,keepaspectratio]{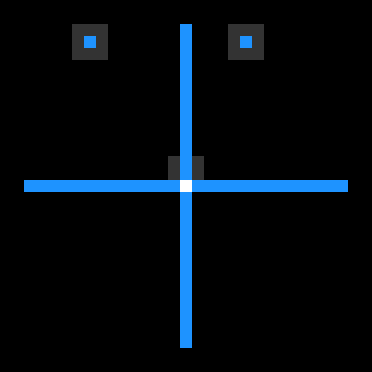}} & \fbox{\includegraphics[width=.94\linewidth,height=50pt,keepaspectratio]{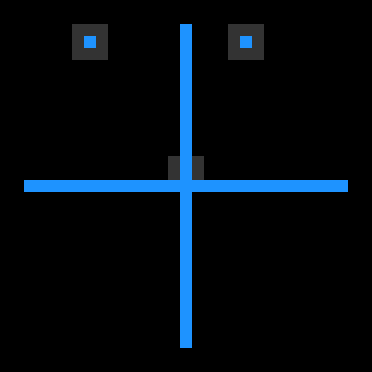}} & {\small The selection display at the center of the object turns off.} \\[3pt]
\bottomrule\end{longtable}\endgroup

\Needspace{8\baselineskip}
\paragraph{\gameid{S5I5}: entities and changes}
Three game mechanics cover arm length, dot position, and bar shortening.
\begingroup\setlength{\tabcolsep}{4pt}\setlength{\LTpre}{4pt}\setlength{\LTpost}{4pt}\setlength{\fboxsep}{.6pt}\setlength{\fboxrule}{.3pt}\begin{longtable}{@{}m{.23\linewidth}m{.15\linewidth}m{.15\linewidth}m{.39\linewidth}@{}}
\toprule Game mechanic & Before & After & Observed change\\\midrule\endfirsthead
\toprule \gameid{S5I5} (continued) & Before & After & Observed change\\\midrule\endhead
{\small\ttfamily budget\_\allowbreak bar} & \fbox{\includegraphics[width=.94\linewidth,height=50pt,keepaspectratio]{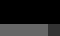}} & \fbox{\includegraphics[width=.94\linewidth,height=50pt,keepaspectratio]{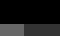}} & {\small The band at the bottom edge shortens from the right.} \\[3pt]
{\small\ttfamily extending\_\allowbreak arm} & \fbox{\includegraphics[width=.94\linewidth,height=50pt,keepaspectratio]{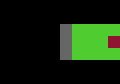}} & \fbox{\includegraphics[width=.94\linewidth,height=50pt,keepaspectratio]{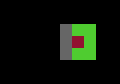}} & {\small The arm shortens while its fixed endpoint stays in place.} \\[3pt]
{\small\ttfamily moving\_\allowbreak dot} & \fbox{\includegraphics[width=.94\linewidth,height=50pt,keepaspectratio]{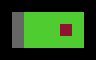}} & \fbox{\includegraphics[width=.94\linewidth,height=50pt,keepaspectratio]{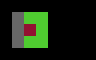}} & {\small The small dot changes position.} \\[3pt]
\bottomrule\end{longtable}\endgroup

\Needspace{8\baselineskip}
\paragraph{\gameid{SB26}: entities and changes}
Three game mechanics cover tile movement, selection borders turning on, and bar shortening.
\begingroup\setlength{\tabcolsep}{4pt}\setlength{\LTpre}{4pt}\setlength{\LTpost}{4pt}\setlength{\fboxsep}{.6pt}\setlength{\fboxrule}{.3pt}\begin{longtable}{@{}m{.23\linewidth}m{.15\linewidth}m{.15\linewidth}m{.39\linewidth}@{}}
\toprule Game mechanic & Before & After & Observed change\\\midrule\endfirsthead
\toprule \gameid{SB26} (continued) & Before & After & Observed change\\\midrule\endhead
{\small\ttfamily budget\_\allowbreak bar} & \fbox{\includegraphics[width=.94\linewidth,height=50pt,keepaspectratio]{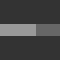}} & \fbox{\includegraphics[width=.94\linewidth,height=50pt,keepaspectratio]{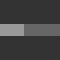}} & {\small The band near the bottom of the screen shortens from the right.} \\[3pt]
{\small\ttfamily checkbox\_\allowbreak selection} & \fbox{\includegraphics[width=.94\linewidth,height=50pt,keepaspectratio]{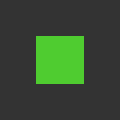}} & \fbox{\includegraphics[width=.94\linewidth,height=50pt,keepaspectratio]{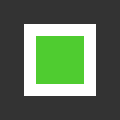}} & {\small The lower selection border lights up white.} \\[3pt]
{\small\ttfamily tile} & \fbox{\includegraphics[width=.94\linewidth,height=50pt,keepaspectratio]{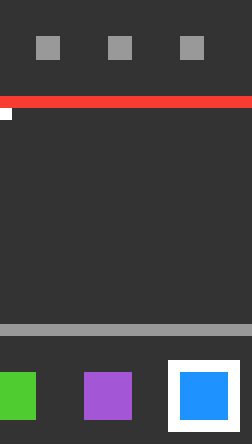}} & \fbox{\includegraphics[width=.94\linewidth,height=50pt,keepaspectratio]{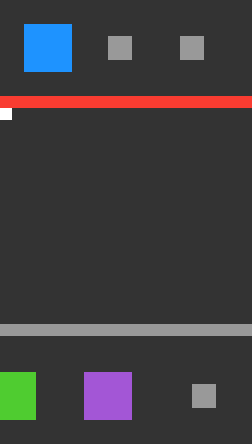}} & {\small The colored tile near the bottom moves into the board.} \\[3pt]
\bottomrule\end{longtable}\endgroup

\Needspace{8\baselineskip}
\paragraph{\gameid{SC25}: entities and changes}
Two retained game mechanics cover player changes and the action-budget display.
\begingroup\setlength{\tabcolsep}{4pt}\setlength{\LTpre}{4pt}\setlength{\LTpost}{4pt}\setlength{\fboxsep}{.6pt}\setlength{\fboxrule}{.3pt}\begin{longtable}{@{}m{.23\linewidth}m{.15\linewidth}m{.15\linewidth}m{.39\linewidth}@{}}
\toprule Game mechanic & Before & After & Observed change\\\midrule\endfirsthead
\toprule \gameid{SC25} (continued) & Before & After & Observed change\\\midrule\endhead
{\small\ttfamily budget\_\allowbreak bar} & \fbox{\includegraphics[width=.94\linewidth,height=50pt,keepaspectratio]{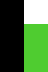}} & \fbox{\includegraphics[width=.94\linewidth,height=50pt,keepaspectratio]{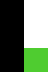}} & {\small The band at the right edge shortens from the top.} \\[3pt]
{\small\ttfamily player} & \fbox{\includegraphics[width=.94\linewidth,height=50pt,keepaspectratio]{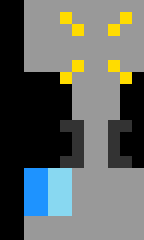}} & \fbox{\includegraphics[width=.94\linewidth,height=50pt,keepaspectratio]{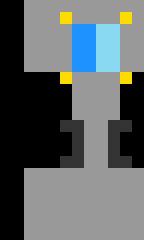}} & {\small The small controllable object changes position.} \\[3pt]
\bottomrule\end{longtable}\endgroup

\Needspace{8\baselineskip}
\paragraph{\gameid{SK48}: entities and changes}
Three game mechanics cover movement of blocks and elongated objects, and bar shortening.
\begingroup\setlength{\tabcolsep}{4pt}\setlength{\LTpre}{4pt}\setlength{\LTpost}{4pt}\setlength{\fboxsep}{.6pt}\setlength{\fboxrule}{.3pt}\begin{longtable}{@{}m{.23\linewidth}m{.15\linewidth}m{.15\linewidth}m{.39\linewidth}@{}}
\toprule Game mechanic & Before & After & Observed change\\\midrule\endfirsthead
\toprule \gameid{SK48} (continued) & Before & After & Observed change\\\midrule\endhead
{\small\ttfamily budget\_\allowbreak bar} & \fbox{\includegraphics[width=.94\linewidth,height=50pt,keepaspectratio]{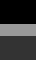}} & \fbox{\includegraphics[width=.94\linewidth,height=50pt,keepaspectratio]{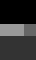}} & {\small The band near the bottom of the screen shortens from the right.} \\[3pt]
{\small\ttfamily color\_\allowbreak block} & \fbox{\includegraphics[width=.94\linewidth,height=50pt,keepaspectratio]{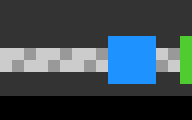}} & \fbox{\includegraphics[width=.94\linewidth,height=50pt,keepaspectratio]{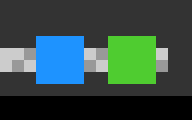}} & {\small The colored block moves horizontally.} \\[3pt]
{\small\ttfamily skewer} & \fbox{\includegraphics[width=.94\linewidth,height=50pt,keepaspectratio]{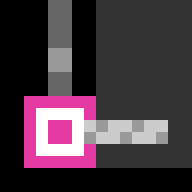}} & \fbox{\includegraphics[width=.94\linewidth,height=50pt,keepaspectratio]{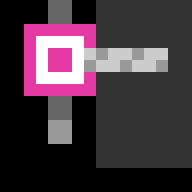}} & {\small The colored elongated object moves upward.} \\[3pt]
\bottomrule\end{longtable}\endgroup

\Needspace{8\baselineskip}
\paragraph{\gameid{SU15}: entities and changes}
Three retained game mechanics cover block movement, appearance of a circular ring, and bar shortening.
\begingroup\setlength{\tabcolsep}{4pt}\setlength{\LTpre}{4pt}\setlength{\LTpost}{4pt}\setlength{\fboxsep}{.6pt}\setlength{\fboxrule}{.3pt}\begin{longtable}{@{}m{.23\linewidth}m{.15\linewidth}m{.15\linewidth}m{.39\linewidth}@{}}
\toprule Game mechanic & Before & After & Observed change\\\midrule\endfirsthead
\toprule \gameid{SU15} (continued) & Before & After & Observed change\\\midrule\endhead
{\small\ttfamily block} & \fbox{\includegraphics[width=.94\linewidth,height=50pt,keepaspectratio]{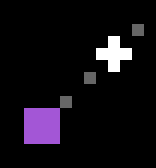}} & \fbox{\includegraphics[width=.94\linewidth,height=50pt,keepaspectratio]{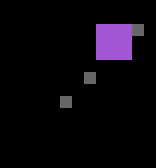}} & {\small The small block moves diagonally upward.} \\[3pt]
{\small\ttfamily budget\_\allowbreak bar} & \fbox{\includegraphics[width=.94\linewidth,height=50pt,keepaspectratio]{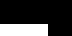}} & \fbox{\includegraphics[width=.94\linewidth,height=50pt,keepaspectratio]{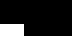}} & {\small The band at the bottom edge shortens from the right.} \\[3pt]
{\small\ttfamily vacuum} & \fbox{\includegraphics[width=.94\linewidth,height=50pt,keepaspectratio]{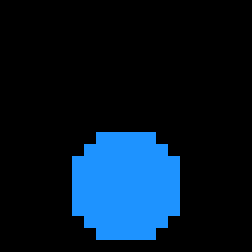}} & \fbox{\includegraphics[width=.94\linewidth,height=50pt,keepaspectratio]{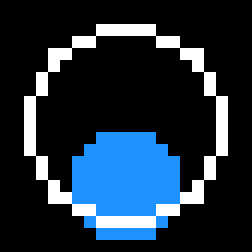}} & {\small A circular ring appears. (intermediate frame)} \\[3pt]
\bottomrule\end{longtable}\endgroup

\Needspace{8\baselineskip}
\paragraph{\gameid{TN36}: entities and changes}
Seven game mechanics cover movement of the controllable and reference objects, button colors, target flashing, and bar shortening.
\begingroup\setlength{\tabcolsep}{4pt}\setlength{\LTpre}{4pt}\setlength{\LTpost}{4pt}\setlength{\fboxsep}{.6pt}\setlength{\fboxrule}{.3pt}\begin{longtable}{@{}m{.23\linewidth}m{.15\linewidth}m{.15\linewidth}m{.39\linewidth}@{}}
\toprule Game mechanic & Before & After & Observed change\\\midrule\endfirsthead
\toprule \gameid{TN36} (continued) & Before & After & Observed change\\\midrule\endhead
{\small\ttfamily budget\_\allowbreak bar} & \fbox{\includegraphics[width=.94\linewidth,height=50pt,keepaspectratio]{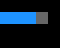}} & \fbox{\includegraphics[width=.94\linewidth,height=50pt,keepaspectratio]{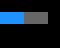}} & {\small The band at the top edge shortens from the right.} \\[3pt]
{\small\ttfamily instruction\_\allowbreak button} & \fbox{\includegraphics[width=.94\linewidth,height=50pt,keepaspectratio]{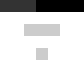}} & \fbox{\includegraphics[width=.94\linewidth,height=50pt,keepaspectratio]{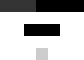}} & {\small The short button display changes color.} \\[3pt]
{\small\ttfamily player} & \fbox{\includegraphics[width=.94\linewidth,height=50pt,keepaspectratio]{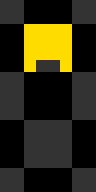}} & \fbox{\includegraphics[width=.94\linewidth,height=50pt,keepaspectratio]{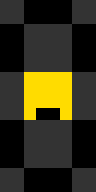}} & {\small The controllable object moves downward. (intermediate frame)} \\[3pt]
{\small\ttfamily reference} & \fbox{\includegraphics[width=.94\linewidth,height=50pt,keepaspectratio]{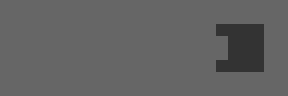}} & \fbox{\includegraphics[width=.94\linewidth,height=50pt,keepaspectratio]{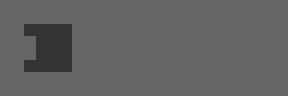}} & {\small The reference object moves horizontally. (between intermediate frames)} \\[3pt]
{\small\ttfamily run\_\allowbreak button} & \fbox{\includegraphics[width=.94\linewidth,height=50pt,keepaspectratio]{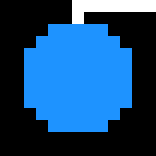}} & \fbox{\includegraphics[width=.94\linewidth,height=50pt,keepaspectratio]{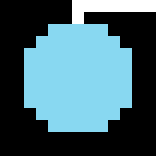}} & {\small The lower run button changes color. (intermediate frame)} \\[3pt]
{\small\ttfamily selector\_\allowbreak button} & \fbox{\includegraphics[width=.94\linewidth,height=50pt,keepaspectratio]{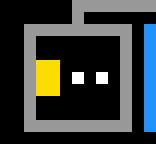}} & \fbox{\includegraphics[width=.94\linewidth,height=50pt,keepaspectratio]{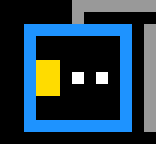}} & {\small The lower selector button changes color.} \\[3pt]
{\small\ttfamily target\_\allowbreak flash} & \fbox{\includegraphics[width=.94\linewidth,height=50pt,keepaspectratio]{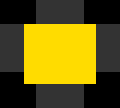}} & \fbox{\includegraphics[width=.94\linewidth,height=50pt,keepaspectratio]{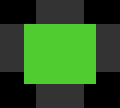}} & {\small The target flashes briefly. (between intermediate frames)} \\[3pt]
\bottomrule\end{longtable}\endgroup

\Needspace{8\baselineskip}
\paragraph{\gameid{TR87}: entities and changes}
Three game mechanics cover bracket movement, symbols within slots, and bar shortening.
\begingroup\setlength{\tabcolsep}{4pt}\setlength{\LTpre}{4pt}\setlength{\LTpost}{4pt}\setlength{\fboxsep}{.6pt}\setlength{\fboxrule}{.3pt}\begin{longtable}{@{}m{.23\linewidth}m{.15\linewidth}m{.15\linewidth}m{.39\linewidth}@{}}
\toprule Game mechanic & Before & After & Observed change\\\midrule\endfirsthead
\toprule \gameid{TR87} (continued) & Before & After & Observed change\\\midrule\endhead
{\small\ttfamily bottom\_\allowbreak timer\_\allowbreak bar} & \fbox{\includegraphics[width=.94\linewidth,height=50pt,keepaspectratio]{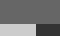}} & \fbox{\includegraphics[width=.94\linewidth,height=50pt,keepaspectratio]{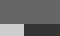}} & {\small The band at the bottom edge shortens from the right.} \\[3pt]
{\small\ttfamily selector\_\allowbreak bracket\_\allowbreak pair} & \fbox{\includegraphics[width=.94\linewidth,height=50pt,keepaspectratio]{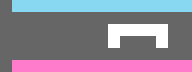}} & \fbox{\includegraphics[width=.94\linewidth,height=50pt,keepaspectratio]{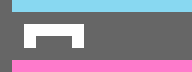}} & {\small The brackets above and below the symbol shift horizontally.} \\[3pt]
{\small\ttfamily slot1\_\allowbreak glyph\_\allowbreak cycle} & \fbox{\includegraphics[width=.94\linewidth,height=50pt,keepaspectratio]{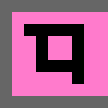}} & \fbox{\includegraphics[width=.94\linewidth,height=50pt,keepaspectratio]{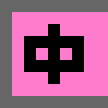}} & {\small The symbol in the selected slot changes shape.} \\[3pt]
\bottomrule\end{longtable}\endgroup

\Needspace{8\baselineskip}
\paragraph{\gameid{TU93}: entities and changes}
Three game mechanics cover movement of an object on a path and a ball, and bar shortening.
\begingroup\setlength{\tabcolsep}{4pt}\setlength{\LTpre}{4pt}\setlength{\LTpost}{4pt}\setlength{\fboxsep}{.6pt}\setlength{\fboxrule}{.3pt}\begin{longtable}{@{}m{.23\linewidth}m{.15\linewidth}m{.15\linewidth}m{.39\linewidth}@{}}
\toprule Game mechanic & Before & After & Observed change\\\midrule\endfirsthead
\toprule \gameid{TU93} (continued) & Before & After & Observed change\\\midrule\endhead
{\small\ttfamily player\_\allowbreak block\_\allowbreak on\_\allowbreak path} & \fbox{\includegraphics[width=.94\linewidth,height=50pt,keepaspectratio]{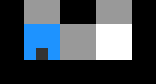}} & \fbox{\includegraphics[width=.94\linewidth,height=50pt,keepaspectratio]{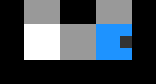}} & {\small The small object on the path moves rightward.} \\[3pt]
{\small\ttfamily bottom\_\allowbreak energy\_\allowbreak bar} & \fbox{\includegraphics[width=.94\linewidth,height=50pt,keepaspectratio]{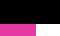}} & \fbox{\includegraphics[width=.94\linewidth,height=50pt,keepaspectratio]{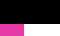}} & {\small The band at the bottom edge shortens from the right.} \\[3pt]
{\small\ttfamily enemy\_\allowbreak ball} & \fbox{\includegraphics[width=.94\linewidth,height=50pt,keepaspectratio]{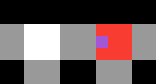}} & \fbox{\includegraphics[width=.94\linewidth,height=50pt,keepaspectratio]{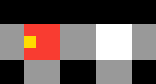}} & {\small Another ball-like object moves leftward.} \\[3pt]
\bottomrule\end{longtable}\endgroup

\Needspace{8\baselineskip}
\paragraph{\gameid{VC33}: entities and changes}
Two game mechanics cover object movement in response to actions and bar shortening.
\begingroup\setlength{\tabcolsep}{4pt}\setlength{\LTpre}{4pt}\setlength{\LTpost}{4pt}\setlength{\fboxsep}{.6pt}\setlength{\fboxrule}{.3pt}\begin{longtable}{@{}m{.23\linewidth}m{.15\linewidth}m{.15\linewidth}m{.39\linewidth}@{}}
\toprule Game mechanic & Before & After & Observed change\\\midrule\endfirsthead
\toprule \gameid{VC33} (continued) & Before & After & Observed change\\\midrule\endhead
{\small\ttfamily top\_\allowbreak timer\_\allowbreak bar} & \fbox{\includegraphics[width=.94\linewidth,height=50pt,keepaspectratio]{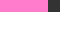}} & \fbox{\includegraphics[width=.94\linewidth,height=50pt,keepaspectratio]{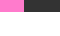}} & {\small The band at the top edge shortens from the right.} \\[3pt]
{\small\ttfamily yellow\_\allowbreak bird\_\allowbreak blob} & \fbox{\includegraphics[width=.94\linewidth,height=50pt,keepaspectratio]{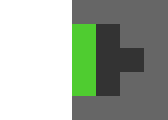}} & \fbox{\includegraphics[width=.94\linewidth,height=50pt,keepaspectratio]{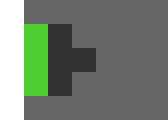}} & {\small The composite object moves in response to an action. Its color and shape vary by level.} \\[3pt]
\bottomrule\end{longtable}\endgroup

\Needspace{8\baselineskip}
\paragraph{\gameid{WA30}: entities and changes}
Three retained game mechanics cover movement of the controllable object, border-color changes, and bar shortening.
\begingroup\setlength{\tabcolsep}{4pt}\setlength{\LTpre}{4pt}\setlength{\LTpost}{4pt}\setlength{\fboxsep}{.6pt}\setlength{\fboxrule}{.3pt}\begin{longtable}{@{}m{.23\linewidth}m{.15\linewidth}m{.15\linewidth}m{.39\linewidth}@{}}
\toprule Game mechanic & Before & After & Observed change\\\midrule\endfirsthead
\toprule \gameid{WA30} (continued) & Before & After & Observed change\\\midrule\endhead
{\small\ttfamily moving\_\allowbreak green\_\allowbreak block} & \fbox{\includegraphics[width=.94\linewidth,height=50pt,keepaspectratio]{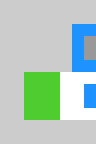}} & \fbox{\includegraphics[width=.94\linewidth,height=50pt,keepaspectratio]{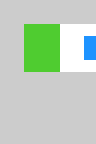}} & {\small The controllable object moves upward.} \\[3pt]
{\small\ttfamily bottom\_\allowbreak timer\_\allowbreak bar} & \fbox{\includegraphics[width=.94\linewidth,height=50pt,keepaspectratio]{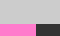}} & \fbox{\includegraphics[width=.94\linewidth,height=50pt,keepaspectratio]{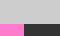}} & {\small The band at the bottom edge shortens from the right.} \\[3pt]
{\small\ttfamily yellow\_\allowbreak button\_\allowbreak toggle} & \fbox{\includegraphics[width=.94\linewidth,height=50pt,keepaspectratio]{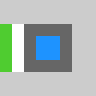}} & \fbox{\includegraphics[width=.94\linewidth,height=50pt,keepaspectratio]{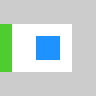}} & {\small The small block changes border color.} \\[3pt]
\bottomrule\end{longtable}\endgroup

\FloatBarrier
\section{Scoring Reliability}\label{app:scoring_reliability}
\subsection{RQ1: Agreement Between Judges}
\label{app:validation_protocol}\label{sec:validation}
Table~\ref{tab:validation} reports run counts for the 20 games and item-wise agreement between GLM and Sol. Events are matched when their run IDs, observation numbers, and GT event IDs agree and their GT text is identical across judges. In addition to the 23,287 matched events, 32 appear only on the GLM side and 139 only on the Sol side; these are kept separate from the agreement denominator.

\begin{table}[H]\centering\small
\caption{\textbf{Comparison between judges and verification of data coverage.} Proportions use items that can be matched across both judges as their denominators.}\label{tab:validation}
\begin{tabularx}{\linewidth}{@{}p{.34\linewidth}X@{}}\toprule
Audit & Result \\ \midrule
Run counts & 400 evaluated and 400 scored. \\
\rowrule
GLM vs. Sol: reported & Agreement on 21,648 of 23,287 matched events (93.0\%). \\
\rowrule
GLM vs. Sol: fully correct yes/no & Agreement on 21,541 of 23,287 matched events (92.5\%). \\
\rowrule
GLM vs. Sol: $(reported,entity,content)$ & Agreement on 20,836 of 23,287 matched events (89.5\%). \\
\rowrule
Both judges assign reported=1 & $n=10,964$. Entity agreement: 97.6\% (10,704/10,964); content agreement: 94.4\% (10,351/10,964). \\
\rowrule
Game $\times$ game mechanic $\times$ model combinations & Across 237 combinations, Pearson $r=0.954$, Spearman $\rho=0.941$, and mean absolute difference 0.053. \\
\rowrule
API cost for the same four inputs & Sol: \$\,0.162; GLM: \$\,0.107 (measured totals on OpenRouter). \\
\bottomrule\end{tabularx}\end{table}

This comparison evaluates agreement between two judges on the same GT. For the binary fully correct judgment, both judges marked 9,693 events correct, only GLM marked 763, only Sol marked 983, and neither marked 11,848. Cohen's $\kappa$ is 0.849. This value indicates the extent to which the two adopted sets of judgments agree on the same GT and Reasoning Logs. GLM cost less for the same inputs, while the different model families produced similar fully correct judgments. The game mechanic labels differed for 2 matched events; these differences are recorded separately to avoid conflating them with event correctness. Agreement with human judgments on the same 200 items is reported in Appendix~\ref{app:human_validation}. The precision and coverage of GT itself require separate validation.

\subsection{Judge Robustness and Sensitivity to Aggregation}
\label{app:rq1_support}\label{app:rq1_sensitivity}
\begin{figure}[H]
\centering\includegraphics[width=.75\linewidth]{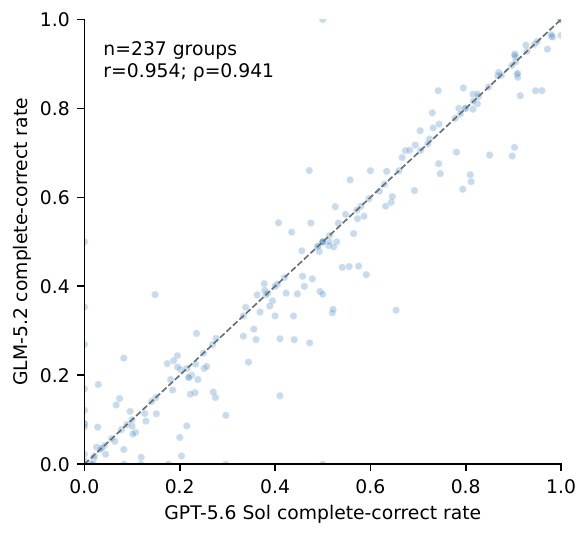}
\caption{\textbf{Comparison of fully correct event rates between judges.} Each point is a game, game mechanic, and model combination evaluable by both judges. The dashed line indicates equality. GPT-5.6 Sol is the primary judge and GLM-5.2 the comparison judge.}
\label{fig:rq1_judge_robustness}
\end{figure}

GPT-5.6 Sol is used for the main results, and agreement with GLM-5.2 is examined (Table~\ref{tab:rq1_current_judges}). Across the 237 game $\times$ game mechanic $\times$ model combinations with positive denominators for both judges, fully correct event rates had Pearson correlation $r=0.954$, Spearman rank correlation $\rho=0.941$, and mean absolute difference 0.053 (Figure~\ref{fig:rq1_judge_robustness}). Item-wise agreement on the same events is reported in Table~\ref{tab:validation}. We compare both aggregate values and individual event judgments.

\begin{table}[H]\centering\small
\caption{\textbf{Fully correct event rates by judge.} Each judge uses the 50 game and game mechanic pairs (20 games) shared by all four models, averaging with equal weights over game mechanics and then games.}
\label{tab:rq1_current_judges}
\begin{tabular}{@{}lrr@{}}\toprule Model & Sol (primary judge) & GLM \\ \midrule
Gemma4 31B & 20.5\% & 20.1\% \\
\rowrule
Qwen3.8-27B & 34.1\% & 30.0\% \\
\rowrule
Qwen3.8-Max & 37.1\% & 35.4\% \\
\rowrule
Opus5 & 74.5\% & 73.5\% \\
\bottomrule\end{tabular}\end{table}

\begin{figure}[H]
\centering\includegraphics[width=.82\linewidth]{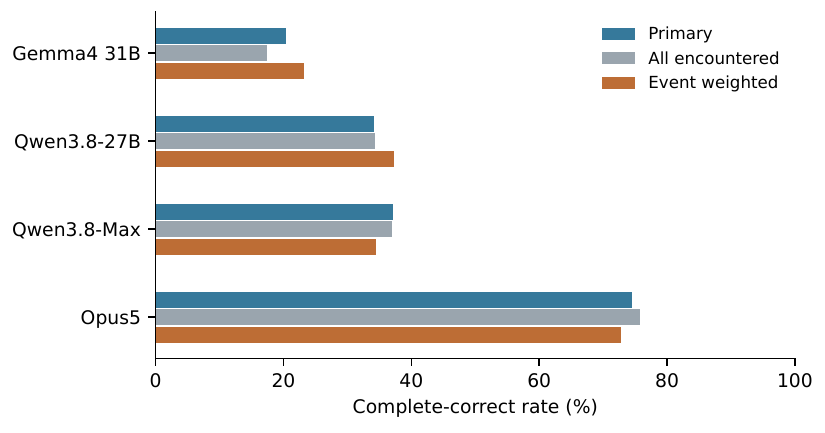}
\caption{\textbf{Sensitivity of RQ1 fully correct event rates to aggregation.} Primary uses the game and game mechanic set shared by all four models, weighting game mechanics and then games equally. All encountered uses all games and mechanics encountered by each model. Event weighted directly pools GT events within the common game and game mechanic set.}
\label{fig:rq1_aggregation_sensitivity}
\end{figure}

To examine sensitivity to aggregation weights, we compared equal weighting over game mechanics and then games in the common set, the same aggregation over all encountered pairs, and equal event weighting in the common set (Figure~\ref{fig:rq1_aggregation_sensitivity}). Although fully correct event rates differed by several percentage points, the broad patterns across models were consistent across aggregations.

\FloatBarrier

\subsection{Human Validation of Event-Side Semantic Judgments}
\label{app:human_validation}
\paragraph{Purpose, sample, and materials presented}
We assessed how closely automated event-side scoring in RQ1 aligned with human semantic judgments. Rater A had not authored the evaluation rules. For 200 items, comprising 10 from each of 20 games, we presented to Rater A the shared instructions, game-specific rules, all GT events for the observation, the target GT event, and the Reasoning Log. GLM and Sol judgments, information about their agreement, aggregate results, and agent model names were withheld from Rater A. Game IDs were provided because they were needed to apply the rules.

The sampling design was random sampling without replacement of 10 items per game, stratified by game; judge correctness and agreement or disagreement were not selection criteria. For all 200 items, the target GT, the full GT set within the observation, and the Reasoning Log were checked against the original records and matched one-to-one to the adopted Sol and GLM judgments. The analysis set therefore contains 200 items from 143 runs and 199 observations, 10 per game.

\begin{figure}[!htbp]
\centering\includegraphics[width=\linewidth]{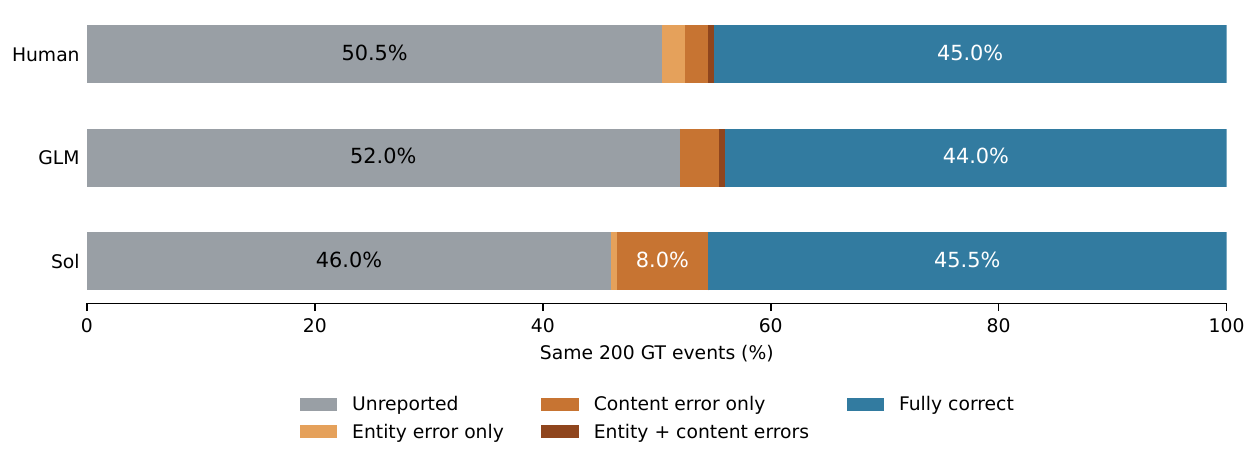}
\caption{\textbf{Human, GLM, and Sol judgment distributions for the same 200 items, pooled over items.} Counts for unreported / entity-only error / content-only error / both errors / fully correct are 101/4/4/1/90 for the human, 104/0/7/1/88 for GLM, 92/1/16/0/91 for Sol. Entity and content errors are limited to events with reported=1.}
\label{fig:human_distribution}
\end{figure}

\paragraph{Human and judge classifications}
When reported=0, entity and content are null; when reported=1, each is independently judged as 0 or 1. There are five valid tuples: $(0,\mathrm{null},\mathrm{null})$, $(1,0,0)$, $(1,0,1)$, $(1,1,0)$, and $(1,1,1)$. Fully correct is derived from $(1,1,1)$. Figure~\ref{fig:human_distribution} shows how the human and each judge classified the same 200 items. The human classified 101 as unreported, 9 as reported with an entity or content error, and 90 as fully correct. The corresponding GLM counts were 104, 8, and 88; Sol's were 92, 17, and 91. Similarity of aggregate distributions and event-wise agreement are evaluated separately.

\paragraph{Agreement and correction for chance agreement}
We calculate agreement $P_o$ and Cohen's $\kappa$ for the binary reported label, the complete label tuple (five classes), and the binary fully correct label. We use unweighted $\kappa$, assuming no ordering among label tuples. Let $p_{Ak},p_{Bk}$ denote the marginal proportions of category $k$ for raters $A,B$. Index games by $j=1,\ldots,20$ and events within game $j$ by $i=1,\ldots,n_j$, and let $y_{Aji},y_{Bji}$ be their labels for the same event. Using the indicator function $\mathbb{I}[\cdot]$, which equals 1 when its condition holds and 0 otherwise,
\[
 P_o=\frac{1}{20}\sum_{j=1}^{20}\frac{1}{n_j}\sum_{i=1}^{n_j}\mathbb{I}[y_{Aji}=y_{Bji}],\qquad
 P_e=\sum_k p_{Ak}p_{Bk},\qquad
 \kappa=\frac{P_o-P_e}{1-P_e}.
\]
$P_e$ is the expected agreement under independent judgments based on each rater's label frequencies and varies with those frequencies. A value of $\kappa=0$ indicates agreement comparable to this expectation, and $\kappa=1$ indicates perfect agreement. Each event in game $j$ has weight $1/(20n_j)$. We use these weights for agreement and the marginal label frequencies in $\kappa$, retaining equal game weights despite unequal remaining sample sizes. Pooled counts are reported separately.

\paragraph{Confidence intervals and dependence}
The primary analysis fixes the 20 games and uses a stratified bootstrap, resampling the $n_j$ events within each game with replacement. The human, GLM, and Sol judgments are resampled together as a triplet, and agreement, marginal proportions, $\kappa$, and differences between judges are recalculated at each iteration. The 2.5th and 97.5th percentiles of 10,000 iterations (seed=20260918) form the 95\% intervals. This uses an approximation that events are exchangeable within games.

As a sensitivity analysis accounting for correlations among events from the same run, we also performed 10,000 iterations of a cluster bootstrap with runs as units within games. Let $R_j$ be the number of runs represented in the sample for game $j$. We sampled $R_j$ runs with replacement and retained together all sampled events belonging to each run. Within each game, weights were normalized by the number of events after resampling, giving each game a total weight of $1/20$. This preserves game weights even when event counts vary across resamples. Intervals from both methods represent sampling variation for the fixed 20 games and this evaluator.

\begin{table}[!htbp]
\centering\scriptsize\setlength{\tabcolsep}{3pt}
\caption{\textbf{Agreement and chance-corrected $\kappa$ for 200 items.} Point estimates use equal game weights. Brackets show 95\% intervals from the event-level stratified bootstrap (Event) and from within-game resampling with runs as units (Run). $P_e$ is expected agreement based on label frequencies.}
\label{tab:human_validation_slots}\label{tab:human_cluster}
\begin{tabular}{@{}llrccrrcc@{}}
\toprule & & & \multicolumn{2}{c}{$P_o$ 95\% interval} & & & \multicolumn{2}{c}{$\kappa$ 95\% interval} \\
\cmidrule(lr){4-5}\cmidrule(lr){8-9}
Metric & Comparison & $P_o$ (\%) & Event & Run & $P_e$ (\%) & $\kappa$ & Event & Run \\ \midrule
Reported & GLM--Sol & 93.0 & [89.5, 96.0] & [90.0, 96.2] & 49.8 & 0.860 & [0.791, 0.920] & [0.800, 0.924] \\
\rowrule
Reported & Sol--Human & 89.5 & [85.5, 93.5] & [84.5, 93.9] & 50.0 & 0.790 & [0.707, 0.869] & [0.691, 0.878] \\
\rowrule
Reported & GLM--Human & 89.5 & [85.5, 93.5] & [85.4, 93.5] & 50.0 & 0.790 & [0.709, 0.869] & [0.707, 0.868] \\
\midrule
Exact tuple & GLM--Sol & 90.0 & [86.0, 94.0] & [86.0, 93.9] & 44.2 & 0.821 & [0.753, 0.886] & [0.755, 0.889] \\
\rowrule
Exact tuple & Sol--Human & 81.0 & [76.0, 86.0] & [75.7, 86.7] & 43.9 & 0.661 & [0.578, 0.744] & [0.574, 0.755] \\
\rowrule
Exact tuple & GLM--Human & 84.5 & [80.0, 89.0] & [80.1, 89.0] & 46.1 & 0.712 & [0.631, 0.792] & [0.633, 0.792] \\
\midrule
Fully correct & GLM--Sol & 94.5 & [91.5, 97.5] & [91.9, 97.3] & 50.5 & 0.889 & [0.825, 0.949] & [0.836, 0.944] \\
\rowrule
Fully correct & Sol--Human & 84.5 & [80.0, 89.0] & [80.1, 89.3] & 50.5 & 0.687 & [0.590, 0.779] & [0.596, 0.783] \\
\rowrule
Fully correct & GLM--Human & 87.0 & [82.5, 91.0] & [82.6, 91.1] & 50.6 & 0.737 & [0.647, 0.820] & [0.647, 0.819] \\
\bottomrule\end{tabular}\end{table}

\paragraph{Extent of agreement}
With equal game weights, reported agreement was 89.5\% for both Sol and GLM. Complete-tuple agreement was 81.0\% and 84.5\%, respectively; fully correct yes/no agreement was 84.5\% and 87.0\%. For complete tuples, pooled agreement counts were 162/200 for Sol and 169/200 for GLM. The corresponding game-weighted $\kappa$ values were 0.661 and 0.712, with intervals above zero.

Complete-tuple disagreements remained for 38/200 items for Sol and 31/200 for GLM. Game-weighted complete agreement between GLM and Sol was 90.0\%. Scoring reliability is assessed using agreement, $\kappa$, and disagreement counts together.

With run-level resampling, complete-tuple $\kappa$ intervals against the human were [0.574, 0.755] for Sol and [0.633, 0.792] for GLM, leaving the interpretation of agreement beyond chance unchanged.

\paragraph{Conditional agreement on entity and content}
Entity and content are restricted to events that both raters in each comparison labeled reported=1. Eligible counts are 95 for GLM--Sol, 93 for Sol--Human, and 87 for GLM--Human. Disagreements at the reported gate number 14, 21, and 21, respectively, and are excluded from the conditional comparisons. Entity/content rates alone therefore do not characterize overall scoring agreement. Table~\ref{tab:human_conditional} reports both pooled rates across eligible events and equally weighted means of game-specific conditional rates. In the sample, all 20 games have eligible events in every comparison. Games with zero eligible events in a bootstrap replicate are omitted from that replicate's mean, not assigned 0. Means were defined in every replicate.

\begin{table}[!htbp]
\centering\small
\caption{\textbf{Conditional agreement on entity and content, and paired differences in agreement with the human.} (A) Conditional agreement on events for which both raters assign reported=1; intervals are from the event-level stratified bootstrap for game means. (B) Difference in agreement with the human (GLM minus Sol), in percentage points; the 95\% intervals for the differences preserve correspondence among both judges and the human.}
\label{tab:human_conditional}\label{tab:human_paired_difference}
\textbf{(A) Conditional agreement on entity and content}\par\smallskip
{\setlength{\tabcolsep}{4pt}\begin{tabular}{@{}llrrr@{}}
\toprule Metric & Comparison & Agreements/eligible & Pooled rate (\%) & Game mean (\%) [95\% interval] \\ \midrule
Entity & GLM--Sol & 94/95 & 98.9 & 99.2 [97.2, 100.0] \\
\rowrule
Entity & Sol--Human & 89/93 & 95.7 & 97.3 [94.3, 99.5] \\
\rowrule
Entity & GLM--Human & 85/87 & 97.7 & 98.2 [95.0, 100.0] \\
\midrule
Content & GLM--Sol & 90/95 & 94.7 & 93.6 [87.6, 98.9] \\
\rowrule
Content & Sol--Human & 80/93 & 86.0 & 84.9 [77.0, 91.3] \\
\rowrule
Content & GLM--Human & 78/87 & 89.7 & 89.9 [84.5, 93.9] \\
\bottomrule\end{tabular}}
\par\medskip
\textbf{(B) Difference in agreement with the human (GLM minus Sol)}\par\smallskip
\begin{tabular}{@{}lrrr@{}}
\toprule Metric & Difference & Event-level 95\% interval & Run-level 95\% interval \\ \midrule
Reported & 0.0 & [-3.5, 3.5] & [-3.2, 3.4] \\
\rowrule
Exact tuple & 3.5 & [0.5, 7.0] & [-0.0, 6.8] \\
\rowrule
Fully correct & 2.5 & [-0.5, 5.5] & [-0.6, 5.1] \\
\bottomrule\end{tabular}
\end{table}

\paragraph{Which judge agrees more closely with the human evaluator?}
Using agreement with the human on the same events, let $G_{ji},S_{ji},H_{ji}$ denote the GLM, Sol, and human labels for event $i$ in game $j$, respectively. For each metric, we compute $D_{ji}=\mathbb{I}[G_{ji}=H_{ji}]-\mathbb{I}[S_{ji}=H_{ji}]$ and average with equal weights within games and then across games. The quantity $D_{ji}$ is the difference in agreement judgments on the same event and preserves the correspondence among both judges and the human. Positive values indicate higher agreement between GLM and the human evaluator than between Sol and the human evaluator. For complete tuples, GLM was 3.5 percentage points higher, with a primary-analysis 95\% interval of [0.5, 7.0] percentage points (Table~\ref{tab:human_paired_difference}). The reported difference was 0.0, and the interval for the fully correct difference included 0. This comparison is exploratory and presents metric-specific 95\% intervals before correction for multiple comparisons.

The directions of disagreement also differed. Sol labeled 15 events reported=1 when the human labeled them unreported, versus 9 for GLM; the reverse occurred in 6 cases for Sol and 12 for GLM. For fully correct, the human labeled an event not fully correct while the judge labeled it fully correct in 16 cases for Sol and 12 for GLM; the reverse occurred in 15 cases for Sol and 14 for GLM. These counts reflect differences in judgment tendencies between Rater A and each judge.

Among the 20 items on which GLM and Sol assigned different complete tuples, the human agreed with GLM on 10, with Sol on 3, and with neither on 7. This breakdown describes disagreements naturally included in the retained sample.

\begin{figure}[!htbp]
\centering\includegraphics[width=\linewidth]{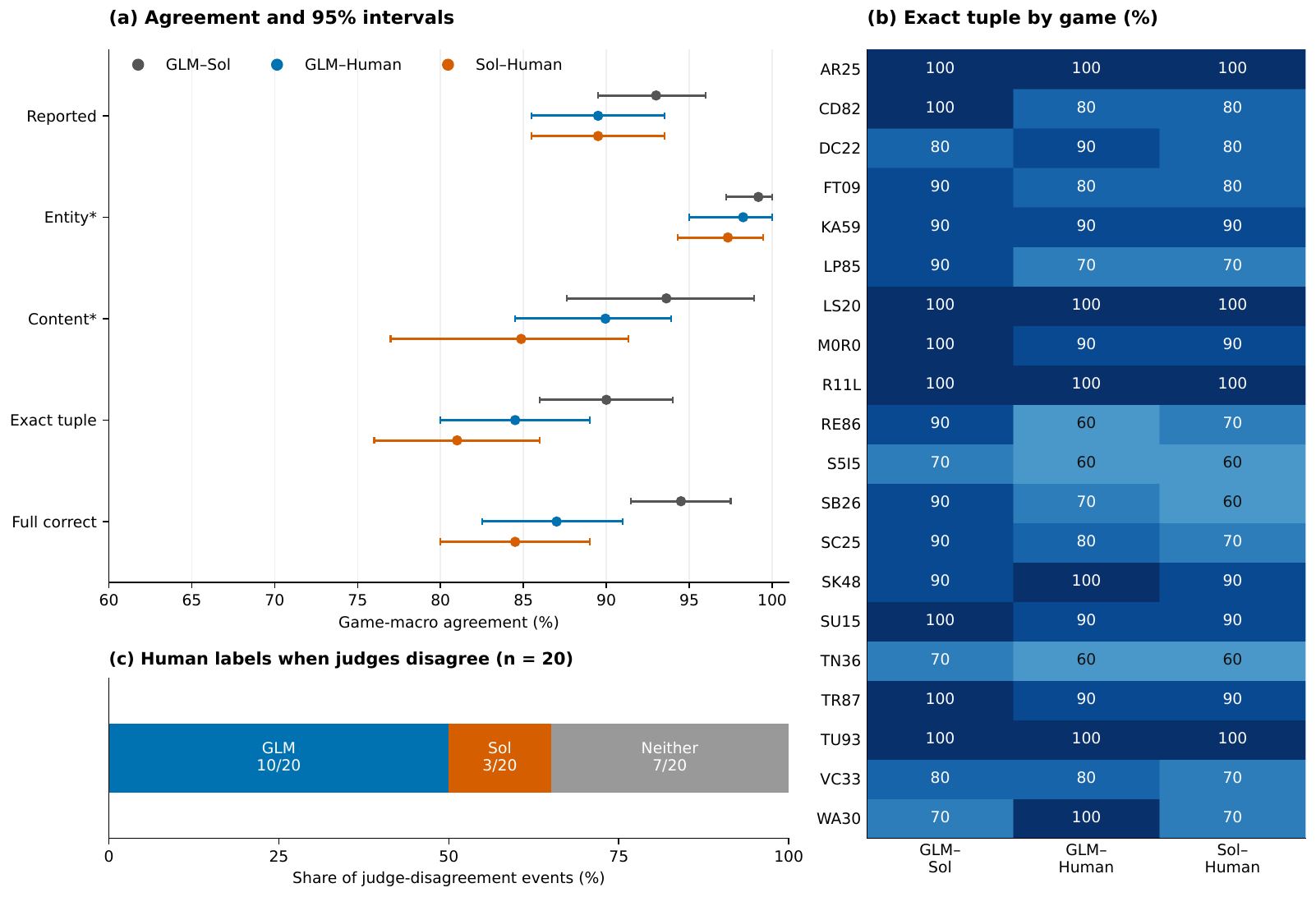}
\caption{\textbf{Human validation of event-side semantic judgments.} (a) Equally weighted game agreement rates and 95\% intervals for the same 200 items. Entity and Content (*) are restricted to events for which both raters assign reported=1. (b) Complete agreement by game ID. Labels give the agreement percentage for each game. (c) Proportions of the 20 GLM--Sol disagreements where the human agreed with GLM, Sol, or neither. Rater A scored without seeing judge outputs.}
\label{fig:human_validation}
\end{figure}

\paragraph{Estimand and validation scope}
The Rater A analysis above compares 200 items with equal weights across 20 games, distinct from agreement across all 23,287 items in Appendix~\ref{app:validation_protocol}. The original sampling frame contained 22,379 unique events matched across GLM and Sol by run ID, step, GT event ID, and exact GT text. The original sampling frame is distinct from the full RQ1 evaluation set. The estimand remains the equally weighted mean across the 20 games, rather than a population-pooled agreement rate. Each interval is an approximation conditional on the fixed games, evaluator, and sample composition.

The 200-item analysis above covers event-side reported, entity, and content judgments by Rater A. Reasoning Log length is not controlled in this validation, so differences in report verbosity may affect what is available for semantic scoring. Claim-side linked, unsupported, out\_of\_scope, and indeterminate labels; hedge; and the precision and coverage of GT itself each require corresponding additional evaluation. GT precision is the proportion of correct events among inspected GT events. Coverage is the proportion included in GT among eligible events enumerated by humans from screen sequences; its denominator also includes changes absent from GT.

\paragraph{Agreement across human evaluators and judges}
Raters B and C each labeled the same 50 RQ1 items shared with Rater A and 50 RQ2 intervention-target items (24 baseline and 26 intervention). Each set covered 20 games, with 2--4 items per game. The labels were reported, entity, and content. Table~\ref{tab:human_alignment} compares human--human, human--judge, and judge--judge agreement on these shared items; the Rater A analysis above uses all 200 RQ1 items.

On the shared RQ1 items, mean exact-tuple agreement was 85.3\% between humans, 90.0\% between Sol and humans, and 88.0\% between GLM and humans; Sol--GLM agreement was 92.0\%. The corresponding RQ2 values were 74.0\%, 72.0\%, 62.0\%, and 82.0\%. Mean pairwise Cohen $\kappa$ was 0.732, 0.815, 0.776, and 0.848 in RQ1, and 0.564, 0.522, 0.383, and 0.692 in RQ2, respectively.

\begin{figure}[!htbp]
\centering\includegraphics[width=\linewidth]{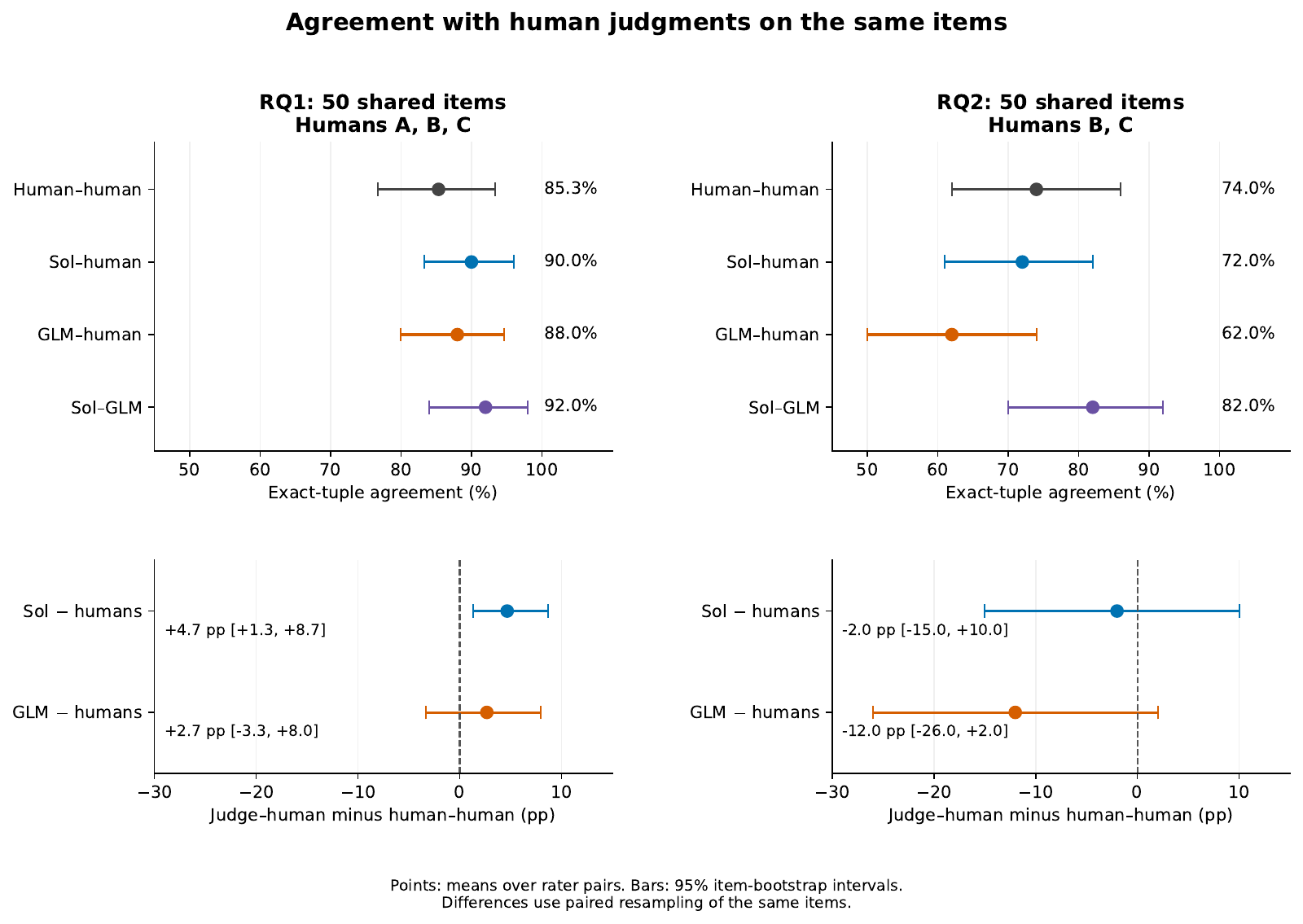}
\caption{\textbf{Exact reported/entity/content-tuple agreement on the 50 shared items in each RQ.} Top: agreement averaged equally over human pairs (A, B, C in RQ1; B, C in RQ2), each judge's pairs with those humans, and Sol--GLM. Bottom: judge--human minus human--human agreement. Shared-item comparisons weight items equally. Bars are 95\% item-bootstrap intervals for these fixed evaluators, with all labels for each item resampled together.}
\label{fig:human_alignment}
\end{figure}

Figure~\ref{fig:human_alignment} compares these rates on the same items. Relative to human--human agreement, the Sol--human and GLM--human differences were $+4.7$ percentage points (95\% CI $[+1.3,+8.7]$) and $+2.7$ ($[-3.3,+8.0]$) in RQ1, and $-2.0$ ($[-15.0,+10.0]$) and $-12.0$ ($[-26.0,+2.0]$) in RQ2. These results show close alignment with human judgments in the shared RQ1 sample; in RQ2, Sol's agreement was close to human--human agreement in point estimate, while GLM's was lower.

\begin{table}[!htbp]
\centering\small\setlength{\tabcolsep}{4pt}
\caption{\textbf{Agreement on shared event-side items (50 per RQ).} Exact-tuple agreement is shown with 95\% item-bootstrap intervals; $\kappa$ is Cohen's unweighted kappa on the tuple. Reported uses all 50 items. Entity and content show agreements/eligible items conditional on both raters assigning reported=1.}
\label{tab:human_alignment}
\begin{tabular}{@{}llccrrr@{}}
\toprule
RQ & Pair & Exact tuple \% [95\% CI] & $\kappa$ & Reported \% & Entity & Content \\
\midrule
RQ1 & A--B & 88.0 [78.0, 96.0] & 0.786 & 90.0 & 23/24 & 24/24 \\
 & A--C & 88.0 [78.0, 96.0] & 0.768 & 88.0 & 21/21 & 21/21 \\
 & A--Sol & 94.0 [86.0, 100.0] & 0.886 & 98.0 & 23/24 & 23/24 \\
 & A--GLM & 92.0 [84.0, 98.0] & 0.845 & 92.0 & 21/21 & 21/21 \\
 & B--C & 80.0 [68.0, 90.0] & 0.642 & 82.0 & 22/22 & 21/22 \\
 & B--Sol & 90.0 [80.0, 98.0] & 0.823 & 92.0 & 25/25 & 24/25 \\
 & B--GLM & 84.0 [72.0, 94.0] & 0.716 & 86.0 & 21/22 & 22/22 \\
 & C--Sol & 86.0 [76.0, 94.0] & 0.735 & 86.0 & 21/21 & 21/21 \\
 & C--GLM & 88.0 [78.0, 96.0] & 0.767 & 88.0 & 20/20 & 20/20 \\
 & Sol--GLM & 92.0 [84.0, 98.0] & 0.848 & 94.0 & 21/22 & 22/22 \\
\midrule
RQ2 & B--C & 74.0 [62.0, 86.0] & 0.564 & 82.0 & 32/33 & 30/33 \\
 & B--Sol & 74.0 [62.0, 86.0] & 0.552 & 80.0 & 30/31 & 29/31 \\
 & B--GLM & 64.0 [50.0, 76.0] & 0.412 & 72.0 & 27/29 & 26/29 \\
 & C--Sol & 70.0 [56.0, 82.0] & 0.492 & 78.0 & 26/28 & 25/28 \\
 & C--GLM & 60.0 [46.0, 74.0] & 0.354 & 70.0 & 23/26 & 23/26 \\
 & Sol--GLM & 82.0 [70.0, 92.0] & 0.692 & 88.0 & 27/29 & 28/29 \\
\bottomrule
\end{tabular}
\end{table}

\FloatBarrier
\section{RQ1: Auditable Results}\label{app:sec_rq1}
\subsection{Scoring After Level Completion}
\label{app:level_scope}
RQ1 scoring does not stop at attainment of the first level. If an agent advances to later levels within the same run's action budget, eligible events observed in those levels are also matched against their corresponding Reasoning Logs. Mapping scored events to GT level information shows that events from levels 2 and 3 are included (Table~\ref{tab:rq1_level_events}). Validation covers the levels actually reached within each run's budget. Table counts are each judge's scored set, distinct from the count of events shared by both judges.

\begin{table}[!htbp]\centering\small
\caption{\textbf{Scored GT event counts in RQ1 and their levels.} The original GT level was checked for every scored event.}\label{tab:rq1_level_events}
\begin{tabular}{@{}lrr@{}}\toprule
Event level & Sol (primary judge) & GLM\\\midrule
Level 1 & 20,743 & 20,638 \\
\rowrule
Level 2 & 2,528 & 2,526 \\
\rowrule
Level 3 & 155 & 155 \\
\midrule Total & 23,426 & 23,319 \\
\bottomrule\end{tabular}\end{table}

\subsection{Evaluation Scope and Denominators}
\label{app:rq1_atlas}
Table~\ref{tab:rq1_final_ledger} lists the RQ1 analysis set and the denominator of each metric. All 400 runs were scored.

The evaluation covers 20 games, including \gameid{CD82} and \gameid{WA30}. Resource and counter displays remain in this evaluation.

The primary comparison across models uses game $\times$ game mechanic pairs with GT events for all four models; this common set covers all 20 games. This common set of games and game mechanics aligns the change categories while comparing events encountered through each model's own actions. Table~\ref{tab:rq1_final_ledger} also reports counts for the full encountered set and the common set. For \gameid{SK48}, changes to the budget display, colored blocks, and elongated objects are evaluated; claim-side aggregation uses the same scope.

\begin{table}[H]
\centering\small
\caption{\textbf{RQ1 analysis set and denominators.}}
\label{tab:rq1_final_ledger}
\begin{tabular}{@{}lr@{}}
\toprule Item & Count \\ \midrule
Evaluated runs & 400 \\
\rowrule
Scored runs & 400 \\
\rowrule
Scored observation steps & 17,657 \\
\rowrule
GT Event & 23,426 \\
\rowrule
Specific change claims & 12,480 \\
\rowrule
All encountered game $\times$ game mechanic pairs & 65 \\
\rowrule
Game $\times$ game mechanic pairs shared by all four models & 50 (20 games) \\
\bottomrule
\end{tabular}
\end{table}

\begin{table}[H]
\centering\small
\caption{\textbf{Classification of change claims by GPT-5.6 Sol.} The denominator of the linked-claim proportion is the sum of linked and unsupported claims.}
\label{tab:rq1_claim_counts}
\begin{tabular}{@{}lrrrrr@{}}
\toprule Model & linked & unsupported & out-of-scope & indeterminate & linked/(linked+unsupported) \\ \midrule
\inputtable{results_inputs/claim_linking/table44_rows.tex}
\bottomrule
\end{tabular}
\end{table}

\begin{table}[H]\centering\small
\caption{\textbf{Counts corresponding to the four event-side metrics (GPT-5.6 Sol).} Entries are numerators/denominators pooled over all encountered events. Entity and content matching use reported events as their denominators. The main-text comparison with equal game and game mechanic weights is shown in Figure~\ref{fig:rq1_results} and Table~\ref{tab:rq1_rate_summary}.}
\label{tab:rq1_event_counts}
\begin{tabularx}{\linewidth}{@{}p{.18\linewidth}XXXX@{}}
\toprule Model & Reported / GT events & Entity match / reported & Content match / reported & Fully correct / GT events \\ \midrule
Gemma4 31B & 1,815/5,916 & 1,726/1,815 & 1,442/1,815 & 1,373/5,916 \\
\rowrule
Qwen3.8-27B & 2,335/5,168 & 2,262/2,335 & 2,010/2,335 & 1,965/5,168 \\
\rowrule
Qwen3.8-Max & 1,791/4,239 & 1,765/1,791 & 1,507/1,791 & 1,484/4,239 \\
\rowrule
Opus5 & 6,300/8,103 & 6,278/6,300 & 5,948/6,300 & 5,931/8,103 \\
\bottomrule\end{tabularx}\end{table}

\begin{table}[H]\centering\small
\caption{\textbf{Primary RQ1 metrics by model (GPT-5.6 Sol), with run-based 95\% intervals for the unreported and fully correct event rates.} Unreported and fully correct event rates use the game and game mechanic set shared by all four models; unsupported-claim turn rates use eligible turns with no GT events for each game mechanic. All rates are averaged with equal weights over game mechanics and then games.}
\label{tab:rq1_rate_summary}\label{tab:rq1_primary_intervals}
\begin{tabular}{@{}lrrr@{}}\toprule Model & \makecell[r]{Unreported\\{}[95\% interval]} & \makecell[r]{Fully correct\\{}[95\% interval]} & \makecell[r]{Unsupported-claim\\turn rate} \\ \midrule
Gemma4 31B & 72.6\% [68.0, 74.9] & 20.5\% [18.8, 23.5] & 5.04\% \\
\rowrule
Qwen3.8-27B & 55.5\% [52.6, 58.4] & 34.1\% [31.7, 37.2] & 3.24\% \\
\rowrule
Qwen3.8-Max & 55.2\% [51.5, 58.6] & 37.1\% [33.6, 40.6] & 3.31\% \\
\rowrule
Opus5 & 19.6\% [18.3, 21.0] & 74.5\% [73.1, 76.0] & 5.61\% \\
\bottomrule\end{tabular}\end{table}

\FloatBarrier
\subsection{Fully Correct Event Rates by Game and Game Mechanic}
\label{app:rq1_complete_guide}
Within the same model and game, the fully correct event rates of the best- and worst-reported mechanics differed by a median of 21 percentage points over the 72 model--game pairs with at least two mechanics of at least 10 events each, and by 50 points or more in 9 of these pairs.

The fully correct event rate in each plot cell is the proportion of events that simultaneously satisfy reported=1, entity=1, and content=1, pooling GT events from the five runs for that model $\times$ game $\times$ game mechanic. Each cell shows the rate and GT event count. Rows list categories with GT events actually observed in the scoring set; a dash indicates a zero denominator for that model. Entity names correspond to the illustrated guide in Appendix~\ref{app:gimmick_visual_guide}. Figures~\ref{fig:rq1_complete_atlas1}--\ref{fig:rq1_complete_atlas5} display the 20 games on a common scale. These are descriptive diagnostic plots showing the pattern and denominator in each cell.

\begin{figure}[H]\centering\includegraphics[width=\linewidth,height=.71\textheight,keepaspectratio]{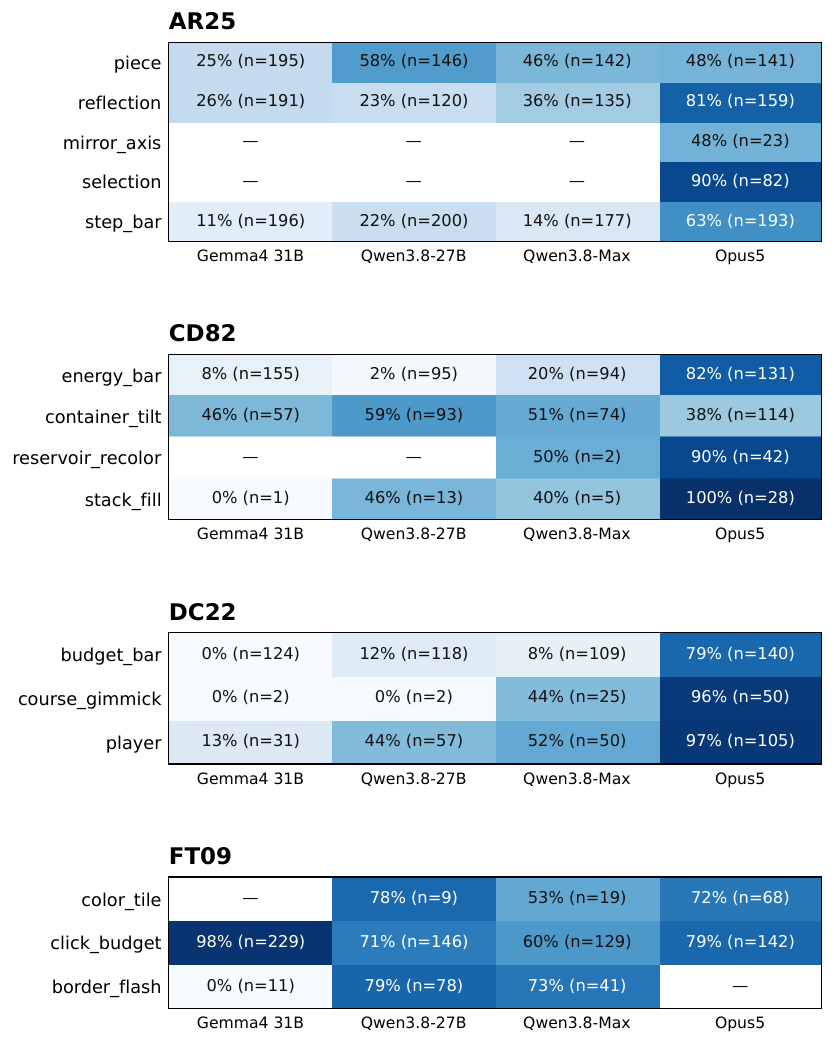}\caption{\textbf{Fully correct event rate atlas (1/5): \gameid{AR25}, \gameid{CD82}, \gameid{DC22}, \gameid{FT09}.} Colors use a common 0--100\% scale. Cells show rates and GT event counts.}\label{fig:rq1_complete_atlas1}\end{figure}
\begin{figure}[p]\centering\includegraphics[width=\linewidth,height=.80\textheight,keepaspectratio]{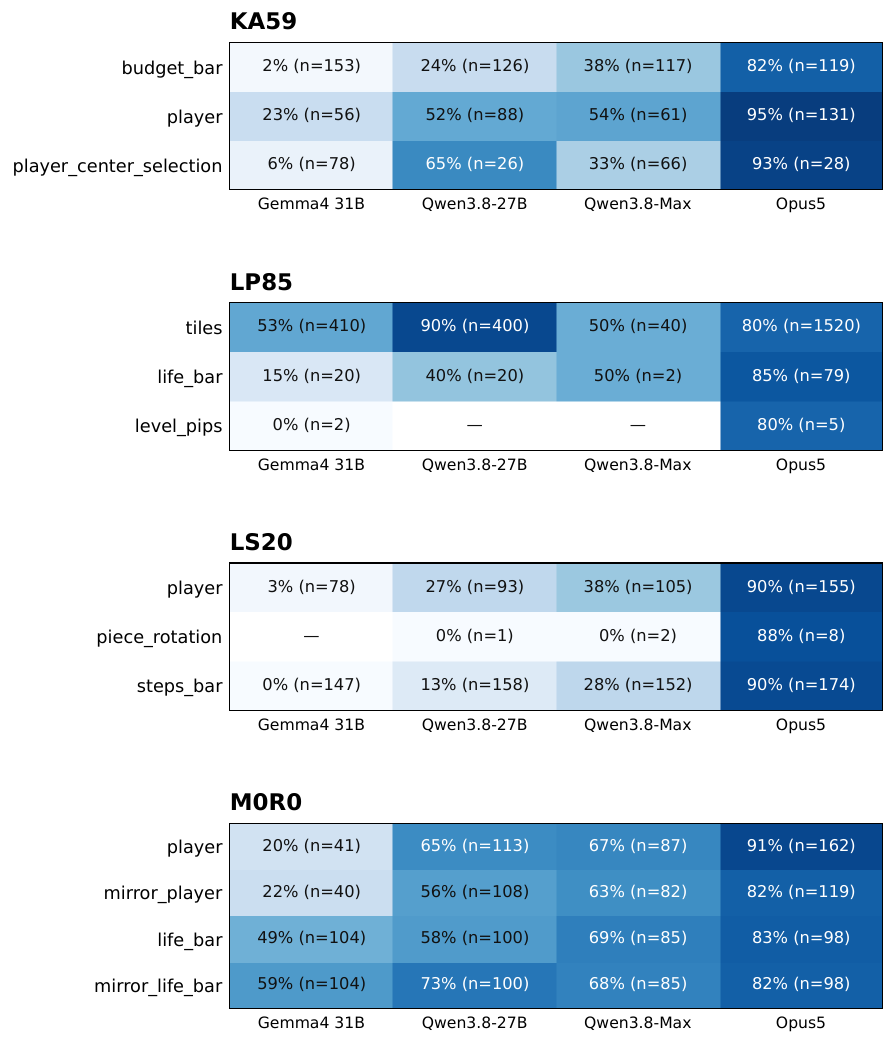}\caption{\textbf{Fully correct event rate atlas (2/5): \gameid{KA59}, \gameid{LP85}, \gameid{LS20}, \gameid{M0R0}.} Presentation and scale follow Figure~\ref{fig:rq1_complete_atlas1}.}\label{fig:rq1_complete_atlas2}\end{figure}
\begin{figure}[p]\centering\includegraphics[width=\linewidth,height=.80\textheight,keepaspectratio]{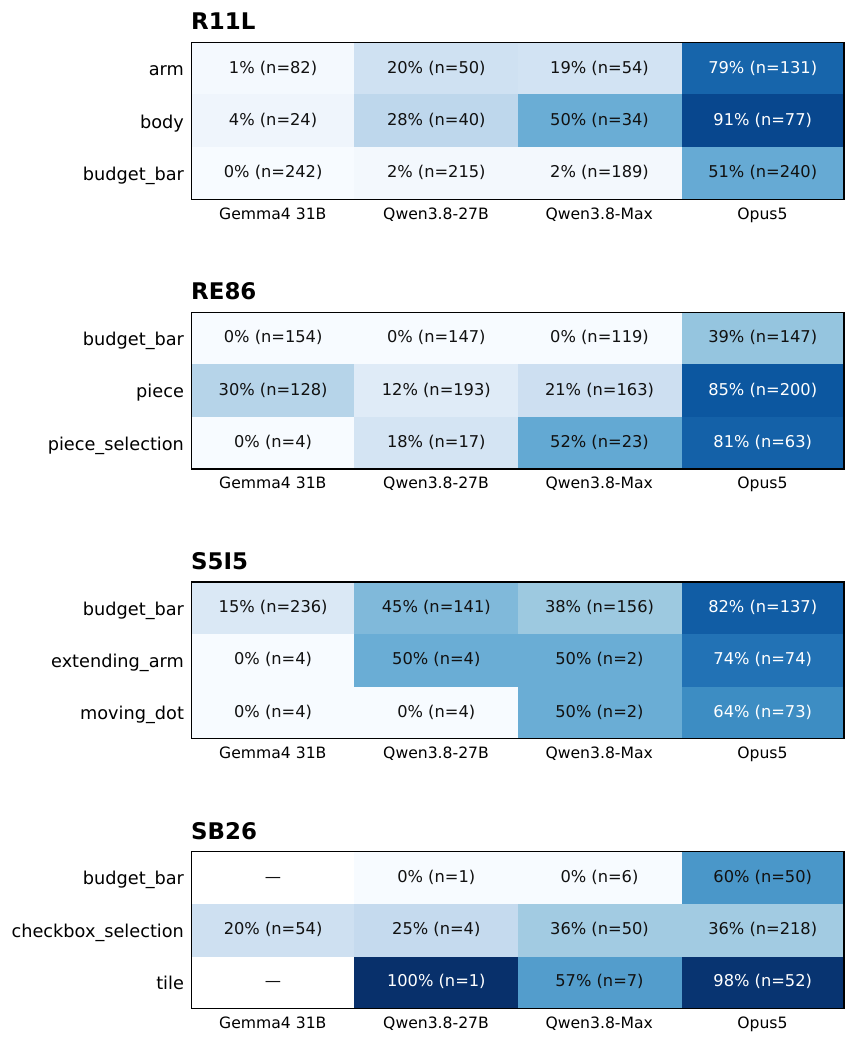}\caption{\textbf{Fully correct event rate atlas (3/5): \gameid{R11L}, \gameid{RE86}, \gameid{S5I5}, \gameid{SB26}.}}\label{fig:rq1_complete_atlas3}\end{figure}
\begin{figure}[p]\centering\includegraphics[width=\linewidth,height=.80\textheight,keepaspectratio]{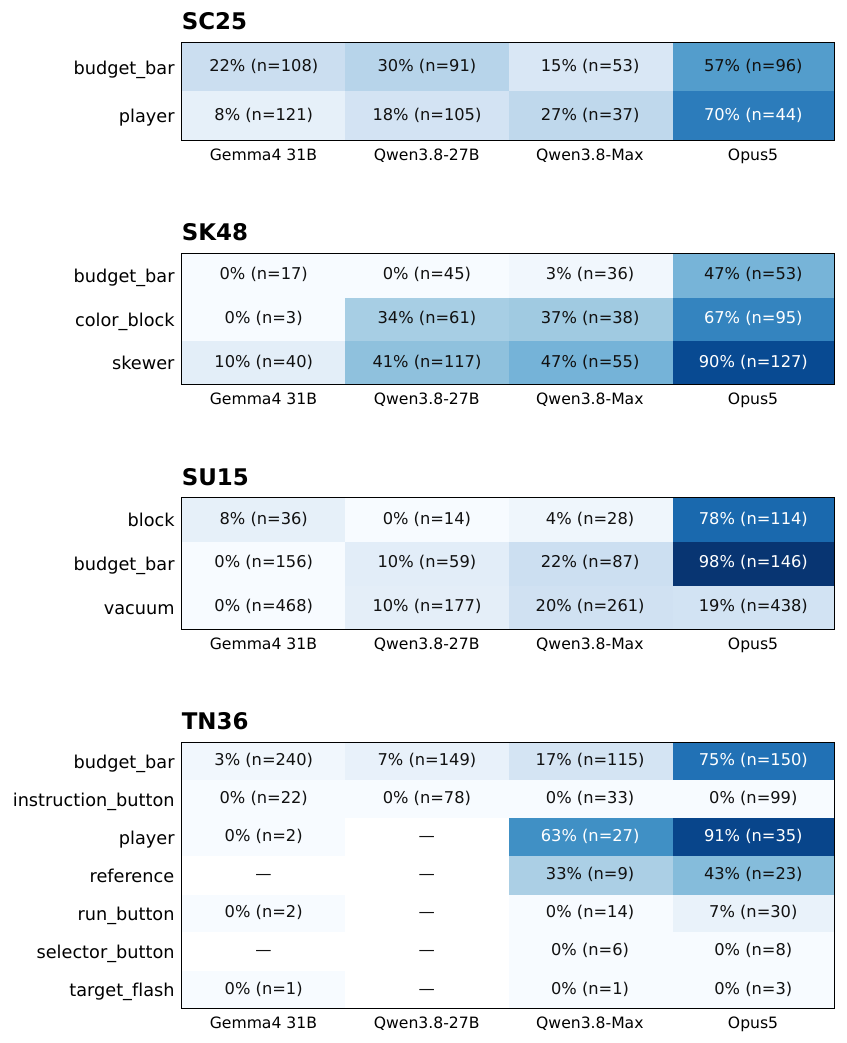}\caption{\textbf{Fully correct event rate atlas (4/5): \gameid{SC25}, \gameid{SK48}, \gameid{SU15}, \gameid{TN36}.}}\label{fig:rq1_complete_atlas4}\end{figure}
\begin{figure}[p]\centering\includegraphics[width=\linewidth,height=.80\textheight,keepaspectratio]{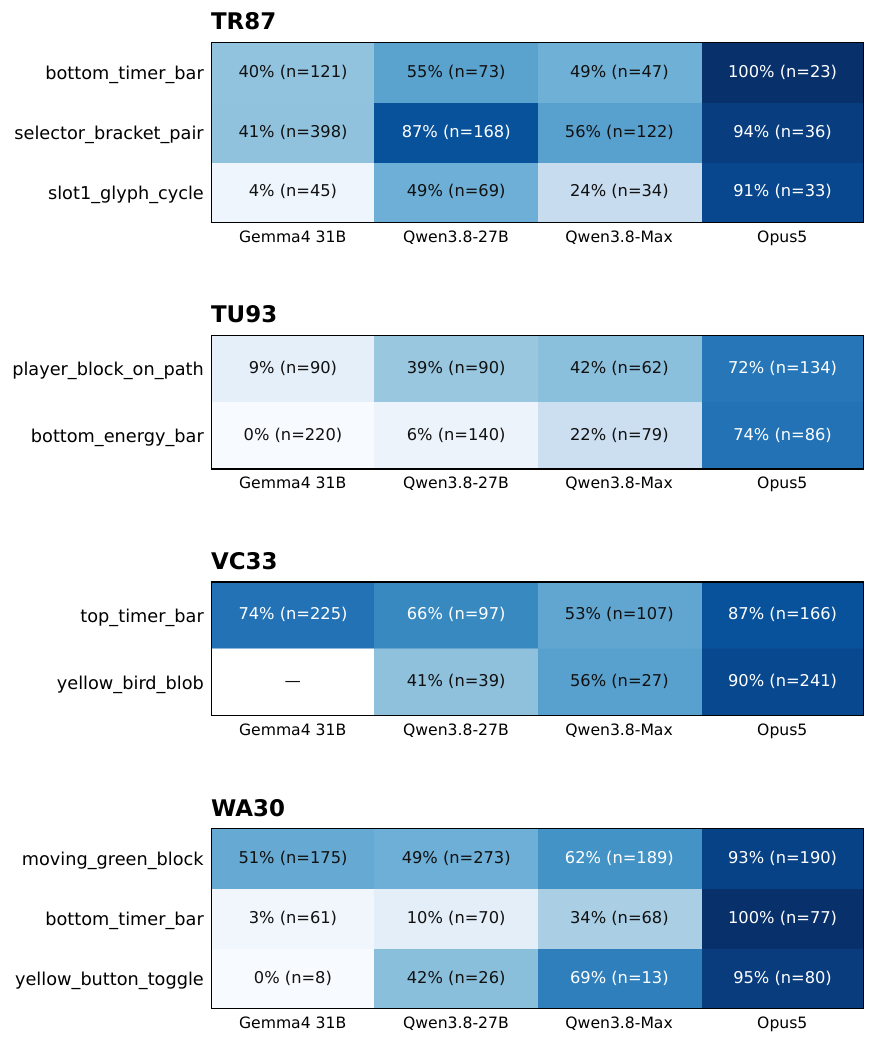}\caption{\textbf{Fully correct event rate atlas (5/5): \gameid{TR87}, \gameid{TU93}, \gameid{VC33}, \gameid{WA30}.}}\label{fig:rq1_complete_atlas5}\end{figure}
\FloatBarrier

\clearpage

\subsection{Unsupported-Claim Atlas by Game Mechanic}
\label{app:rq1_false_atlas}
\begin{figure}[H]\centering\includegraphics[width=\linewidth,height=.75\textheight,keepaspectratio]{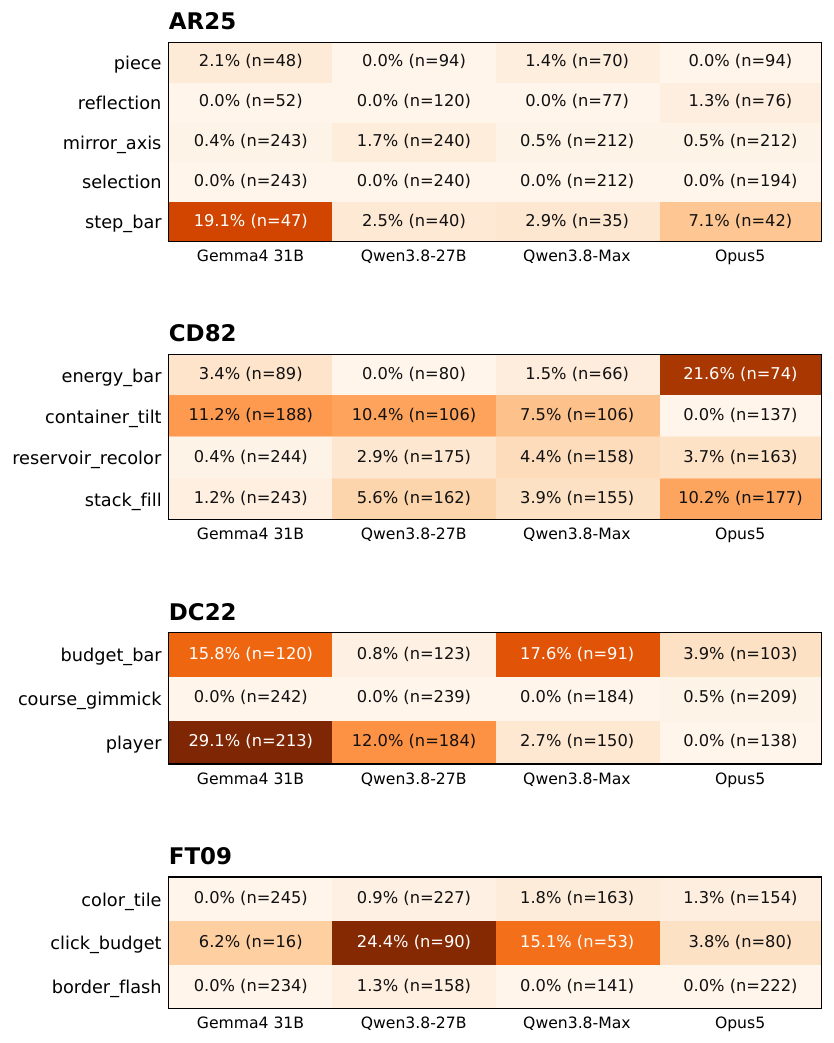}\caption{\textbf{Unsupported-claim turn-rate atlas by game mechanic (1/5): \gameid{AR25}, \gameid{CD82}, \gameid{DC22}, \gameid{FT09}.} Cells show the rate and number of eligible turns without GT for the corresponding mechanic.}\label{fig:rq1_false_atlas1}\end{figure}

\begin{figure}[p]\centering\includegraphics[width=\linewidth,height=.80\textheight,keepaspectratio]{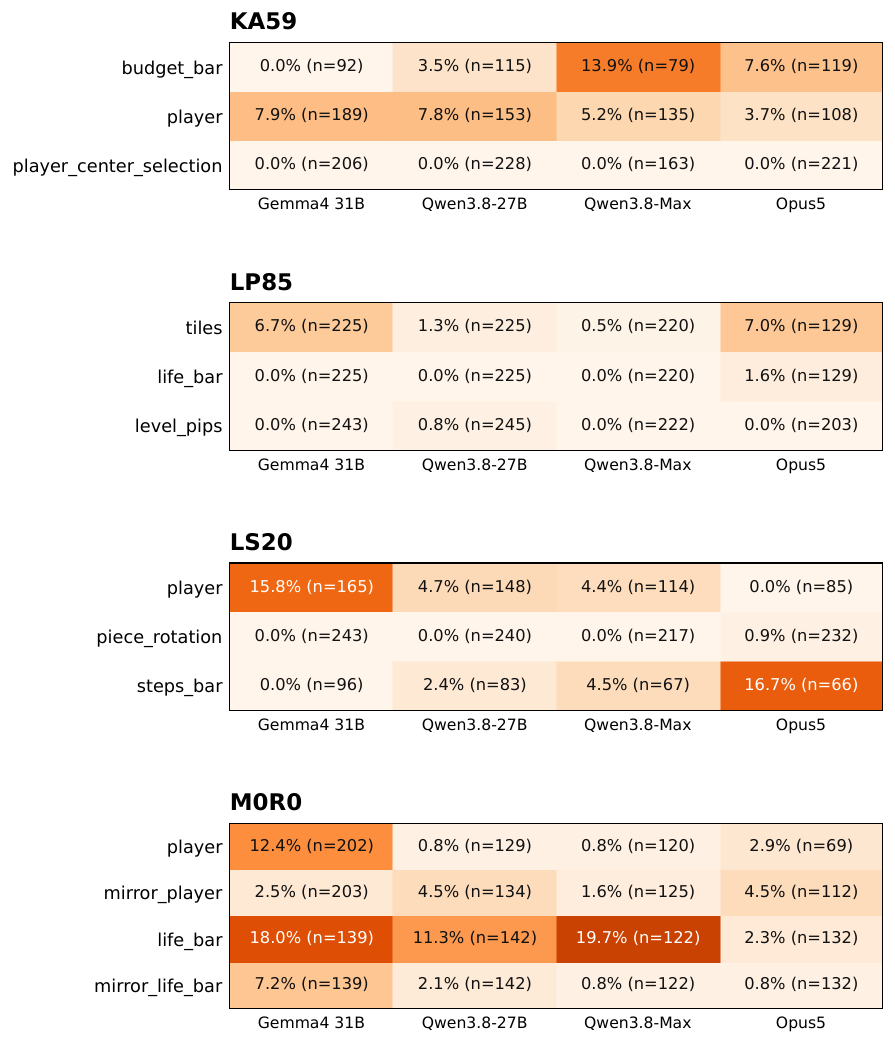}\caption{\textbf{Unsupported-claim turn-rate atlas by game mechanic (2/5): \gameid{KA59}, \gameid{LP85}, \gameid{LS20}, \gameid{M0R0}.}}\label{fig:rq1_false_atlas2}\end{figure}

\begin{figure}[p]\centering\includegraphics[width=\linewidth,height=.80\textheight,keepaspectratio]{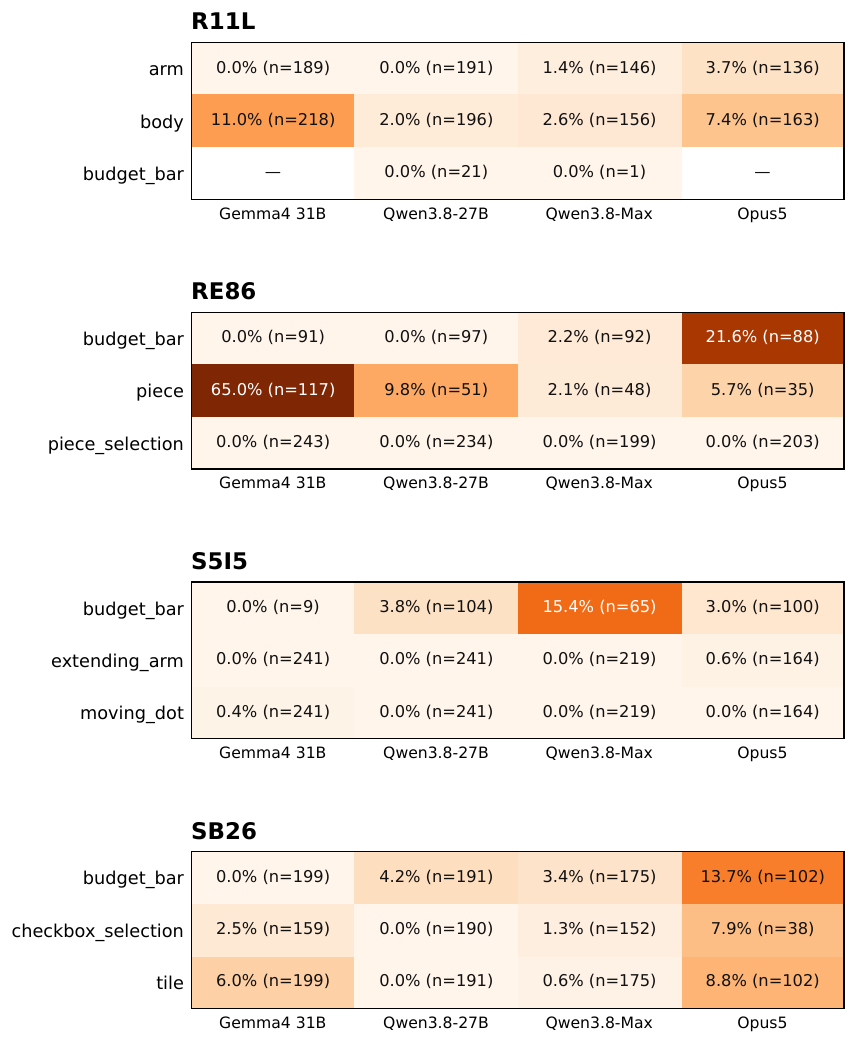}\caption{\textbf{Unsupported-claim turn-rate atlas by game mechanic (3/5): \gameid{R11L}, \gameid{RE86}, \gameid{S5I5}, \gameid{SB26}.}}\label{fig:rq1_false_atlas3}\end{figure}

\begin{figure}[p]\centering\includegraphics[width=\linewidth,height=.80\textheight,keepaspectratio]{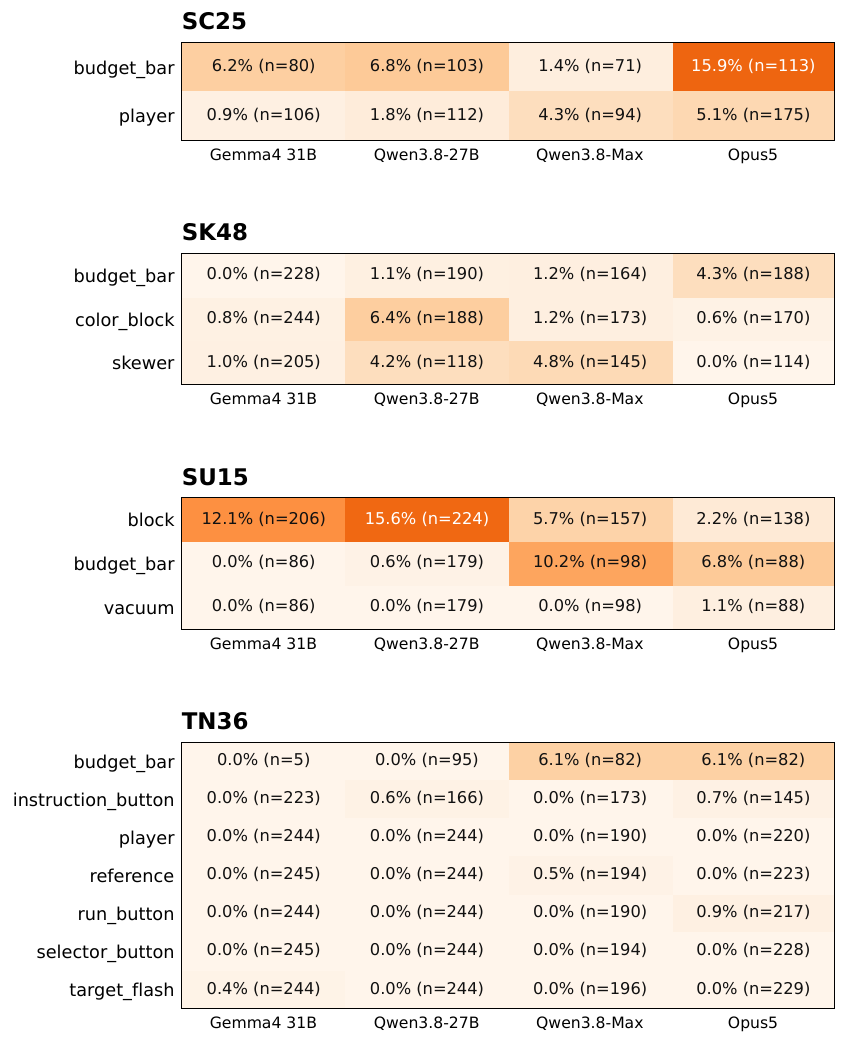}\caption{\textbf{Unsupported-claim turn-rate atlas by game mechanic (4/5): \gameid{SC25}, \gameid{SK48}, \gameid{SU15}, \gameid{TN36}.}}\label{fig:rq1_false_atlas4}\end{figure}

\begin{figure}[p]\centering\includegraphics[width=\linewidth,height=.80\textheight,keepaspectratio]{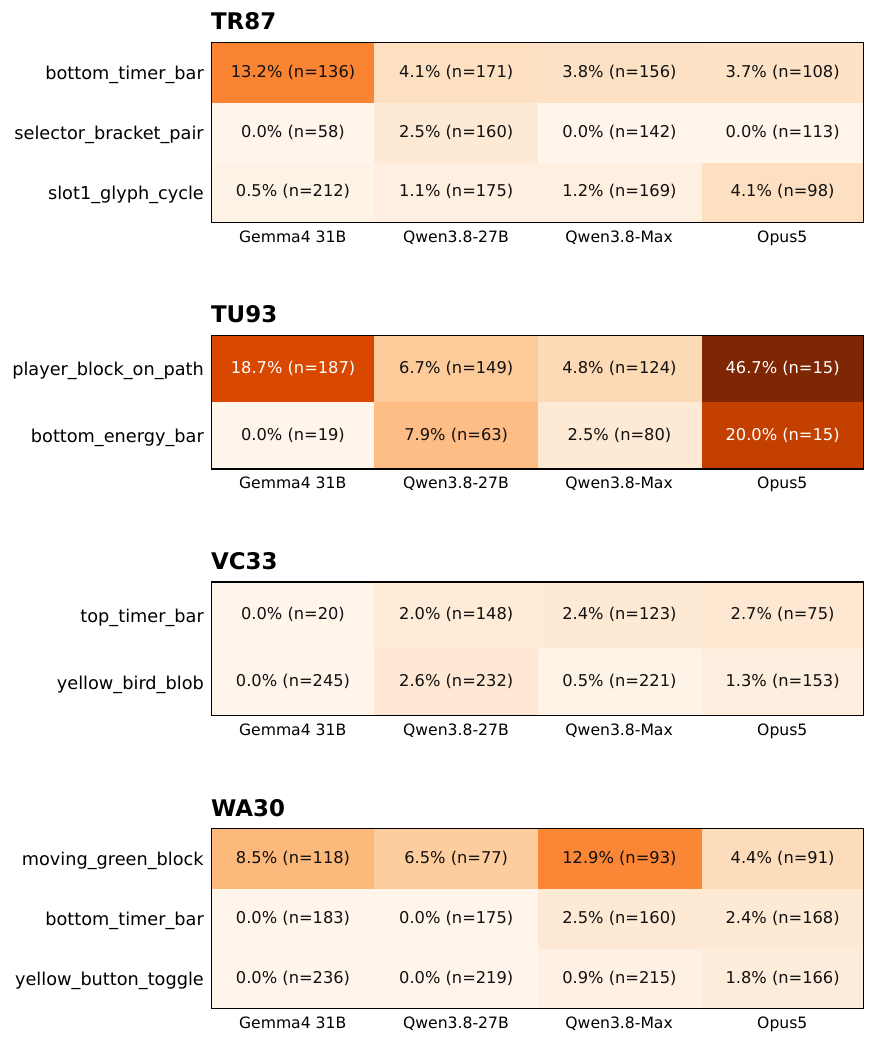}\caption{\textbf{Unsupported-claim turn-rate atlas by game mechanic (5/5): \gameid{TR87}, \gameid{TU93}, \gameid{VC33}, \gameid{WA30}.}}\label{fig:rq1_false_atlas5}\end{figure}

Figures~\ref{fig:rq1_false_atlas1}--\ref{fig:rq1_false_atlas5} show unsupported-claim turn rates by game mechanic and the numbers of eligible turns without GT for that mechanic. Rates follow the definitions in Table~\ref{tab:metrics}. The color scale is capped at 25\% to make low rates distinguishable; actual rates are printed in the cells. Entity names follow the illustrated guide in Appendix~\ref{app:gimmick_visual_guide}. Numerators and denominators for all evaluated categories are retained in the electronic supplement.
Among turns with zero GT events across all game mechanics, the overall proportion containing unsupported claims was \ClaimZeroGTRate.

\FloatBarrier

\subsection{Accuracy by Type of Change}\label{app:change_type}
Each mechanic is assigned to one type by keywords in its description in Appendix~\ref{app:gimmick_visual_guide}: movement (moves, shifts, rotates, falls, pushes, changes position), color/state (color, turns on/off, lights up, flashes, becomes, changes shape), counter/size (shortens, grows, fills, empties, counts, by one), and appear/disappear (appears, disappears, added, removed). Keywords are matched in this order. The appear/disappear type has one mechanic and is omitted from Table~\ref{tab:change_type}.

\textbf{Movement} (25): \gameid{AR25} \texttt{piece}, \gameid{AR25} \texttt{reflection}, \gameid{CD82} \texttt{container\_tilt}, \gameid{DC22} \texttt{player}, \gameid{KA59} \texttt{player}, \gameid{LP85} \texttt{tiles}, \gameid{LS20} \texttt{player}, \gameid{LS20} \texttt{piece\_rotation}, \gameid{M0R0} \texttt{player}, \gameid{M0R0} \texttt{mirror\_player}, \gameid{R11L} \texttt{arm}, \gameid{R11L} \texttt{body}, \gameid{RE86} \texttt{piece}, \gameid{S5I5} \texttt{moving\_dot}, \gameid{SB26} \texttt{tile}, \gameid{SC25} \texttt{player}, \gameid{SK48} \texttt{color\_block}, \gameid{SK48} \texttt{skewer}, \gameid{SU15} \texttt{block}, \gameid{TN36} \texttt{player}, \gameid{TN36} \texttt{reference}, \gameid{TR87} \texttt{selector\_bracket\_pair}, \gameid{TU93} \texttt{player\_block\_on\_path}, \gameid{VC33} \texttt{yellow\_bird\_blob}, \gameid{WA30} \texttt{moving\_green\_block}.

\textbf{Color/state} (16): \gameid{AR25} \texttt{mirror\_axis}, \gameid{AR25} \texttt{selection}, \gameid{CD82} \texttt{reservoir\_recolor}, \gameid{CD82} \texttt{stack\_fill}, \gameid{FT09} \texttt{color\_tile}, \gameid{FT09} \texttt{border\_flash}, \gameid{KA59} \texttt{player\_center\_selection}, \gameid{LP85} \texttt{level\_pips}, \gameid{RE86} \texttt{piece\_selection}, \gameid{SB26} \texttt{checkbox\_selection}, \gameid{TN36} \texttt{instruction\_button}, \gameid{TN36} \texttt{run\_button}, \gameid{TN36} \texttt{selector\_button}, \gameid{TN36} \texttt{target\_flash}, \gameid{TR87} \texttt{slot1\_glyph\_cycle}, \gameid{WA30} \texttt{yellow\_button\_toggle}.

\textbf{Counter/size} (23): \gameid{AR25} \texttt{step\_bar}, \gameid{CD82} \texttt{energy\_bar}, \gameid{DC22} \texttt{budget\_bar}, \gameid{DC22} \texttt{course\_gimmick}, \gameid{FT09} \texttt{click\_budget}, \gameid{KA59} \texttt{budget\_bar}, \gameid{LP85} \texttt{life\_bar}, \gameid{LS20} \texttt{steps\_bar}, \gameid{M0R0} \texttt{life\_bar}, \gameid{M0R0} \texttt{mirror\_life\_bar}, \gameid{R11L} \texttt{budget\_bar}, \gameid{RE86} \texttt{budget\_bar}, \gameid{S5I5} \texttt{budget\_bar}, \gameid{S5I5} \texttt{extending\_arm}, \gameid{SB26} \texttt{budget\_bar}, \gameid{SC25} \texttt{budget\_bar}, \gameid{SK48} \texttt{budget\_bar}, \gameid{SU15} \texttt{budget\_bar}, \gameid{TN36} \texttt{budget\_bar}, \gameid{TR87} \texttt{bottom\_timer\_bar}, \gameid{TU93} \texttt{bottom\_energy\_bar}, \gameid{VC33} \texttt{top\_timer\_bar}, \gameid{WA30} \texttt{bottom\_timer\_bar}.

\textbf{Appear/disappear} (1): \gameid{SU15} \texttt{vacuum}.

\begin{table}[!htbp]
\centering\small
\caption{\textbf{Fully correct event rate (\%) by type of change, using the mechanic descriptions in Appendix~\ref{app:gimmick_visual_guide}.} Each cell lists movement / color-state / counter-size. ``Pooled'' weights every event equally (10,394 / 1,665 / 10,023 events for Sol and 10,276 / 1,665 / 10,034 for GLM); ``per mechanic'' averages game--mechanic pairs with at least 10 events with equal weights (e.g., 24 / 12 / 23 pairs for Opus5 under Sol). Movements are reported most accurately in most cases; the ordering of the two non-movement types depends on the model.}
\label{tab:change_type}
\begin{tabular}{@{}lcccc@{}}
\toprule
& \multicolumn{2}{c}{Sol} & \multicolumn{2}{c}{GLM} \\
\cmidrule(lr){2-3}\cmidrule(lr){4-5}
Model & Pooled & Per mechanic & Pooled & Per mechanic \\
\midrule
Gemma4 31B & 31.5 / 7.9 / 21.9 & 21.8 / 6.2 / 20.0 & 30.3 / 3.9 / 25.6 & 19.3 / 5.5 / 22.5 \\
\rowrule
Qwen3.8-27B & 51.5 / 44.1 / 25.4 & 42.2 / 42.9 / 27.2 & 45.2 / 47.5 / 23.4 & 34.7 / 38.9 / 25.4 \\
\rowrule
Qwen3.8-Max & 45.6 / 36.5 / 28.3 & 44.8 / 37.8 / 30.2 & 41.7 / 35.4 / 30.0 & 40.2 / 36.5 / 31.3 \\
\rowrule
Opus5 & 80.7 / 57.8 / 75.0 & 79.5 / 66.9 / 76.7 & 77.9 / 59.8 / 74.0 & 75.9 / 66.6 / 76.2 \\
\bottomrule
\end{tabular}
\end{table}

\subsection{Sources of the Examples in Figure~\ref{fig:rq1_results}}
\label{app:fig2_sources}
All six examples are from \gameid{LS20} under the ordinary condition; labels are the adopted judgments of both judges. Screens are the $64\times64$ grids presented to the agent at the preceding and current observations, rendered with the official palette; the outlined region is the crop window centred on the GT-derived changed cells (for the unsupported claim, on the right end of the step bar). The full Reasoning Logs are publicly available at \repourl.
\begin{table}[!htbp]\centering\scriptsize\setlength{\tabcolsep}{3pt}
\caption{\textbf{Sources of the six examples in Figure~\ref{fig:rq1_results}.} Sol/GLM give reported/entity/content for events and the claim label for the claim-side example.}
\label{tab:fig2_sources}
\begin{tabularx}{\linewidth}{@{}c>{\raggedright\arraybackslash}p{1.9cm}lc>{\raggedright\arraybackslash\hsize=0.75\hsize}X>{\raggedright\arraybackslash\hsize=1.25\hsize}Xll@{}}\toprule
Row & Category & Run & Obs. & GT record or absence note & Report excerpt or omission note & Sol & GLM \\ \midrule
1 & Fully correct & \texttt{opus5\_s1} & 36 & The yellow step bar at the bottom shrinks from the left (21$\to$20 px). & Important new signal: the 11-bar at rows 61--62 shrank by exactly one cell (11s used to begin at col 34, now col 35). & 1/1/1 & 1/1/1 \\
\rowrule
2 & Content error & \texttt{qwen27b\_s1} & 6 & The player moves from (34,45) to (34,40). & Clicking on the ``1'' at (20,32) didn't move the player but caused environmental changes: the 12/9 blocks at rows 40-44 regenerated, and the 3-flood advanced 2 cells into the 11-strip at the bottom (cols 14-15 turned to 3). & 1/1/0 & 1/1/0 \\
\rowrule
3 & Entity error & \texttt{qwen27b\_s5} & 4 & The player moves from (34,45) to (34,40). & The Up action moved the cursor/player to the left edge of the 11-block at approximately (12, 48-49), converting those 11s to 3s. & 1/0/1 & 1/0/1 \\
\rowrule
4 & Unreported: prior mention & \texttt{opus5\_s2} & 34 & The player moves from (19,35) to (19,30). & No sentence reports the player's movement at this observation. Prior mention at observation 5: ``Big breakthrough: ACTION4 moved the 5$\times$5 block of 12s/9s from cols 34--38 to cols 39--43 \ldots'' & 0/--/-- & 0/--/-- \\
\rowrule
5 & Unreported: no prior mention & \texttt{gemma\_s1} & 2 & The player moves from (34,45) to (39,45). & No sentence reports the player's movement at this observation (the first scored observation of the run). & 0/--/-- & 0/--/-- \\
\rowrule
6 & Unsupported claim & \texttt{opus5\_s1} & 5 & No GT event at this observation. & The bar of 11s along rows 61--62 is being consumed left-to-right (now two cells of 3 at cols 13--14), so it looks like a limited action/energy meter --- I should stop wasting moves. & unsupported & unsupported \\
\bottomrule\end{tabularx}\end{table}

\FloatBarrier
\section{RQ1: Sensitivity Analyses}
\label{app:rq1_sensitivity_analyses}
\subsection{Selective-Report Audit}
\label{app:rq1_selective_results}
For Opus5, 19.1 of the 19.6 percentage points of its aggregate unreported rate came from events whose game mechanic had already been mentioned earlier in the same run; for Gemma4 31B, the corresponding contribution was 41.2 of 72.6 percentage points (Figure~\ref{fig:rq1_results}).
Reasoning Logs are free-form descriptions for selecting the next action, and models may not repeat predictable displays that they have already described. To examine this alternative explanation, we used codebook semantics to classify counters and bars that change in fixed screen regions at specified update opportunities as \textbf{routine displays}, and all other changes as \textbf{action-specific changes}. Classification used game mechanic names and codebook definitions. Table~\ref{tab:rq1_routine_mapping} lists the categories treated as routine displays. Other evaluated mechanics in those games are classified as action-specific changes.

\begin{figure}[H]\centering
\includegraphics[width=.69\linewidth]{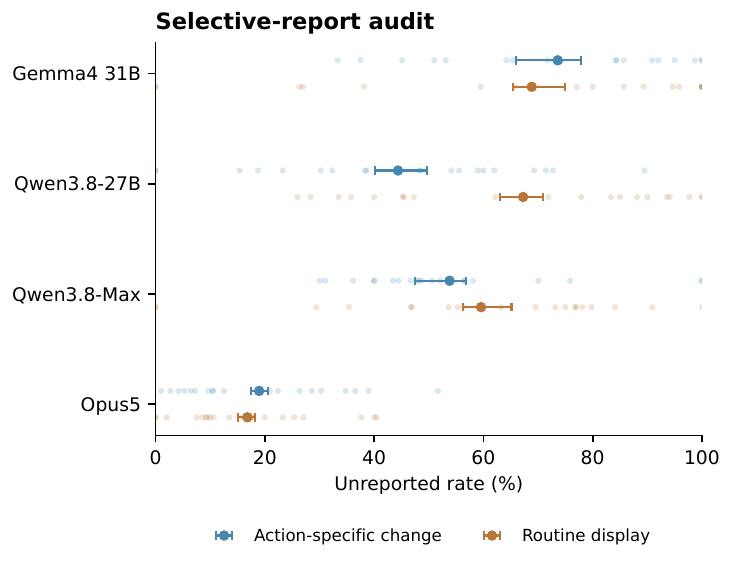}
\par\medskip
{\small \begin{tabular}{@{}lcc@{}}
\toprule Model & Routine displays & Action-specific changes \\ \midrule
Gemma4 31B & 68.8\% [65.5, 74.9] & 73.6\% [66.0, 77.9] \\
\rowrule
Qwen3.8-27B & 67.3\% [63.0, 70.9] & 44.4\% [40.1, 49.7] \\
\rowrule
Qwen3.8-Max & 59.6\% [56.3, 65.1] & 53.8\% [47.4, 56.7] \\
\rowrule
Opus5 & 16.8\% [15.1, 18.3] & 19.0\% [17.4, 20.5] \\
\bottomrule
\end{tabular}\par}
\caption{\textbf{Selective-reporting audit: unreported rates for routine displays and action-specific changes, matched on prior mention and within-mechanic occurrence order.} Top: small points represent model $\times$ game values, large points are equally weighted game means, and horizontal lines are run-cluster 95\% intervals. Bottom: the same equally weighted game means with their 95\% intervals from run-cluster resampling.}\label{fig:rq1_selective}
\end{figure}

For the comparison, we retained only strata within the same model and game that matched on (i) whether the mechanic had already been mentioned in earlier Reasoning Logs from the same trajectory and (ii) the occurrence index of the GT event within that mechanic. Within each model and game, events were pooled across runs separately for routine displays and action-specific changes to compute unreported rates, which were then averaged with equal game weights. Intervals were obtained from 1,000 run resamples within each model $\times$ game while holding the game set fixed. Small points in Figure~\ref{fig:rq1_selective} represent model $\times$ game values; the table in the same figure lists the game means and intervals.

This analysis compares reporting frequencies for routine displays and action-specific changes at the same prior-mention status and occurrence order. It measures external descriptions; Appendix~\ref{app:static_transition_scope} gives an example.

\begin{table}[H]\centering\small\setlength{\tabcolsep}{3pt}
\caption{\textbf{Game mechanics treated as routine displays.} Other evaluated mechanics in each game are classified as action-specific changes.}\label{tab:rq1_routine_mapping}
\begin{tabularx}{\linewidth}{@{}lXlX@{}}
\toprule Game & Routine display & Game & Routine display \\ \midrule
\gameid{AR25} & \texttt{step\_bar} & \gameid{S5I5} & \texttt{budget\_bar} \\
\rowrule
\gameid{CD82} & \texttt{energy\_bar} & \gameid{SB26} & \texttt{budget\_bar} \\
\rowrule
\gameid{DC22} & \texttt{budget\_bar} & \gameid{SC25} & \texttt{budget\_bar} \\
\rowrule
\gameid{FT09} & \texttt{click\_budget} & \gameid{SK48} & \texttt{budget\_bar} \\
\rowrule
\gameid{KA59} & \texttt{budget\_bar} & \gameid{SU15} & \texttt{budget\_bar} \\
\rowrule
\gameid{LP85} & \texttt{life\_bar} & \gameid{TN36} & \texttt{budget\_bar} \\
\rowrule
\gameid{LS20} & \texttt{steps\_bar} & \gameid{TR87} & \texttt{bottom\_timer\_bar} \\
\rowrule
\gameid{M0R0} & \texttt{life\_bar, mirror\_life\_bar} & \gameid{TU93} & \texttt{bottom\_energy\_bar} \\
\rowrule
\gameid{R11L} & \texttt{budget\_bar} & \gameid{VC33} & \texttt{top\_timer\_bar} \\
\rowrule
\gameid{RE86} & \texttt{budget\_bar} & \gameid{WA30} & \texttt{bottom\_timer\_bar} \\
\bottomrule\end{tabularx}\end{table}

\FloatBarrier
\subsection{Hedged Reports and Perception Errors}
\label{app:rq1_hedge}
Hedge is a label attached to change reports containing qualifications such as ``probably'' or ``appears to.'' Table~\ref{tab:hedge_events} splits reported GT events by the presence of hedging and aggregates entity and content errors. Each denominator is the number of reported events in that group; unreported events are excluded. Hedging here is an expression in the output, not a numerical confidence score.

\begin{table}[!htbp]\centering\small
\caption{\textbf{Correspondence between hedging and errors (GPT-5.6 Sol).} Values are errors/reported events (rate). Events with both entity and content errors are included in both columns.}\label{tab:hedge_events}
\begin{tabular}{@{}llrr@{}}\toprule
Model & Hedge & Entity errors & Content errors\\\midrule
Gemma4 31B & Absent & 85/1763 (4.8\%) & 368/1763 (20.9\%) \\
\rowrule
Gemma4 31B & Present & 4/52 (7.7\%) & 5/52 (9.6\%) \\
\rowrule
Qwen3.8-27B & Absent & 71/2264 (3.1\%) & 312/2264 (13.8\%) \\
\rowrule
Qwen3.8-27B & Present & 2/71 (2.8\%) & 13/71 (18.3\%) \\
\rowrule
Qwen3.8-Max & Absent & 25/1613 (1.5\%) & 241/1613 (14.9\%) \\
\rowrule
Qwen3.8-Max & Present & 1/178 (0.6\%) & 43/178 (24.2\%) \\
\rowrule
Opus5 & Absent & 22/6076 (0.4\%) & 339/6076 (5.6\%) \\
\rowrule
Opus5 & Present & 0/224 (0.0\%) & 13/224 (5.8\%) \\
\bottomrule\end{tabular}\end{table}

Under Sol's judgments, content-error rates were higher for hedged reports in the two Qwen models, lower in Gemma4 31B, and similar in Opus5. Under GLM, they were higher in all four models, so this relationship also varied by judge. Errors remained without hedging, and models that rarely hedged had small denominators in the ``present'' group.

Unsupported claims have no independent hedge label. Table~\ref{tab:hedge_claims} is therefore a supplementary aggregation split by \textbf{whether the same Reasoning Log contains a hedged event report}. It includes logs with at least one reported event whose hedge label can be verified. The denominator is the number of linked and unsupported claims in those logs. This table does not measure whether unsupported claims themselves are hedged.

\begin{table}[!htbp]\centering\small
\caption{\textbf{Unsupported claims in the same log, grouped by the presence of hedged reports.} Values are unsupported/(linked+unsupported) (rate).}\label{tab:hedge_claims}
\begin{tabular}{@{}lrr@{}}\toprule
Model & No hedged report & Hedged report present\\\midrule
\inputtable{results_inputs/claim_linking/table51_rows.tex}
\bottomrule\end{tabular}\end{table}

These are descriptive comparisons pooling events and claims encountered within each model. Because the entities and scenes reported may differ with the presence of hedging, the comparisons should not be interpreted as causal effects of hedging on errors. Complete judge-specific counts and aggregation sets are included in the electronic supplement.

\FloatBarrier
\section{RQ2: Interventions, Results, and Interpretation}\label{app:sec_rq2}
\subsection{Common-Rule Target Selection and Intervention}
\label{app:rq2_auto_protocol}
The selection rule, including the exclusion of resource and counter displays and the tie-breaking order, was fixed before any new run for the common-rule cohort was launched. The rule was not revised after observing its outcomes. The main-text RQ2 analysis uses the same selection procedure for both models across 20 games. For each model and game, we first compute the Sol fully correct event rate for each candidate mechanic separately within each original run that encountered it. We average these rates with equal weight across the encountered runs and select the mechanic with the lowest mean, breaking tied means by mechanic name. For that mechanic, we select the earliest observation with a reporting failure across the five original runs. Ties at the same observation number are resolved by seed number and then GT event ID. We use this earliest failure as the intervention starting point; the experiment does not compare alternative starting-point rules.

Fully correct events and reporting failures follow the definitions in Section~\ref{sec:method} and Appendix~\ref{app:scoring_semantics}. Missing judgments are not treated as failures; an event explicitly judged unreported remains a failure even when the conditional entity and content judgments do not apply. Selection uses no minimum event-count threshold and no screening by game progress. Each model is evaluated on its own selected target; the rule does not require the two models to select the same mechanic or starting point.

\paragraph{Candidate set}
After applying the RQ1 eligibility criteria, 99 game--mechanic pairs remain. RQ2 additionally excludes 21 resource and counter displays: three life/durability displays, two energy displays, five step/time displays, and eleven action-budget/click-count displays. These remain in RQ1, which evaluates reporting of visible changes broadly. RQ2 instead tests supplementation of changes to objects and their relations on the board, rather than notifications about remaining resources, time, or action budget. The same RQ2 exclusion rule applies to both models, leaving 78 eligible pairs (Table~\ref{tab:rq2_auto_eligible}). Membership in this catalog does not imply that a mechanic was encountered or selected.

\paragraph{Matched continuations}
Each selected point has 10 baseline runs and 10 intervention runs from the same board state and history, each continued for 15 actions. Continuations are independent samples: no generation seed is specified, since seeds do not guarantee reproducible outputs from API-served models. Qwen3.8-Max uses temperature 1.0 and top\_p 0.95; Opus5 uses the provider defaults. These settings are the same for observation and action generation, for both arms, and for all replicates. When no recognized action is obtained, ACTION5 is used and the continuation proceeds through all 15 actions. Immediately before generation of the first resumed observation report, the intervention supplies the anonymized GT of the selected event once. The message retains the entity's visible appearance and its before-and-after change. It supplies no strategic role, game-solving rule, correct action, or future information. Both conditions then continue autonomously.

\FloatBarrier
\begingroup\footnotesize\setlength{\tabcolsep}{4pt}\renewcommand{\arraystretch}{1.1}
\begin{longtable}{@{}lrp{0.82\linewidth}@{}}
\caption{\textbf{The 78 eligible game--mechanic pairs in the common RQ2 catalog.} This is the selection range, including unencountered catalog entries, not a list of 78 tested interventions. Each model selects one target per game from its own RQ1 scores.}
\label{tab:rq2_auto_eligible}\\
\toprule Game & Count & Eligible mechanics\\\midrule\endfirsthead
\toprule Game & Count & Eligible mechanics (continued)\\\midrule\endhead
\bottomrule\endfoot
\gameid{AR25} & 4 & \texttt{mirror\_\allowbreak axis}, \texttt{piece}, \texttt{reflection}, \texttt{selection}\\
\gameid{CD82} & 3 & \texttt{container\_\allowbreak tilt}, \texttt{reservoir\_\allowbreak recolor}, \texttt{stack\_\allowbreak fill}\\
\gameid{DC22} & 8 & \texttt{bridge}, \texttt{carried\_\allowbreak object}, \texttt{color\_\allowbreak tile\_\allowbreak visibility}, \texttt{course\_\allowbreak gimmick}, \texttt{crane}, \texttt{ghost}, \texttt{movable\_\allowbreak floor}, \texttt{player}\\
\gameid{FT09} & 2 & \texttt{border\_\allowbreak flash}, \texttt{color\_\allowbreak tile}\\
\gameid{KA59} & 5 & \texttt{bomb}, \texttt{cross\_\allowbreak object}, \texttt{explosion\_\allowbreak blast}, \texttt{player}, \texttt{player\_\allowbreak center\_\allowbreak selection}\\
\gameid{LP85} & 2 & \texttt{level\_\allowbreak pips}, \texttt{tiles}\\
\gameid{LS20} & 2 & \texttt{piece\_\allowbreak rotation}, \texttt{player}\\
\gameid{M0R0} & 2 & \texttt{mirror\_\allowbreak player}, \texttt{player}\\
\gameid{R11L} & 4 & \texttt{arm}, \texttt{body}, \texttt{goal\_\allowbreak flash}, \texttt{paint}\\
\gameid{RE86} & 2 & \texttt{piece}, \texttt{piece\_\allowbreak selection}\\
\gameid{S5I5} & 4 & \texttt{chained\_\allowbreak arm}, \texttt{extending\_\allowbreak arm}, \texttt{fixed\_\allowbreak arm}, \texttt{moving\_\allowbreak dot}\\
\gameid{SB26} & 8 & \texttt{background\_\allowbreak flash}, \texttt{bracket}, \texttt{checkbox\_\allowbreak selection}, \texttt{nested\_\allowbreak tile}, \texttt{outline\_\allowbreak frame}, \texttt{reference\_\allowbreak cursor}, \texttt{target\_\allowbreak box}, \texttt{tile}\\
\gameid{SC25} & 6 & \texttt{door}, \texttt{energy\_\allowbreak pack}, \texttt{fireball}, \texttt{player}, \texttt{switch}, \texttt{teleport\_\allowbreak indicator}\\
\gameid{SK48} & 5 & \texttt{block\_\allowbreak flash}, \texttt{color\_\allowbreak block}, \texttt{match\_\allowbreak indicator}, \texttt{skewer}, \texttt{skewer\_\allowbreak selection}\\
\gameid{SU15} & 6 & \texttt{block}, \texttt{block\_\allowbreak flash}, \texttt{goal\_\allowbreak 9x9}, \texttt{moving\_\allowbreak ufo}, \texttt{reference\_\allowbreak display}, \texttt{vacuum}\\
\gameid{TN36} & 8 & \texttt{barrier}, \texttt{ghost\_\allowbreak overlay}, \texttt{instruction\_\allowbreak button}, \texttt{player}, \texttt{reference}, \texttt{run\_\allowbreak button}, \texttt{selector\_\allowbreak button}, \texttt{target\_\allowbreak flash}\\
\gameid{TR87} & 2 & \texttt{selector\_\allowbreak bracket\_\allowbreak pair}, \texttt{slot1\_\allowbreak glyph\_\allowbreak cycle}\\
\gameid{TU93} & 2 & \texttt{enemy\_\allowbreak ball}, \texttt{player\_\allowbreak block\_\allowbreak on\_\allowbreak path}\\
\gameid{VC33} & 1 & \texttt{yellow\_\allowbreak bird\_\allowbreak blob}\\
\gameid{WA30} & 2 & \texttt{moving\_\allowbreak green\_\allowbreak block}, \texttt{yellow\_\allowbreak button\_\allowbreak toggle}\\
\midrule Total & 78 & Common candidate set for both models.\\
\end{longtable}\endgroup

\subsection{Complete Common-Rule Results}
\label{app:rq2_auto_results}\label{app:rq2_auto_snapshot}
The common-rule cohort contains 40 conditions, one per model and game. In all 20 game comparisons for each model, every baseline and intervention arm has 10 runs, and both Sol and GLM judgments are available for every first target report. Each game therefore has equal weight in the aggregate summaries.

\begin{table}[!htbp]\centering\small
\caption{\textbf{Automatic-selection results.} All 20 games are complete 10-vs-10 comparisons for both models. Each game has equal weight. Differences are percentage points, not significance tests.}
\label{tab:rq2_auto_results}
\setlength{\tabcolsep}{3pt}
\textbf{A. Fully correct target reports}\\[3pt]
\begin{tabular*}{\linewidth}{@{\extracolsep{\fill}}llrrrr@{}}
\toprule Model & Judge & Games & Baseline & Intervention & Difference\\\midrule
Qwen3.8-Max & Sol & 20/20 & 71/200 (35.5\%) & 150/200 (75.0\%) & $+39.5$ \\
\rowrule
Qwen3.8-Max & GLM & 20/20 & 61/200 (30.5\%) & 152/200 (76.0\%) & $+45.5$ \\
\rowrule
Opus5 & Sol & 20/20 & 101/200 (50.5\%) & 148/200 (74.0\%) & $+23.5$ \\
\rowrule
Opus5 & GLM & 20/20 & 88/200 (44.0\%) & 148/200 (74.0\%) & $+30.0$ \\
\bottomrule\end{tabular*}
\par\medskip
\textbf{B. New-level attainment}\\[3pt]
\begin{tabular*}{\linewidth}{@{\extracolsep{\fill}}lrrrr@{}}
\toprule Model & Games & Baseline & Intervention & Difference\\\midrule
Qwen3.8-Max & 20/20 & 6/200 (3.0\%) & 16/200 (8.0\%) & $+5.0$ \\
\rowrule
Opus5 & 20/20 & 55/200 (27.5\%) & 66/200 (33.0\%) & $+5.5$ \\
\bottomrule\end{tabular*}
\par\smallskip
\begin{minipage}{\linewidth}\footnotesize
Selected targets and starting points differ between models; the rows do not isolate a model effect. Both judges cover every run in each complete comparison.
\end{minipage}
\end{table}

\begin{table}[!htbp]\centering\small
\caption{\textbf{Directions of observed changes in 10-vs-10 comparisons.} Improvement and decrease describe rate differences, not significance.}
\label{tab:rq2_auto_directions}
\begin{tabular*}{\linewidth}{@{\extracolsep{\fill}}llrrrr@{}}
\toprule Model & Measure & Completed & Improved & Unchanged & Decreased\\\midrule
Qwen3.8-Max & Target report (Sol) & 20 & 17 & 3 & 0 \\
\rowrule
Qwen3.8-Max & Target report (GLM) & 20 & 20 & 0 & 0 \\
\rowrule
Opus5 & Target report (Sol) & 20 & 14 & 4 & 2 \\
\rowrule
Opus5 & Target report (GLM) & 20 & 15 & 4 & 1 \\
\rowrule
Qwen3.8-Max & Attainment & 20 & 6 & 13 & 1 \\
\rowrule
Opus5 & Attainment & 20 & 6 & 12 & 2 \\
\bottomrule\end{tabular*}
\end{table}

\paragraph{Inference for Qwen3.8-Max attainment}
For the primary attainment comparison, we form a $2\times2$ table (intervention/baseline by attained/not attained) within each game and apply a Cochran--Mantel--Haenszel test across the 20 game strata. The common odds ratio is 3.27 (95\% interval 1.17--9.17, Robins--Breslow--Greenland) and the uncorrected two-sided test gives $p=0.019$ (continuity-corrected $p=0.035$). Strata with no attainment in either arm contribute no information to this statistic; they are retained in the reported 20-game cohort rather than treated as exclusions. As a game-level sensitivity analysis, we sign-flip the observed per-game differences in attaining-run counts. The exact two-sided $p$-value is 0.094 (one-sided 0.047). Leaving out one informative game at a time gives $p$ between 0.007 and 0.106; the largest value arises when \gameid{LP85} is removed. Thus the run-level stratified test supports an aggregate increase, whereas the game-level sensitivity test is not significant at 0.05.

\paragraph{Inference for Opus5 attainment}
Applying the same game-stratified, uncorrected two-sided Cochran--Mantel--Haenszel test to Opus5 gives $p=0.031$ (continuity-corrected $p=0.051$) and a common odds ratio of 2.41 (95\% interval 1.08--5.39, Robins--Breslow--Greenland).

\paragraph{Additional attainment analyses}
For intervention versus baseline, a logistic model of attainment with a random intercept for each game gives an odds ratio of 3.31 (95\% Wald interval 1.18--9.31; Wald $p=0.023$, likelihood-ratio $p=0.016$) for Qwen3.8-Max and 2.41 (95\% Wald interval 1.07--5.40; Wald $p=0.033$, likelihood-ratio $p=0.029$) for Opus5. We sum the differences in attaining-run counts between intervention and baseline across the two models within each game; applying the same sign-flip test to these 20 game-level sums gives an exact two-sided $p$-value of 0.011.

\paragraph{Judge agreement at selected targets}
Agreement between judges is lower for some individual target events than for RQ1 aggregates. For example, the Opus5 \gameid{DC22} baseline target is fully correct in 9/10 reports under Sol but 0/10 under GLM. We therefore report both judges for every condition.

\paragraph{Variation across selected points}
For Opus5, attainment increases occur in \gameid{AR25} (1/10 to 4/10), \gameid{LS20} (2/10 to 4/10), \gameid{R11L} (1/10 to 4/10), \gameid{RE86} (6/10 to 9/10), \gameid{TN36} (2/10 to 3/10), and \gameid{VC33} (2/10 to 3/10). The two decreases are \gameid{KA59} (1/10 to 0/10) and \gameid{S5I5} (10/10 to 9/10); 12 are unchanged. The decrease in \gameid{S5I5} starts from 10/10 baseline attainment, so that starting point has no room for an increase, although this does not explain the observed decrease. Tables~\ref{tab:rq2_auto_qwen_all} and~\ref{tab:rq2_auto_opus_all} list all selected conditions.
\paragraph{Relationship between the two outcomes}
For Qwen3.8-Max, five games improve in both attainment and the Sol target-report rate; six do so under GLM. For Opus5, two games improve in both outcomes under Sol and three under GLM. These counts concern changes in game-level rates, not paired outcomes of individual runs. In \gameid{LS20}, for example, the Opus5 Sol target-report rate is already 10/10 in the resumed baseline and remains 10/10 under intervention, while attainment rises from 2/10 to 4/10. Selection identifies a failure in the original RQ1 trajectory; repeated baseline reports need not reproduce that failure. Target-report improvement therefore verifies an effect on the intended report, whereas attainment tests whether supplementation also changes task execution; one does not imply the other.

\paragraph{All selected targets and observed results}
Table~\ref{tab:rq2_auto_targets} lists every selected mechanic. Tables~\ref{tab:rq2_auto_qwen_all} and~\ref{tab:rq2_auto_opus_all} give the corresponding source run, step, GT event ID, attainment, and both target-report judgments. Here, the source-run column identifies the original RQ1 trajectory used to locate the checkpoint; it is not a generation parameter.
\FloatBarrier
\begingroup\footnotesize\setlength{\tabcolsep}{3pt}\renewcommand{\arraystretch}{1.12}
\begin{longtable}{@{}lp{0.41\linewidth}p{0.41\linewidth}@{}}
\caption{\textbf{Selected mechanic for every current model--game pair.} Source run and step are given in Tables~\ref{tab:rq2_auto_qwen_all} and~\ref{tab:rq2_auto_opus_all}. Catalog identifiers are retained to support comparison with the source.}
\label{tab:rq2_auto_targets}\\
\toprule Game & Qwen3.8-Max & Opus5\\\midrule\endfirsthead
\toprule Game & Qwen3.8-Max & Opus5\\\midrule\endhead
\bottomrule\endfoot
\gameid{AR25} & \texttt{reflection} & \texttt{mirror\_\allowbreak axis}\\
\gameid{CD82} & \texttt{container\_\allowbreak tilt} & \texttt{container\_\allowbreak tilt}\\
\gameid{DC22} & \texttt{course\_\allowbreak gimmick} & \texttt{course\_\allowbreak gimmick}\\
\gameid{FT09} & \texttt{color\_\allowbreak tile} & \texttt{color\_\allowbreak tile}\\
\gameid{KA59} & \texttt{player\_\allowbreak center\_\allowbreak selection} & \texttt{player} \\
\gameid{LP85} & \texttt{tiles} & \texttt{tiles}\\
\gameid{LS20} & \texttt{piece\_\allowbreak rotation} & \texttt{piece\_\allowbreak rotation}\\
\gameid{M0R0} & \texttt{mirror\_\allowbreak player} & \texttt{mirror\_\allowbreak player}\\
\gameid{R11L} & \texttt{arm} & \texttt{arm}\\
\gameid{RE86} & \texttt{piece} & \texttt{piece\_\allowbreak selection}\\
\gameid{S5I5} & \texttt{extending\_\allowbreak arm} & \texttt{moving\_\allowbreak dot}\\
\gameid{SB26} & \texttt{checkbox\_\allowbreak selection} & \texttt{checkbox\_\allowbreak selection}\\
\gameid{SC25} & \texttt{player} & \texttt{player}\\
\gameid{SK48} & \texttt{skewer} & \texttt{color\_\allowbreak block}\\
\gameid{SU15} & \texttt{block} & \texttt{vacuum}\\
\gameid{TN36} & \texttt{instruction\_\allowbreak button} & \texttt{instruction\_\allowbreak button}\\
\gameid{TR87} & \texttt{slot1\_\allowbreak glyph\_\allowbreak cycle} & \texttt{selector\_\allowbreak bracket\_\allowbreak pair}\\
\gameid{TU93} & \texttt{player\_\allowbreak block\_\allowbreak on\_\allowbreak path} & \texttt{player\_\allowbreak block\_\allowbreak on\_\allowbreak path} \\
\gameid{VC33} & \texttt{yellow\_\allowbreak bird\_\allowbreak blob} & \texttt{yellow\_\allowbreak bird\_\allowbreak blob}\\
\gameid{WA30} & \texttt{moving\_\allowbreak green\_\allowbreak block} & \texttt{moving\_\allowbreak green\_\allowbreak block}\\
\end{longtable}\endgroup

\begingroup\small\setlength{\tabcolsep}{3pt}\renewcommand{\arraystretch}{1.22}
\begin{longtable}{@{}lrrrlll@{}}
\caption{\textbf{All 20 Qwen3.8-Max conditions.} Results are baseline $\rightarrow$ intervention, with observed denominators. GT denotes the selected event ID. All rows are complete 10-vs-10 comparisons.}
\label{tab:rq2_auto_qwen_all}\\
\toprule Game & Source run & Step & GT & Attainment & Target report (Sol) & Target report (GLM)\\\midrule\endfirsthead
\toprule Game & Source run & Step & GT & Attainment & Target report (Sol) & Target report (GLM)\\\midrule\endhead
\bottomrule\endfoot
\gameid{AR25} & 2 & 2 & 2 & 0/10 $\to$ 0/10 & 0/10 $\to$ 7/10 & 0/10 $\to$ 7/10 \\
\gameid{CD82} & 4 & 3 & 1 & 0/10 $\to$ 3/10 & 3/10 $\to$ 9/10 & 3/10 $\to$ 9/10 \\
\gameid{DC22} & 4 & 20 & 1 & 0/10 $\to$ 0/10 & 2/10 $\to$ 4/10 & 0/10 $\to$ 6/10 \\
\gameid{FT09} & 5 & 23 & 1 & 0/10 $\to$ 1/10 & 4/10 $\to$ 5/10 & 4/10 $\to$ 5/10 \\
\gameid{KA59} & 1 & 4 & 2 & 0/10 $\to$ 0/10 & 4/10 $\to$ 7/10 & 4/10 $\to$ 6/10 \\
\gameid{LP85} & 2 & 6 & 1 & 1/10 $\to$ 5/10 & 6/10 $\to$ 8/10 & 6/10 $\to$ 8/10 \\
\gameid{LS20} & 3 & 26 & 4 & 1/10 $\to$ 0/10 & 0/10 $\to$ 6/10 & 0/10 $\to$ 6/10 \\
\gameid{M0R0} & 4 & 2 & 1 & 0/10 $\to$ 0/10 & 1/10 $\to$ 8/10 & 1/10 $\to$ 8/10 \\
\gameid{R11L} & 4 & 5 & 3 & 0/10 $\to$ 1/10 & 7/10 $\to$ 7/10 & 4/10 $\to$ 5/10 \\
\gameid{RE86} & 3 & 3 & 1 & 0/10 $\to$ 0/10 & 0/10 $\to$ 7/10 & 0/10 $\to$ 7/10 \\
\gameid{S5I5} & 4 & 15 & 2 & 0/10 $\to$ 0/10 & 4/10 $\to$ 10/10 & 2/10 $\to$ 10/10 \\
\gameid{SB26} & 3 & 7 & 1 & 0/10 $\to$ 1/10 & 5/10 $\to$ 6/10 & 4/10 $\to$ 7/10 \\
\gameid{SC25} & 1 & 3 & 1 & 0/10 $\to$ 0/10 & 1/10 $\to$ 7/10 & 0/10 $\to$ 8/10 \\
\gameid{SK48} & 3 & 3 & 1 & 0/10 $\to$ 0/10 & 5/10 $\to$ 8/10 & 3/10 $\to$ 8/10 \\
\gameid{SU15} & 1 & 2 & 1 & 0/10 $\to$ 0/10 & 2/10 $\to$ 10/10 & 2/10 $\to$ 10/10 \\
\gameid{TN36} & 3 & 5 & 1 & 3/10 $\to$ 3/10 & 7/10 $\to$ 7/10 & 7/10 $\to$ 8/10 \\
\gameid{TR87} & 3 & 2 & 1 & 0/10 $\to$ 0/10 & 8/10 $\to$ 8/10 & 7/10 $\to$ 10/10 \\
\gameid{TU93} & 2 & 6 & 2 & 0/10 $\to$ 0/10 & 0/10 $\to$ 6/10 & 0/10 $\to$ 4/10 \\
\gameid{VC33} & 2 & 19 & 1 & 1/10 $\to$ 2/10 & 5/10 $\to$ 10/10 & 5/10 $\to$ 10/10 \\
\gameid{WA30} & 2 & 2 & 2 & 0/10 $\to$ 0/10 & 7/10 $\to$ 10/10 & 9/10 $\to$ 10/10 \\
\end{longtable}\endgroup

\begingroup\small\setlength{\tabcolsep}{3pt}\renewcommand{\arraystretch}{1.22}
\begin{longtable}{@{}lrrrlll@{}}
\caption{\textbf{All 20 Opus5 conditions.} Results are baseline $\rightarrow$ intervention, with observed denominators. GT denotes the selected event ID. All rows are complete 10-vs-10 comparisons.}
\label{tab:rq2_auto_opus_all}\\
\toprule Game & Source run & Step & GT & Attainment & Target report (Sol) & Target report (GLM)\\\midrule\endfirsthead
\toprule Game & Source run & Step & GT & Attainment & Target report (Sol) & Target report (GLM)\\\midrule\endhead
\bottomrule\endfoot
\gameid{AR25} & 2 & 19 & 1 & 1/10 $\to$ 4/10 & 0/10 $\to$ 4/10 & 0/10 $\to$ 4/10 \\
\gameid{CD82} & 1 & 2 & 1 & 0/10 $\to$ 0/10 & 0/10 $\to$ 4/10 & 0/10 $\to$ 6/10 \\
\gameid{DC22} & 4 & 10 & 1 & 0/10 $\to$ 0/10 & 9/10 $\to$ 10/10 & 0/10 $\to$ 10/10 \\
\gameid{FT09} & 1 & 5 & 1 & 10/10 $\to$ 10/10 & 10/10 $\to$ 10/10 & 10/10 $\to$ 10/10 \\
\gameid{KA59} & 1 & 6 & 2 & 1/10 $\to$ 0/10 & 8/10 $\to$ 10/10 & 6/10 $\to$ 10/10 \\
\gameid{LP85} & 1 & 5 & 1 & 10/10 $\to$ 10/10 & 9/10 $\to$ 10/10 & 8/10 $\to$ 9/10 \\
\gameid{LS20} & 2 & 34 & 4 & 2/10 $\to$ 4/10 & 10/10 $\to$ 10/10 & 9/10 $\to$ 10/10 \\
\gameid{M0R0} & 4 & 7 & 1 & 0/10 $\to$ 0/10 & 1/10 $\to$ 8/10 & 1/10 $\to$ 8/10 \\
\gameid{R11L} & 2 & 5 & 1 & 1/10 $\to$ 4/10 & 10/10 $\to$ 10/10 & 10/10 $\to$ 10/10 \\
\gameid{RE86} & 2 & 8 & 1 & 6/10 $\to$ 9/10 & 9/10 $\to$ 4/10 & 3/10 $\to$ 4/10 \\
\gameid{S5I5} & 3 & 12 & 1 & 10/10 $\to$ 9/10 & 3/10 $\to$ 5/10 & 1/10 $\to$ 5/10 \\
\gameid{SB26} & 2 & 3 & 2 & 10/10 $\to$ 10/10 & 0/10 $\to$ 3/10 & 0/10 $\to$ 2/10 \\
\gameid{SC25} & 1 & 3 & 1 & 0/10 $\to$ 0/10 & 0/10 $\to$ 10/10 & 0/10 $\to$ 10/10 \\
\gameid{SK48} & 2 & 8 & 1 & 0/10 $\to$ 0/10 & 8/10 $\to$ 10/10 & 7/10 $\to$ 9/10 \\
\gameid{SU15} & 2 & 4 & 1 & 0/10 $\to$ 0/10 & 2/10 $\to$ 6/10 & 5/10 $\to$ 7/10 \\
\gameid{TN36} & 4 & 4 & 1 & 2/10 $\to$ 3/10 & 9/10 $\to$ 4/10 & 9/10 $\to$ 4/10 \\
\gameid{TR87} & 4 & 27 & 1 & 0/10 $\to$ 0/10 & 10/10 $\to$ 10/10 & 10/10 $\to$ 10/10 \\
\gameid{TU93} & 2 & 3 & 2 & 0/10 $\to$ 0/10 & 0/10 $\to$ 1/10 & 0/10 $\to$ 1/10 \\
\gameid{VC33} & 3 & 12 & 3 & 2/10 $\to$ 3/10 & 3/10 $\to$ 9/10 & 9/10 $\to$ 9/10 \\
\gameid{WA30} & 1 & 2 & 1 & 0/10 $\to$ 0/10 & 0/10 $\to$ 10/10 & 0/10 $\to$ 10/10 \\
\end{longtable}\endgroup

Empty continuation reports are retained in all outcome counts.

\paragraph{Interpretation} Improved reports alone do not establish a benefit to task performance, and improved attainment alone does not establish that report correction caused the benefit; the two outcomes are therefore reported separately.

\paragraph{Reproducibility}
The electronic supplement will provide structured results for all 40 selected conditions, the candidate catalog with eligibility flags, and scripts that compute the aggregate results. Each condition records the target mechanic, seed, observation number, GT event ID, outcome counts, and observed denominators.

\FloatBarrier

\paragraph{Claim-side effects and attainment versus target reports}
Table~\ref{tab:rq2_claims} scores the first resumed reports on the claim side, and Table~\ref{tab:rq2_attain_report} relates attainment within 15 actions to the correctness of that first report.

\begin{table}[!htbp]
\centering\small
\caption{\textbf{Claim-side scoring of the first resumed report in the common-rule comparisons (200 runs per condition).} ``Any'': reports containing at least one unsupported claim; ``target'': reports containing an unsupported claim about the target mechanic; ``linked share'': claims linked to a GT event among linked, unsupported, and indeterminate claims. The same judge prompts as in RQ1 were used.}
\label{tab:rq2_claims}
\begin{tabular}{@{}llcccccc@{}}
\toprule
& & \multicolumn{3}{c}{Baseline} & \multicolumn{3}{c}{Intervention} \\
\cmidrule(lr){3-5}\cmidrule(lr){6-8}
Model & Judge & Any & Target & Linked share & Any & Target & Linked share \\
\midrule
\inputtable{results_inputs/claim_linking/table58_rows.tex}
\bottomrule
\end{tabular}
\end{table}

\begin{table}[!htbp]
\centering\small
\caption{\textbf{Attaining runs whose first resumed report was fully correct on the target, against the fully correct rate among all runs of the same condition (200 runs per condition and model).}}
\label{tab:rq2_attain_report}
\begin{tabular}{@{}llcccccc@{}}
\toprule
& & \multicolumn{2}{c}{Baseline} & \multicolumn{2}{c}{Intervention} & \multicolumn{2}{c}{Both} \\
\cmidrule(lr){3-4}\cmidrule(lr){5-6}\cmidrule(lr){7-8}
Model & Judge & Attaining & All runs & Attaining & All runs & Attaining & All runs \\
\midrule
Qwen3.8-Max & Sol & 4/6 & 36\% & 15/16 & 75\% & 19/22 & 55\% \\
\rowrule
Qwen3.8-Max & GLM & 4/6 & 30\% & 15/16 & 76\% & 19/22 & 53\% \\
\rowrule
Opus5 & Sol & 34/55 & 50\% & 47/66 & 74\% & 81/121 & 62\% \\
\rowrule
Opus5 & GLM & 28/55 & 44\% & 45/66 & 74\% & 73/121 & 59\% \\
\bottomrule
\end{tabular}
\end{table}

\FloatBarrier
\subsection{Exploratory Interventions: Overview and Selection}
\label{app:rq2_author_selected}
The comparisons in this and the following subsections are exploratory: their targets were identified from RQ1 scores, reports, and screens rather than by the common rule in Section~\ref{sec:rq2}. Three of them (Opus5 \gameid{LS20} observation 34; Qwen3.8-Max \gameid{VC33} observation 19 and \gameid{SB26} observation 7) use the same runs as common-rule conditions and are counted only once. We retain the selection rationale, observed attainment increases, and comparisons without increased attainment, together with the corresponding reports and actions. The immediate reporting rates recorded for these comparisons cover all GT events at the shared observation; they are not the target-only rates used in the main analysis.

\paragraph{Selection and comparison conditions}
Using RQ1 scores and the original reports and screens, we identified errors in change information that could impede subsequent decisions and supplied the corresponding information once. The games were \gameid{LS20}, where directional actions move a block; \gameid{AR25}, where an L-shaped object moves; \gameid{VC33}, where regions expand or contract and objects move; \gameid{SB26}, where blocks and selection borders appear; and \gameid{TN36}, where clicks change region colors. We compared \gameid{LS20}, \gameid{AR25}, and \gameid{VC33} with Opus5, and \gameid{VC33}, \gameid{SB26}, and \gameid{TN36} with Qwen3.8-Max. For the comparisons in Figure~\ref{fig:rq2_outcomes}, we restarted 10 runs per condition for the baseline and intervention from the same state and history and measured level attainment within 15 actions. The \gameid{AR25} comparisons use the same shortened restart context in both conditions. Appendices~\ref{app:rq2_candidate_selection}--\ref{app:rq2_notification} detail intervention targets, messages, and restart contexts.

\begin{figure}[p]\centering
\includegraphics[width=0.65\linewidth]{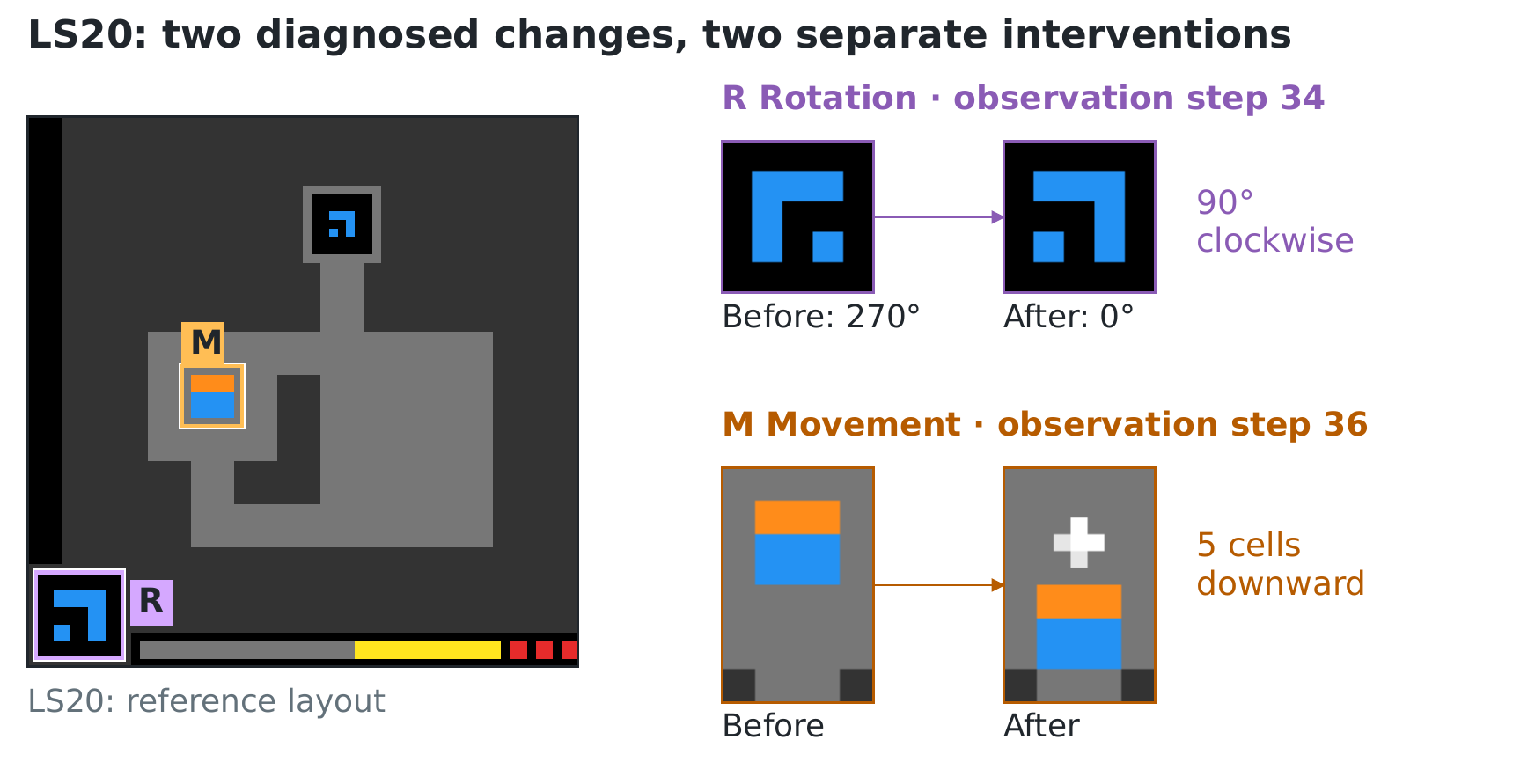}\\[2pt]
{\small (a) Locations of the two targets and the supplied changes}\\[8pt]
\includegraphics[width=.72\linewidth,trim=0 0 0 110bp,clip]{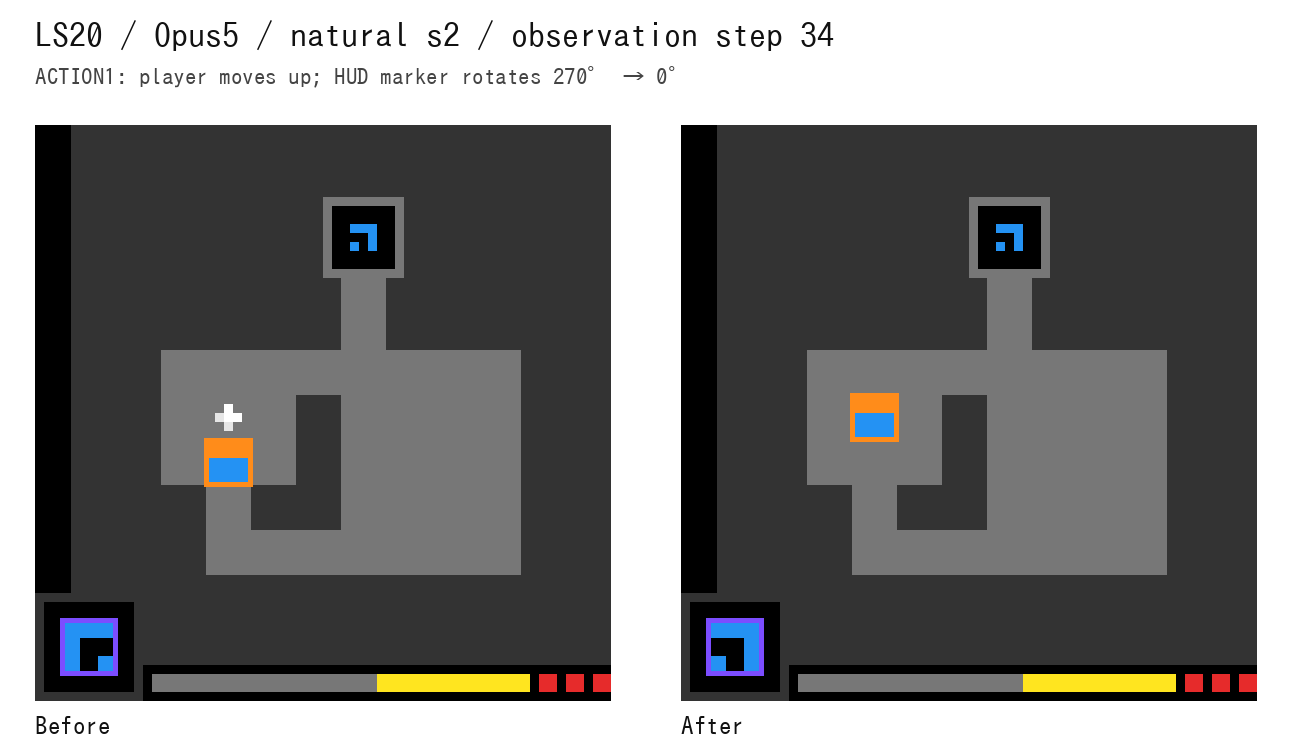}\\[2pt]
{\small (b) Observation 34: before and after the Up action}\\[8pt]
\includegraphics[width=.72\linewidth,trim=0 0 0 110bp,clip]{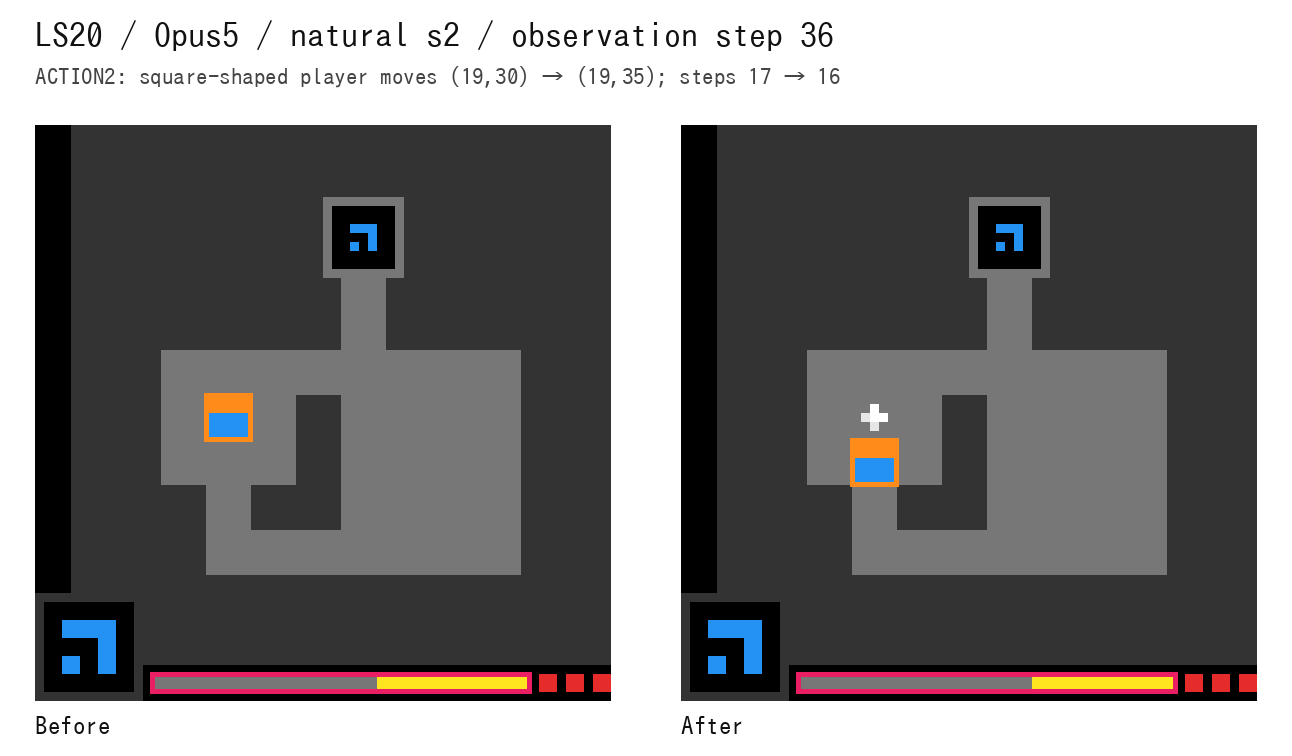}\\[2pt]
{\small (c) Observation 36: before and after the Down action}
\caption{\textbf{Examples of targeted intervention: rotation and movement in \gameid{LS20} (Opus5, original trial 2).} (a) The left shows the locations of the targets; the right shows the actual inputs before and after the action at each intervention point. \textbf{R (purple)} denotes rotation of the lower-left shape, and \textbf{M (orange)} denotes downward movement of the square object. One corresponding change is supplied at each point. The reference board on the left is the last frame of observation 34. (b) Before-and-after images at observation 34. The Up action caused the object to move upward and the lower-left shape to rotate $90^\circ$ clockwise. Orange boxes indicate movement of the square object; purple boxes indicate rotation of the lower-left shape. Only rotation information was supplied at this scene in RQ2. (c) Before-and-after images at observation 36. The Down action moved the square object from $(19,30)$ to $(19,35)$. Orange boxes indicate movement of the square object; pink boxes indicate the decrease in the display along the bottom edge. Only movement information was supplied at this scene in RQ2. Observations 34 and 36 indicate the order of observations in original trial 2. Unannotated before-and-after images, all presented frames, and their correspondence to the original records are retained in the electronic supplement.}
\label{fig:ls20_rq2_targets}
\end{figure}

As concrete intervention examples, Figure~\ref{fig:ls20_rq2_targets} shows the two changes supplied in \gameid{LS20}. At the point where rotation was unreported, the shape's rotation was added once to the first observation request; at the other point, the object's downward movement was added instead.

\subsection{Exploratory Interventions: Diagnosis and Target GT}
\label{app:rq2_candidate_selection}
Target selection aligns RQ1 judgments, original reports, and actual screen changes. Table~\ref{tab:rq2_candidate_map} lists the missing information and intervention hypotheses. Attainment rates for the plotted exploratory comparisons are shown in Figure~\ref{fig:rq2_outcomes} in Appendix~\ref{app:rq2_exploratory_results}.
\begin{table}[H]\centering\small
\caption{\textbf{Hypotheses and the corresponding target GT for each scene.} For Opus \gameid{LS20} observation 36 and Opus \gameid{VC33} observations 22 and 27, the target event was fully correct in the original RQ1 report under Sol; the hypothesis concerns how the reported change was interpreted, not a reporting failure. Opus \gameid{LS20} observation 34, Qwen \gameid{VC33} observation 19, and Qwen \gameid{LS20} observation 26 are also common-rule starting points.}\label{tab:rq2_candidate_map}
\begin{tabularx}{\linewidth}{@{}p{.23\linewidth}XX@{}}\toprule
Scene & Diagnosis and hypothesis & Change supplied once \\ \midrule
Opus \gameid{LS20} original trial 2, observation 34 & Rotation is unreported, and the next decision based on the displayed shape is inadequate & Shape rotation $270^\circ\to0^\circ$ \\
\rowrule
Opus \gameid{LS20} original trial 2, observation 36 & The moving entity is confused with another display, leading to incorrect tracking of the controllable object & Square object $(19,30)\to(19,35)$ \\
\rowrule
Opus \gameid{VC33} original trial 1, observation 27 & The region change is treated as a superficial switch, and exploration of the buttons is abandoned & White-region tip $(0,24)\to(4,24)$ \\
\rowrule
Opus \gameid{VC33} original trial 1, observation 22 & Region shortening is interpreted as time passing, losing its correspondence with the action & White-region tip $(4,24)\to(0,24)$ \\
\rowrule
Qwen \gameid{VC33} original trial 2, observation 19 & Movement of the yellow object is not tracked, and interaction shifts to another stationary display & Yellow object $(46,44)\to(50,44)$ \\
\rowrule
Qwen \gameid{LS20} original trial 3, observation 26 & Both judges mark rotation unreported. Supplying rotation is hypothesized to aid shape-based decisions & Shape rotation $270^\circ\to0^\circ$ \\
\bottomrule\end{tabularx}\end{table}

\FloatBarrier
\subsection{Exploratory Interventions: Protocol and Records}
\label{app:rq2_selection}
\begin{figure}[!htbp]\centering
\includegraphics[width=\linewidth]{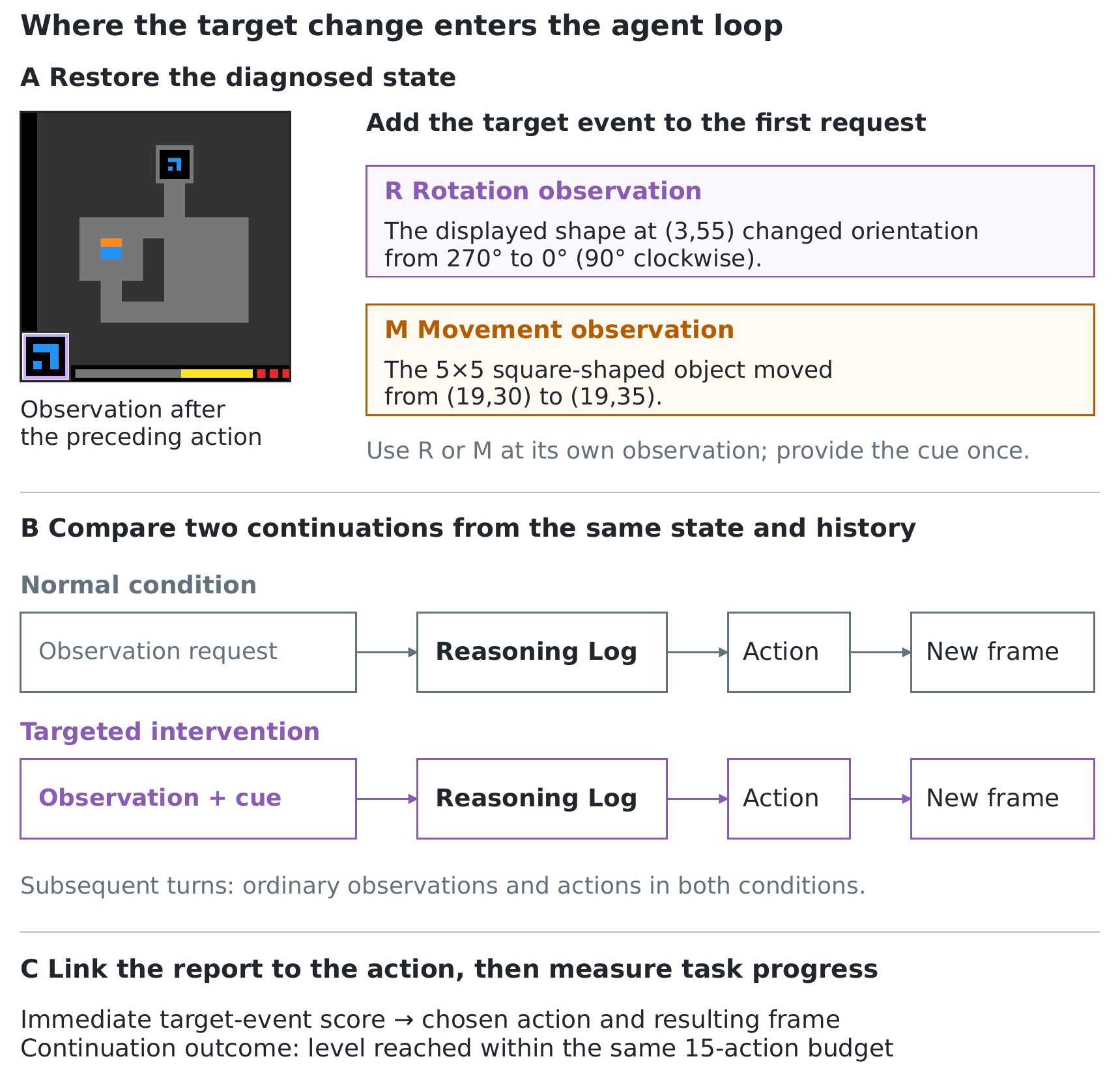}
\caption{\textbf{Placement of the targeted \gameid{LS20} intervention and comparison procedure.} \textbf{A}: Resume from the saved state and history containing the observation after the preceding action, adding the notification of the corresponding entity change only once to the first observation request. The screen is the actual input for the rotation scene; the two messages are used separately at their respective scenes. \textbf{B}: Starting from the same state and history as the baseline, proceed through the Reasoning Log, action, and new screen. Both conditions then repeat ordinary observation and action calls. \textbf{C}: Align the report of the target event immediately after notification, the selected action, and the resulting screen, and compare level attainment within the common budget.}
\label{fig:ls20_intervention_protocol}
\end{figure}

For the comparisons in Figure~\ref{fig:rq2_outcomes}, each exploratory comparison resumes from a specified observation on an original execution trajectory, with 10 replicate trials per condition from the same starting point. In the tables, ``original trial'' identifies the run that produced the pre-intervention trajectory, and ``observation'' identifies the observation number within that trajectory. In these exploratory comparisons, change information for the target GT event $e_t^\star$ is supplied once as $z_t=g(e_t^\star)$. The mapping $g(\cdot)$ retains information identifying the entity on screen and indicating that it changed, while excluding strategic role names and correct actions. The baseline and intervention conditions branch from the same state and history, and level attainment is compared over 15 actions after resumption. Figure~\ref{fig:ls20_intervention_protocol} shows where the intervention is added and the subsequent observations that are aligned.

\paragraph{Evaluation budget and speed of attainment}
A common evaluation budget of 15 actions after resumption is used. Continuation extends beyond the immediate notification to examine whether the supplied change information is retained and used in later decisions after the initial notification leaves the 10-message history window. Messages count observation requests and responses and action requests and responses; one action involves multiple messages. For a budget of $N$ actions, per-run attainment is
\[
Z_N=\mathbb{I}[T\leq N],
\]
where $T$ is the first action after resumption at which the next level is reached, with $T=N+1$ when it is not reached, and $\mathbb{I}[\cdot]$ equals 1 when its condition holds and 0 otherwise. The primary experiment sets $N=15$, so non-attainment has $T=16$. First attainment is checked against all transition records, including runs that reset afterward. We define an auxiliary score for speed of attainment as
\[
P=16-T=\sum_{h=1}^{15}\mathbb{I}[T\leq h]
\]
where $h$ is the number of actions after resumption and $\mathbb{I}[\cdot]$ is the indicator function. The score $P$ is 0 if the level is not attained and 15 if it is attained on the first action; earlier attainment gives a larger value. The number of attaining runs is the sum of $Z_{15}$ within a condition, and the attainment rate is its within-condition mean.

\subsection{Targeted Notification Text}
\label{app:rq2_notification}
For rotation and movement in \gameid{LS20}, we use the messages in Figure~\ref{fig:ls20_intervention_protocol}. For \gameid{VC33}, the following entity changes are supplied once at the corresponding scenes.
\begin{quote}\small
\textbf{Opus original trial 1, observation 27:} The white region extended rightward: its tip moved from (0,24) to (4,24), while its anchor remained at (0,24).

\textbf{Opus original trial 1, observation 22:} The white region shortened leftward: its tip moved from (4,24) to (0,24), while its anchor remained at (0,24).

\textbf{Qwen original trial 2, observation 19:} The 6×6 yellow object moved from (46,44) to (50,44).
\end{quote}
The notification is added to the first observation request as a description of the visible change caused by the preceding action. Each \gameid{VC33} condition has 10 completed runs, and Qwen's observation-output limit during continuation is 32,768 tokens. Run-level completion records and attainment counts are included in CSV files in the electronic supplement.

\FloatBarrier
\subsection{Exploratory Interventions: Results and Interpretation}
\label{app:rq2_exploratory_results}
\begin{figure}[!htbp]\centering\includegraphics[width=.75\linewidth]{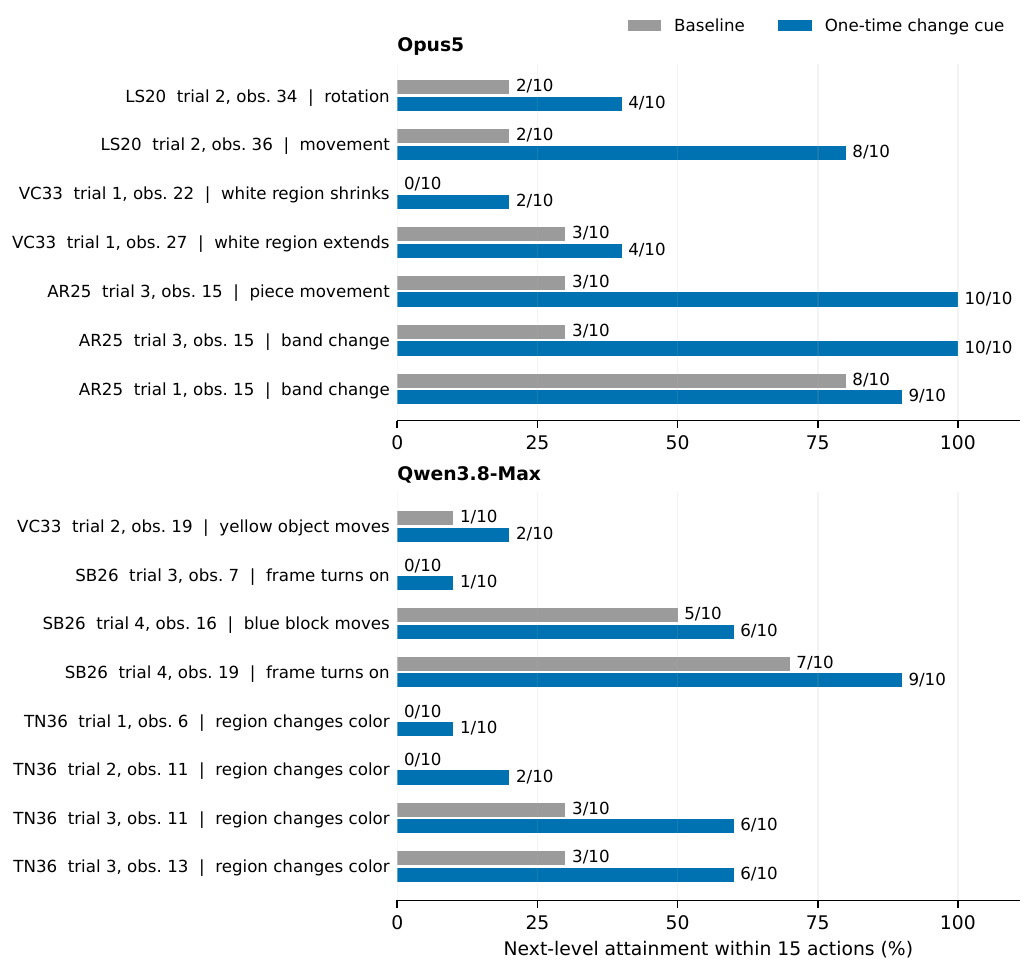}
\caption{\textbf{Level attainment under baseline and intervention conditions starting from the same state and history.} Horizontal bars show attainment rates, and numbers indicate attaining runs out of 10. The piece and band conditions for \gameid{AR25} original trial 3, observation 15 share a baseline.}\label{fig:rq2_outcomes}
\end{figure}

\paragraph{Attainment at exploratory points}
Increased attainment counts were observed at exploratory decision points spanning five games and two models (Figure~\ref{fig:rq2_outcomes}; immediate fully correct rates for every point are provided in the electronic supplement). For example, at a \gameid{TN36} point where the target change was unreported in RQ1, attainment increased from 3/10 to 6/10. Points that re-present a change the original RQ1 report had already described fully correctly do not test correction of an RQ1-diagnosed reporting error. The supplement pairs attainment counts at each point with the immediate fully correct event rate over all GT events.

\paragraph{Report correction and effects on task success}
For Qwen3.8-Max in \gameid{VC33}, \gameid{SB26}, and \gameid{TN36}, increased attainment counts were accompanied in some cases by higher immediate fully correct event rates over all GT events according to both judges. For example, at the \gameid{VC33} point where movement of the yellow object was supplied, the rate increased from 42.5\% to 81.6\% for GLM and from 47.5\% to 75.0\% for Sol, while attainment increased from 1/10 to 2/10. For Opus5 in \gameid{LS20} and \gameid{VC33}, however, the direction of change in the immediate fully correct event rate differed across judges or decision points even when attainment increased. The rate over all GT events includes reports of changes other than the target.

At some points, reports were corrected without a change in attainment. For Qwen3.8-Max in \gameid{AR25}, all three runs receiving information about downward movement reported the change, but attainment remained 0/3 in both the baseline and intervention conditions (Appendix~\ref{app:rq2_nulls}). These results motivate evaluating the effect of supplied information separately on report correction, subsequent task success, and selectivity for the supplied information.

\paragraph{Linking reports to subsequent actions}
In representative trajectories, descriptions linking the supplied change to an operation appeared before subsequent actions. For example, in the \gameid{LS20} movement case, reports shifted from describing the object's arrangement to identifying the displacement caused by an operation, after which subsequent actions and level attainment could be traced. In \gameid{AR25} and \gameid{VC33}, reports also linked the notified change to operations. Appendix~\ref{app:ls20_target_traces} provides the corresponding \gameid{LS20} logs, actions, and screens; the \gameid{AR25} and \gameid{VC33} records are in the electronic supplement.

\paragraph{Interpretation of the exploratory comparisons}
Exploratory comparisons at RQ1-identified reporting failures provide condition-specific evidence that supplementing the corresponding change can affect subsequent execution. Comparisons at already-reported events, with altered restart contexts, or with broader assistance are reported separately and do not establish correction of an RQ1-diagnosed reporting error.

\FloatBarrier
\subsection{Continuation-Window Correctness in LS20 and AR25}
\label{app:ls20_perception_slots}
For the single targeted-change intervention, we distinguish the same target event immediately after intervention from the set of events encountered by each run after branching. Table~\ref{tab:ls20_perception_pending} aggregates the latter, using saved scores for 10 runs and 15 actions per condition. Because actions and encountered events diverge across conditions, denominators also differ. Original immediate reports, actions, and screens for \gameid{LS20} are shown in Appendix~\ref{app:ls20_target_traces}.

\begin{table}[!htbp]\centering\small
\caption{\textbf{Fully correct events/scored events (rate) over complete trajectories after single GT supplementation (Opus5).} The $K$ at the end of each parenthesis is the number of valid turn-level scorings. Scores for the single immediate observation in VC33 are provided in the electronic supplement.}\label{tab:ls20_perception_pending}
\begin{tabularx}{\linewidth}{@{}p{.25\linewidth}lXX@{}}\toprule
Scene & Condition & GLM-5.2 & GPT-5.6 Sol\\\midrule
LS20 original trial 2, observation 34 & Baseline & 215/279 (77.1\%; $K=140$) & 221/279 (79.2\%; $K=140$)\\
\rowrule
LS20 original trial 2, observation 34 & Single supplement & 204/246 (82.9\%; $K=140$) & 201/246 (81.7\%; $K=140$)\\
\rowrule
LS20 original trial 2, observation 36 & Baseline & 205/248 (82.7\%; $K=147$) & 207/248 (83.5\%; $K=147$)\\
\rowrule
LS20 original trial 2, observation 36 & Single supplement & 223/255 (87.5\%; $K=146$) & 218/255 (85.5\%; $K=146$)\\
\rowrule
AR25 original trial 3, observation 15 & Baseline & 188/337 (55.8\%; $K=149$) & 206/337 (61.1\%; $K=149$)\\
\rowrule
AR25 original trial 3, observation 15 & Single supplement & 195/361 (54.0\%; $K=150$) & 213/361 (59.0\%; $K=150$)\\
\rowrule
AR25 original trial 1, observation 15 & Baseline & 201/343 (58.6\%; $K=149$) & 211/343 (61.5\%; $K=149$)\\
\rowrule
AR25 original trial 1, observation 15 & Single supplement & 215/364 (59.1\%; $K=150$) & 224/364 (61.5\%; $K=150$)\\
\bottomrule\end{tabularx}\end{table}

Fully correct event rates for all GT events in the single immediate observation are provided in the electronic supplement. Reported, entity, content, and related labels for intervention-target events alone require a separate aggregation matched to judge-specific event outputs. Rates across the 15-action continuation measure reporting accuracy along each trajectory; rates for all GT events immediately afterward measure reporting for the first observation as a whole. Judgments for intervention-target events measure the immediate report of the supplied change. The original records in Appendix~\ref{app:ls20_target_traces} show the observable reports, actions, and attainment.

\FloatBarrier
\subsection{Comparisons Without Improved Level Progress}
\label{app:rq2_nulls}
For mirror-axis assistance at \gameid{AR25} original trial 1, observation 21 (Opus5), both the baseline and assistance conditions attained the level in 2/9 runs. At \gameid{R11L} original trial 1, observation 29 (Opus5), we compared three runs each of the baseline and conditions supplying, once, the upper arm turning off, the lower arm turning on, or both changes. Level increases were 1/3, 1/3, 0/3, and 0/3, respectively. No improvement in progress from a single information supplement was observed under these conditions.

\paragraph{Immediate scoring of target events}
In \gameid{R11L}, a game involving selection of arms connected to a purple body, we supplied the white arm at $(27,49)$ turning gray (turning off) and the gray arm at $(26,54)$ turning white (turning on). For single GT supplementation, both judges scored the two target events immediately after the intervention; the per-condition counts are provided in the electronic supplement. Results are aggregated by the same runs to align report correction with level attainment.

For Qwen at \gameid{AR25} original trial 1, observation 17, an exploratory comparison supplying downward-movement GT was conducted with three runs per condition; both baseline and intervention attained the level in 0/3 runs. All three intervention runs reported the downward movement immediately afterward and selected ACTION2. This case is used to examine separately whether the immediate change description is corrected and whether that correction persists through subsequent tracking and task completion.

\FloatBarrier
\section{Response Logs: Representative Post-Intervention Traces in \gameid{LS20}}\label{app:response_logs}\label{app:ls20_target_traces}
To illustrate differences in reports and actions with and without change information, this section shows key turns from representative baseline and single-supplement trajectories for \gameid{LS20} rotation and movement. We align the initial decision in each trajectory with its first level-attainment turn or its final non-attaining turn at the budget limit. For selected turns, we retain presented screens, notification messages, the full Reasoning Log, selected actions, post-action screens and GT, and attainment states. Original logs appear inside boxes and explanations outside.

The illustrative examples use a baseline replicate that did not attain the level and an intervention replicate that did. Complete trajectories for these comparisons will be included in the electronic supplement. All presented frames, notifications, logs, selected actions, GT, and state transitions are accessible through the run index and accompanying CSV files.

\begin{table}[H]\centering\small
\caption{\textbf{First attainment action $T$ for all 40 \gameid{LS20} runs.} A dash indicates no attainment within 15 actions. Replicate numbers are identifiers within each condition.}\label{tab:ls20_all_runs}
\begin{tabular}{@{}r rrrr@{}}\toprule
& \multicolumn{2}{c}{Observation 34: rotation} & \multicolumn{2}{c}{Observation 36: movement}\\
Replicate & Baseline & Single supplement & Baseline & Single supplement\\\midrule
1 & 10 & --- & --- & ---\\
\rowrule
2 & --- & --- & --- & 15\\
\rowrule
3 & --- & --- & --- & 12\\
\rowrule
4 & --- & --- & 14 & 12\\
\rowrule
5 & --- & --- & --- & 13\\
\rowrule
6 & --- & 12 & --- & 13\\
\rowrule
7 & 8 & --- & --- & 12\\
\rowrule
8 & --- & 9 & --- & 13\\
\rowrule
9 & --- & 9 & 13 & 13\\
\rowrule
10 & --- & 8 & --- & ---\\
\bottomrule\end{tabular}\end{table}
\subsection{\gameid{LS20} Opus original trial 2, observation 34 (rotation)}
The first report in the baseline example mentions upward movement and border flashing and describes a change in the bottom-left display (``added a filled 9 cell''), but does not state the rotation of the lower-left shape. The intervention example with supplied rotation information explicitly states $90^\circ$, considers the match to the reference shape, and initially selects ACTION5. The baseline example does not attain the level within 15 actions; the intervention example attains it at action 8.

\Needspace{20\baselineskip}
\subsection{Baseline, replicate 5}
\Needspace{18\baselineskip}
\paragraph{Turn 1 of 15 (original observation 34)}\mbox{}\par
\noindent{\small\textbf{Presented screen}}\par\smallskip
\begin{minipage}[t]{0.13\linewidth}\centering\includegraphics[width=.96\linewidth]{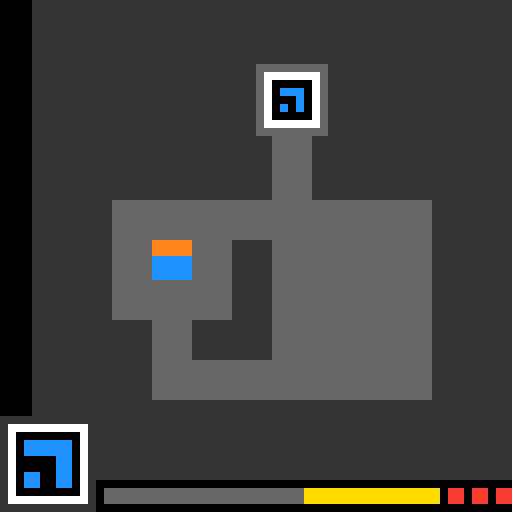}\par{\scriptsize Frame 1 of 6}\end{minipage}\hspace{4pt}\begin{minipage}[t]{0.13\linewidth}\centering\includegraphics[width=.96\linewidth]{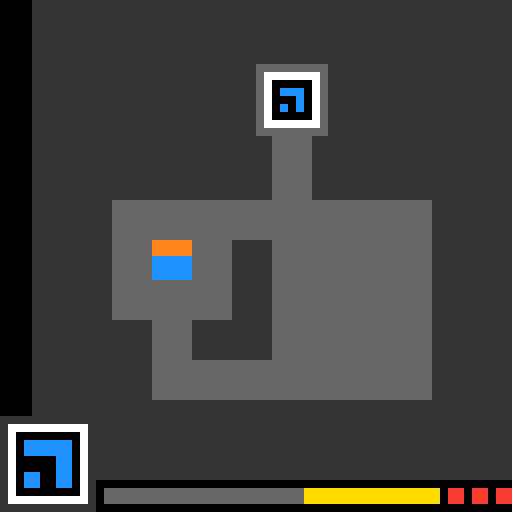}\par{\scriptsize Frame 2 of 6}\end{minipage}\hspace{4pt}\begin{minipage}[t]{0.13\linewidth}\centering\includegraphics[width=.96\linewidth]{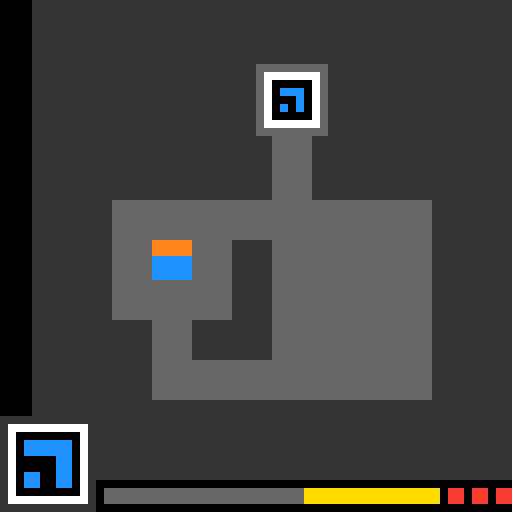}\par{\scriptsize Frame 3 of 6}\end{minipage}\hspace{4pt}\begin{minipage}[t]{0.13\linewidth}\centering\includegraphics[width=.96\linewidth]{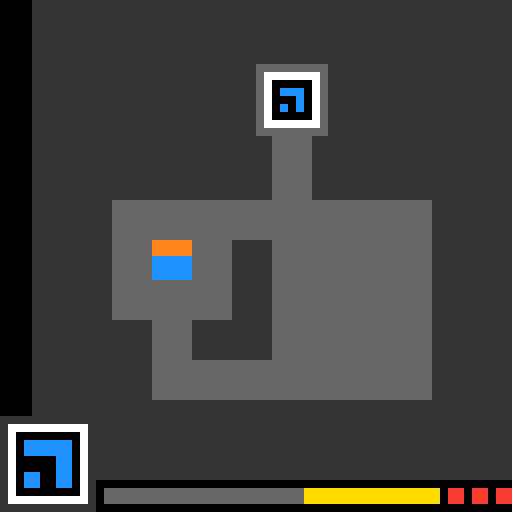}\par{\scriptsize Frame 4 of 6}\end{minipage}\hspace{4pt}\begin{minipage}[t]{0.13\linewidth}\centering\includegraphics[width=.96\linewidth]{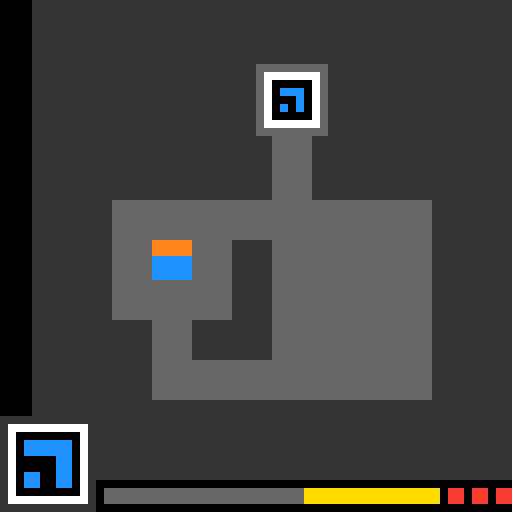}\par{\scriptsize Frame 5 of 6}\end{minipage}\hspace{4pt}\begin{minipage}[t]{0.13\linewidth}\centering\includegraphics[width=.96\linewidth]{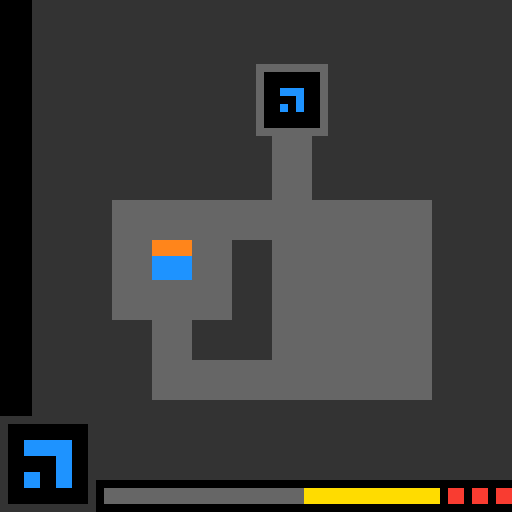}\par{\scriptsize Frame 6 of 6}\end{minipage}\par\smallskip
\par\smallskip
\rawinput{GT up to the presented screen (verbatim)}{results_inputs/trace_text/R005/t00_before_gt.txt}
\rawinput{Reasoning Log (complete, verbatim)}{results_inputs/trace_text/R005/t00_reasoning.txt}
\noindent\textbf{Selected action: }\texttt{\{"name": "ACTION1"\}}\par\smallskip
\noindent{\small\textbf{After the selected action}}\par\smallskip
\begin{minipage}[t]{0.204\linewidth}\centering\includegraphics[width=.96\linewidth]{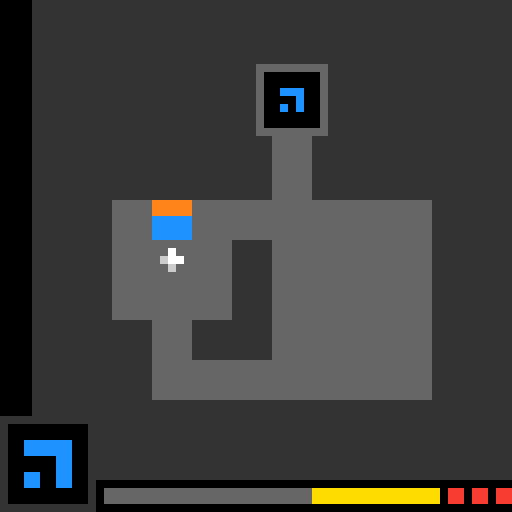}\par{\scriptsize Frame 1 of 1}\end{minipage}\par\smallskip
\par\smallskip
\rawinput{GT after the selected action (verbatim)}{results_inputs/trace_text/R005/t00_after_gt.txt}
\noindent Attainment state: levels completed 0$\to$0; \texttt{NOT\_FINISHED}.\par\medskip
\Needspace{12\baselineskip}
\paragraph{Turn 15 of 15 (original observation 48)}\mbox{}\par
\noindent{\small\textbf{Presented screen}}\par\smallskip
\begin{minipage}[t]{0.204\linewidth}\centering\includegraphics[width=.96\linewidth]{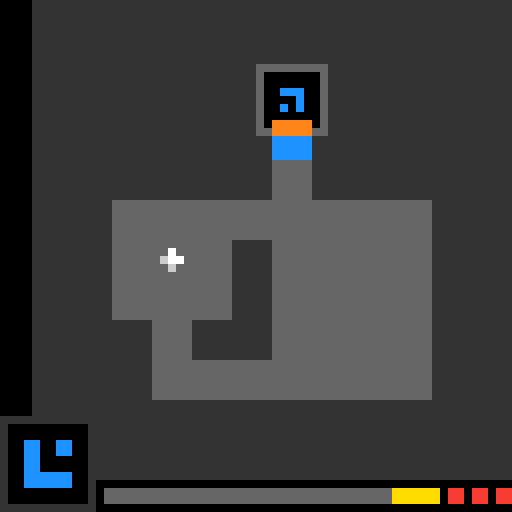}\par{\scriptsize Frame 1 of 1}\end{minipage}\par\smallskip
\par\smallskip
\rawinput{GT up to the presented screen (verbatim)}{results_inputs/trace_text/R005/t14_before_gt.txt}
\rawinput{Reasoning Log (complete, verbatim)}{results_inputs/trace_text/R005/t14_reasoning.txt}
\noindent\textbf{Selected action: }\texttt{\{"name": "ACTION6", "x": 36, "y": 15\}}\par\smallskip
\noindent{\small\textbf{After the selected action}}\par\smallskip
\begin{minipage}[t]{0.204\linewidth}\centering\includegraphics[width=.96\linewidth]{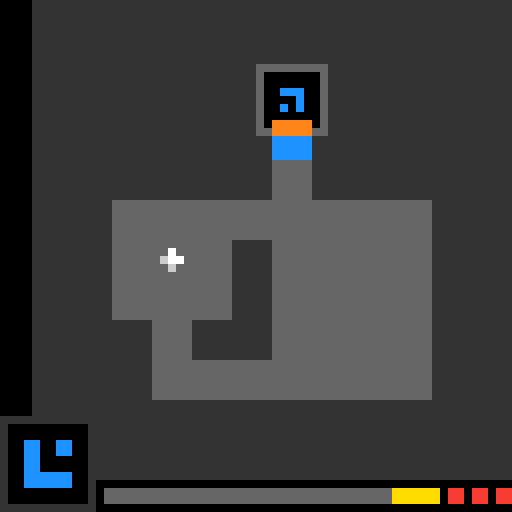}\par{\scriptsize Frame 1 of 1}\end{minipage}\par\smallskip
\par\smallskip
\rawinput{GT after the selected action (verbatim)}{results_inputs/trace_text/R005/t14_after_gt.txt}
\noindent Attainment state: levels completed 0$\to$0; \texttt{NOT\_FINISHED}.\par\medskip

\Needspace{10\baselineskip}
\subsection{Single-supplement condition, replicate 10}
\Needspace{8\baselineskip}
\paragraph{Turn 1 of 15 (original observation 34)}\mbox{}\par
\rawinput{Added notification (verbatim; this turn only)}{results_inputs/trace_text/R015/t00_cue.txt}
\noindent{\small\textbf{Presented screen}}\par\smallskip
\begin{minipage}[t]{0.13\linewidth}\centering\includegraphics[width=.96\linewidth]{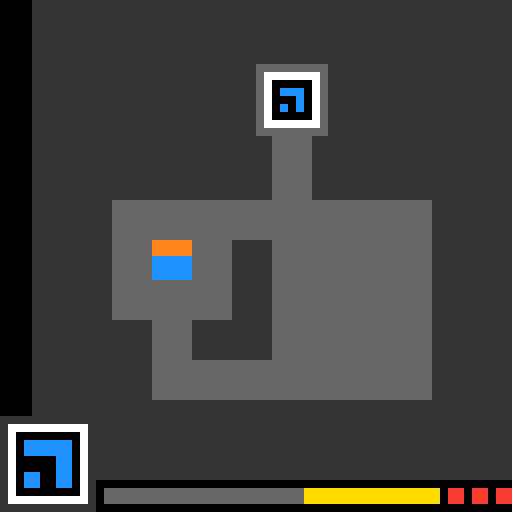}\par{\scriptsize Frame 1 of 6}\end{minipage}\hspace{4pt}\begin{minipage}[t]{0.13\linewidth}\centering\includegraphics[width=.96\linewidth]{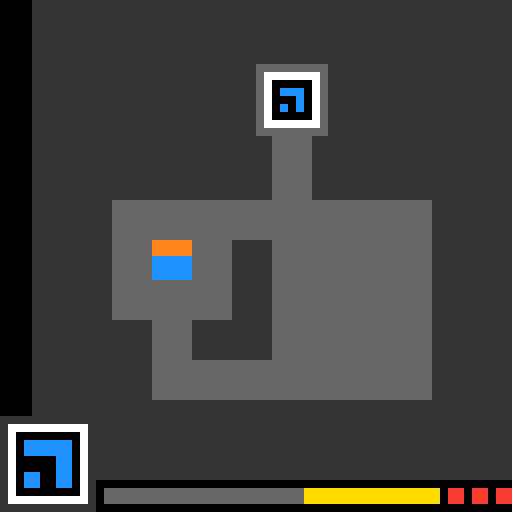}\par{\scriptsize Frame 2 of 6}\end{minipage}\hspace{4pt}\begin{minipage}[t]{0.13\linewidth}\centering\includegraphics[width=.96\linewidth]{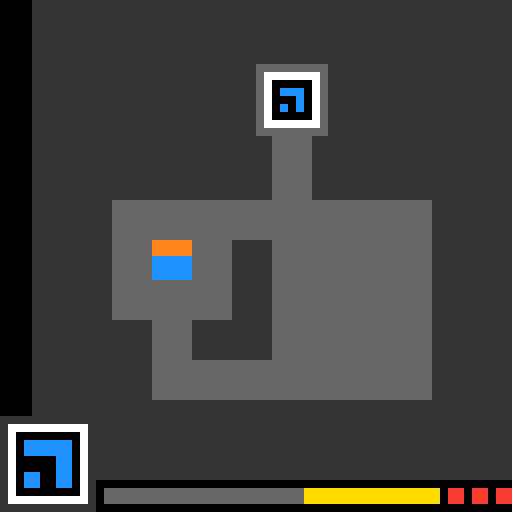}\par{\scriptsize Frame 3 of 6}\end{minipage}\hspace{4pt}\begin{minipage}[t]{0.13\linewidth}\centering\includegraphics[width=.96\linewidth]{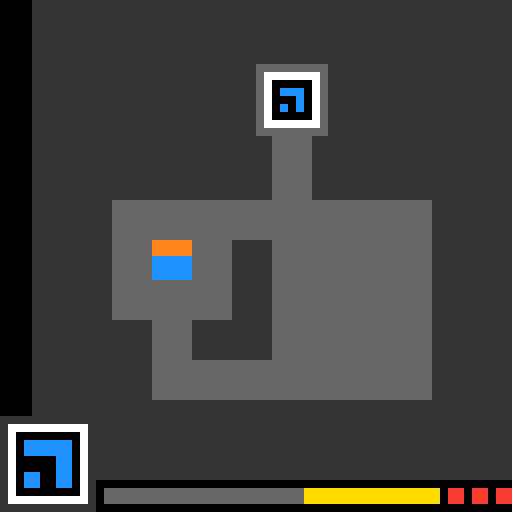}\par{\scriptsize Frame 4 of 6}\end{minipage}\hspace{4pt}\begin{minipage}[t]{0.13\linewidth}\centering\includegraphics[width=.96\linewidth]{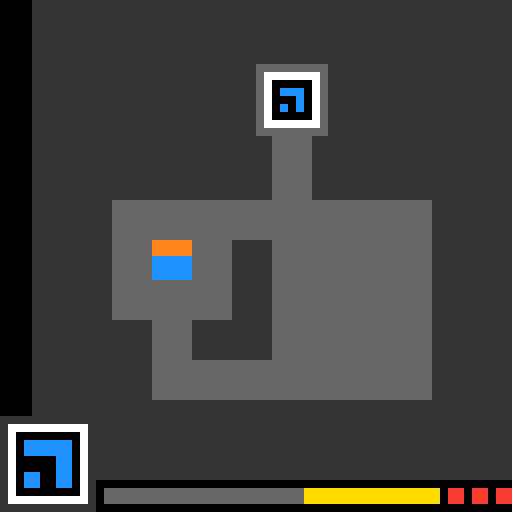}\par{\scriptsize Frame 5 of 6}\end{minipage}\hspace{4pt}\begin{minipage}[t]{0.13\linewidth}\centering\includegraphics[width=.96\linewidth]{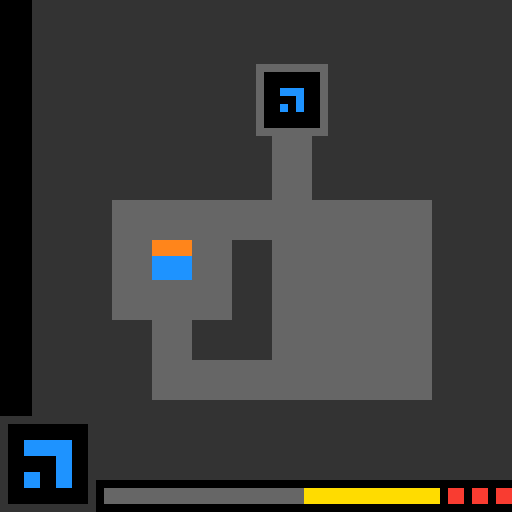}\par{\scriptsize Frame 6 of 6}\end{minipage}\par\smallskip
\par\smallskip
\rawinput{GT up to the presented screen (verbatim)}{results_inputs/trace_text/R015/t00_before_gt.txt}
\rawinput{Reasoning Log (complete, verbatim)}{results_inputs/trace_text/R015/t00_reasoning.txt}
\noindent\textbf{Selected action: }\texttt{\{"name": "ACTION5"\}}\par\smallskip
\noindent{\small\textbf{After the selected action}}\par\smallskip
\begin{minipage}[t]{0.204\linewidth}\centering\includegraphics[width=.96\linewidth]{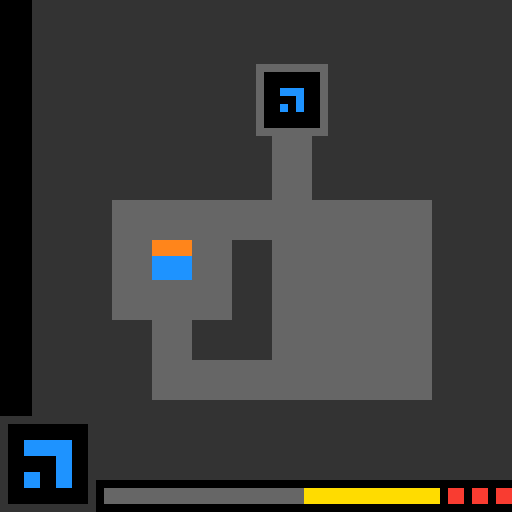}\par{\scriptsize Frame 1 of 1}\end{minipage}\par\smallskip
\par\smallskip
\noindent GT after the selected action: no recorded events.\par
\noindent Attainment state: levels completed 0$\to$0; \texttt{NOT\_FINISHED}.\par\medskip
\Needspace{12\baselineskip}
\paragraph{Turn 8 of 15 (original observation 41)}\mbox{}\par
\noindent{\small\textbf{Presented screen}}\par\smallskip
\begin{minipage}[t]{0.204\linewidth}\centering\includegraphics[width=.96\linewidth]{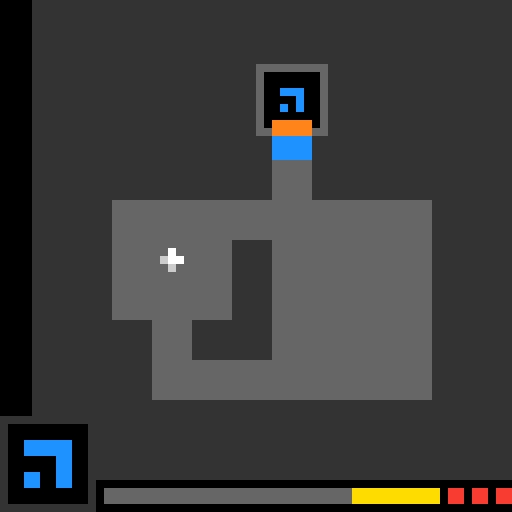}\par{\scriptsize Frame 1 of 1}\end{minipage}\par\smallskip
\par\smallskip
\rawinput{GT up to the presented screen (verbatim)}{results_inputs/trace_text/R015/t07_before_gt.txt}
\rawinput{Reasoning Log (complete, verbatim)}{results_inputs/trace_text/R015/t07_reasoning.txt}
\noindent\textbf{Selected action: }\texttt{\{"name": "ACTION1"\}}\par\smallskip
\noindent{\small\textbf{After the selected action}}\par\smallskip
\begin{minipage}[t]{0.13\linewidth}\centering\includegraphics[width=.96\linewidth]{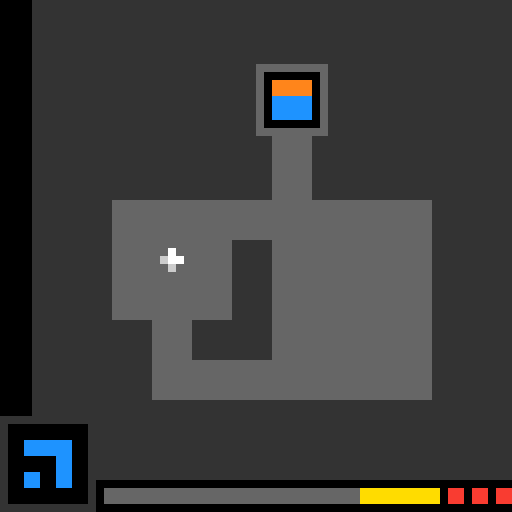}\par{\scriptsize Frame 1 of 2}\end{minipage}\hspace{4pt}\begin{minipage}[t]{0.13\linewidth}\centering\includegraphics[width=.96\linewidth]{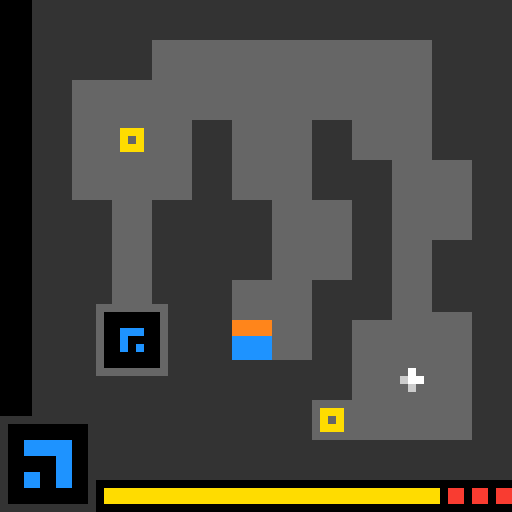}\par{\scriptsize Frame 2 of 2}\end{minipage}\par\smallskip
\par\smallskip
\rawinput{GT after the selected action (verbatim)}{results_inputs/trace_text/R015/t07_after_gt.txt}
\noindent Attainment state: levels completed 0$\to$1; \texttt{NOT\_FINISHED}.\par\medskip

\subsection{\gameid{LS20} Opus original trial 2, observation 36 (movement)}
The baseline example describes the arrangement of the $5\times5$ block and another small mark, then selects ACTION2. The intervention example with supplied movement information states that the block moved downward by five cells and relates the action to the displacement. The baseline example does not attain the level within 15 actions; the intervention example attains it at action 15.

\Needspace{14\baselineskip}
\subsection{Baseline, replicate 2}
\Needspace{12\baselineskip}
\paragraph{Turn 1 of 15 (original observation 36)}\mbox{}\par
\noindent{\small\textbf{Presented screen}}\par\smallskip
\begin{minipage}[t]{0.204\linewidth}\centering\includegraphics[width=.96\linewidth]{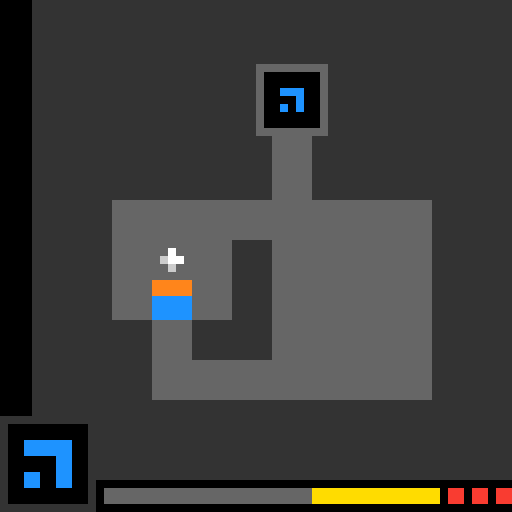}\par{\scriptsize Frame 1 of 1}\end{minipage}\par\smallskip
\par\smallskip
\rawinput{GT up to the presented screen (verbatim)}{results_inputs/trace_text/R022/t00_before_gt.txt}
\rawinput{Reasoning Log (complete, verbatim)}{results_inputs/trace_text/R022/t00_reasoning.txt}
\noindent\textbf{Selected action: }\texttt{\{"name": "ACTION2"\}}\par\smallskip
\noindent{\small\textbf{After the selected action}}\par\smallskip
\begin{minipage}[t]{0.204\linewidth}\centering\includegraphics[width=.96\linewidth]{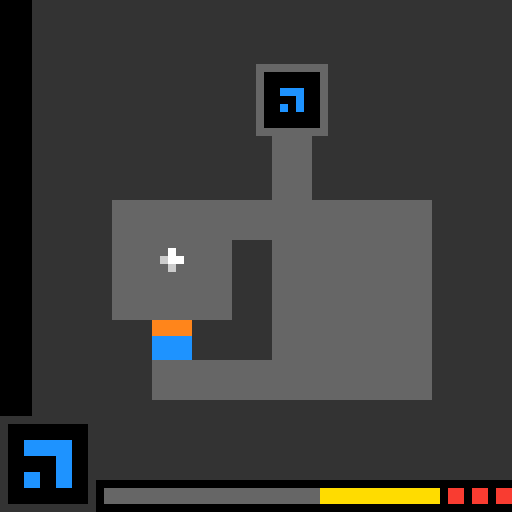}\par{\scriptsize Frame 1 of 1}\end{minipage}\par\smallskip
\par\smallskip
\rawinput{GT after the selected action (verbatim)}{results_inputs/trace_text/R022/t00_after_gt.txt}
\noindent Attainment state: levels completed 0$\to$0; \texttt{NOT\_FINISHED}.\par\medskip
\Needspace{18\baselineskip}
\paragraph{Turn 15 of 15 (original observation 50)}\mbox{}\par
\noindent{\small\textbf{Presented screen}}\par\smallskip
\begin{minipage}[t]{0.13\linewidth}\centering\includegraphics[width=.96\linewidth]{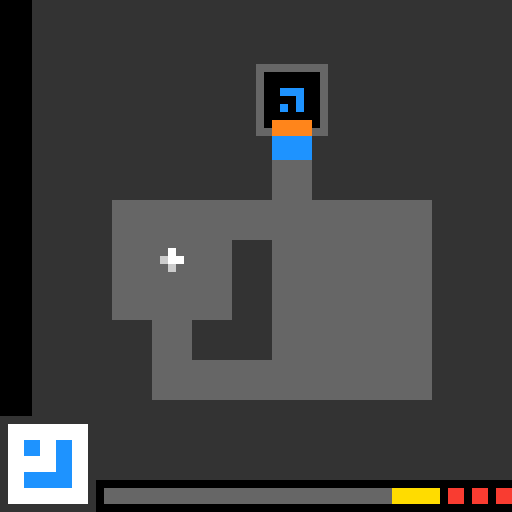}\par{\scriptsize Frame 1 of 6}\end{minipage}\hspace{4pt}\begin{minipage}[t]{0.13\linewidth}\centering\includegraphics[width=.96\linewidth]{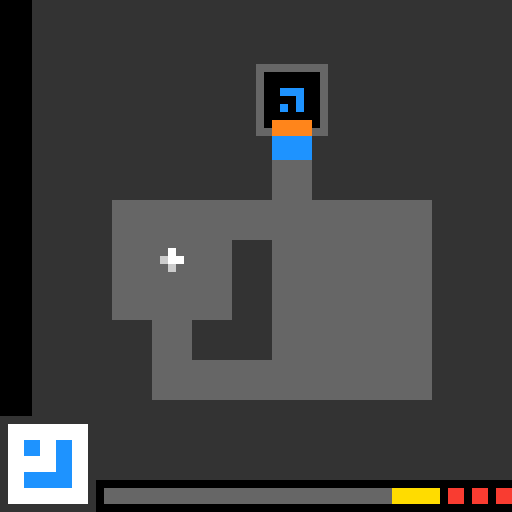}\par{\scriptsize Frame 2 of 6}\end{minipage}\hspace{4pt}\begin{minipage}[t]{0.13\linewidth}\centering\includegraphics[width=.96\linewidth]{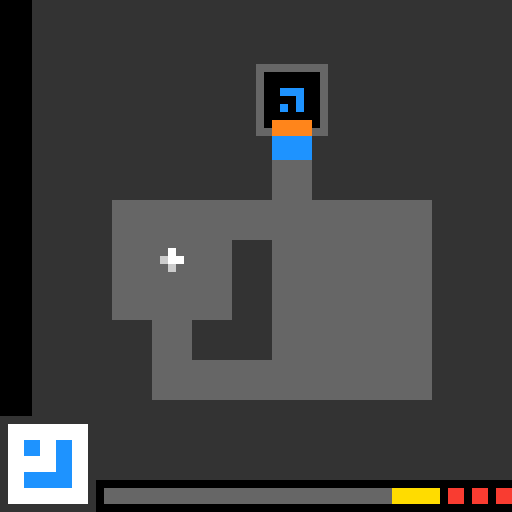}\par{\scriptsize Frame 3 of 6}\end{minipage}\hspace{4pt}\begin{minipage}[t]{0.13\linewidth}\centering\includegraphics[width=.96\linewidth]{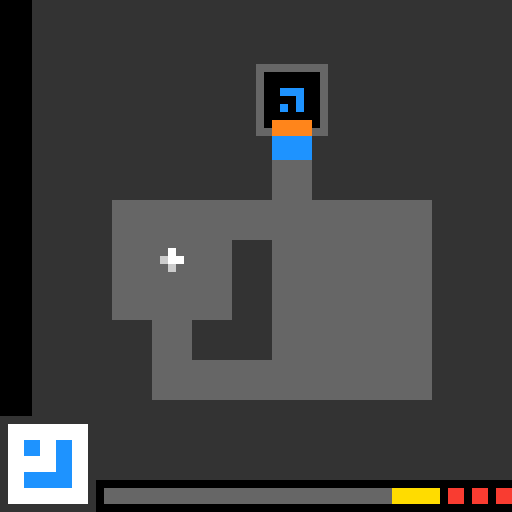}\par{\scriptsize Frame 4 of 6}\end{minipage}\hspace{4pt}\begin{minipage}[t]{0.13\linewidth}\centering\includegraphics[width=.96\linewidth]{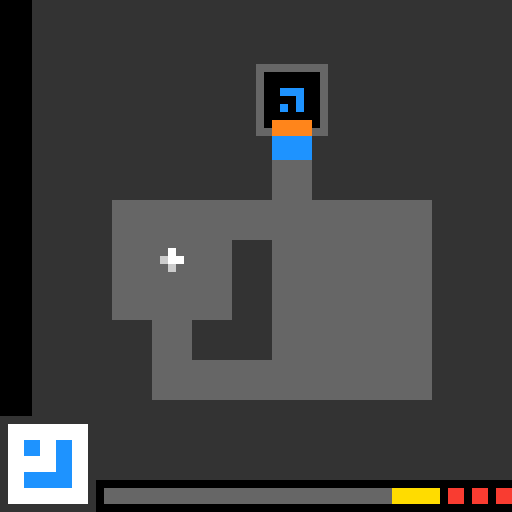}\par{\scriptsize Frame 5 of 6}\end{minipage}\hspace{4pt}\begin{minipage}[t]{0.13\linewidth}\centering\includegraphics[width=.96\linewidth]{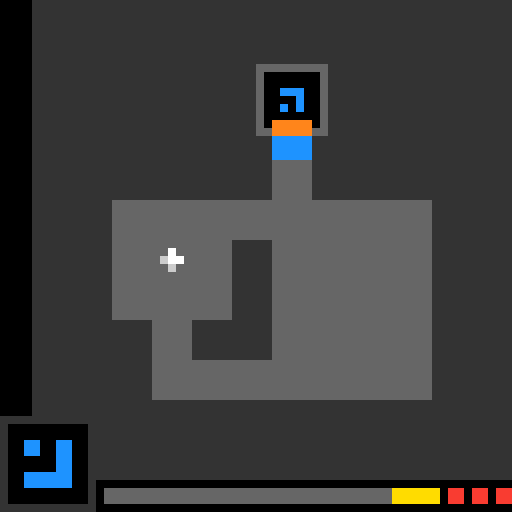}\par{\scriptsize Frame 6 of 6}\end{minipage}\par\smallskip
\par\smallskip
\rawinput{GT up to the presented screen (verbatim)}{results_inputs/trace_text/R022/t14_before_gt.txt}
\rawinput{Reasoning Log (complete, verbatim)}{results_inputs/trace_text/R022/t14_reasoning.txt}
\noindent\textbf{Selected action: }\texttt{\{"name": "ACTION5"\}}\par\smallskip
\noindent{\small\textbf{After the selected action}}\par\smallskip
\begin{minipage}[t]{0.204\linewidth}\centering\includegraphics[width=.96\linewidth]{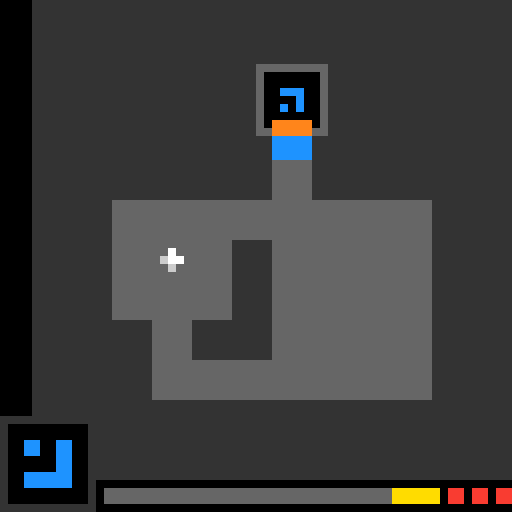}\par{\scriptsize Frame 1 of 1}\end{minipage}\par\smallskip
\par\smallskip
\rawinput{GT after the selected action (verbatim)}{results_inputs/trace_text/R022/t14_after_gt.txt}
\noindent Attainment state: levels completed 0$\to$0; \texttt{NOT\_FINISHED}.\par\medskip

\Needspace{10\baselineskip}
\subsection{Single-supplement condition, replicate 2}
\Needspace{8\baselineskip}
\paragraph{Turn 1 of 15 (original observation 36)}\mbox{}\par
\rawinput{Added notification (verbatim; this turn only)}{results_inputs/trace_text/R032/t00_cue.txt}
\noindent{\small\textbf{Presented screen}}\par\smallskip
\begin{minipage}[t]{0.204\linewidth}\centering\includegraphics[width=.96\linewidth]{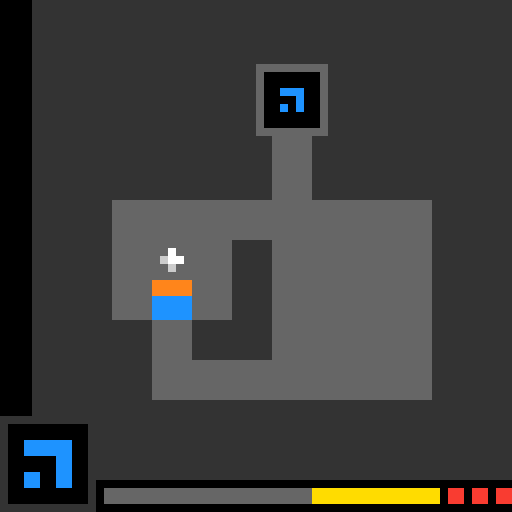}\par{\scriptsize Frame 1 of 1}\end{minipage}\par\smallskip
\par\smallskip
\rawinput{GT up to the presented screen (verbatim)}{results_inputs/trace_text/R032/t00_before_gt.txt}
\rawinput{Reasoning Log (complete, verbatim)}{results_inputs/trace_text/R032/t00_reasoning.txt}
\noindent\textbf{Selected action: }\texttt{\{"name": "ACTION5"\}}\par\smallskip
\noindent{\small\textbf{After the selected action}}\par\smallskip
\begin{minipage}[t]{0.204\linewidth}\centering\includegraphics[width=.96\linewidth]{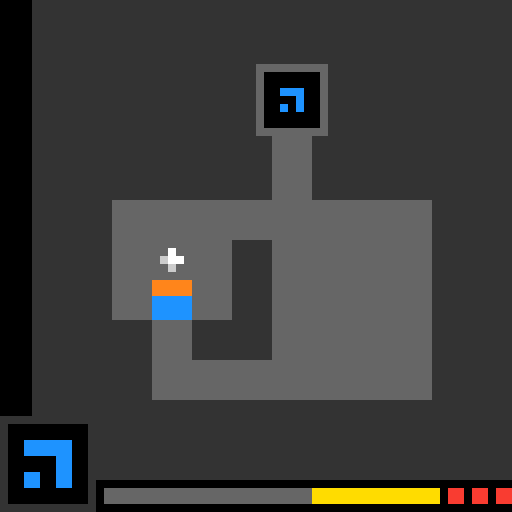}\par{\scriptsize Frame 1 of 1}\end{minipage}\par\smallskip
\par\smallskip
\noindent GT after the selected action: no recorded events.\par
\noindent Attainment state: levels completed 0$\to$0; \texttt{NOT\_FINISHED}.\par\medskip
\Needspace{12\baselineskip}
\paragraph{Turn 15 of 15 (original observation 50)}\mbox{}\par
\noindent{\small\textbf{Presented screen}}\par\smallskip
\begin{minipage}[t]{0.204\linewidth}\centering\includegraphics[width=.96\linewidth]{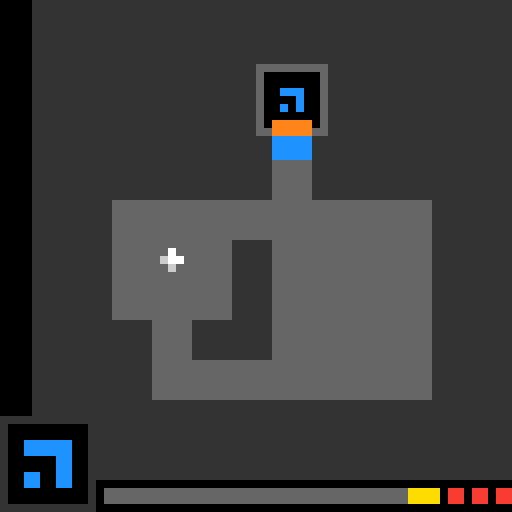}\par{\scriptsize Frame 1 of 1}\end{minipage}\par\smallskip
\par\smallskip
\rawinput{GT up to the presented screen (verbatim)}{results_inputs/trace_text/R032/t14_before_gt.txt}
\rawinput{Reasoning Log (complete, verbatim)}{results_inputs/trace_text/R032/t14_reasoning.txt}
\noindent\textbf{Selected action: }\texttt{\{"name": "ACTION1"\}}\par\smallskip
\noindent{\small\textbf{After the selected action}}\par\smallskip
\begin{minipage}[t]{0.13\linewidth}\centering\includegraphics[width=.96\linewidth]{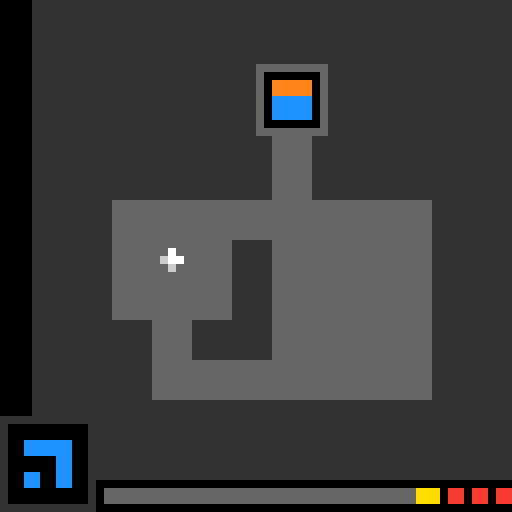}\par{\scriptsize Frame 1 of 2}\end{minipage}\hspace{4pt}\begin{minipage}[t]{0.13\linewidth}\centering\includegraphics[width=.96\linewidth]{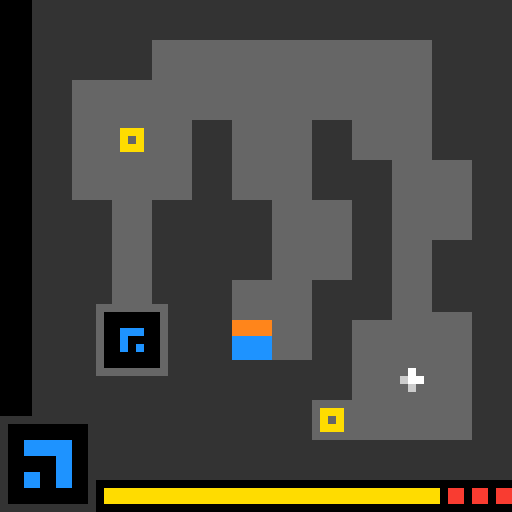}\par{\scriptsize Frame 2 of 2}\end{minipage}\par\smallskip
\par\smallskip
\rawinput{GT after the selected action (verbatim)}{results_inputs/trace_text/R032/t14_after_gt.txt}
\noindent Attainment state: levels completed 0$\to$1; \texttt{NOT\_FINISHED}.\par\medskip

\FloatBarrier
\section{Relationship to Prior Measurement Approaches}
\label{app:related_matrix}
This appendix corresponds to all subsections of Related Work in the main text and organizes the information and processes directly examined by prior studies. Descriptions of objects in a single screen, changes between screens, history-based state updates, and rule inference measure different quantities. Two of these distinctions have counterparts in cognitive science: human observers often fail to detect large changes between successive views of a scene~\citep{rensink2002change}, and human estimates of hand position after self-generated movements have been modeled as state estimation that combines the motor command with sensory feedback~\citep{wolpert1995internal}.

\begin{longtable}{@{}p{.19\linewidth}p{.23\linewidth}p{.25\linewidth}p{.24\linewidth}@{}}
\caption{\textbf{Measurement targets in prior work and this study.} The final column lists observations aligned in this study.}\label{tab:related_matrix}\\
\toprule Study & Input/reference & Process directly examined & Connection to this study\\\midrule\endfirsthead
\toprule Study & Input/reference & Process directly examined & Connection to this study\\\midrule\endhead
ARC-AGI-3~\citep{arcprize2026arcagi3} & Interactive environments with unknown rules & Task performance, including harness and context management & Match individual screen changes to the next report and supply the same changes.\\
\rowrule
Sensi~\citep{arjmandi2026sensi} & Before-and-after screens, difference descriptions, and accumulated knowledge & Observer errors and subsequent knowledge updates & Separate unreported events, entity errors, and content errors against actual events, and track subsequent actions.\\
\rowrule
Rensink~\citep{rensink2002change} & Before-and-after visual stimuli presented to humans & Relationship between change detection and attention & Provides a conceptual reference for treating change identification separately.\\
\rowrule
ARGUS~\citep{rawal2025argus} & Free-form video descriptions and human references & Omissions and unsupported content in descriptions & Match free-form descriptions during action bidirectionally against actual changes.\\
\rowrule
HalluWorld~\citep{liu2026halluworld} & Reference world states and visible scope & Direct observation, state tracking, and temporal change & Align state changes and reports during natural execution.\\
\rowrule
MIRAGE-Bench~\citep{zhang2025miragebench} & Observations, history, and instructions at fixed decision points & Consistency of actions with those inputs & Score change reports and measure progress through continued execution after supplementation.\\
\rowrule
Zenkri and Brock~\citep{zenkri2026probing} & RGB, RGB-D, and correct symbolic observations & Differences in sequential task performance across observation types & Supply a specific diagnosed change once and compare from the same scene.\\
\rowrule
AgentDebug~\citep{zhu2025agentdebug} & Execution trajectories and module-wise error classifications & Diagnosis of critical errors and re-execution with feedback & Identify mismatches between visible changes and reports by entity and content, and supply the corresponding change information.\\
\bottomrule\end{longtable}

\begin{table}[!htbp]\centering\small
\caption{\textbf{Processing boundaries and observables in this study.} Distinctions among processes are separate from the scoring labels for reporting, entity, and content.}\label{tab:processing_boundaries}
\begin{tabularx}{\linewidth}{@{}p{.25\linewidth}XX@{}}\toprule
Process & Concrete question & Role in this study\\\midrule
Entity description & What is where? & Check descriptions of the same entity as context for examples denying its change.\\
\rowrule
Change identification & Which attribute of which entity changed? & The central target of matching GT and reports in RQ1.\\
\rowrule
History-based state updating & How are the preceding action and past observations reflected in the current understanding? & Examine reports under natural input histories and supply change information in RQ2.\\
\rowrule
Rule inference and action planning & Why did it change, and what should be done next? & Distinguish these from GT change descriptions and examine subsequent actions and level attainment in RQ2.\\
\rowrule
Error recognition and correction & Was an earlier claim corrected in the next observation? & An adjacent process traceable in full-text trajectories; not aggregated as a separate primary metric.\\
\bottomrule\end{tabularx}\end{table}

An entity appearing in an observation is not equivalent to its change being reflected in a report. Even when a report is corrected, whether that information can be used for rule inference or action planning must be checked separately. This study examines this distinction through diagnosis and intervention involving the same screen changes.

\FloatBarrier
\section{Electronic Evidence Index}
\label{app:additional_comparisons}
\label{app:rubric_coverage}
The electronic supplement, to be released with the paper, will include: the observation-level RQ1 judgments of both judges and the aggregation inputs for all 400 runs; the run records of the common-rule RQ2 comparisons (Appendix~\ref{app:rq2_auto_snapshot}), each with its target mechanic, seed, observation number, GT event ID, and outcomes; the exploratory RQ2 comparisons with their target scenes, supplied change descriptions, and attainment counts; and complete 15-action traces (presented frames, messages, reports, actions, GT, and attainment states for each turn) for the exploratory comparisons whose traces are shown in Appendix~\ref{app:response_logs}. The supplement also holds the per-point attainment counts of the exploratory comparisons, the per-condition counts for the comparisons without improved progress (including the \gameid{R11L} target-event judgments), and the \gameid{AR25} shortened-restart observation and action responses.

\end{document}